\documentclass{article}
\usepackage{iclr2027_conference,times}

\usepackage{amsmath,amsfonts,bm}

\def\eqref#1{equation~\ref{#1}}

\def\1{\bm{1}}

\DeclareMathAlphabet{\mathsfit}{\encodingdefault}{\sfdefault}{m}{sl}
\SetMathAlphabet{\mathsfit}{bold}{\encodingdefault}{\sfdefault}{bx}{n}

\usepackage{hyperref}
\usepackage{url}
\hypersetup{
  hypertexnames=false,
  pdftitle={Complementary Retrieval Geometries for Enhancing Multivariate Time Series Forecasting},
  pdfauthor={Kaipeng Xu, Xiang Liu, Yan Wang, Yanyu Chen, Shan Liu}
}
\usepackage{booktabs}
\usepackage{array}
\usepackage{graphicx}
\usepackage{multirow}
\usepackage{longtable}
\usepackage{amssymb}
\usepackage{algorithm}
\usepackage{float}
\usepackage{algpseudocode}
\usepackage{placeins}
\usepackage{pifont}
\AtBeginEnvironment{figure}{\setlength{\abovecaptionskip}{4pt}}
\AtBeginEnvironment{figure*}{\setlength{\abovecaptionskip}{4pt}}
\newcommand{\obsnum}[1]{\raisebox{-0.08ex}{\scalebox{1.12}{\ding{#1}}}}
\makeatletter

\newif\ifappendixtoc
\appendixtocfalse
\let\coreg@addcontentsline\addcontentsline
\renewcommand{\addcontentsline}[3]{%
  \coreg@addcontentsline{#1}{#2}{#3}%
  \ifappendixtoc
    \ifstrequal{#2}{section}{\coreg@addcontentsline{atoc}{#2}{#3}}{}
    \ifnum\value{section}=4
      \ifstrequal{#2}{subsection}{\coreg@addcontentsline{atoc}{#2}{#3}}{}
      \ifstrequal{#2}{subsubsection}{\coreg@addcontentsline{atoc}{#2}{#3}}{}
    \else\ifnum\value{section}=5
      \ifstrequal{#2}{subsection}{\coreg@addcontentsline{atoc}{#2}{#3}}{}
      \ifstrequal{#2}{subsubsection}{\coreg@addcontentsline{atoc}{#2}{#3}}{}
    \fi\fi
  \fi
}
\newcommand{\appendixcontents}{%
  \clearpage
  \section*{Appendix Contents}
  \thispagestyle{plain}
  \@starttoc{atoc}
  \clearpage
}
\makeatother

\title{Complementary Retrieval Geometries for Enhancing Multivariate Time Series Forecasting}

\author{%
  \begin{minipage}[t]{\dimexpr\textwidth-2\tabcolsep\relax}
  \raggedright\normalfont
  \textbf{Kaipeng Xu\textsuperscript{1}, Xiang Liu\textsuperscript{1}\thanks{Corresponding author: Xiang Liu (\href{mailto:liux22@jiangnan.edu.cn}{\nolinkurl{liux22@jiangnan.edu.cn}}).}, Yan Wang\textsuperscript{1}, Yanyu Chen\textsuperscript{1}, Shan Liu\textsuperscript{2}}\\[0.6em]
  {\small
  \textsuperscript{1}School of Automation and Intelligent Science, Jiangnan University, Wuxi 214122, China\\[0.3em]
  \textsuperscript{2}School of Automation, Southeast University, Nanjing 210096, China\\[0.5em]
  \href{mailto:1050324217@stu.jiangnan.edu.cn}{\nolinkurl{1050324217@stu.jiangnan.edu.cn}},
  \href{mailto:liux22@jiangnan.edu.cn}{\nolinkurl{liux22@jiangnan.edu.cn}}\\
  \href{mailto:wangyan88@jiangnan.edu.cn}{\nolinkurl{wangyan88@jiangnan.edu.cn}},
  \href{mailto:7241905006@stu.jiangnan.edu.cn}{\nolinkurl{7241905006@stu.jiangnan.edu.cn}}\\
  \href{mailto:liushan22@seu.edu.cn}{\nolinkurl{liushan22@seu.edu.cn}}}
  \end{minipage}%
}

\iclrfinalcopy

\begin{document}

\maketitle
\lhead{Accepted as a conference paper at ICLR 2027}

\begin{abstract}
Retrieval-augmented forecasting provides multivariate time-series forecasters with additional evidence by reusing trajectories that follow similar historical states; its effectiveness depends on how predictive historical similarity is defined. Existing methods typically organize retrieval around one principal criterion, causing a target variable's temporal shape and its dynamic role in a multivariate system to share the same similarity definition. We propose CoReG, a complementary retrieval framework for multivariate time-series forecasting. CoReG constructs two semantically distinct retrieval geometries: TimeGeo matches the target variable's multiscale temporal shape, while RoleGeo matches its system role using stable cross-variate relations and time-aligned role responses. The two paths independently retrieve the target variable's own historical future segments, form separate views relative to the same frozen backbone forecast, and produce the final prediction through symmetric merging. Across ten datasets and seven forecasting Backbones, CoReG reduces MSE in 68 of 70 dataset--Backbone pairs and MAE in all 70 pairs, with mean relative reductions of 14.06\% and 10.12\%, respectively. Code is available at \url{https://github.com/18e0-x/CoReg}.

\end{abstract}

\section{Introduction}

Multivariate time-series forecasting generates multiple future steps from historical observations of multiple variables and has been applied to settings such as energy-load and traffic forecasting~\citep{lai2018modeling,song2020stsgcn}. Modern forecasters learn temporal dependencies from the current history window and explicitly model cross-variate dependencies to generate the future sequence~\citep{zhang2023crossformer,liu2024itransformer}. Retrieval-augmented forecasting adds another source of information by searching the training history for reference segments and using their subsequent values as external evidence for the current prediction. MQ-ReTCNN, ReTime, RATD, RAFT, and PFRP all demonstrate the predictive value of such historical evidence~\citep{yang2022mqretcnn,jing2022retime,liu2024ratd,han2025raft,du2026pfrp}. Retrieval-augmented forecasting therefore faces a basic question: \textbf{\textit{what makes a historical state similar for future prediction?}}

Existing retrieval methods typically organize candidate segments according to historical patterns, representational similarity, or global temporal structure~\citep{yang2022mqretcnn,jing2022retime,liu2024ratd,han2025raft,cao2026gtr}. This single-geometry retrieval paradigm uses one retrieval space to determine both which candidates are selected and what their evidence means. For multivariate series, whether one geometry can express every predictive historical analogy remains an open question.

\textbf{\textit{\obsnum{172} Temporal resemblance is only one source of predictive analogy.}} Historical analogies can arise from the target variable's temporal shape, including trends, periodic phases, local fluctuations, and transitions at different time scales. Multi-scale forecasting studies decompose or aggregate dynamics over different temporal ranges to extract local and global temporal structure~\citep{wu2021autoformer,wang2023micn}. Whether the target variable has exhibited a similar waveform in the past therefore provides a natural basis for retrieving future responses. However, this view describes only how the target variable evolves in isolation; it does not characterize its relative state within the surrounding multivariate system.

\textbf{\textit{\obsnum{173} Predictive analogy can also arise from system role.}} In a multivariate system, synchronized changes, cross-variate dependencies, and lead--lag relations between the target and other variables also carry predictive information. Studies of spatiotemporal synchronization, cross-dimension dependence, and leading indicators show that these relations can improve target prediction~\citep{song2020stsgcn,zhang2023crossformer,liu2024itransformer,zhao2024lift}. Consequently, two target windows can have different local waveforms yet correspond to useful future responses when they occupy similar dynamic roles. We refer to these two sources of similarity as temporal shape and system role.

\begin{figure}[t]
    \centering
    \includegraphics[width=\linewidth]{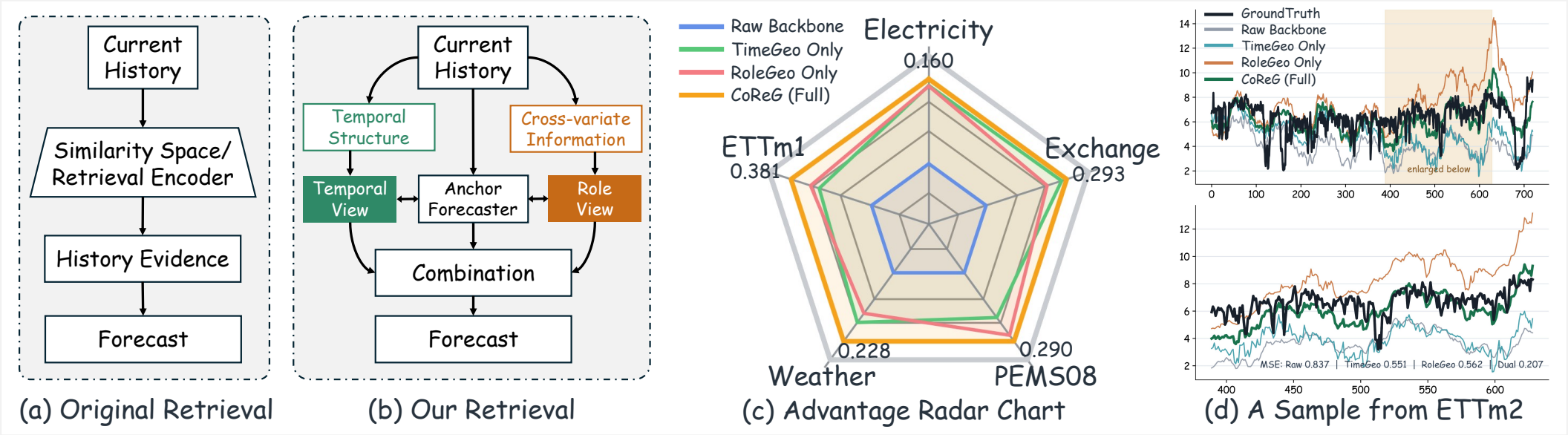}
    \caption{From a single retrieval space to complementary retrieval geometries. (a) A single retrieval paradigm selects historical evidence using one notion of similarity. (b) CoReG retrieves evidence from temporal-shape and system-role views to enhance a shared forecaster. (c) The relative strengths of the two views vary across datasets, while their combination delivers more consistently low errors. (d) A representative window shows their distinct corrections and complementary result. A larger radar radius indicates lower error.}
    \label{fig:introduction}
    \vspace{-12pt}
\end{figure}

\textbf{\textit{\obsnum{174} No single retrieval geometry is sufficient across forecasting conditions.}} Figure~\ref{fig:introduction}(c) shows that the relative strengths of the temporal-shape and system-role views vary across datasets, with no fixed ordering between the two branches. This variation indicates that predictive historical analogies depend on the dataset and forecasting condition: some conditions favor matching the target variable's temporal shape, whereas others rely more on its dynamic role in the system. A single retrieval geometry therefore cannot reliably cover all forecasting states, motivating complementary retrieval geometries.

These observations indicate that the central challenge is to represent heterogeneous predictive analogies while retaining reliable retrieval matches. Temporal shape and system role correspond to different predictive geometries; placing them in one space mixes the sources of historical evidence and weakens state-specific evidence reading. This motivates the central question of this paper: \textbf{\textit{can independent retrieval geometries preserve the semantics of different predictive similarities and use them as complementary historical evidence for joint forecasting?}}

To answer this question, we propose CoReG (Complementary Retrieval Geometries), which decomposes predictive historical similarity into two semantically independent retrieval geometries: temporal shape and system role. TimeGeo searches for historical references according to the target variable's multiscale temporal shape, whereas RoleGeo matches historical states according to the target's dynamic role in the multivariate system. The two paths retrieve historical future segments of the target variable, form independent enhanced views relative to the same frozen Backbone forecast, and produce the final prediction through symmetric fusion. Experiments across ten datasets and seven forecasting Backbones show that both geometries provide useful predictive evidence, their relative effects vary with the dataset, forecasting horizon, and prediction state, and their combination yields more consistent forecasting gains. Based on this design and these empirical findings, our main contributions are summarized as follows:

\noindent\textbf{\textit{\obsnum{172} Conceptual Perspective.}} We introduce a complementary retrieval-geometry perspective for multivariate retrieval-augmented forecasting, organizing historical similarity into temporal shape and system role.

\noindent\textbf{\textit{\obsnum{173} Methodological Framework.}} We construct two independent retrieval paths, TimeGeo and RoleGeo, so that target-local temporal structure and cross-variate dynamics separately participate in selecting target-owned future-value evidence, while joint forecasting preserves their complementarity.

\noindent\textbf{\textit{\obsnum{174} Empirical Findings.}} We show that TimeGeo and RoleGeo provide differentiated predictive evidence whose relative strengths vary across forecasting conditions, while their combination yields reliable improvements across datasets and forecasting Backbones.

\section{Related Works}

\subsection{Multivariate Time Series Forecasting and Cross-Variate Modeling}

Multivariate time series forecasting builds predictors through temporal representations and cross-variate interactions. DLinear shows that simple linear mappings can form strong forecasting baselines~\citep{zeng2023dlinear}; PatchTST extends the effective history through patching and channel-independent modeling~\citep{nie2023patchtst}; iTransformer treats variables as tokens and learns their dependencies with attention~\citep{liu2024itransformer}; and Crossformer jointly captures temporal and cross-variate dependencies~\citep{zhang2023crossformer}. Recent work continues this line: PatchMLP and CSformer coordinate channel-independent processing with cross-variate mixing~\citep{tang2025patchmlp,wang2025csformer}, PHAT models heterogeneous periodicity across variables~\citep{ma2026phat}, and ChannelTokenFormer jointly addresses channel dependencies, asynchronous sampling, and missing observations~\citep{jang2026channeltokenformer}. These methods mainly forecast from the joint representation of the current multivariate input.

\subsection{Retrieval-Augmented Forecasting}

Retrieval-augmented forecasting extracts reference evidence from historical data or external knowledge to complement a local history window. RATD injects reference series with similar representations into diffusion denoising~\citep{liu2024ratd}, and RAFT retrieves pattern-similar historical candidates and their subsequent values~\citep{han2025raft}. PFRP uses a fixed-size global memory bank to provide retrieval forecasts for local univariate forecasters~\citep{du2026pfrp}, while GTR retrieves global temporal representations to extend the context of multivariate forecasting backbones~\citep{cao2026gtr}.

\begin{table}[H]
\centering
\caption{Concise comparison between CoReG and directly related retrieval-augmented forecasting methods. Methods are ordered by publication year. Cross-variate retrieval evidence indicates that retrieval explicitly uses structural or role information across variables.}
\label{tab:main-retrieval-comparison}
\small
\setlength{\tabcolsep}{2.7pt}
\resizebox{\columnwidth}{!}{%
\begin{tabular}{l l c c c}
\toprule
Method & Retrieval criterion & Multivariate Forecasting & Plug-and-Play & Cross-variate \\
\midrule
RATD (2024) & Pre-trained representation distance & \checkmark & $\times$ & $\times$ \\
RAFT (2025) & Historical-pattern similarity & \checkmark & $\times$ & $\times$ \\
PFRP (2026) & Representation-feature similarity & $\times$ & \checkmark & $\times$ \\
GTR (2026) & Global temporal representation & \checkmark & \checkmark & $\times$ \\
RAST (2026) & Spatio-temporal representation similarity & $\times$ & \checkmark & $\times$ \\
SpecReTF (2026) & Amplitude + phase + frame weights & \checkmark & \checkmark & $\times$ \\
CoReG (Ours) & Temporal shape + system role & \checkmark & \checkmark & \checkmark \\
\bottomrule
\end{tabular}
}
\end{table}

Retrieval methods also organize historical similarity through different representations. RAST separately encodes and retrieves spatial and temporal patterns, then fuses the retrieved representations to enhance traffic forecasting~\citep{ruan2026rast}; SpecReTF measures historical-window similarity using amplitude distributions and phase in the short-time frequency domain~\citep{nguyen2026specretf}. As shown in Table~\ref{tab:main-retrieval-comparison}, CoReG retrieves the target variable's historical future evidence based on multiscale temporal shape and system role under stable-relation supervision, and uses both types of evidence to enhance forecasting.

\section{Method}\label{sec:method}

\subsection{Overview and Paired Anchor}

\begin{figure}[H]
\centering
\includegraphics[width=\textwidth]{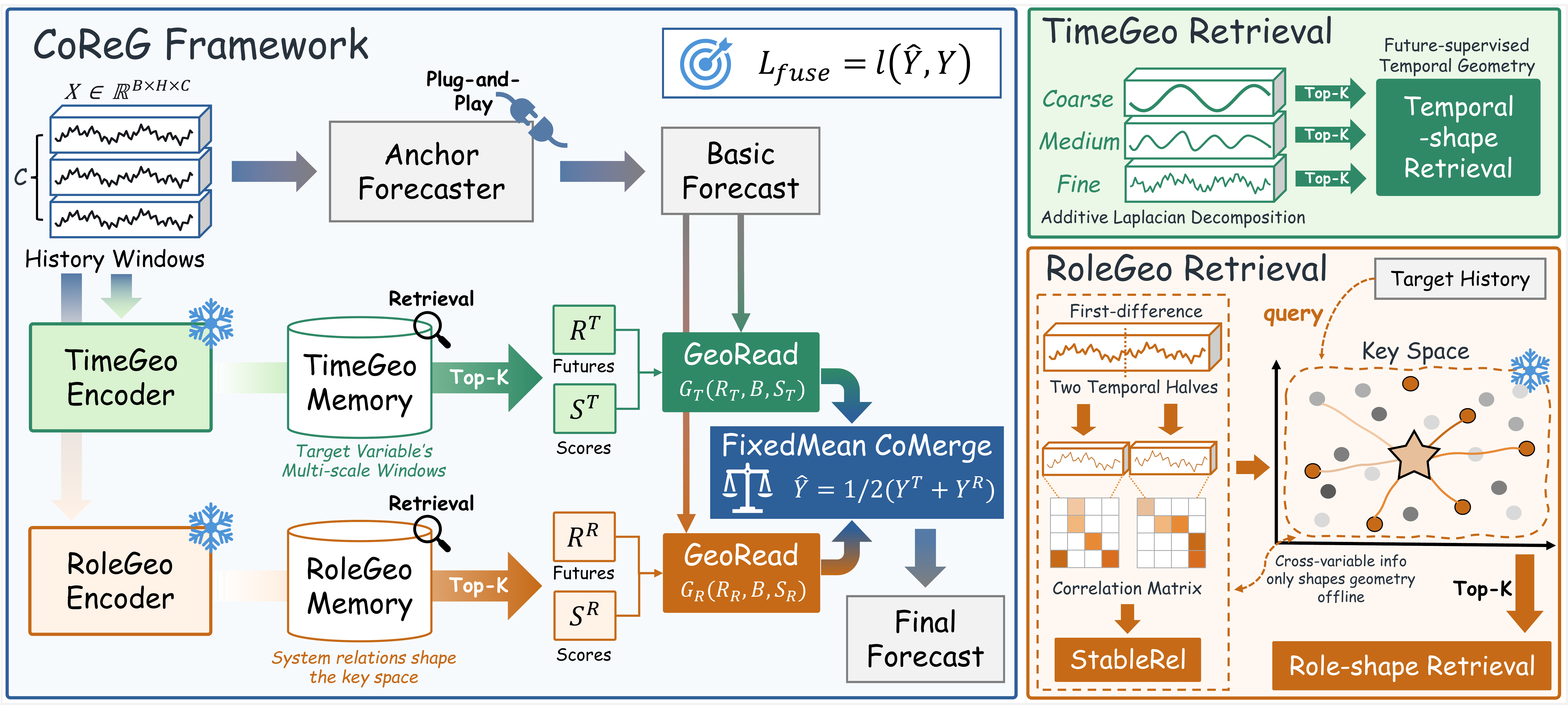}
\caption{Overview of CoReG. A frozen Anchor provides the shared forecast for both paths. TimeGeo and RoleGeo retrieve historical predictive evidence according to temporal shape and system role, and independent GeoRead modules form two enhanced views. FixedMean CoMerge combines these views into the final prediction. The right panels summarize the construction of the two retrieval geometries.}
\label{fig:coreg-framework}
\end{figure}

CoReG targets multivariate time-series forecasting. Given a historical window $X\in\mathbb{R}^{N\times L\times C}$, the task is to produce $\widehat{Y}\in\mathbb{R}^{N\times H\times C}$ over a horizon of length $H$, where $N$, $L$, and $C$ denote the batch size, history length, and number of variables, respectively. For a target variable, predictive historical analogies arise from both its temporal shape and its dynamic role in the multivariate system. CoReG therefore constructs two predictive retrieval geometries, TimeGeo and RoleGeo, and attaches their retrieval evidence to a paired backbone. As shown in Figure~\ref{fig:coreg-framework}, the framework contains a shared Anchor forecast, two independent retrieval paths, and a final symmetric merger.

CoReG uses the trained checkpoint of the paired backbone as an Anchor Forecaster $A$. The Anchor remains frozen during fusion training and inference and produces the shared baseline forecast:
\begin{equation}
B_{\mathrm{anc}}=A(X),\qquad B_{\mathrm{anc}}\in\mathbb{R}^{N\times H\times C}.
\end{equation}
For target variable $c$, TimeGeo and RoleGeo produce retrieval forecasts $R_T,R_R$ and adjusted Top-$K$ scores $S_T,S_R$, respectively. Two independent GeoRead modules combine each retrieval forecast with the shared Anchor to form two complete forecast views.

\subsection{Shared Windows, Memory, and Retrieval Protocol}

Both paths follow the same history--future window and candidate retrieval protocol. For training-series start time $t$ and variable $c$, we define a length-$L$ history and its immediately following length-$H$ future as
{
\begin{equation}
h_{t,c}=V_{t:t+L-1,c},\qquad f_{t,c}=V_{t+L:t+L+H-1,c}.
\end{equation}}
Window starts slide along the time axis, so adjacent windows can overlap. Each complete window lies within the training series, and memories are constructed separately for each forecast horizon. For a one-dimensional window $u$, each path applies window-level normalization to its input and future value:
{
\begin{equation}
\mu(u)=\frac{1}{|u|}\sum_i u_i,\qquad
\sigma(u)=\mathrm{Std}(u)\vee 10^{-6},\qquad
\bar{u}=\frac{u-\mu(u)}{\sigma(u)}.
\end{equation}}

Each path maintains a separate memory for every variable. Candidate windows are partitioned into contiguous time strata; each stratum keeps the actual window whose predictive encoding is closest to the stratum centroid, together with its history key, normalized future value, and start time:
{
\begin{equation}
\mathcal{M}_c=\{(k_{m,c},\tilde{f}_{m,c},t_m)\}_{m=1}^{M}.
\end{equation}}
Contrastive training and fusion-stage retrieval mask candidates whose complete history--future interval overlaps the current sample. Retrieval first selects Top-$K$ legal memory entries by query--key dot-product similarity $a_m$. A two-layer fully connected confidence network with GELU activation takes the normalized current history and candidate future and outputs $g_m\in(0,1)$ through a sigmoid. TimeGeo uses the corresponding history and future components at each scale. Candidates retain their original similarity ranking; the adjusted score and aggregation weight are
{
\begin{equation}
r_m=a_mg_m,\qquad
\alpha_m=\frac{\exp(r_m)}{\sum_{j=1}^{K}\exp(r_j)}.
\end{equation}}
Candidate futures are aggregated using $\alpha_m$, and the adjusted scores form the GeoRead input $S_T$ or $S_R$. Encoder outputs are further L2-normalized. Both paths use the same form of predictive contrastive loss, with positives selected from their respective supervision signatures. Each path has an independent two-layer fully connected predictive encoder with ReLU activation, and training uses no additional data augmentation.

\subsection{TimeGeo: Multiscale Temporal-Shape Retrieval}

TimeGeo retrieves multiscale temporal shapes from the target variable itself. Slow evolution, intermediate transitions, and local perturbations in a historical window can carry distinct predictive implications. TimeGeo compares these components independently and reconstructs their retrieved future evidence into one forecast window.

Let $P_s(u)$ denote non-overlapping block averaging of a one-dimensional window $u$ with block length $s$, with each block average repeated to the original length. With the scale set $\mathcal{S}=(4,2,1)$, TimeGeo constructs three additive components:
\begin{equation}
\ell_4(u)=P_4(u),\qquad
\ell_2(u)=P_2(u)-P_4(u),\qquad
\ell_1(u)=u-P_2(u).
\end{equation}
\begin{equation}
u=\ell_4(u)+\ell_2(u)+\ell_1(u).
\end{equation}
Here, $\ell_4$ retains slow variation, $\ell_2$ expresses intermediate transitions, and $\ell_1$ captures local residuals. For each scale $s\in\mathcal{S}$, TimeGeo encodes normalized $\ell_s(x_{b,c})$ as a query key and selects Top-$K$ candidates from the TimeGeo memory of variable $c$ by key dot-product similarity. Candidate futures undergo the same Laplacian decomposition and are aggregated using the shared retrieval weights to form the scale forecast:
{
\begin{equation}
\tilde{r}^{(s)}_{b,c}=\sum_{m=1}^{K}\alpha^{(s)}_{b,c,m}\ell_s(\tilde{f}_{m,c}).
\end{equation}}

The three scale forecasts are added in normalized space:
{
\begin{equation}
\tilde{r}^{T}_{b,c}=\sum_{s\in\mathcal{S}}\tilde{r}^{(s)}_{b,c}.
\end{equation}}
Adjusted Top-$K$ scores are averaged elementwise across scales by candidate rank to form the GeoRead input $S_T[b,c,:]$. The output affine gate acts on the reconstructed result, which is then restored using the current history's mean and standard deviation:
{
\begin{equation}
R_{T,b,:,c}=\sigma(x_{b,c})\left[a_o(\bar{x}_{b,c})\odot\tilde{r}^{T}_{b,c}+b_o(\bar{x}_{b,c})\right]+\mu(x_{b,c}).
\end{equation}}

The TimeGeo predictive encoder is trained with predictive contrastive supervision from the target variable's window-normalized future.

\subsection{RoleGeo: Stable System-Role Retrieval}

RoleGeo retrieves the dynamic role of a target variable within the multivariate system. It constructs role-predictive supervision from stable cross-variate relations in the training period, so that retrieval keys capture both target future behavior and stable system role.

For a training series $V\in\mathbb{R}^{T\times C}$, RoleGeo first computes first-order differences:
{
\begin{equation}
D_{t,c}=V_{t+1,c}-V_{t,c}.
\end{equation}}
The difference sequence is partitioned into two contiguous regions, and relation matrices $R^{(1)}$ and $R^{(2)}$ are computed from standardized differences in the two regions. StableRel retains signed relations supported by both regions:
\begin{equation}
S_{ij}=\sqrt{\max(R^{(1)}_{ij}R^{(2)}_{ij},0)},\qquad
Q_{ij}=\mathrm{sign}(R^{(1)}_{ij}+R^{(2)}_{ij})S_{ij}.
\end{equation}
Removing the diagonal and normalizing yield relation weights $W$ and a variable-level relation consistency $c_i\in[0,1]$:
{
\begin{equation}
W_{ii}=0,\qquad
W_{ij}=\frac{Q_{ij}}{\sum_kS_{ik}+\epsilon},
\end{equation}}
{
\begin{equation}
c_i=\mathrm{clip}_{[0,1]}\left(\frac{\sum_jS_{ij}^{2}}{\sum_jS_{ij}+\epsilon}\right).
\end{equation}}

Using variable-wise normalized first differences from the complete training period, the time-aligned role response of variable $i$ is
\begin{equation}
E_{t,i}=\bar{D}_{t,i}-\sum_{j=1}^{C}W_{ij}\bar{D}_{t,j}.
\end{equation}
Variable-level normalization for role-response construction uses each variable's difference mean and centered RMS over the complete training period. The role-response future $e_{t,i}$ shares the start and length of the target future $f_{t,i}$. The two futures are independently standardized using the window-level formula in Section~3.2 to construct the role-predictive signature
\begin{equation}
z_{t,i}=\mathrm{concat}\left(
\sqrt{1-c_i}\,\overline{f}_{t,i},
\sqrt{c_i}\,\overline{e}_{t,i}
\right).
\end{equation}

RoleEncoder takes only the target variable's history $h_{t,i}$, while the role-predictive signature $z_{t,i}$ selects contrastive positives. For window--variable pair $i$ in a minibatch, let $t_i$ denote the window start. The valid candidate set and positive are
{
\begin{equation}
\mathcal{J}(i)=\{j:|t_i-t_j|\ge L+H\},\qquad
p(i)=\arg\min_{j\in\mathcal{J}(i)}\|z_i-z_j\|_2.
\end{equation}}
Candidates can come from other variables, and all valid candidates except the positive serve as negatives. Let $\mathcal I=\{i:\mathcal J(i)\ne\varnothing\}$ contain the batch samples with at least one valid candidate. Only these samples contribute to the loss; batches with no valid samples are skipped. Let $q_i$ be the normalized encoder output and $\tau$ the temperature. The predictive contrastive loss is
{
\begin{equation}
\mathcal{L}_{\mathrm{PCL}}=-\frac{1}{|\mathcal{I}|}\sum_{i\in\mathcal{I}}\log
\frac{\exp(q_i^\top q_{p(i)}/\tau)}
{\sum_{j\in\mathcal{J}(i)}\exp(q_i^\top q_j/\tau)}.
\end{equation}}

At inference, RoleEncoder encodes the target variable's history as a query key and retrieves and aggregates that variable's normalized futures using the protocol in Section~3.2. RoleGeo's independent output affine gate adjusts the aggregate, which is then restored to the forecasting scale using the current history's mean and standard deviation to obtain $R_R$. The adjusted Top-$K$ scores form $S_R$.

\subsection{Geometry-Specific Readout and FixedMean CoMerge}

The two retrieval geometries have distinct reliability conditions, so CoReG assigns them independent GeoRead modules. For path $v\in\{T,R\}$, GeoRead maps the path's adjusted Top-$K$ scores $S_v$ to two coefficients for the retrieval forecast and the Anchor forecast:
{
\begin{equation}
\beta_v[b,c,:]=
\mathrm{Softmax}\left(
W^{(v)}_2\mathrm{GELU}\left(W^{(v)}_1S_v[b,c,:]+b^{(v)}_1\right)+b^{(v)}_2
\right).
\end{equation}}
The coefficients are normalized only within the corresponding GeoRead. For a given $(b,c)$, they are shared across all forecast steps, yielding the path view
\begin{equation}
Y_v[b,h,c]=\beta_v[b,c,0]R_v[b,h,c]+\beta_v[b,c,1]B_{\mathrm{anc}}[b,h,c].
\end{equation}
The two GeoRead modules produce the complete path views $Y_T$ and $Y_R$. FixedMean CoMerge applies a fixed symmetric average:
{
\begin{equation}
\widehat{Y}=\frac{1}{2}(Y_T+Y_R).
\end{equation}}

\subsection{Staged Training and Inference}

Algorithm~\ref{alg:coreg-training} summarizes the concise training flow of CoReG.

\begin{algorithm}[H]
\caption{Training flow of CoReG}\label{alg:coreg-training}
{
\begin{algorithmic}[1]
\Require Training series $V$, paired backbone $A$
\Ensure Frozen geometry assets and trained fusion modules
\State Train and freeze the Anchor $A$ on the training split.
\State Construct aligned history--future windows; train and freeze the TimeGeo and RoleGeo encoders with signature-guided PCL.
\State Build and freeze per-variable TimeGeo and RoleGeo memories from time-stratified representative windows.
\State For each fusion batch, compute $B_{\mathrm{anc}}$, $(R_T,S_T)$, $(R_R,S_R)$, and
\Statex \hspace{1em}$\widehat{Y}=\frac{1}{2}\left[G_T(R_T,B_{\mathrm{anc}},S_T)+G_R(R_R,B_{\mathrm{anc}},S_R)\right]$.
\State Optimize the final forecasting loss, updating only confidence networks, affine gates, path readouts, and GeoRead modules.
\end{algorithmic}
}
\end{algorithm}

Fusion training optimizes the trainable readout parameters with the final forecast loss. Let $\ell$ denote the native loss used to train the paired Backbone:
\begin{equation}
\mathcal{L}_{\mathrm{fuse}}=\ell(\widehat{Y},Y).
\end{equation}
At inference, the same forward pipeline uses the current history, frozen Anchor, and training-period memories. It reads no test future or test label and performs no memory or parameter update.

\section{Experiments}

This section evaluates CoReG's forecasting performance, retrieval complementarity, and compatibility with different backbones. Appendices~\hyperref[app:settings]{C}--\hyperref[app:additional]{E} provide detailed settings, per-horizon results, complete ablations, and additional analyses.

\subsection{Experimental Settings}

\textbf{Datasets.} We use ten datasets (ETTh1, ETTh2, ETTm1, ETTm2, Weather, Electricity, Exchange, PEMS04, PEMS08, and Solar), covering energy, weather, traffic, and financial multivariate settings.

\textbf{Baselines.} CoReG is paired with DLinear~\citep{zeng2023dlinear}, MICN~\citep{wang2023micn}, iTransformer~\citep{liu2024itransformer}, PatchMLP~\citep{tang2025patchmlp}, xPatch~\citep{stitsyuk2025xpatch}, Amplifier~\citep{fei2025amplifier}, and DTAF~\citep{lu2026dtaf}.

\textbf{Implementation Details.} The input length is fixed to 720, and we evaluate horizons 96, 192, 336, and 720 using MSE and MAE. Backbones are trained for up to 10 epochs with learning rate 0.0001, batch size 64, and early-stopping patience 3; the CoReG forecast encoder is trained for 80 epochs, followed by at most 10 fusion-training epochs.

\subsection{Main Results}

\definecolor{coreggreen}{RGB}{0,120,65}
\definecolor{coregred}{RGB}{180,35,35}

This subsection examines whether CoReG consistently enhances forecasters with different inductive biases. For each Dataset--Backbone pair, the Backbone checkpoint and evaluation protocol are held fixed; CoReG is added to the original forecaster and the resulting error change is measured. Table~\ref{tab:main-results} summarizes the paired results across four forecasting horizons to evaluate the applicability of complementary retrieval across architectures and data conditions.

\begin{table*}[t]
\centering
\caption{Paired CoReG results across seven forecasting Backbones, averaged over four horizons. +CoReG also reports relative changes; green and red denote decreased and non-decreased errors.}
\label{tab:main-results}
\footnotesize
\setlength{\tabcolsep}{1pt}
\renewcommand{\arraystretch}{1.35}
\resizebox{\textwidth}{!}{%
\begin{tabular}{@{}ll*{14}{c}@{}}
\toprule
Dataset & Variant & \multicolumn{2}{c}{\shortstack{DLinear\\(2023)}} & \multicolumn{2}{c}{\shortstack{MICN\\(2023)}} & \multicolumn{2}{c}{\shortstack{iTransformer\\(2024)}} & \multicolumn{2}{c}{\shortstack{PatchMLP\\(2025)}} & \multicolumn{2}{c}{\shortstack{xPatch\\(2025)}} & \multicolumn{2}{c}{\shortstack{Amplifier\\(2025)}} & \multicolumn{2}{c}{\shortstack{DTAF\\(2026)}} \\
\cmidrule(lr){3-4}\cmidrule(lr){5-6}\cmidrule(lr){7-8}\cmidrule(lr){9-10}\cmidrule(lr){11-12}\cmidrule(lr){13-14}\cmidrule(lr){15-16}
 &  & MSE & MAE & MSE & MAE & MSE & MAE & MSE & MAE & MSE & MAE & MSE & MAE & MSE & MAE \\
\midrule
\multirow{2}{*}{ETTh1} & Raw & 0.512 & 0.514 & 0.534 & 0.544 & 0.539 & 0.534 & 0.576 & 0.554 & 0.519 & 0.510 & 0.613 & 0.572 & 0.529 & 0.518 \\
 & +CoReG & \textcolor{coreggreen}{$\substack{\displaystyle 0.502\\[-1pt]\scriptstyle \downarrow\,2.01\%}$} & \textcolor{coreggreen}{$\substack{\displaystyle 0.509\\[-1pt]\scriptstyle \downarrow\,1.10\%}$} & \textcolor{coreggreen}{$\substack{\displaystyle 0.518\\[-1pt]\scriptstyle \downarrow\,2.90\%}$} & \textcolor{coreggreen}{$\substack{\displaystyle 0.532\\[-1pt]\scriptstyle \downarrow\,2.22\%}$} & \textcolor{coreggreen}{$\substack{\displaystyle 0.514\\[-1pt]\scriptstyle \downarrow\,4.55\%}$} & \textcolor{coreggreen}{$\substack{\displaystyle 0.519\\[-1pt]\scriptstyle \downarrow\,2.71\%}$} & \textcolor{coreggreen}{$\substack{\displaystyle 0.532\\[-1pt]\scriptstyle \downarrow\,7.66\%}$} & \textcolor{coreggreen}{$\substack{\displaystyle 0.527\\[-1pt]\scriptstyle \downarrow\,4.82\%}$} & \textcolor{coreggreen}{$\substack{\displaystyle 0.511\\[-1pt]\scriptstyle \downarrow\,1.54\%}$} & \textcolor{coreggreen}{$\substack{\displaystyle 0.506\\[-1pt]\scriptstyle \downarrow\,0.78\%}$} & \textcolor{coreggreen}{$\substack{\displaystyle 0.522\\[-1pt]\scriptstyle \downarrow\,14.86\%}$} & \textcolor{coreggreen}{$\substack{\displaystyle 0.522\\[-1pt]\scriptstyle \downarrow\,8.73\%}$} & \textcolor{coreggreen}{$\substack{\displaystyle 0.521\\[-1pt]\scriptstyle \downarrow\,1.46\%}$} & \textcolor{coreggreen}{$\substack{\displaystyle 0.514\\[-1pt]\scriptstyle \downarrow\,0.82\%}$} \\
\multirow{2}{*}{ETTh2} & Raw & 0.323 & 0.399 & 0.335 & 0.410 & 0.328 & 0.394 & 0.392 & 0.429 & 0.303 & 0.368 & 0.362 & 0.418 & 0.303 & 0.371 \\
 & +CoReG & \textcolor{coreggreen}{$\substack{\displaystyle 0.293\\[-1pt]\scriptstyle \downarrow\,9.27\%}$} & \textcolor{coreggreen}{$\substack{\displaystyle 0.377\\[-1pt]\scriptstyle \downarrow\,5.43\%}$} & \textcolor{coreggreen}{$\substack{\displaystyle 0.293\\[-1pt]\scriptstyle \downarrow\,12.36\%}$} & \textcolor{coreggreen}{$\substack{\displaystyle 0.379\\[-1pt]\scriptstyle \downarrow\,7.55\%}$} & \textcolor{coreggreen}{$\substack{\displaystyle 0.312\\[-1pt]\scriptstyle \downarrow\,4.87\%}$} & \textcolor{coreggreen}{$\substack{\displaystyle 0.383\\[-1pt]\scriptstyle \downarrow\,2.93\%}$} & \textcolor{coreggreen}{$\substack{\displaystyle 0.359\\[-1pt]\scriptstyle \downarrow\,8.42\%}$} & \textcolor{coreggreen}{$\substack{\displaystyle 0.409\\[-1pt]\scriptstyle \downarrow\,4.62\%}$} & \textcolor{coreggreen}{$\substack{\displaystyle 0.296\\[-1pt]\scriptstyle \downarrow\,2.26\%}$} & \textcolor{coreggreen}{$\substack{\displaystyle 0.364\\[-1pt]\scriptstyle \downarrow\,1.02\%}$} & \textcolor{coreggreen}{$\substack{\displaystyle 0.316\\[-1pt]\scriptstyle \downarrow\,12.84\%}$} & \textcolor{coreggreen}{$\substack{\displaystyle 0.385\\[-1pt]\scriptstyle \downarrow\,8.02\%}$} & \textcolor{coreggreen}{$\substack{\displaystyle 0.298\\[-1pt]\scriptstyle \downarrow\,1.50\%}$} & \textcolor{coreggreen}{$\substack{\displaystyle 0.367\\[-1pt]\scriptstyle \downarrow\,1.12\%}$} \\
\multirow{2}{*}{ETTm1} & Raw & 0.396 & 0.419 & 0.402 & 0.426 & 0.408 & 0.436 & 0.416 & 0.442 & 0.396 & 0.416 & 0.402 & 0.428 & 0.396 & 0.417 \\
 & +CoReG & \textcolor{coreggreen}{$\substack{\displaystyle 0.381\\[-1pt]\scriptstyle \downarrow\,3.88\%}$} & \textcolor{coreggreen}{$\substack{\displaystyle 0.416\\[-1pt]\scriptstyle \downarrow\,0.90\%}$} & \textcolor{coreggreen}{$\substack{\displaystyle 0.383\\[-1pt]\scriptstyle \downarrow\,4.62\%}$} & \textcolor{coreggreen}{$\substack{\displaystyle 0.419\\[-1pt]\scriptstyle \downarrow\,1.66\%}$} & \textcolor{coreggreen}{$\substack{\displaystyle 0.391\\[-1pt]\scriptstyle \downarrow\,4.14\%}$} & \textcolor{coreggreen}{$\substack{\displaystyle 0.427\\[-1pt]\scriptstyle \downarrow\,2.21\%}$} & \textcolor{coreggreen}{$\substack{\displaystyle 0.397\\[-1pt]\scriptstyle \downarrow\,4.76\%}$} & \textcolor{coreggreen}{$\substack{\displaystyle 0.429\\[-1pt]\scriptstyle \downarrow\,2.94\%}$} & \textcolor{coreggreen}{$\substack{\displaystyle 0.390\\[-1pt]\scriptstyle \downarrow\,1.52\%}$} & \textcolor{coreggreen}{$\substack{\displaystyle 0.413\\[-1pt]\scriptstyle \downarrow\,0.73\%}$} & \textcolor{coreggreen}{$\substack{\displaystyle 0.390\\[-1pt]\scriptstyle \downarrow\,2.97\%}$} & \textcolor{coreggreen}{$\substack{\displaystyle 0.422\\[-1pt]\scriptstyle \downarrow\,1.37\%}$} & \textcolor{coreggreen}{$\substack{\displaystyle 0.388\\[-1pt]\scriptstyle \downarrow\,2.03\%}$} & \textcolor{coreggreen}{$\substack{\displaystyle 0.412\\[-1pt]\scriptstyle \downarrow\,1.15\%}$} \\
\multirow{2}{*}{ETTm2} & Raw & 0.201 & 0.298 & 0.210 & 0.308 & 0.220 & 0.313 & 0.228 & 0.316 & 0.196 & 0.288 & 0.205 & 0.302 & 0.195 & 0.288 \\
 & +CoReG & \textcolor{coregred}{$\substack{\displaystyle 0.201\\[-1pt]\scriptstyle \uparrow\,0.02\%}$} & \textcolor{coreggreen}{$\substack{\displaystyle 0.296\\[-1pt]\scriptstyle \downarrow\,0.88\%}$} & \textcolor{coreggreen}{$\substack{\displaystyle 0.204\\[-1pt]\scriptstyle \downarrow\,3.13\%}$} & \textcolor{coreggreen}{$\substack{\displaystyle 0.299\\[-1pt]\scriptstyle \downarrow\,3.01\%}$} & \textcolor{coreggreen}{$\substack{\displaystyle 0.210\\[-1pt]\scriptstyle \downarrow\,4.53\%}$} & \textcolor{coreggreen}{$\substack{\displaystyle 0.305\\[-1pt]\scriptstyle \downarrow\,2.67\%}$} & \textcolor{coreggreen}{$\substack{\displaystyle 0.216\\[-1pt]\scriptstyle \downarrow\,5.02\%}$} & \textcolor{coreggreen}{$\substack{\displaystyle 0.307\\[-1pt]\scriptstyle \downarrow\,2.76\%}$} & \textcolor{coreggreen}{$\substack{\displaystyle 0.194\\[-1pt]\scriptstyle \downarrow\,0.92\%}$} & \textcolor{coreggreen}{$\substack{\displaystyle 0.286\\[-1pt]\scriptstyle \downarrow\,0.76\%}$} & \textcolor{coreggreen}{$\substack{\displaystyle 0.200\\[-1pt]\scriptstyle \downarrow\,2.67\%}$} & \textcolor{coreggreen}{$\substack{\displaystyle 0.297\\[-1pt]\scriptstyle \downarrow\,1.65\%}$} & \textcolor{coreggreen}{$\substack{\displaystyle 0.195\\[-1pt]\scriptstyle \downarrow\,0.05\%}$} & \textcolor{coreggreen}{$\substack{\displaystyle 0.287\\[-1pt]\scriptstyle \downarrow\,0.29\%}$} \\
\multirow{2}{*}{Weather} & Raw & 0.238 & 0.289 & 0.242 & 0.294 & 0.239 & 0.279 & 0.230 & 0.271 & 0.221 & 0.251 & 0.239 & 0.279 & 0.228 & 0.262 \\
 & +CoReG & \textcolor{coreggreen}{$\substack{\displaystyle 0.228\\[-1pt]\scriptstyle \downarrow\,4.09\%}$} & \textcolor{coreggreen}{$\substack{\displaystyle 0.275\\[-1pt]\scriptstyle \downarrow\,4.97\%}$} & \textcolor{coreggreen}{$\substack{\displaystyle 0.228\\[-1pt]\scriptstyle \downarrow\,5.69\%}$} & \textcolor{coreggreen}{$\substack{\displaystyle 0.275\\[-1pt]\scriptstyle \downarrow\,6.51\%}$} & \textcolor{coreggreen}{$\substack{\displaystyle 0.235\\[-1pt]\scriptstyle \downarrow\,1.70\%}$} & \textcolor{coreggreen}{$\substack{\displaystyle 0.275\\[-1pt]\scriptstyle \downarrow\,1.26\%}$} & \textcolor{coreggreen}{$\substack{\displaystyle 0.229\\[-1pt]\scriptstyle \downarrow\,0.28\%}$} & \textcolor{coreggreen}{$\substack{\displaystyle 0.271\\[-1pt]\scriptstyle \downarrow\,0.20\%}$} & \textcolor{coreggreen}{$\substack{\displaystyle 0.221\\[-1pt]\scriptstyle \downarrow\,0.21\%}$} & \textcolor{coreggreen}{$\substack{\displaystyle 0.251\\[-1pt]\scriptstyle \downarrow\,0.11\%}$} & \textcolor{coreggreen}{$\substack{\displaystyle 0.233\\[-1pt]\scriptstyle \downarrow\,2.46\%}$} & \textcolor{coreggreen}{$\substack{\displaystyle 0.273\\[-1pt]\scriptstyle \downarrow\,2.01\%}$} & \textcolor{coreggreen}{$\substack{\displaystyle 0.224\\[-1pt]\scriptstyle \downarrow\,1.89\%}$} & \textcolor{coreggreen}{$\substack{\displaystyle 0.255\\[-1pt]\scriptstyle \downarrow\,2.54\%}$} \\
\multirow{2}{*}{Exchange} & Raw & 0.579 & 0.542 & 0.974 & 0.764 & 0.502 & 0.489 & 0.695 & 0.551 & 0.471 & 0.456 & 0.457 & 0.472 & 0.456 & 0.462 \\
 & +CoReG & \textcolor{coreggreen}{$\substack{\displaystyle 0.293\\[-1pt]\scriptstyle \downarrow\,49.38\%}$} & \textcolor{coreggreen}{$\substack{\displaystyle 0.401\\[-1pt]\scriptstyle \downarrow\,26.02\%}$} & \textcolor{coreggreen}{$\substack{\displaystyle 0.338\\[-1pt]\scriptstyle \downarrow\,65.32\%}$} & \textcolor{coreggreen}{$\substack{\displaystyle 0.436\\[-1pt]\scriptstyle \downarrow\,42.86\%}$} & \textcolor{coreggreen}{$\substack{\displaystyle 0.450\\[-1pt]\scriptstyle \downarrow\,10.24\%}$} & \textcolor{coreggreen}{$\substack{\displaystyle 0.462\\[-1pt]\scriptstyle \downarrow\,5.56\%}$} & \textcolor{coreggreen}{$\substack{\displaystyle 0.558\\[-1pt]\scriptstyle \downarrow\,19.72\%}$} & \textcolor{coreggreen}{$\substack{\displaystyle 0.505\\[-1pt]\scriptstyle \downarrow\,8.37\%}$} & \textcolor{coreggreen}{$\substack{\displaystyle 0.438\\[-1pt]\scriptstyle \downarrow\,6.94\%}$} & \textcolor{coreggreen}{$\substack{\displaystyle 0.445\\[-1pt]\scriptstyle \downarrow\,2.40\%}$} & \textcolor{coreggreen}{$\substack{\displaystyle 0.453\\[-1pt]\scriptstyle \downarrow\,1.08\%}$} & \textcolor{coreggreen}{$\substack{\displaystyle 0.463\\[-1pt]\scriptstyle \downarrow\,2.02\%}$} & \textcolor{coreggreen}{$\substack{\displaystyle 0.425\\[-1pt]\scriptstyle \downarrow\,6.90\%}$} & \textcolor{coreggreen}{$\substack{\displaystyle 0.444\\[-1pt]\scriptstyle \downarrow\,3.88\%}$} \\
\multirow{2}{*}{Electricity} & Raw & 0.307 & 0.373 & 0.391 & 0.431 & 0.170 & 0.269 & 0.416 & 0.412 & 0.315 & 0.370 & 0.435 & 0.422 & 0.175 & 0.273 \\
 & +CoReG & \textcolor{coreggreen}{$\substack{\displaystyle 0.160\\[-1pt]\scriptstyle \downarrow\,47.96\%}$} & \textcolor{coreggreen}{$\substack{\displaystyle 0.256\\[-1pt]\scriptstyle \downarrow\,31.46\%}$} & \textcolor{coreggreen}{$\substack{\displaystyle 0.170\\[-1pt]\scriptstyle \downarrow\,56.55\%}$} & \textcolor{coreggreen}{$\substack{\displaystyle 0.275\\[-1pt]\scriptstyle \downarrow\,36.01\%}$} & \textcolor{coreggreen}{$\substack{\displaystyle 0.158\\[-1pt]\scriptstyle \downarrow\,7.17\%}$} & \textcolor{coreggreen}{$\substack{\displaystyle 0.253\\[-1pt]\scriptstyle \downarrow\,5.94\%}$} & \textcolor{coreggreen}{$\substack{\displaystyle 0.162\\[-1pt]\scriptstyle \downarrow\,61.13\%}$} & \textcolor{coreggreen}{$\substack{\displaystyle 0.259\\[-1pt]\scriptstyle \downarrow\,37.28\%}$} & \textcolor{coreggreen}{$\substack{\displaystyle 0.163\\[-1pt]\scriptstyle \downarrow\,48.28\%}$} & \textcolor{coreggreen}{$\substack{\displaystyle 0.255\\[-1pt]\scriptstyle \downarrow\,31.03\%}$} & \textcolor{coreggreen}{$\substack{\displaystyle 0.161\\[-1pt]\scriptstyle \downarrow\,62.94\%}$} & \textcolor{coreggreen}{$\substack{\displaystyle 0.255\\[-1pt]\scriptstyle \downarrow\,39.50\%}$} & \textcolor{coreggreen}{$\substack{\displaystyle 0.163\\[-1pt]\scriptstyle \downarrow\,7.14\%}$} & \textcolor{coreggreen}{$\substack{\displaystyle 0.255\\[-1pt]\scriptstyle \downarrow\,6.44\%}$} \\
\multirow{2}{*}{PEMS04} & Raw & 0.255 & 0.345 & 0.261 & 0.350 & 0.176 & 0.287 & 0.166 & 0.283 & 0.193 & 0.282 & 0.321 & 0.408 & 0.255 & 0.336 \\
 & +CoReG & \textcolor{coreggreen}{$\substack{\displaystyle 0.146\\[-1pt]\scriptstyle \downarrow\,42.81\%}$} & \textcolor{coreggreen}{$\substack{\displaystyle 0.255\\[-1pt]\scriptstyle \downarrow\,26.17\%}$} & \textcolor{coreggreen}{$\substack{\displaystyle 0.146\\[-1pt]\scriptstyle \downarrow\,43.89\%}$} & \textcolor{coreggreen}{$\substack{\displaystyle 0.255\\[-1pt]\scriptstyle \downarrow\,27.16\%}$} & \textcolor{coreggreen}{$\substack{\displaystyle 0.142\\[-1pt]\scriptstyle \downarrow\,19.38\%}$} & \textcolor{coreggreen}{$\substack{\displaystyle 0.251\\[-1pt]\scriptstyle \downarrow\,12.64\%}$} & \textcolor{coreggreen}{$\substack{\displaystyle 0.139\\[-1pt]\scriptstyle \downarrow\,16.27\%}$} & \textcolor{coreggreen}{$\substack{\displaystyle 0.250\\[-1pt]\scriptstyle \downarrow\,11.76\%}$} & \textcolor{coreggreen}{$\substack{\displaystyle 0.148\\[-1pt]\scriptstyle \downarrow\,23.48\%}$} & \textcolor{coreggreen}{$\substack{\displaystyle 0.248\\[-1pt]\scriptstyle \downarrow\,11.76\%}$} & \textcolor{coreggreen}{$\substack{\displaystyle 0.149\\[-1pt]\scriptstyle \downarrow\,53.63\%}$} & \textcolor{coreggreen}{$\substack{\displaystyle 0.256\\[-1pt]\scriptstyle \downarrow\,37.20\%}$} & \textcolor{coreggreen}{$\substack{\displaystyle 0.153\\[-1pt]\scriptstyle \downarrow\,39.92\%}$} & \textcolor{coreggreen}{$\substack{\displaystyle 0.255\\[-1pt]\scriptstyle \downarrow\,24.23\%}$} \\
\multirow{2}{*}{PEMS08} & Raw & 0.417 & 0.391 & 0.276 & 0.283 & 0.310 & 0.306 & 0.325 & 0.303 & 0.377 & 0.329 & 0.483 & 0.424 & 0.426 & 0.365 \\
 & +CoReG & \textcolor{coreggreen}{$\substack{\displaystyle 0.290\\[-1pt]\scriptstyle \downarrow\,30.43\%}$} & \textcolor{coreggreen}{$\substack{\displaystyle 0.284\\[-1pt]\scriptstyle \downarrow\,27.34\%}$} & \textcolor{coreggreen}{$\substack{\displaystyle 0.249\\[-1pt]\scriptstyle \downarrow\,9.54\%}$} & \textcolor{coreggreen}{$\substack{\displaystyle 0.262\\[-1pt]\scriptstyle \downarrow\,7.27\%}$} & \textcolor{coreggreen}{$\substack{\displaystyle 0.294\\[-1pt]\scriptstyle \downarrow\,5.24\%}$} & \textcolor{coreggreen}{$\substack{\displaystyle 0.275\\[-1pt]\scriptstyle \downarrow\,10.05\%}$} & \textcolor{coreggreen}{$\substack{\displaystyle 0.299\\[-1pt]\scriptstyle \downarrow\,8.00\%}$} & \textcolor{coreggreen}{$\substack{\displaystyle 0.274\\[-1pt]\scriptstyle \downarrow\,9.69\%}$} & \textcolor{coreggreen}{$\substack{\displaystyle 0.327\\[-1pt]\scriptstyle \downarrow\,13.06\%}$} & \textcolor{coreggreen}{$\substack{\displaystyle 0.284\\[-1pt]\scriptstyle \downarrow\,13.77\%}$} & \textcolor{coreggreen}{$\substack{\displaystyle 0.315\\[-1pt]\scriptstyle \downarrow\,34.78\%}$} & \textcolor{coreggreen}{$\substack{\displaystyle 0.282\\[-1pt]\scriptstyle \downarrow\,33.47\%}$} & \textcolor{coreggreen}{$\substack{\displaystyle 0.336\\[-1pt]\scriptstyle \downarrow\,21.01\%}$} & \textcolor{coreggreen}{$\substack{\displaystyle 0.280\\[-1pt]\scriptstyle \downarrow\,23.28\%}$} \\
\multirow{2}{*}{Solar} & Raw & 0.213 & 0.275 & 0.205 & 0.260 & 0.199 & 0.265 & 0.192 & 0.251 & 0.192 & 0.221 & 0.204 & 0.262 & 0.215 & 0.245 \\
 & +CoReG & \textcolor{coreggreen}{$\substack{\displaystyle 0.191\\[-1pt]\scriptstyle \downarrow\,10.06\%}$} & \textcolor{coreggreen}{$\substack{\displaystyle 0.235\\[-1pt]\scriptstyle \downarrow\,14.64\%}$} & \textcolor{coreggreen}{$\substack{\displaystyle 0.199\\[-1pt]\scriptstyle \downarrow\,2.88\%}$} & \textcolor{coreggreen}{$\substack{\displaystyle 0.252\\[-1pt]\scriptstyle \downarrow\,3.23\%}$} & \textcolor{coreggreen}{$\substack{\displaystyle 0.188\\[-1pt]\scriptstyle \downarrow\,5.29\%}$} & \textcolor{coreggreen}{$\substack{\displaystyle 0.234\\[-1pt]\scriptstyle \downarrow\,11.74\%}$} & \textcolor{coreggreen}{$\substack{\displaystyle 0.188\\[-1pt]\scriptstyle \downarrow\,1.96\%}$} & \textcolor{coreggreen}{$\substack{\displaystyle 0.242\\[-1pt]\scriptstyle \downarrow\,3.53\%}$} & \textcolor{coregred}{$\substack{\displaystyle 0.199\\[-1pt]\scriptstyle \uparrow\,3.63\%}$} & \textcolor{coreggreen}{$\substack{\displaystyle 0.212\\[-1pt]\scriptstyle \downarrow\,4.20\%}$} & \textcolor{coreggreen}{$\substack{\displaystyle 0.191\\[-1pt]\scriptstyle \downarrow\,6.57\%}$} & \textcolor{coreggreen}{$\substack{\displaystyle 0.234\\[-1pt]\scriptstyle \downarrow\,10.53\%}$} & \textcolor{coreggreen}{$\substack{\displaystyle 0.202\\[-1pt]\scriptstyle \downarrow\,6.04\%}$} & \textcolor{coreggreen}{$\substack{\displaystyle 0.212\\[-1pt]\scriptstyle \downarrow\,13.77\%}$} \\
\bottomrule
\end{tabular}
}
\end{table*}

Table~\ref{tab:main-results} reports the mean error over four forecasting horizons for each dataset--Backbone pair. CoReG reduces MSE in 68 of 70 pairs and MAE in all 70 pairs, with mean relative reductions across pairs of 14.06\% and 10.12\%, respectively. Gains are most pronounced on Exchange, Electricity, and the PEMS datasets, while improvements on ETT and Weather are more moderate.

\subsection{Ablation Studies}

\begin{table*}[t]
\centering
\caption{CoReG ablation and joint single-retriever comparison with DLinear. Dataset columns report MSE and MAE averaged over four horizons; the last two columns report mean relative changes from FULL across four datasets, calculated from unrounded averages. Green and red denote errors below and not below FULL.}
\label{tab:main-ablation-dlinear}
\scriptsize
\setlength{\tabcolsep}{2.2pt}
\renewcommand{\arraystretch}{0.93}
\resizebox{\textwidth}{!}{%
\begin{tabular}{@{}l*{10}{c}@{}}
\toprule
Variant & \multicolumn{2}{c}{ETTm1} & \multicolumn{2}{c}{Weather} & \multicolumn{2}{c}{Exchange} & \multicolumn{2}{c}{PEMS08} & \multicolumn{2}{c}{Avg. $\Delta$} \\
\cmidrule(lr){2-3}\cmidrule(lr){4-5}\cmidrule(lr){6-7}\cmidrule(lr){8-9}\cmidrule(lr){10-11}
 & MSE & MAE & MSE & MAE & MSE & MAE & MSE & MAE & $\Delta$MSE & $\Delta$MAE \\
\midrule
FULL & 0.3810 & 0.4155 & 0.2282 & 0.2747 & 0.2929 & 0.4012 & 0.2902 & 0.2837 & --- & --- \\
Raw Backbone & \textcolor{coregred}{0.3964} & \textcolor{coregred}{0.4193} & \textcolor{coregred}{0.2380} & \textcolor{coregred}{0.2891} & \textcolor{coregred}{0.5786} & \textcolor{coregred}{0.5423} & \textcolor{coregred}{0.4172} & \textcolor{coregred}{0.3905} & \textcolor{coregred}{+37.40\%} & \textcolor{coregred}{+19.73\%} \\
Retrieval-only CoReG & \textcolor{coregred}{0.4693} & \textcolor{coregred}{0.4874} & \textcolor{coregred}{0.3072} & \textcolor{coregred}{0.3360} & \textcolor{coregred}{0.9592} & \textcolor{coregred}{0.7350} & \textcolor{coregred}{0.6331} & \textcolor{coregred}{0.5349} & \textcolor{coregred}{+100.86\%} & \textcolor{coregred}{+52.84\%} \\
Same-channel Retrieval & \textcolor{coregred}{0.3829} & \textcolor{coregred}{0.4169} & \textcolor{coregred}{0.2308} & \textcolor{coregred}{0.2769} & \textcolor{coregred}{0.3039} & \textcolor{coregred}{0.4077} & \textcolor{coregred}{0.2931} & \textcolor{coregred}{0.2858} & \textcolor{coregred}{+1.59\%} & \textcolor{coregred}{+0.88\%} \\
TimeGeo Only & \textcolor{coregred}{0.3840} & \textcolor{coregred}{0.4172} & \textcolor{coregred}{0.2297} & \textcolor{coregred}{0.2760} & \textcolor{coregred}{0.2947} & \textcolor{coregred}{0.4028} & \textcolor{coregred}{0.2968} & \textcolor{coregred}{0.2863} & \textcolor{coregred}{+1.08\%} & \textcolor{coregred}{+0.54\%} \\
RoleGeo Only & \textcolor{coregred}{0.3830} & \textcolor{coregred}{0.4168} & \textcolor{coregred}{0.2305} & \textcolor{coregred}{0.2775} & \textcolor{coregred}{0.3007} & \textcolor{coregred}{0.4043} & \textcolor{coregred}{0.2917} & \textcolor{coregred}{0.2867} & \textcolor{coregred}{+1.18\%} & \textcolor{coregred}{+0.78\%} \\
w/ Shifted Peer Responses & \textcolor{coreggreen}{0.3807} & \textcolor{coreggreen}{0.4154} & \textcolor{coregred}{0.2441} & \textcolor{coregred}{0.2868} & \textcolor{coregred}{0.2942} & \textcolor{coregred}{0.4024} & \textcolor{coreggreen}{0.2899} & \textcolor{coreggreen}{0.2836} & \textcolor{coregred}{+1.80\%} & \textcolor{coregred}{+1.15\%} \\
w/o Stable Relations & \textcolor{coregred}{0.3816} & \textcolor{coregred}{0.4158} & \textcolor{coregred}{0.2288} & \textcolor{coregred}{0.2752} & \textcolor{coregred}{0.2993} & \textcolor{coregred}{0.4056} & \textcolor{coregred}{0.2938} & \textcolor{coregred}{0.2851} & \textcolor{coregred}{+0.96\%} & \textcolor{coregred}{+0.47\%} \\
w/ Shared Readout & \textcolor{coregred}{0.3815} & \textcolor{coregred}{0.4158} & \textcolor{coregred}{0.2287} & \textcolor{coregred}{0.2755} & \textcolor{coregred}{0.2933} & \textcolor{coregred}{0.4015} & \textcolor{coregred}{0.2909} & \textcolor{coregred}{0.2841} & \textcolor{coregred}{+0.18\%} & \textcolor{coregred}{+0.14\%} \\
Joint-CM & \textcolor{coregred}{0.3827} & \textcolor{coregred}{0.4163} & \textcolor{coregred}{0.2297} & \textcolor{coregred}{0.2778} & \textcolor{coregred}{0.3540} & \textcolor{coregred}{0.4273} & \textcolor{coreggreen}{0.2885} & \textcolor{coregred}{0.2849} & \textcolor{coregred}{+5.34\%} & \textcolor{coregred}{+2.06\%} \\
Joint-CM-Large & \textcolor{coregred}{0.3837} & \textcolor{coregred}{0.4155} & \textcolor{coregred}{0.2285} & \textcolor{coregred}{0.2762} & \textcolor{coregred}{0.3117} & \textcolor{coregred}{0.4131} & \textcolor{coregred}{0.2943} & \textcolor{coregred}{0.2913} & \textcolor{coregred}{+2.16\%} & \textcolor{coregred}{+1.54\%} \\
Concat & \textcolor{coregred}{0.3826} & \textcolor{coregred}{0.4166} & \textcolor{coregred}{0.2301} & \textcolor{coregred}{0.2771} & \textcolor{coregred}{0.3320} & \textcolor{coregred}{0.4176} & \textcolor{coregred}{0.2925} & \textcolor{coregred}{0.2875} & \textcolor{coregred}{+3.85\%} & \textcolor{coregred}{+1.64\%} \\
\bottomrule
\end{tabular}}
\end{table*}

Table~\ref{tab:main-ablation-dlinear} shows the contributions of both retrieval geometries, stable relations, temporal alignment, and independent readout. Joint-CM learns temporal shape and system role with one encoder in a shared retrieval space. Joint-CM-Large matches FULL's memory and Top-K budgets, while Concat retrieves using concatenated pretrained representations. Relative to FULL, the two parameter-matched variants increase MSE/MAE by 5.34\%/2.06\% and 2.16\%/1.54\%, respectively, supporting independent retrieval.

\subsection{How Do the Two Geometries Form Complementary Predictive Evidence?}

\begin{figure*}[t]
\centering
\includegraphics[width=\textwidth]{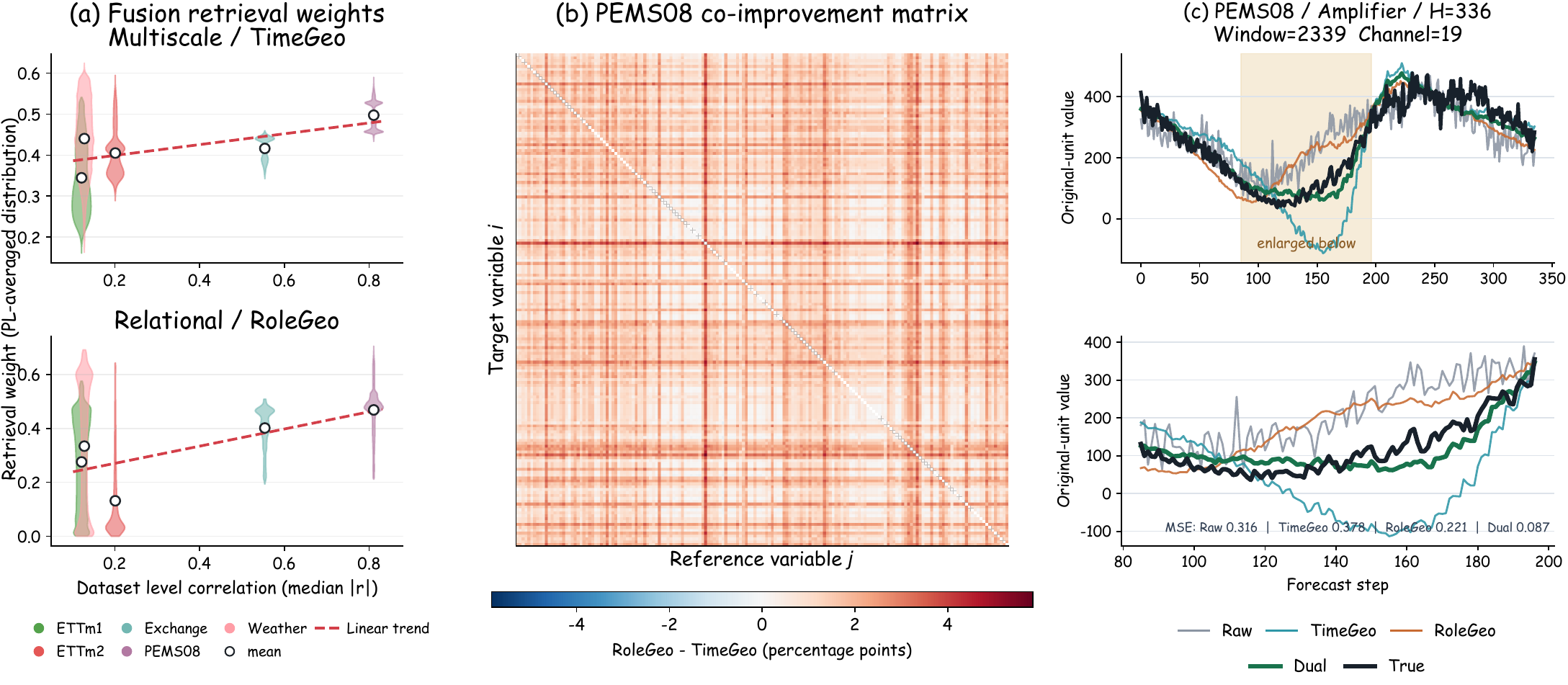}
\caption{Complementary predictive evidence from TimeGeo and RoleGeo. (a) GeoRead coefficients and dataset correlation structure. (b) RoleGeo-minus-TimeGeo variable-pair co-improvement rates on PEMS08. (c) Distinct corrections and joint prediction in a representative PEMS08/Amplifier/Horizon-336 window.}
\label{fig:retrieval-evidence}
\end{figure*}

\textbf{\textit{Retrieval evidence is read differently across dataset structures.}} Figure~\ref{fig:retrieval-evidence}(a) shows that both GeoRead coefficients tend to increase with cross-variate correlation. Both coefficients are relatively high on PEMS08 and Exchange, whereas the RoleGeo coefficient is markedly lower on ETTm2. Differences among datasets with similar correlations suggest that dataset-specific dynamics also influence how much each path relies on retrieved forecasts.

\textbf{\textit{RoleGeo produces coordinated gains across related variables.}} The broad positive regions in Figure~\ref{fig:retrieval-evidence}(b) show that, on PEMS08, RoleGeo reduces window-level MSE for both variables in a pair more often than TimeGeo does. The stripes indicate that this advantage is concentrated in specific groups of variables.

\textbf{\textit{Complementary corrections translate into a better forecast.}} In the PEMS08 window in Figure~\ref{fig:retrieval-evidence}(c), TimeGeo and RoleGeo correct different parts of the trajectory. Their combination yields an MSE of 0.087, compared with 0.316 for Raw, 0.378 for TimeGeo, and 0.221 for RoleGeo.

\subsection{Plug-and-Play Comparison}

\begin{table*}[t]
\centering
\caption{Average plug-and-play comparison on MICN. Dataset rows report MSE and MAE averaged over four horizons; summary rows report mean relative gain, improved cases, and best cases across 20 settings. Green and red indicate errors below and not below Raw, respectively; best and second-best results are bold and underlined.}
\label{tab:main-plugin-micn}
\scriptsize
\setlength{\tabcolsep}{1.6pt}
\renewcommand{\arraystretch}{0.93}
\resizebox{\textwidth}{!}{%
\begin{tabular}{@{}l c *{12}{c}@{}}
\toprule
Dataset & Horizon & \multicolumn{2}{c}{Raw} & \multicolumn{2}{c}{CoReG} & \multicolumn{2}{c}{SARAF (2026)} & \multicolumn{2}{c}{GTR (2026)} & \multicolumn{2}{c}{$\delta$-Adapter (2026)} & \multicolumn{2}{c}{GLAFF (2024)} \\
\cmidrule(lr){3-4}\cmidrule(lr){5-6}\cmidrule(lr){7-8}\cmidrule(lr){9-10}\cmidrule(lr){11-12}\cmidrule(lr){13-14}
 &  & MSE & MAE & MSE & MAE & MSE & MAE & MSE & MAE & MSE & MAE & MSE & MAE \\
\midrule
ETTh1 & Avg. & \underline{0.5337} & 0.5441 & \textcolor{coreggreen}{$\substack{\displaystyle \textbf{0.5182}\\[-1pt]\scriptstyle \downarrow\,2.90\%}$} & \textcolor{coreggreen}{$\substack{\displaystyle \textbf{0.5320}\\[-1pt]\scriptstyle \downarrow\,2.22\%}$} & \textcolor{coregred}{$\substack{\displaystyle 0.5433\\[-1pt]\scriptstyle \uparrow\,1.80\%}$} & \textcolor{coreggreen}{$\substack{\displaystyle \underline{0.5408}\\[-1pt]\scriptstyle \downarrow\,0.61\%}$} & \textcolor{coregred}{$\substack{\displaystyle 0.5412\\[-1pt]\scriptstyle \uparrow\,1.41\%}$} & \textcolor{coregred}{$\substack{\displaystyle 0.5512\\[-1pt]\scriptstyle \uparrow\,1.30\%}$} & \textcolor{coregred}{$\substack{\displaystyle 0.5427\\[-1pt]\scriptstyle \uparrow\,1.69\%}$} & \textcolor{coreggreen}{$\substack{\displaystyle 0.5436\\[-1pt]\scriptstyle \downarrow\,0.09\%}$} & \textcolor{coregred}{$\substack{\displaystyle 0.5690\\[-1pt]\scriptstyle \uparrow\,6.61\%}$} & \textcolor{coregred}{$\substack{\displaystyle 0.5630\\[-1pt]\scriptstyle \uparrow\,3.47\%}$} \\
\midrule
ETTh2 & Avg. & 0.3348 & 0.4101 & \textcolor{coreggreen}{$\substack{\displaystyle \textbf{0.2934}\\[-1pt]\scriptstyle \downarrow\,12.36\%}$} & \textcolor{coreggreen}{$\substack{\displaystyle \textbf{0.3791}\\[-1pt]\scriptstyle \downarrow\,7.55\%}$} & \textcolor{coreggreen}{$\substack{\displaystyle \underline{0.3208}\\[-1pt]\scriptstyle \downarrow\,4.18\%}$} & \textcolor{coreggreen}{$\substack{\displaystyle \underline{0.3905}\\[-1pt]\scriptstyle \downarrow\,4.78\%}$} & \textcolor{coregred}{$\substack{\displaystyle 0.3373\\[-1pt]\scriptstyle \uparrow\,0.75\%}$} & \textcolor{coregred}{$\substack{\displaystyle 0.4173\\[-1pt]\scriptstyle \uparrow\,1.76\%}$} & \textcolor{coregred}{$\substack{\displaystyle 0.3417\\[-1pt]\scriptstyle \uparrow\,2.06\%}$} & \textcolor{coregred}{$\substack{\displaystyle 0.4114\\[-1pt]\scriptstyle \uparrow\,0.32\%}$} & \textcolor{coregred}{$\substack{\displaystyle 0.4270\\[-1pt]\scriptstyle \uparrow\,27.54\%}$} & \textcolor{coregred}{$\substack{\displaystyle 0.4644\\[-1pt]\scriptstyle \uparrow\,13.24\%}$} \\
\midrule
Exchange & Avg. & 0.9735 & 0.7638 & \textcolor{coreggreen}{$\substack{\displaystyle \textbf{0.3376}\\[-1pt]\scriptstyle \downarrow\,65.32\%}$} & \textcolor{coreggreen}{$\substack{\displaystyle \textbf{0.4364}\\[-1pt]\scriptstyle \downarrow\,42.86\%}$} & \textcolor{coreggreen}{$\substack{\displaystyle \underline{0.4574}\\[-1pt]\scriptstyle \downarrow\,53.01\%}$} & \textcolor{coreggreen}{$\substack{\displaystyle \underline{0.4492}\\[-1pt]\scriptstyle \downarrow\,41.19\%}$} & \textcolor{coregred}{$\substack{\displaystyle 1.0303\\[-1pt]\scriptstyle \uparrow\,5.83\%}$} & \textcolor{coreggreen}{$\substack{\displaystyle 0.7048\\[-1pt]\scriptstyle \downarrow\,7.72\%}$} & \textcolor{coreggreen}{$\substack{\displaystyle 0.8743\\[-1pt]\scriptstyle \downarrow\,10.19\%}$} & \textcolor{coreggreen}{$\substack{\displaystyle 0.7116\\[-1pt]\scriptstyle \downarrow\,6.83\%}$} & \textcolor{coregred}{$\substack{\displaystyle 1.2927\\[-1pt]\scriptstyle \uparrow\,32.79\%}$} & \textcolor{coregred}{$\substack{\displaystyle 0.8645\\[-1pt]\scriptstyle \uparrow\,13.18\%}$} \\
\midrule
Weather & Avg. & 0.2421 & 0.2938 & \textcolor{coreggreen}{$\substack{\displaystyle \textbf{0.2283}\\[-1pt]\scriptstyle \downarrow\,5.69\%}$} & \textcolor{coreggreen}{$\substack{\displaystyle \textbf{0.2747}\\[-1pt]\scriptstyle \downarrow\,6.51\%}$} & \textcolor{coregred}{$\substack{\displaystyle 0.2491\\[-1pt]\scriptstyle \uparrow\,2.89\%}$} & \textcolor{coregred}{$\substack{\displaystyle 0.3000\\[-1pt]\scriptstyle \uparrow\,2.11\%}$} & \textcolor{coregred}{$\substack{\displaystyle 0.2435\\[-1pt]\scriptstyle \uparrow\,0.58\%}$} & \textcolor{coregred}{$\substack{\displaystyle 0.2946\\[-1pt]\scriptstyle \uparrow\,0.27\%}$} & \textcolor{coreggreen}{$\substack{\displaystyle \underline{0.2326}\\[-1pt]\scriptstyle \downarrow\,3.92\%}$} & \textcolor{coreggreen}{$\substack{\displaystyle 0.2874\\[-1pt]\scriptstyle \downarrow\,2.18\%}$} & \textcolor{coreggreen}{$\substack{\displaystyle 0.2327\\[-1pt]\scriptstyle \downarrow\,3.88\%}$} & \textcolor{coreggreen}{$\substack{\displaystyle \underline{0.2843}\\[-1pt]\scriptstyle \downarrow\,3.23\%}$} \\
\midrule
PEMS08 & Avg. & 0.2757 & 0.2826 & \textcolor{coreggreen}{$\substack{\displaystyle \textbf{0.2494}\\[-1pt]\scriptstyle \downarrow\,9.54\%}$} & \textcolor{coreggreen}{$\substack{\displaystyle \underline{0.2620}\\[-1pt]\scriptstyle \downarrow\,7.27\%}$} & \textcolor{coreggreen}{$\substack{\displaystyle 0.2605\\[-1pt]\scriptstyle \downarrow\,5.51\%}$} & \textcolor{coreggreen}{$\substack{\displaystyle 0.2750\\[-1pt]\scriptstyle \downarrow\,2.69\%}$} & \textcolor{coreggreen}{$\substack{\displaystyle 0.2617\\[-1pt]\scriptstyle \downarrow\,5.08\%}$} & \textcolor{coreggreen}{$\substack{\displaystyle 0.2725\\[-1pt]\scriptstyle \downarrow\,3.57\%}$} & \textcolor{coreggreen}{$\substack{\displaystyle \underline{0.2540}\\[-1pt]\scriptstyle \downarrow\,7.87\%}$} & \textcolor{coreggreen}{$\substack{\displaystyle \textbf{0.2615}\\[-1pt]\scriptstyle \downarrow\,7.47\%}$} & \textcolor{coreggreen}{$\substack{\displaystyle 0.2596\\[-1pt]\scriptstyle \downarrow\,5.84\%}$} & \textcolor{coreggreen}{$\substack{\displaystyle 0.2725\\[-1pt]\scriptstyle \downarrow\,3.57\%}$} \\
\midrule
\multirow{3}{*}{\centering Sum.} & Mean relative gain & --- & --- & \textcolor{coreggreen}{\textbf{+17.37\%}} & \textcolor{coreggreen}{\textbf{+12.32\%}} & \textcolor{coreggreen}{\underline{+10.34\%}} & \textcolor{coreggreen}{\underline{+8.59\%}} & \textcolor{coregred}{-0.80\%} & \textcolor{coreggreen}{+0.93\%} & \textcolor{coreggreen}{+3.17\%} & \textcolor{coreggreen}{+2.88\%} & \textcolor{coregred}{-22.88\%} & \textcolor{coregred}{-7.11\%} \\
 & Improved cases & --- & --- & \textcolor{coreggreen}{\textbf{20/20}} & \textcolor{coreggreen}{\textbf{20/20}} & \textcolor{coreggreen}{9/20} & \textcolor{coreggreen}{12/20} & \textcolor{coreggreen}{9/20} & \textcolor{coreggreen}{9/20} & \textcolor{coreggreen}{\underline{13/20}} & \textcolor{coreggreen}{\underline{14/20}} & \textcolor{coreggreen}{12/20} & \textcolor{coreggreen}{10/20} \\
 & Best cases & 0/20 & 0/20 & \textbf{17/20} & \textbf{17/20} & \underline{2/20} & \underline{2/20} & 0/20 & 0/20 & 1/20 & 1/20 & 0/20 & 0/20 \\
\bottomrule
\end{tabular}
}
\end{table*}

\begin{figure}[t]
\centering
\includegraphics[width=\linewidth,trim=0 6bp 0 0,clip]{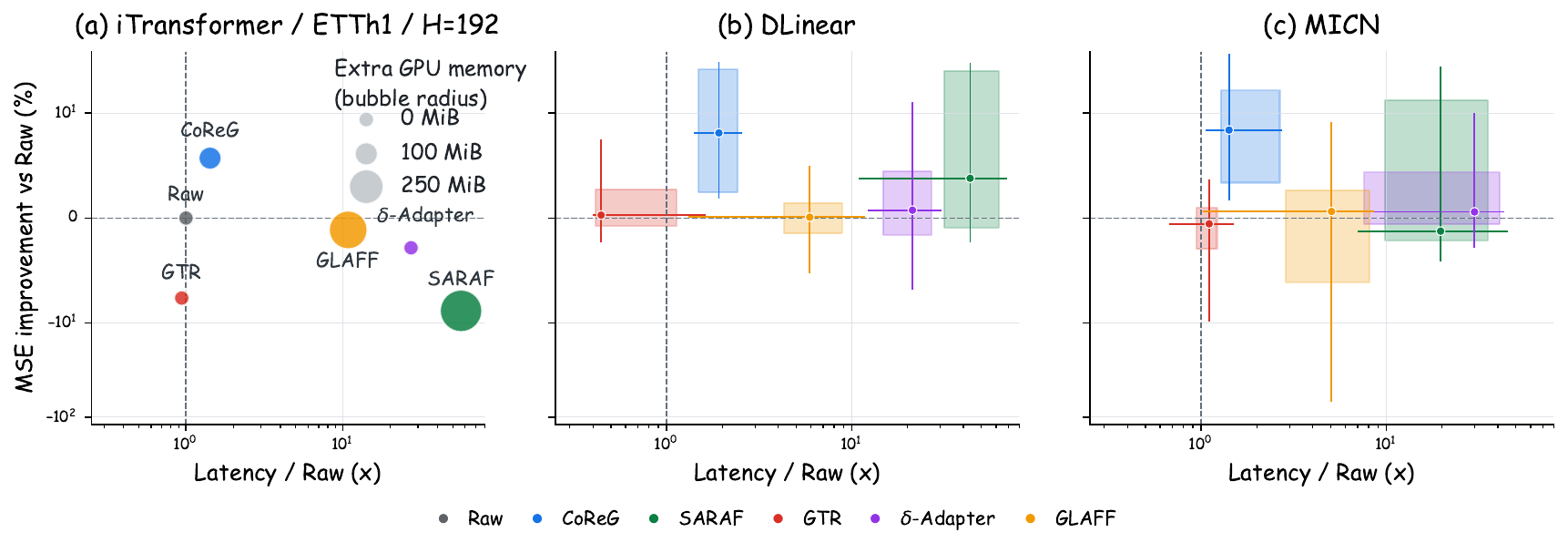}
\vspace{-5pt}
\caption{Accuracy--resource trade-offs of plug-in modules. (a) MSE improvement, latency, and additional memory for iTransformer/ETTh1/Horizon 192. (b--c) MSE improvement and latency across 20 matched DLinear and MICN settings. Dots, boxes, and whiskers denote the median, 25th--75th, and 10th--90th percentiles.}
\label{fig:main-efficiency}
\end{figure}
We compare CoReG with SARAF~\citep{zhou2026saraf}, GTR~\citep{cao2026gtr}, the online $\delta$-Adapter protocol~\citep{liang2026the}, and GLAFF~\citep{wang2024glaff}. Table~\ref{tab:main-plugin-micn} shows that CoReG reduces both MSE and MAE for MICN on all five datasets and attains the lowest error in $17/20$ settings for each metric; SARAF is particularly effective on Exchange, while the $\delta$-Adapter is competitive on selected Weather and PEMS08 metrics. Figure~\ref{fig:main-efficiency} further shows that CoReG achieves a clear improvement in the representative iTransformer case at latency close to Raw and with modest additional memory; across the DLinear and MICN settings, it also has the highest median MSE improvement at median latency around one to two times Raw. SARAF, $\delta$-Adapter, and GLAFF have median latencies several to tens of times Raw, whereas GTR has lower latency but a median improvement near zero. Together, the accuracy and resource results show a more favorable accuracy--latency trade-off for CoReG across Backbones.

\section{Conclusion}

This paper presents CoReG, which enhances multivariate time-series forecasters through complementary retrieval geometries. CoReG preserves the semantics of temporal-shape and system-role similarities in independent paths, allowing distinct historical evidence to contribute separately to prediction. Experiments across datasets and forecasting backbones show that both geometries carry independent predictive value, their relative advantages vary with forecasting conditions, and their combination yields the most consistent improvements. These findings frame retrieval-augmented forecasting as a problem of organizing predictive analogies: the value of historical evidence depends on the predictive semantics expressed by similarity. This perspective moves retrieval-augmented forecasting from constructing a single retrieval space toward composing multiple semantically distinct and complementary views of historical evidence.

\subsubsection*{Acknowledgments}

This work was supported by the Key Program of the National Natural Science Foundation of China (Grant No.~62633011) and the Jiangsu Province Natural Science Foundation (Grant No.~BK20263035).

\bibliography{references}
\bibliographystyle{iclr2027_conference}

\clearpage
\appendix
\raggedbottom
\appendixtoctrue
\appendixcontents
\clearpage
\section{Extended Related Works}\label{app:related}
\setcounter{table}{0}
\renewcommand{\thetable}{\thesection.\arabic{table}}

\subsection{Multivariate Time Series Forecasting}

Multivariate time series forecasting builds parameterized predictors around temporal and variable dependencies. DLinear shows that simple linear mappings can form strong forecasting baselines~\citep{zeng2023dlinear}; PatchTST extends the effective history through patching and channel-independent modeling~\citep{nie2023patchtst}; iTransformer treats variables as tokens and learns their dependencies with attention~\citep{liu2024itransformer}; and Crossformer jointly captures temporal and cross-variate dependencies~\citep{zhang2023crossformer}. Recent work continues these directions: PatchMLP combines cross-variate mixing with channel-independent processing~\citep{tang2025patchmlp}, xPatch uses a dual-stream architecture to fuse seasonal--trend information~\citep{stitsyuk2025xpatch}, and CSformer coordinates channel-independent representations with channel mixing~\citep{wang2025csformer}. PHAT further models heterogeneous periodicity across variables~\citep{ma2026phat}, while ChannelTokenFormer jointly addresses channel dependencies, asynchronous sampling, and missing observations~\citep{jang2026channeltokenformer}. Together, these methods establish a lineage from temporal representation and variable interaction to adaptation under complex data conditions.

\subsection{Retrieval-Augmented and Similarity-Based Forecasting}

Retrieval-augmented forecasting supplies historical reference information to a predictor. MQ-ReTCNN selects relevant entities from an offline entity-representation database to approximate cross-entity attention~\citep{yang2022mqretcnn}; ReTime retrieves reference series through relational structure before content synthesis~\citep{jing2022retime}; RATD uses distances in a pre-trained representation space to find reference series that guide diffusion generation~\citep{liu2024ratd}; and RAFT retrieves historical candidates and their subsequent values from the training set~\citep{han2025raft}. These methods provide predictive evidence through entity representations, reference series, or future segments.

Retrieved evidence can augment forecasters through different interfaces. TimeRAG supplies reference segments as text prompts to an LLM~\citep{yang2025timerag}, while TimeRAF augments a frozen time-series foundation model through a learnable retriever and channel prompting~\citep{zhang2025timeraf}. PFRP fuses a retrieval forecast from a fixed-size global memory bank with the output of a local forecaster~\citep{du2026pfrp}; GTR retrieves global temporal segments to extend a host forecaster's context~\citep{cao2026gtr}; and SARAF uses stationarity to regulate candidate diversity and future-sequence aggregation~\citep{zhou2026saraf}.

Similarity design also draws on different information sources and representations. RAST separates spatial and temporal features, maintains two stores of historical patterns, and uses retrieved representations for spatio-temporal forecasting~\citep{ruan2026rast}. SpecReTF combines amplitude distributions, phase, and frame-level temporal weights in the short-time frequency domain to retrieve similar historical windows and their future segments~\citep{nguyen2026specretf}.

\subsection{Cross-Variate Dependency Modeling}

Cross-variate dependency modeling incorporates structural information from other variables into a target forecast. Crossformer uses cross-dimensional attention to capture joint temporal and variable dependencies~\citep{zhang2023crossformer}, iTransformer models multivariate correlations through variable tokens~\citep{liu2024itransformer}, and LIFT explicitly estimates locally stationary lead--lag relations and supplies leading-variable information to the forecaster~\citep{zhao2024lift}. Recent studies consider richer relation forms: HyperMixer uses specializable hypergraphs for higher-order, time-varying channel relations~\citep{tian2025hypermixer}; CSformer coordinates channel independence and channel mixing~\citep{wang2025csformer}; VPNet enables scalable local cross-variate interactions over a variable--patch field~\citep{liu2026vpnet}; and CPiRi learns relational structures invariant to channel permutations~\citep{xu2026cpiri}. These methods mainly use variable relations for joint representation and prediction of the current input.

\subsection{Detailed Comparison with Retrieval-Augmented Forecasting Methods}

Table~\ref{tab:extended-retrieval-comparison} summarizes retrieval-augmented forecasting methods using criteria based on entities and relations, historical patterns, global temporal structure, spatio-temporal representations, and frequency-domain features. They also differ in forecasting tasks, backbone interfaces, cross-variate evidence, and memory contents. CoReG combines temporal-shape and system-role retrieval geometries and reads future segments from fixed-size, target-variable-specific memory banks.

RAST separately encodes spatial and temporal features and stores them in two memory banks, using retrieval and cross-attention to fuse historical spatio-temporal patterns for traffic forecasting~\citep{ruan2026rast}. SpecReTF measures historical-window similarity in the short-time frequency domain using amplitude distributions and phase, emphasizing more recent parts of a window when aggregating frame-level scores~\citep{nguyen2026specretf}. CoReG constructs predictive historical analogies from temporal-shape and system-role perspectives: TimeGeo decomposes the target history into multiple temporal scales and retrieves future evidence for each scale, while RoleGeo uses stable cross-variate relations to construct role-predictive supervision and organize a relation-informed key space. Both paths retrieve the target variable's own future segments and use this evidence to augment forecasting.

\begin{table}[!htbp]
\centering
\caption{Detailed comparison between CoReG and representative retrieval-augmented forecasting methods. Methods are ordered by publication year. The symbol $\triangle$ denotes a setting different from ours or a condition not explicitly reported in the original work. Cross-variate retrieval evidence indicates that retrieval explicitly uses structural or role information across variables. A bounded memory bank has a controlled size.}
\label{tab:extended-retrieval-comparison}
\small
\setlength{\tabcolsep}{3.2pt}
\resizebox{\textwidth}{!}{%
\begin{tabular}{l l c c c c c}
\toprule
\multirow{2}{*}{Method} & \multirow{2}{*}{Retrieval criterion} & \multirow{2}{*}{\shortstack{Multivariate\\Forecasting}} & \multirow{2}{*}{Plug-and-Play} & Cross-variate & Future values & Bounded memory \\
& & & & evidence & as values & bank \\
\midrule
MQ-ReTCNN (2022) & Cross-entity encoded context & \checkmark & $\triangle$ & $\times$ & $\times$ & $\times$ \\
ReTime (2022) & Relational structure & $\triangle$ & $\times$ & $\times$ & $\times$ & $\times$ \\
RATD (2024) & Pre-trained representation distance & \checkmark & $\times$ & $\times$ & \checkmark & $\times$ \\
TimeRAG (2025) & DTW distance & $\times$ & $\times$ & $\times$ & $\times$ & $\times$ \\
RAFT (2025) & Historical-pattern similarity & \checkmark & $\times$ & $\times$ & \checkmark & $\times$ \\
TimeRAF (2025) & Learnable feature similarity & \checkmark & $\times$ & $\times$ & $\times$ & $\times$ \\
PFRP (2026) & Representation-feature similarity & $\times$ & \checkmark & $\times$ & \checkmark & \checkmark \\
GTR (2026) & Global temporal representation & \checkmark & \checkmark & $\times$ & $\times$ & $\times$ \\
SARAF (2026) & \shortstack{Time-aligned similarity +\\stationarity-controlled diversity} & \checkmark & \checkmark & $\times$ & \checkmark & $\times$ \\
RAST (2026) & Spatio-temporal representation similarity & $\times$ & \checkmark & $\times$ & $\times$ & \checkmark \\
SpecReTF (2026) & Amplitude + phase + frame weights & \checkmark & \checkmark & $\times$ & \checkmark & $\triangle$ \\
CoReG (Ours) & Temporal shape + system role & \checkmark & \checkmark & \checkmark & \checkmark & \checkmark \\
\bottomrule
\end{tabular}%
}
\end{table}

\FloatBarrier
\clearpage
\section{Complete Methodology and Implementation Details}\label{app:method}

This appendix gives the complete computational definition of CoReG. CoReG combines a frozen paired Anchor Forecaster with two independent retrieval paths, TimeGeo and RoleGeo: the offline stage constructs their frozen geometry assets, and the online stage reads these assets to form and merge two complete forecast views.

\subsection{Offline Construction of Frozen Geometry Assets}

\begin{figure}[!htbp]
\centering
\includegraphics[width=\textwidth]{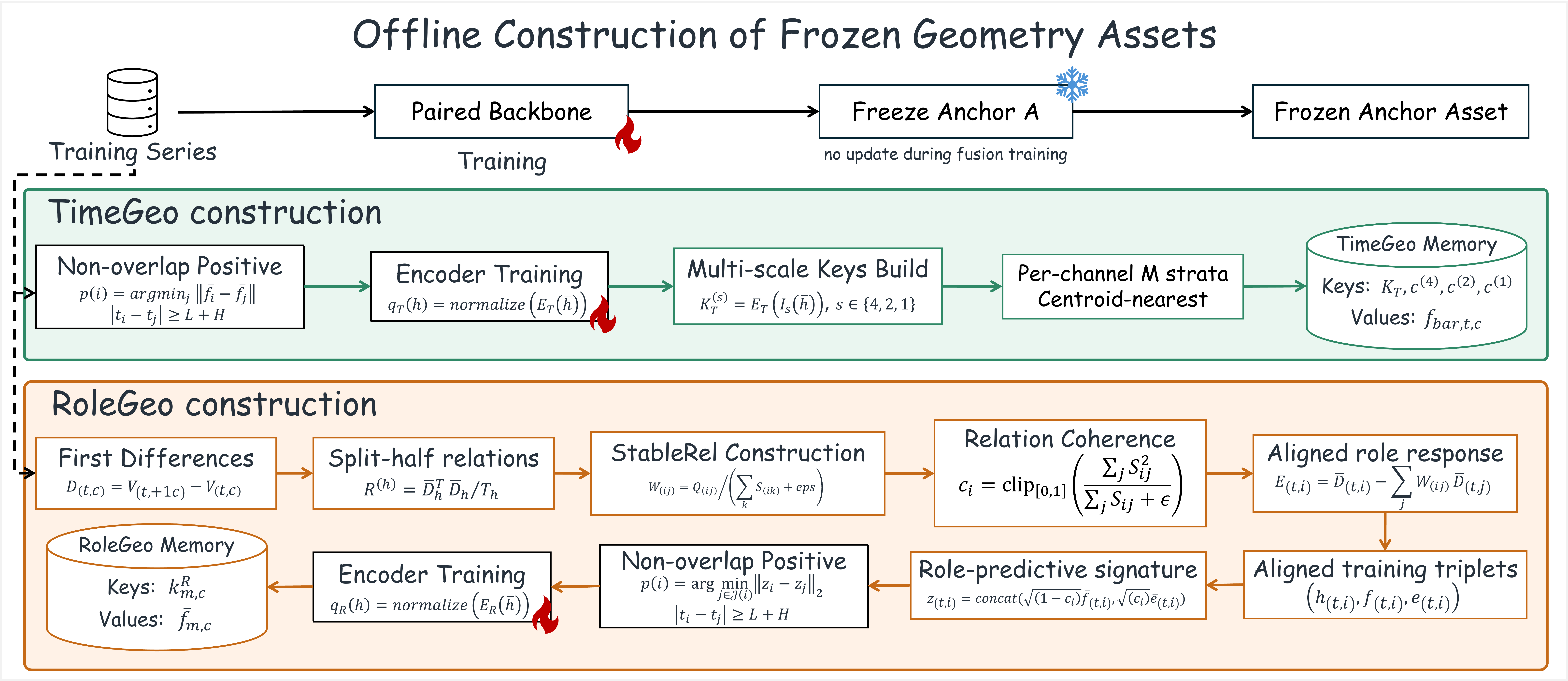}
\caption{Offline construction of CoReG's frozen geometry assets. The training series first produces a paired Anchor checkpoint. TimeGeo constructs its memory through overlap-masked predictive contrastive learning, multi-scale history keys, and per-variable time-stratified representatives. RoleGeo constructs StableRel, relation coherence, and aligned role responses from training-period first differences, then trains a RoleEncoder with role-predictive signatures before constructing its memory. Both memories store target-owned, training-period normalized future values.}
\label{fig:offline-assets}
\end{figure}

CoReG constructs a paired Anchor, a TimeGeo memory, and a RoleGeo memory from the training series. As shown in Figure~\ref{fig:offline-assets}, the Anchor Forecaster is trained with the same data split, preprocessing, input length, horizon, and random seed as CoReG. Fusion training and inference use the same frozen checkpoint. The two retrieval paths construct their encoders and memories independently on the training split, and fusion training does not update these geometry assets.

For a training-series start index $t$ and variable $c$, define the history--future pair
\begin{equation}
h_{t,c}=V_{t:t+L-1,c},\qquad f_{t,c}=V_{t+L:t+L+H-1,c}.
\end{equation}
Training-window starts are generated by sliding along the time axis, so adjacent history--future pairs may overlap. Each candidate future immediately follows its history, and the complete window lies within the training series. A separate memory is constructed for each forecast horizon; the window stride is given in Table~\ref{tab:coreg-configuration}.
Every one-dimensional window $u$ is standardized within the window:
\begin{equation}
\mu(u)=\frac{1}{|u|}\sum_i u_i,\qquad \sigma(u)=\mathrm{Std}(u)\vee10^{-6},\qquad \bar u=\frac{u-\mu(u)}{\sigma(u)}.
\end{equation}
Each geometry has an independent two-layer fully connected predictive encoder with a ReLU activation and L2-normalized output. Encoder dimensions are given in Table~\ref{tab:coreg-configuration}:
\begin{equation}
e(u)=W_2\mathrm{ReLU}(W_1\bar u+b_1)+b_2\in\mathbb{R}^{d},\qquad q(u)=\frac{e(u)}{\|e(u)\|_2}.
\end{equation}
Within each random mini-batch, contrastive candidates must not overlap the current sample's complete history--future interval. Candidates may come from other variables; all legal candidates other than the selected positive serve as negatives. No additional data augmentation is used:
\begin{equation}
\mathcal J(i)=\{j:\ |t_i-t_j|\ge L+H\},\qquad p(i)=\arg\min_{j\in\mathcal J(i)}\|z_i-z_j\|_2,
\end{equation}
\begin{equation}
\mathcal L_{\mathrm{PCL}}=-\frac{1}{|\mathcal I|}\sum_{i\in\mathcal I}\log\frac{\exp(q_i^\top q_{p(i)}/\tau)}{\sum_{j\in\mathcal J(i)}\exp(q_i^\top q_j/\tau)}.
\end{equation}
The current sample's history and future do not overlap those of its positive or negative candidates. TimeGeo uses the target variable's normalized future as its supervision signature, whereas RoleGeo uses the role-predictive signature defined in Section~\ref{sec:complete-rolegeo}. Both encoders are frozen after training; the PCL training configuration is given in Table~\ref{tab:coreg-configuration}.

\subsection{Online Forecasting and Two-view Merging}

\begin{figure}[!htbp]
\centering
\includegraphics[width=0.9\textwidth]{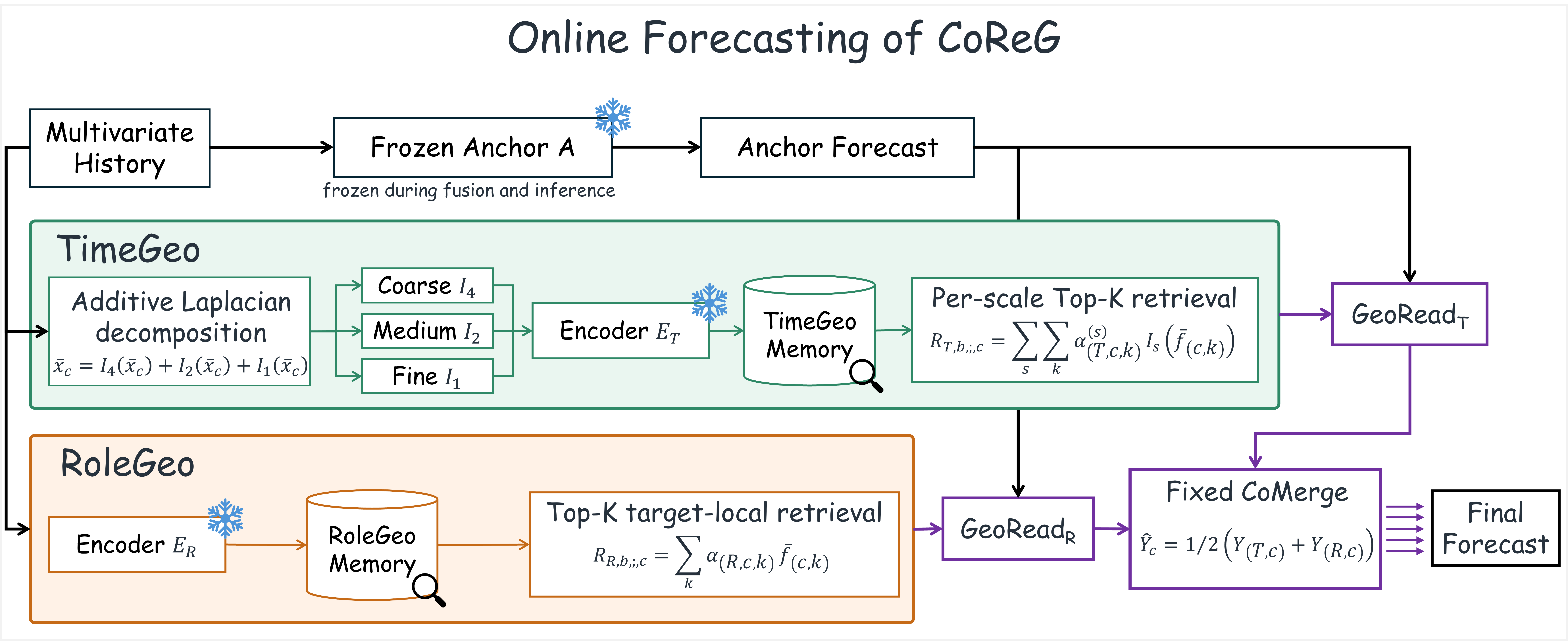}
\caption{Online forecasting with CoReG. The multivariate history enters the frozen Anchor, TimeGeo, and RoleGeo. TimeGeo retrieves separately from three additive Laplacian components, while RoleGeo retrieves with the role-predictive geometry formed offline; both read target-owned training-period future values. GeoRead$_T$ and GeoRead$_R$ separately fuse their retrieval forecast with the Anchor forecast. Fixed CoMerge takes the arithmetic mean of the two complete views.}
\label{fig:online-forecasting}
\end{figure}

Given a multivariate history $X\in\mathbb{R}^{N\times L\times C}$ and future label $Y\in\mathbb{R}^{N\times H\times C}$, online forecasting uses only the current history, the frozen Anchor, and the two training-period memories. Figure~\ref{fig:online-forecasting} shows that the Anchor produces a shared forecast $B_{\mathrm{anc}}$, while TimeGeo and RoleGeo independently retrieve target-local future memories to form retrieval forecasts $R_T,R_R$ and adjusted Top-$K$ scores $S_T,S_R$. Two independent GeoRead modules then produce complete views $Y_T,Y_R$, which Fixed CoMerge averages.

\begin{equation}
B_{\mathrm{anc}}=A(X)\in\mathbb{R}^{N\times H\times C},\qquad R_T,R_R\in\mathbb{R}^{N\times H\times C},\qquad S_T,S_R\in\mathbb{R}^{N\times C\times K},
\end{equation}
\begin{equation}
Y_T=G_T(R_T,B_{\mathrm{anc}},S_T),\qquad Y_R=G_R(R_R,B_{\mathrm{anc}},S_R),\qquad \widehat Y=\frac12(Y_T+Y_R).
\end{equation}
At inference, the RoleGeo query encodes only the target variable's history. StableRel and role responses shape its key geometry during the offline stage; they are not recomputed from the current query. Both paths retrieve target-owned values, and no test label, test future, memory update, or parameter update is used.

\subsection{Shared Predictive Memory and Retrieval Protocol}

For each variable, each path stores a normalized key, target-owned normalized future value, and window start:
\begin{equation}
\mathcal M_c=\{(k_{m,c},\tilde f_{m,c},t_m)\}_{m=1}^{M}.
\end{equation}
Training windows of each target variable are partitioned into contiguous time strata. The actual window nearest the predictive-embedding centroid is retained within each stratum. Both geometry paths use same-variable memories, whose capacity is given in Table~\ref{tab:coreg-configuration}. Training queries mask memory windows that overlap their complete history--future interval; retrieval raises an error if fewer than Top-$K$ legal candidates remain. The two memories, encoders, and retrieval computations are independent, while both preserve target-local future-value ownership.

\subsection{TimeGeo: Additive Multi-scale Temporal Retrieval}

Let $P_s(u)$ denote non-overlapping block averaging with block length $s$, repeated to the original length. With $\mathcal S=(4,2,1)$,
\begin{equation}
\ell_4(u)=P_4(u),\qquad \ell_2(u)=P_2(u)-P_4(u),\qquad \ell_1(u)=u-P_2(u),
\end{equation}
\begin{equation}
u=\ell_4(u)+\ell_2(u)+\ell_1(u).
\end{equation}
For query $x_{b,c}$ and scale $s$, TimeGeo encodes normalized $\ell_s(x_{b,c})$ and retrieves Top-$K$ entries from variable $c$'s TimeGeo memory by dot-product similarity. It applies the same component $\ell_s(\tilde f_m)$ to each candidate future and computes a confidence score from the current history and candidate future using an MLP and a sigmoid output:
\begin{equation}
g^{(s)}_{b,c,m}=\sigma\left(w_2^\top\mathrm{GELU}(W_x\bar x^{(s)}_{b,c}+W_f\ell_s(\tilde f_m)+b)\right).
\end{equation}
Let $a^{(s)}_{b,c,m}$ be the dot-product similarity between the query and candidate keys. The adjusted scores, neighbor weights, and scale forecasts are
\begin{equation}
r^{(s)}_{b,c,m}=a^{(s)}_{b,c,m}g^{(s)}_{b,c,m},\qquad \alpha^{(s)}_{b,c,:}=\mathrm{Softmax}(r^{(s)}_{b,c,:}),
\end{equation}
\begin{equation}
\tilde r^{(s)}_{b,c}=\sum_{m=1}^{K}\alpha^{(s)}_{b,c,m}\ell_s(\tilde f_m),\qquad \tilde r^T_{b,c}=\sum_{s\in\mathcal S}\tilde r^{(s)}_{b,c}.
\end{equation}
An output affine gate and the query statistics restore the retrieved future:
\begin{equation}
R_{T,b,:,c}=\sigma(x_{b,c})\left[a_o(\bar x_{b,c})\odot\tilde r^T_{b,c}+b_o(\bar x_{b,c})\right]+\mu(x_{b,c}).
\end{equation}
The three adjusted Top-$K$ score vectors are averaged elementwise by candidate rank to form $S_T[b,c,:]$. TimeGeo uses a common predictive encoder for the three Laplacian views and produces its temporal geometry through independent retrieval followed by additive reconstruction.

\subsection{RoleGeo: Stable-relation-guided Role-predictive Geometry}\label{sec:complete-rolegeo}

RoleGeo extracts stable cross-variate dynamics during training to shape target-variable predictive similarity. For $V\in\mathbb{R}^{T\times C}$, let
\begin{equation}
D_{t,c}=V_{t+1,c}-V_{t,c}.
\end{equation}
After splitting $D$ into two contiguous halves and centering and RMS-standardizing each variable within each half,
\begin{equation}
R^{(h)}=\frac{(\bar D^{(h)})^\top\bar D^{(h)}}{T_h},\qquad h\in\{1,2\}.
\end{equation}
StableRel retains relations supported by both halves:
\begin{equation}
S_{ij}=\sqrt{\max(R^{(1)}_{ij}R^{(2)}_{ij},0)},\qquad Q_{ij}=\mathrm{sign}(R^{(1)}_{ij}+R^{(2)}_{ij})S_{ij},
\end{equation}
\begin{equation}
W_{ii}=0,\qquad W_{ij}=\frac{Q_{ij}}{\sum_kS_{ik}+\epsilon},\qquad c_i=\mathrm{clip}_{[0,1]}\left(\frac{\sum_jS_{ij}^{2}}{\sum_jS_{ij}+\epsilon}\right).
\end{equation}
For the full training period, variable-wise normalized first differences yield the aligned role response
\begin{equation}
E_{t,i}=\bar D_{t,i}-\sum_{j=1}^{C}W_{ij}\bar D_{t,j}.
\end{equation}
An all-zero row is prepended to $E$ for alignment with the original time indices. The target future $f_{t,i}$ and role-response future $e_{t,i}$ yield the role-predictive signature
\begin{equation}
z_{t,i}=\mathrm{concat}\left(\sqrt{1-c_i}\,\overline f_{t,i},\sqrt{c_i}\,\overline e_{t,i}\right).
\end{equation}
The RoleEncoder receives target history $h_{t,i}$ and uses $z_{t,i}$ for predictive contrastive supervision. Its key space is organized by future behavior and system role, while its memory stores target-owned normalized future values. RoleGeo query and memory keys are L2-normalized encoder outputs, with no additional variable-specific key offset.

\subsection{GeoRead, Fixed CoMerge, and Fusion Training}

The paths use independent GeoRead modules. For $v\in\{T,R\}$, GeoRead maps its adjusted Top-$K$ scores to two coefficients for the retrieval forecast and the Anchor forecast. These coefficients are normalized only within the corresponding GeoRead; no cross-path normalization is performed between TimeGeo and RoleGeo:
\begin{equation}
\beta_v[b,c,:]=\mathrm{Softmax}\left(W^{(v)}_2\mathrm{GELU}(W^{(v)}_1S_v[b,c,:]+b^{(v)}_1)+b^{(v)}_2\right)\in\mathbb{R}^{2},
\end{equation}
\begin{equation}
Y_v[b,h,c]=\beta_v[b,c,0]R_v[b,h,c]+\beta_v[b,c,1]B_{\mathrm{anc}}[b,h,c].
\end{equation}
One coefficient pair is shared across all forecast steps for the same $(b,c)$. Fixed CoMerge averages the two complete views. The retrieval coefficients from the two GeoRead modules act on $R_T$ and $R_R$, respectively, and jointly enter the final prediction after the $1/2$ FixedMean scaling; each coefficient pair describes the retrieval readout within its path:
\begin{equation}
\mathcal L_{\mathrm{fuse}}=\ell(\widehat Y,Y).
\end{equation}

\subsection{Staged Training and Inference}

Table~\ref{tab:training-stages} summarizes the parameter states of offline construction and fusion training.

\begin{table}[!htbp]
\centering
\caption{CoReG stages, frozen parameters, and resulting assets.}
\label{tab:training-stages}
\small
\renewcommand{\arraystretch}{1.28}
\setlength{\tabcolsep}{2pt}
\begin{tabular}{@{}>{\raggedright\arraybackslash}p{0.17\textwidth}>{\raggedright\arraybackslash}p{0.15\textwidth}>{\raggedright\arraybackslash}p{0.21\textwidth}>{\raggedright\arraybackslash}p{0.25\textwidth}>{\raggedright\arraybackslash}p{0.12\textwidth}@{}}
\toprule
\textbf{Stage} & \textbf{Data} & \shortstack[l]{\textbf{Trainable}\\\textbf{parameters}} & \shortstack[l]{\textbf{Frozen}\\\textbf{parameters}} & \textbf{Artifact} \\
\midrule
\textbf{Anchor} & Train/validation split & Backbone & Retrieval paths and GeoRead & Anchor checkpoint \\
\textbf{TimeGeo asset} & Training split & TimeGeo encoder & Anchor & TimeGeo memory \\
\textbf{RoleGeo asset} & Training split & RoleEncoder & Anchor & RoleGeo memory \\
\textbf{Fusion training} & Train/validation split & Non-encoder path readouts and two GeoRead modules & Anchor, encoders, and memories & CoReG checkpoint \\
\bottomrule
\end{tabular}
\end{table}

Before fusion training, the Anchor, both predictive encoders, and all memory tensors are frozen. Fusion training updates the confidence networks, output affine gates, path readout parameters, and both GeoRead modules; FixedMean CoMerge has no trainable parameters. The following algorithms state the training and inference procedures.

\begin{algorithm}[t]
\caption{Training and memory construction for CoReG}
\label{alg:training}
\begin{algorithmic}[1]
\Require Training series $V$, Backbone $A$, forecast horizon $H$
\Ensure Frozen Anchor, TimeGeo memory, RoleGeo memory, and GeoRead parameters
\State Train $A$ on the training split and freeze $A$
\State Enumerate history--future windows; mask overlapping pairs during predictive contrast
\State Train the TimeGeo encoder; select time-stratified representatives and store multi-scale keys with target-owned futures
\State Estimate StableRel $W$ and coherence $c$; construct the aligned role response $E$
\State Train the RoleEncoder; select representatives and store role keys with target-owned futures
\State Freeze both predictive encoders and all memory tensors
\For{each fusion batch $(X,Y,\mathrm{index})$}
\State $B_{\mathrm{anc}}\gets A(X)$; $(R_T,S_T)\gets\mathrm{TimeGeo.retrieve}(X,\mathrm{index})$
\State $(R_R,S_R)\gets\mathrm{RoleGeo.retrieve}(X,\mathrm{index})$
\State $Y_T\gets G_T(R_T,B_{\mathrm{anc}},S_T)$; $Y_R\gets G_R(R_R,B_{\mathrm{anc}},S_R)$
\State $\widehat Y\gets0.5(Y_T+Y_R)$; optimize $\mathcal L_{\mathrm{fuse}}$
\EndFor
\end{algorithmic}
\end{algorithm}

\begin{algorithm}[t]
\caption{Inference with CoReG}
\label{alg:inference}
\begin{algorithmic}[1]
\Require Current multivariate history $X$
\Ensure Forecast $\widehat Y$
\State $B_{\mathrm{anc}}\gets A(X)$; $(R_T,S_T)\gets\mathrm{TimeGeo.retrieve}(X,\mathrm{test\ mode})$
\State $(R_R,S_R)\gets\mathrm{RoleGeo.retrieve}(X,\mathrm{test\ mode})$
\State $Y_T\gets G_T(R_T,B_{\mathrm{anc}},S_T)$; $Y_R\gets G_R(R_R,B_{\mathrm{anc}},S_R)$
\State \Return $\widehat Y\gets0.5(Y_T+Y_R)$
\end{algorithmic}
\end{algorithm}

\subsection{Information Boundary, Cache Identity, and Complexity}

Table~\ref{tab:information-boundary} states the information boundary of the two paths. Test labels and futures are unavailable, and inference does not update memory.

\begin{table}[!htbp]
\centering
\caption{Information available to TimeGeo and RoleGeo during construction and inference.}
\label{tab:information-boundary}
\small
\renewcommand{\arraystretch}{1.28}
\setlength{\tabcolsep}{2pt}
\begin{tabular}{@{}>{\raggedright\arraybackslash}p{0.22\textwidth}>{\raggedright\arraybackslash}p{0.20\textwidth}>{\raggedright\arraybackslash}p{0.24\textwidth}>{\raggedright\arraybackslash}p{0.26\textwidth}@{}}
\toprule
\textbf{Information} & \textbf{TimeGeo} & \textbf{RoleGeo} & \shortstack[l]{\textbf{Availability at}\\\textbf{inference}} \\
\midrule
\textbf{Current target history} & Query history & Query history & Available \\
\textbf{Current peer history} & Not used & Outside the online query & Unavailable \\
\textbf{Training target future} & PCL and memory value & PCL and memory value & Memory asset \\
\textbf{Training peer history} & Not used & StableRel and role response & Offline asset \\
\textbf{Test future} & Unavailable & Unavailable & Unavailable \\
\bottomrule
\end{tabular}
\end{table}

Cache identity binds the preprocessed training-data hash, $L$, $H$, variable count, embedding dimension, memory capacity, retrieval range, representative-selection strategy, random seed, and RoleGeo relation configuration. A cache or checkpoint identity mismatch causes an explicit failure.

Let $M$ be the per-variable memory capacity, $d$ the embedding dimension, and $S=3$ the number of TimeGeo scales. The main retrieval cost per batch and main memory storage are
\begin{equation}
O\left(BC\left[S(Md+KH)+(Md+KH)\right]\right),
\end{equation}
\begin{equation}
O\left(CM[(S+1)d+2H]\right),
\end{equation}
respectively. The offline StableRel matrix costs $O(C^2)$, and the implementation streams candidate futures by query to control peak activation memory.

\FloatBarrier
\clearpage
\section{Experimental Settings}\label{app:settings}
\label{sec:experimental-settings}
\setcounter{table}{0}
\renewcommand{\thetable}{C.\arabic{table}}

\subsection{Datasets, TFB Framework, and Evaluation Protocol}

We implement and evaluate CoReG within the Time Series Forecasting Benchmark (TFB) framework~\citep{qiu2024tfb}. TFB provides unified data loading, experimental configuration, and evaluation pipelines. Our evaluation covers ten public multivariate datasets from transformer monitoring, weather, electricity consumption, exchange rates, traffic flow, and photovoltaic generation. Table~\ref{tab:dataset-statistics} summarizes their statistics. Unless otherwise specified, all methods use the same fixed data splits, preprocessing, input length, prediction horizons, and rolling evaluation windows. The input length is $720$, the prediction horizons are $96$, $192$, $336$, and $720$, and performance is evaluated using mean squared error (MSE) and mean absolute error (MAE).

\begin{table}[H]
\centering
\caption{Statistics of the datasets used for multivariate time-series forecasting evaluation.}
\label{tab:dataset-statistics}
\small
\begin{tabular}{llrrl}
\toprule
Dataset & Domain & Variables & Time points & Sampling frequency \\
\midrule
ETTh & Transformer temperature and load & 7 & 17,420 & 1 h \\
ETTm & Transformer temperature and load & 7 & 69,680 & 15 min \\
Weather & Meteorological observations & 21 & 52,696 & 10 min \\
Electricity & Customer electricity load & 321 & 26,304 & 1 h \\
Exchange & Exchange rates & 8 & 7,588 & 1 day \\
PEMS04 & Traffic flow & 307 & 16,992 & 5 min \\
PEMS08 & Traffic flow & 170 & 17,856 & 5 min \\
Solar & Photovoltaic generation & 137 & 52,560 & 10 min \\
\bottomrule
\end{tabular}
\end{table}

\paragraph{ETT.} The Electricity Transformer Temperature (ETT) dataset~\citep{zhou2021informer} contains oil-temperature and load-related measurements from electricity transformers in two regions of China. It comprises ETTm1, ETTm2, ETTh1, and ETTh2: the ETTm subsets are sampled every 15 minutes and the ETTh subsets hourly. Each subset contains oil temperature and six load-related variables, enabling evaluation across sampling frequencies.

\paragraph{Weather.} The Weather dataset~\citep{wu2021autoformer} records 21 meteorological variables in Germany throughout 2020 at 10-minute intervals, including temperature, humidity, pressure, wind speed, and visibility. Its continuous high-frequency measurements assess multivariate weather dynamics and local fluctuations.

\paragraph{Electricity.} The Electricity dataset~\citep{lai2018modeling} contains electricity-consumption records for 321 clients from 2012 to 2014. We use the commonly adopted hourly version. Its periodic yet heterogeneous client-level patterns assess cross-variable modeling in high-dimensional load series.

\paragraph{Exchange.} The Exchange dataset~\citep{lai2018modeling} contains daily exchange-rate series for eight countries from 1990 to 2016. Its non-stationary and irregular fluctuations evaluate generalization in a low-dimensional but dynamically varying setting.

\paragraph{PEMS04 and PEMS08.} PEMS04 and PEMS08~\citep{song2020stsgcn} are 5-minute traffic-flow datasets from the California traffic-monitoring system, with 307 and 170 road sensors, respectively. Their temporal periodicity, spatial correlation, and local congestion changes assess high-frequency traffic-network forecasting.

\paragraph{Solar.} The Solar dataset~\citep{lai2018modeling} contains 10-minute solar-power generation series from 137 photovoltaic plants in 2006. Daily cycles and weather disturbances make it suitable for evaluating high-frequency, strongly non-stationary renewable-energy series.

\subsection{Implementation and Training Configuration}

We pair CoReG with DLinear~\citep{zeng2023dlinear}, PatchMLP~\citep{tang2025patchmlp}, iTransformer~\citep{liu2024itransformer}, xPatch~\citep{stitsyuk2025xpatch}, MICN~\citep{wang2023micn}, Amplifier~\citep{fei2025amplifier}, and DTAF~\citep{lu2026dtaf}. All experiments use random seed 2027. Fusion training runs for up to 10 epochs, with patience 3, learning rate $0.0001$, and batch size $64$; the remaining backbone model parameters follow the official TFB scripts. Predictive encoders are trained separately during memory construction for 80 epochs, with batch size 256, learning rate $0.001$, and PCL temperature $0.05$. Each paired experiment uses the same trained checkpoint as its corresponding backbone baseline as the Anchor, and the checkpoint remains frozen during retrieval augmentation.

For Backbone tasks that exceed GPU memory with a physical batch size of $64$, we use microbatching with gradient accumulation. The effective batch size remains $64$, while each optimizer update accumulates gradients over multiple smaller microbatches. The optimizer, learning-rate schedule, and early-stopping counter advance once per effective-batch update. Runs that fit in memory use batch size $64$ directly.

\begin{table}[H]
\centering
\caption{Implementation, predictive encoder training, and fusion training configuration of CoReG.}
\label{tab:coreg-configuration}
\small
\begin{tabular}{ll}
\toprule
Item & Configuration \\
\midrule
TimeGeo scales & $(4, 2, 1)$ \\
Window-start stride & 1 \\
Retrieval scope & Variable-specific future values \\
Top-$K$ & 50 \\
Memory entries per variable & 1,000 \\
Predictive encoder hidden dimension & 64 \\
Predictive encoding dimension & 16 \\
PCL epochs & 80 \\
PCL batch size & 256 \\
PCL learning rate & 0.001 \\
PCL temperature & 0.05 \\
Retrieval temperature & 1.0 \\
Fusion-training epochs & 10 \\
Early-stopping patience & 3 \\
Fusion learning rate & 0.0001 \\
Fusion batch size & 64 \\
\bottomrule
\end{tabular}
\end{table}

As shown in Table~\ref{tab:coreg-configuration}, CoReG uses the same retrieval, predictive encoder training, and fusion-training configurations in all paired experiments. Memory construction uses training windows with stride 1; overlapping candidates are masked during training retrieval. During fusion training, the Anchor, predictive encoders, and memories remain frozen, while the confidence networks, output affine gates, retrieval readouts, and within-path fusion parameters are optimized.

The dataset-level StandardScaler is fitted only on the training split, and its statistics are reused for validation and testing. Window-level standardization is applied independently by the two retrieval paths.

\subsection{Computing Environment}

\begin{table}[H]
\centering
\caption{Computing environment for CoReG experiments.}
\label{tab:computing-environment}
\small
\begin{tabular}{ll}
\toprule
Item & Configuration \\
\midrule
GPU & NVIDIA GeForce RTX 4070 Ti SUPER (16 GB) \\
CPU & Intel Core i7-14650HX (16 cores / 24 threads) \\
System memory & 32 GB \\
Operating system & Windows 11 \\
Python & 3.10.20 \\
PyTorch & 2.4.1+cu121 \\
CUDA runtime & 12.1 \\
cuDNN & 9.1 \\
\bottomrule
\end{tabular}
\end{table}

All CoReG experiments run on the same single-machine workstation. Table~\ref{tab:computing-environment} reports the hardware and software versions required to reproduce the experiments.

\FloatBarrier
\clearpage
\section{Supplementary Experiments}\label{app:supplementary}
\setcounter{table}{0}
\renewcommand{\thetable}{\thesection.\arabic{table}}
\setcounter{figure}{0}
\renewcommand{\thefigure}{\thesection.\arabic{figure}}
\subsection{RQ1: How Do TimeGeo and RoleGeo Provide Complementary Retrieval Evidence?}\label{rq:complement}

This section presents case studies of the complementary roles of TimeGeo and RoleGeo along concrete forecast trajectories. The cases cover ETTh2, ETTm1, ETTm2, Electricity, PEMS04, PEMS08, and Solar, together with DLinear, iTransformer, PatchMLP, Amplifier, and MICN, at horizons 96, 192, 336, and 720. Each composite figure contains two independent cases: the upper row shows the complete forecasting window, and the lower row enlarges the key interval marked by shading above. The curves show the original Backbone (Raw), TimeGeo, RoleGeo, the dual-retrieval fusion (Dual), and the ground truth (True), with the case MSE reported at the bottom.

\begin{figure}[!htbp]\centering
\includegraphics[width=\textwidth]{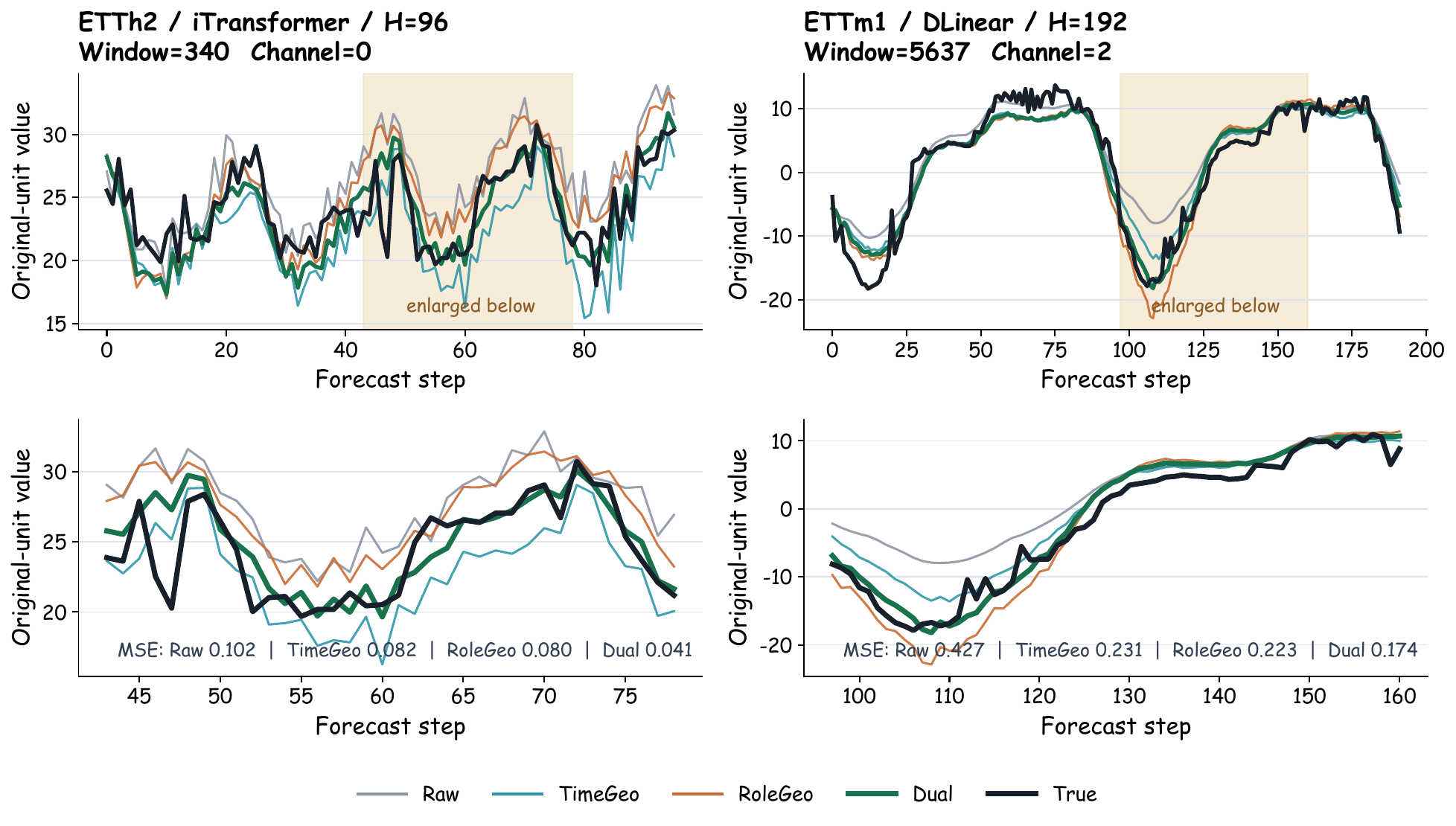}
\caption{Dual-retrieval cases on ETTh2/iTransformer/Horizon 96 and ETTm1/DLinear/Horizon 192. For each case, the upper panel shows the complete window and the lower panel enlarges the shaded interval. Curves represent Raw, TimeGeo, RoleGeo, Dual, and True; the case MSE is reported at the bottom.}
\label{fig:dual-retrieval-01}
\end{figure}

\begin{figure}[!htbp]\centering
\includegraphics[width=\textwidth]{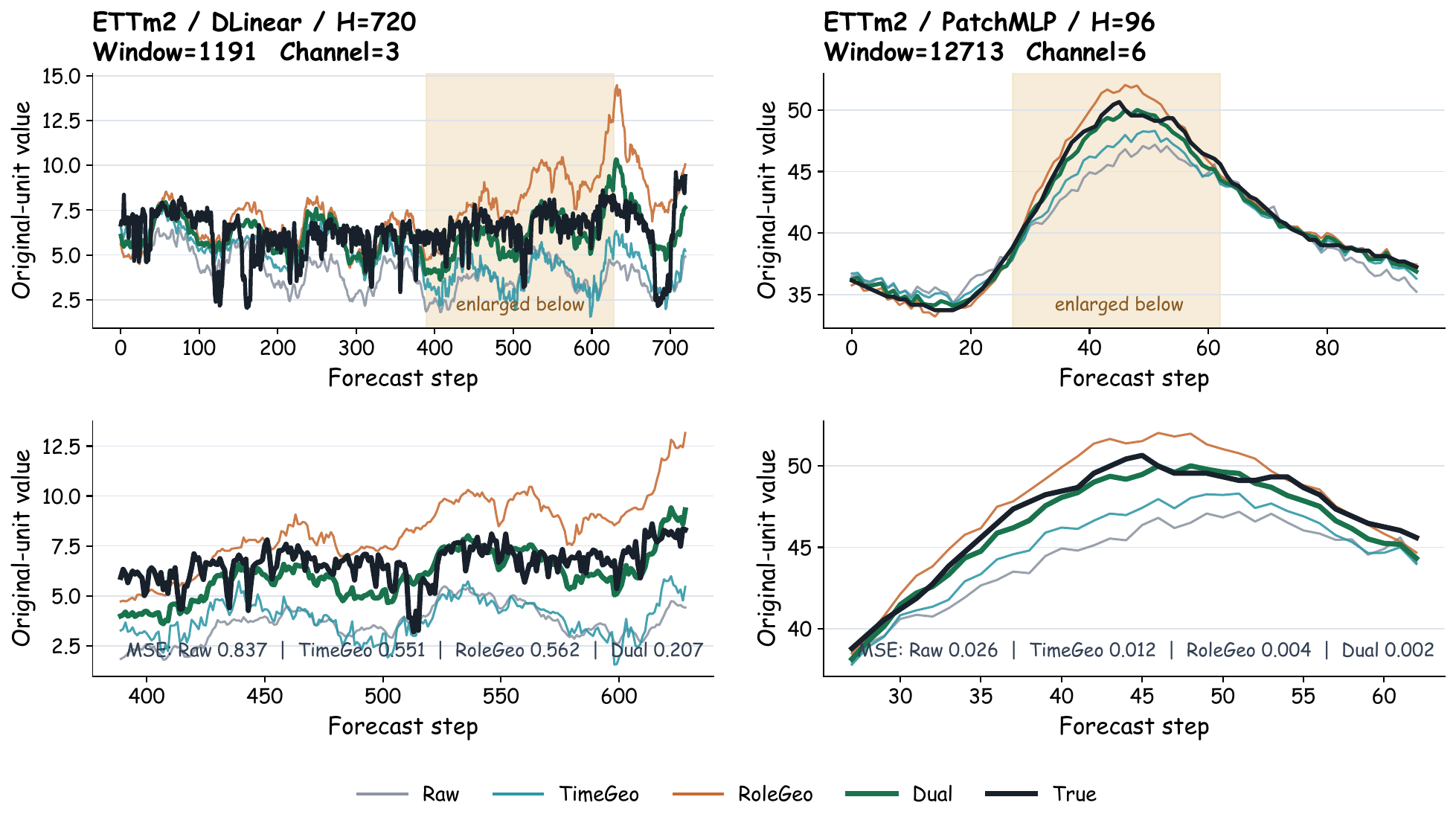}
\caption{Dual-retrieval cases on ETTm2/DLinear/Horizon 720 and ETTm2/PatchMLP/Horizon 96. The left case highlights persistent bias correction at a long horizon, while the right case shows complementary retrieval around a short-horizon periodic peak.}
\label{fig:dual-retrieval-02}
\end{figure}

Figures~\ref{fig:dual-retrieval-01} and~\ref{fig:dual-retrieval-02} focus on periodic and long--short-term changes in the ETT datasets. Across ETTh2, ETTm1, and ETTm2, TimeGeo and RoleGeo track different historical patterns in different intervals: one path follows local periodic or trend structure, while the other supplies a distinct trajectory reference around fluctuations and turning points. After combining the two sources, Dual stays closer to the ground-truth trajectory in the enlarged intervals, together with lower case-level MSE.

\begin{figure}[!htbp]\centering
\includegraphics[width=\textwidth]{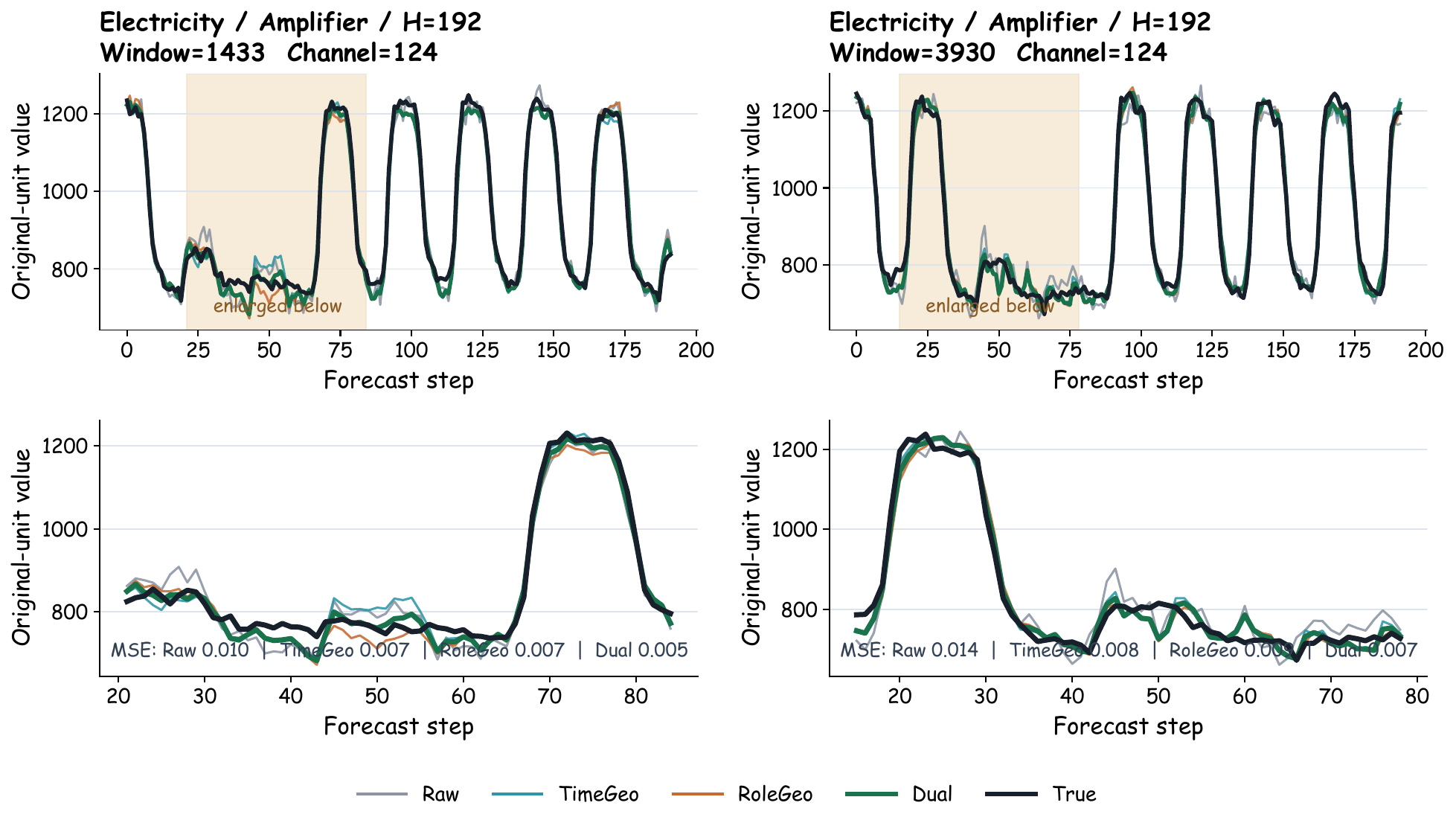}
\caption{Two Electricity/Amplifier/Horizon 192 cases with periodic state transitions. The upper panels show complete cycles and the lower panels enlarge low-amplitude fluctuation intervals where Dual combines the two retrieval sources.}
\label{fig:dual-retrieval-03}
\end{figure}

\begin{figure}[!htbp]\centering
\includegraphics[width=\textwidth]{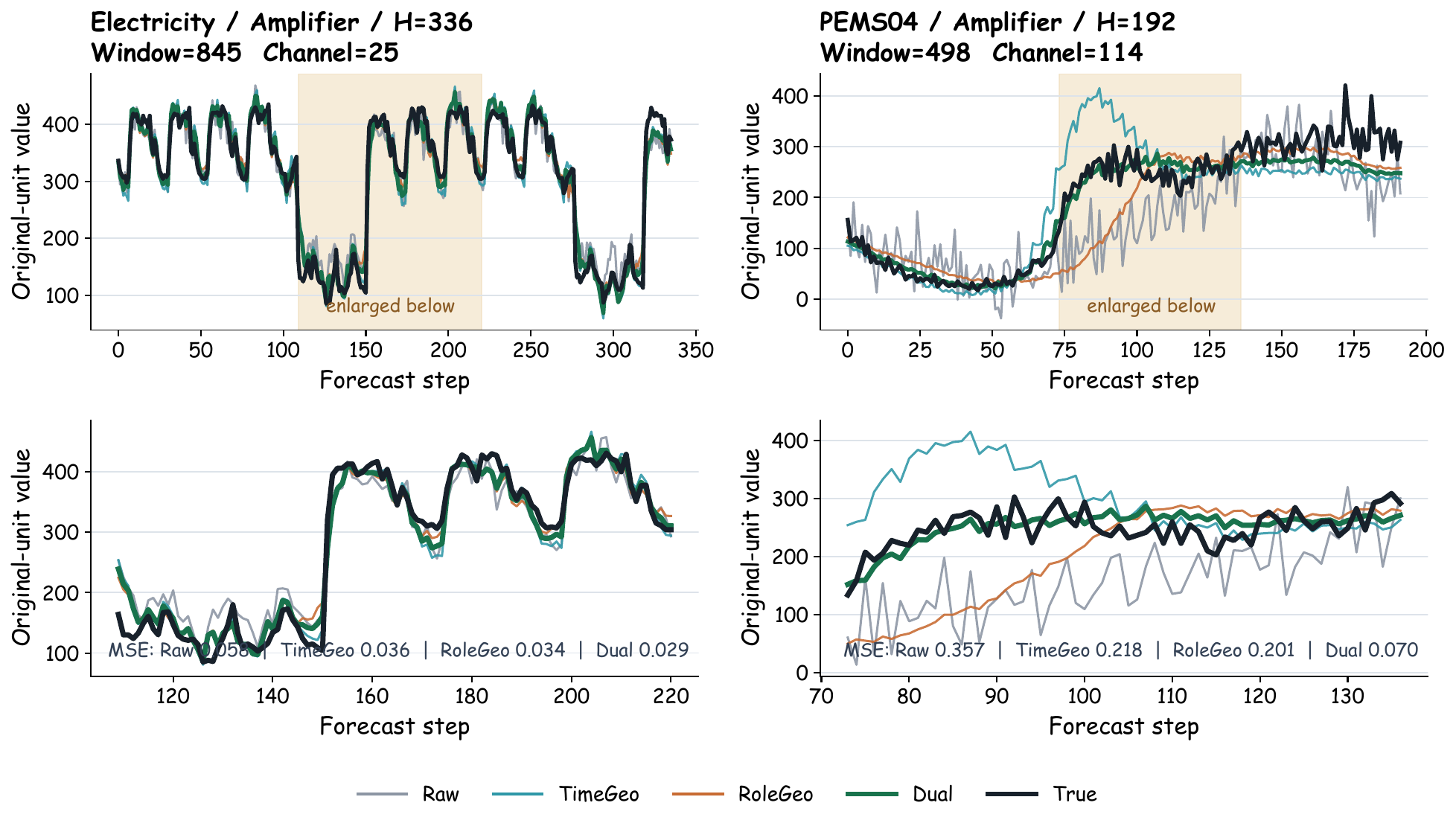}
\caption{Electricity/Amplifier/Horizon 336 and PEMS04/Amplifier/Horizon 192 cases. The examples cover high-frequency periodic behavior and nonstationary state transitions; the enlarged intervals show joint phase and amplitude correction by Dual.}
\label{fig:dual-retrieval-04}
\end{figure}

Figures~\ref{fig:dual-retrieval-03} and~\ref{fig:dual-retrieval-04} show Electricity and PEMS04 cases with pronounced periodic states or rapid state transitions. Around periodic plateaus, transition boundaries, and trough recovery, a single retrieval path can exhibit phase displacement, amplitude shrinkage, or local overshoot. The other geometry supplies a different historical reference, allowing Dual to preserve both state boundaries and waveform amplitude. The enlarged intervals make this correction directly visible.

\begin{figure}[!htbp]\centering
\includegraphics[width=\textwidth]{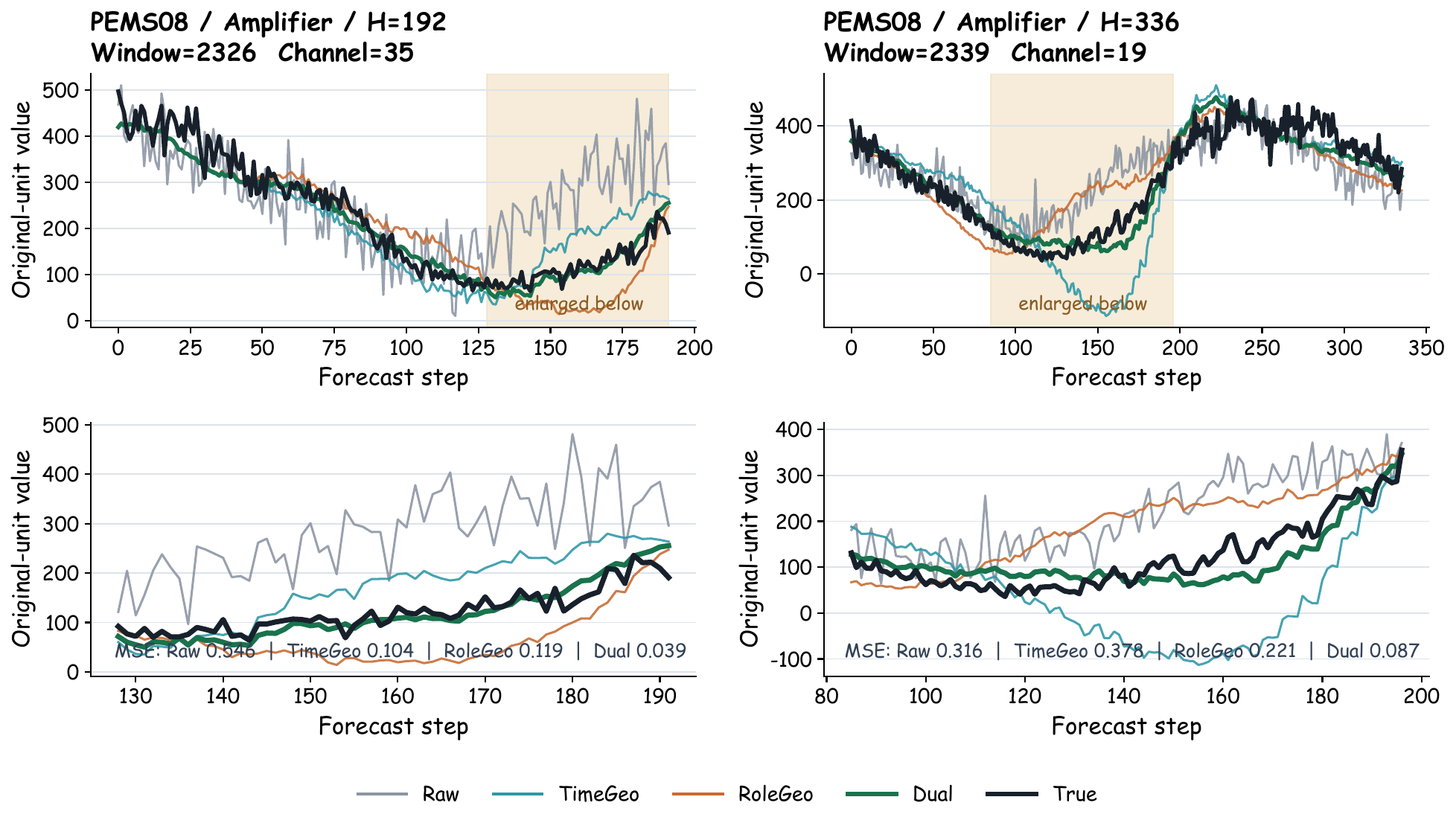}
\caption{PEMS08/Amplifier cases at horizons 192 and 336. The examples highlight local decline--recovery and periodic peak intervals; Dual maintains dynamics closer to True in the enlarged regions.}
\label{fig:dual-retrieval-05}
\end{figure}

\begin{figure}[!htbp]\centering
\includegraphics[width=\textwidth]{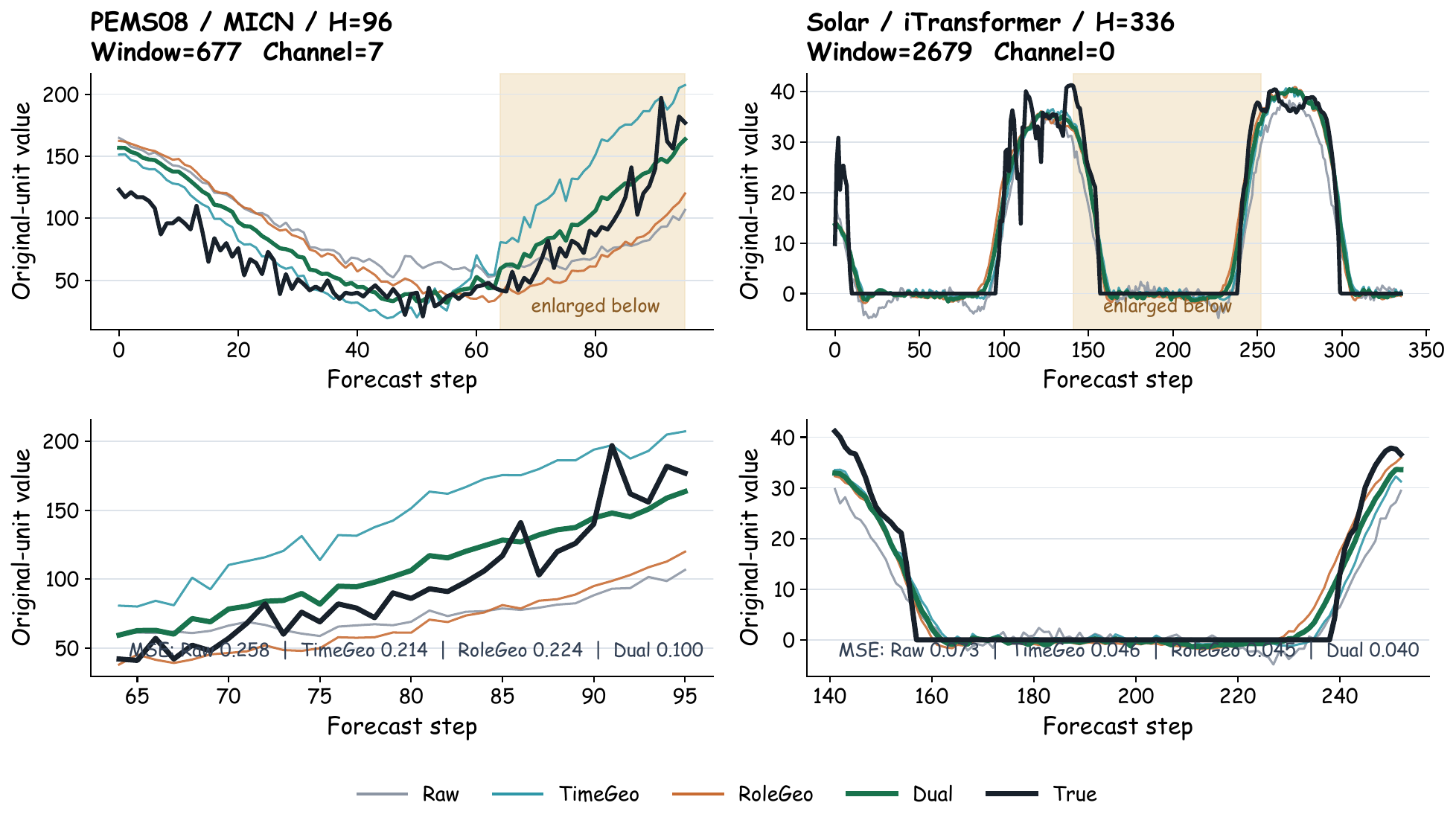}
\caption{PEMS08/MICN/Horizon 96 and Solar/iTransformer/Horizon 336 cases. The left case shows a nonstationary high-dimensional traffic sequence, while the right case shows strong solar periodicity; Dual combines the complementary TimeGeo and RoleGeo references in both trajectories.}
\label{fig:dual-retrieval-06}
\end{figure}

Figures~\ref{fig:dual-retrieval-05} and~\ref{fig:dual-retrieval-06} extend the analysis to PEMS08, MICN, and Solar, covering high-dimensional traffic signals and strongly periodic solar signals. In the PEMS08 cases, the system-state reference supplied by RoleGeo complements the local-shape reference supplied by TimeGeo. In the Solar case, the two paths jointly preserve the rising and falling boundaries of periodic segments. Across these Backbones and data regimes, dual retrieval converts complementary historical evidence into a more stable forecast trajectory.

These cases expose the central mechanism of CoReG at the trajectory level. TimeGeo supplies temporal-shape evidence from the target variable, and RoleGeo supplies historical analogies under stable system roles. Their evidence is complementary around local fluctuations, state transitions, and long-horizon error accumulation. Dual therefore improves trajectory shape, phase alignment, and amplitude tracking across the presented datasets and Backbones, as reflected by the case-level MSE annotations.

\FloatBarrier

\clearpage

\subsection{RQ2: Does the Fusion Readout Adapt Its Retrieval Evidence to Dataset Structure and Forecast Horizon?}\label{rq:readout}

This section analyzes whether the GeoRead modules adjust their reliance on retrieval forecasts according to dataset structure and forecast horizon. The analysis uses DLinear-paired experiments on ETTh1, ETTh2, ETTm1, ETTm2, Exchange, PEMS08, and Weather at horizons 96, 192, 336, and 720, covering 28 tasks. Each trace contains target-variable-level coefficients from evaluation batches. The TimeGeo and RoleGeo retrieval coefficients denote the local retrieval-prediction coefficient within the corresponding ``retrieval--Anchor'' pair; their Anchor coefficients are the complements. They are not cross-path probabilities. FixedMean scales both local retrieval contributions by $1/2$ before they enter the final prediction.

For target variable $c$, the local readouts and their final aggregation are
\begin{equation}
Y_T=\beta_T^{R}R_T+\beta_T^{B}B,\qquad
Y_R=\beta_R^{R}R_R+\beta_R^{B}B,
\end{equation}
\begin{equation}
\widehat{Y}=\frac{1}{2}\beta_T^{R}R_T+\frac{1}{2}\beta_R^{R}R_R+\frac{1}{2}(\beta_T^{B}+\beta_R^{B})B.
\end{equation}
Thus, the coefficients in the following table and figures describe local GeoRead behavior; their sum after FixedMean scaling gives the aggregate retrieval contribution.

\begin{table}[!htbp]
\centering
\caption{GeoRead retrieval coefficients across datasets and forecast horizons. The parenthetical value after each dataset gives its variable count, and Level correlation $|r|$ is the median absolute Pearson correlation among raw variables. The first header row groups columns by prediction length (PL), while the second row lists the TimeGeo and RoleGeo coefficients. The final two columns average each coefficient over the four PLs. These coefficients are independently normalized within their GeoRead and are not cross-path probabilities.}
\label{tab:fusion-retrieval-coefficients}
\scriptsize
\setlength{\tabcolsep}{2.5pt}
\renewcommand{\arraystretch}{1.12}
\resizebox{\textwidth}{!}{%
\begin{tabular}{lrrrrrrrrrrr}
\toprule
Dataset & Level corr. $|r|$ & \multicolumn{2}{c}{PL 96} & \multicolumn{2}{c}{PL 192} & \multicolumn{2}{c}{PL 336} & \multicolumn{2}{c}{PL 720} & \multicolumn{2}{c}{Average} \\
\cmidrule(lr){3-4}\cmidrule(lr){5-6}\cmidrule(lr){7-8}\cmidrule(lr){9-10}\cmidrule(lr){11-12}
 & & TimeGeo & RoleGeo & TimeGeo & RoleGeo & TimeGeo & RoleGeo & TimeGeo & RoleGeo & TimeGeo & RoleGeo \\
\midrule
ETTh1 (7) & 0.119 & 0.337 & 0.293 & 0.268 & 0.217 & 0.308 & 0.278 & 0.218 & 0.203 & 0.283 & 0.248 \\
ETTh2 (7) & 0.200 & 0.476 & 0.252 & 0.435 & 0.261 & 0.325 & 0.298 & 0.244 & 0.225 & 0.370 & 0.259 \\
ETTm1 (7) & 0.122 & 0.454 & 0.280 & 0.321 & 0.250 & 0.317 & 0.296 & 0.287 & 0.276 & 0.345 & 0.276 \\
ETTm2 (7) & 0.201 & 0.358 & 0.100 & 0.370 & 0.119 & 0.418 & 0.108 & 0.474 & 0.200 & 0.405 & 0.132 \\
Exchange (8) & 0.554 & 0.441 & 0.424 & 0.392 & 0.333 & 0.440 & 0.465 & 0.392 & 0.382 & 0.416 & 0.401 \\
PEMS08 (170) & 0.811 & 0.470 & 0.387 & 0.527 & 0.455 & 0.535 & 0.552 & 0.458 & 0.480 & 0.497 & 0.468 \\
Weather (21) & 0.128 & 0.530 & 0.413 & 0.407 & 0.306 & 0.457 & 0.366 & 0.367 & 0.251 & 0.440 & 0.334 \\
\bottomrule
\end{tabular}}
\end{table}

Table~\ref{tab:fusion-retrieval-coefficients} shows substantial task-conditioned variation in the local retrieval coefficients. PEMS08 and Exchange generally retain relatively high coefficients for both geometries, whereas ETTm2 has a lower RoleGeo coefficient. Weather assigns a higher TimeGeo coefficient at the shortest horizon and reduces it as the horizon grows. The within-dataset changes across horizons further show that GeoRead adapts its local retrieval reading to the forecast range.

\begin{figure}[!htbp]\centering
\includegraphics[width=\textwidth]{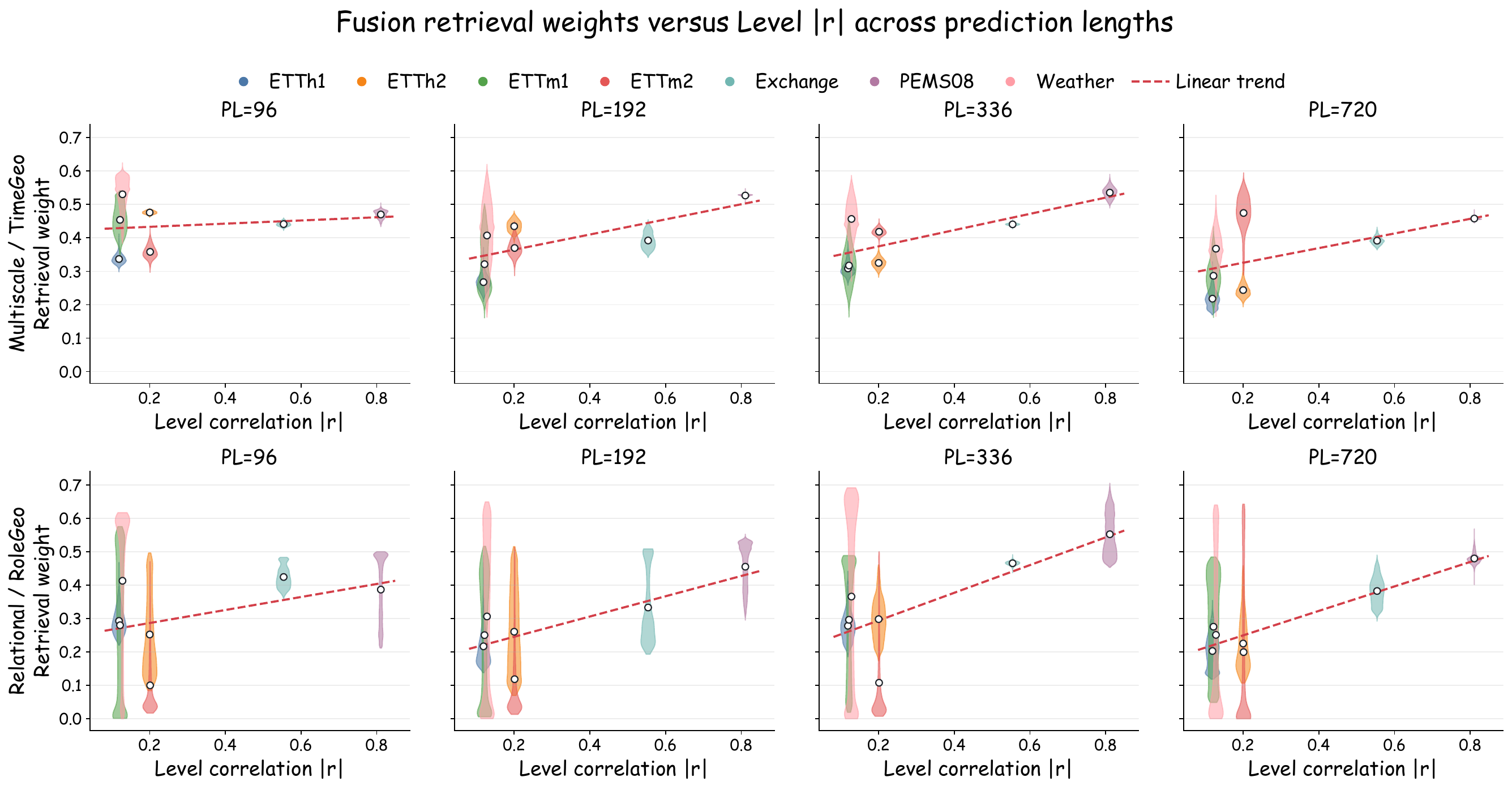}
\caption{GeoRead retrieval coefficients versus dataset-level correlation across forecast horizons. The upper row shows TimeGeo and the lower row RoleGeo; columns correspond to horizons 96, 192, 336, and 720. The horizontal axis is the median absolute Pearson correlation among raw variables, and the vertical axis is the corresponding local retrieval coefficient. Violins show evaluation-batch coefficient distributions, white circles show dataset means, and colors identify datasets.}
\label{fig:fusion-level-correlation}
\end{figure}

Figure~\ref{fig:fusion-level-correlation} shows that datasets with stronger overall level correlation often exhibit more pronounced GeoRead retrieval-coefficient patterns, especially PEMS08 and Exchange. Distribution location and spread still vary across horizons, so overall correlation explains only part of the cross-dataset differences; the realized coefficients also depend on the forecast horizon, target variable, and local dynamics.

\begin{figure}[!htbp]\centering
\includegraphics[width=\textwidth]{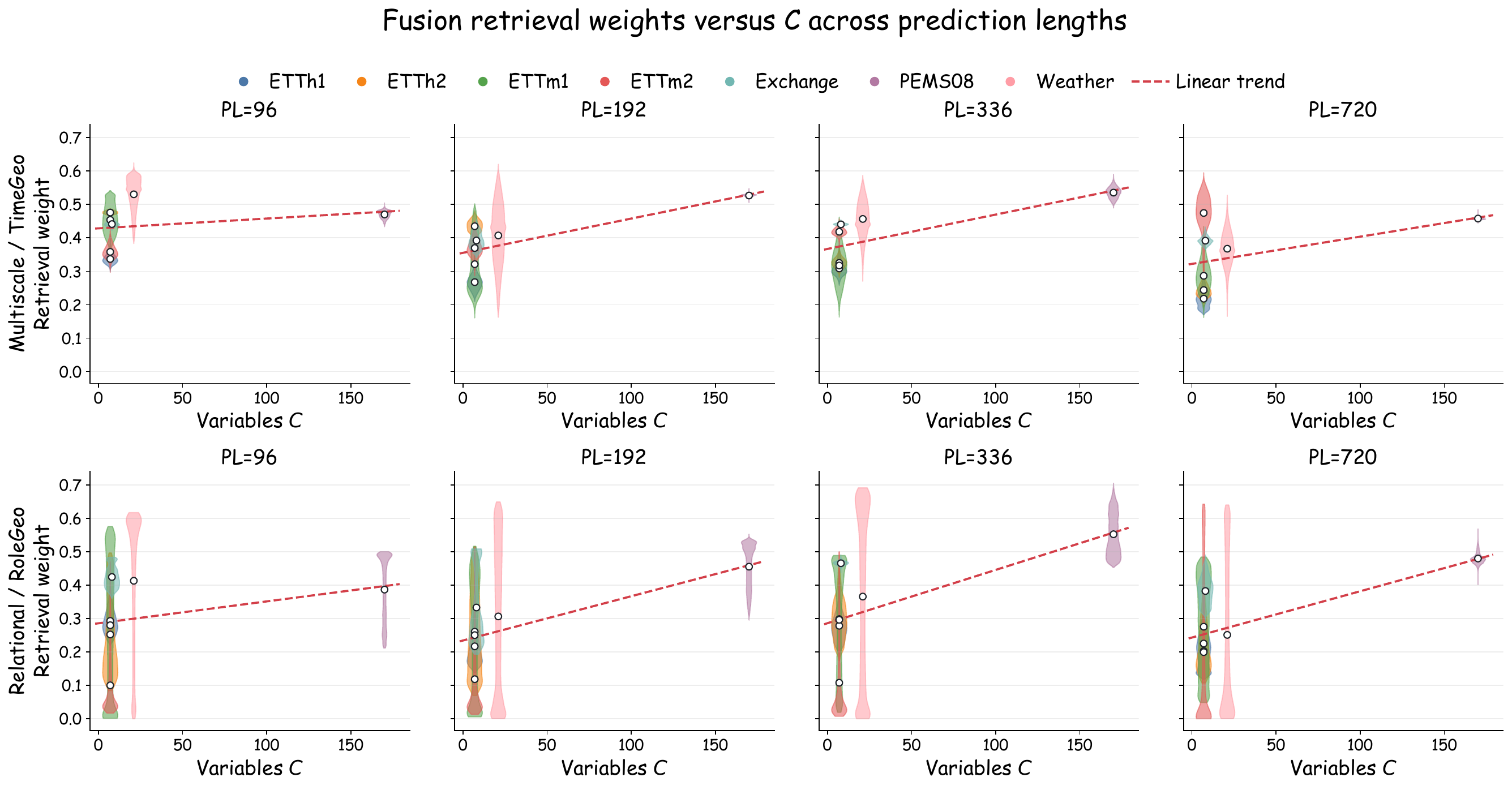}
\caption{GeoRead retrieval coefficients versus the number of variables across forecast horizons. The upper row shows TimeGeo and the lower row RoleGeo; columns correspond to horizons 96, 192, 336, and 720. The horizontal axis is the dataset variable count $C$, and the vertical axis is the corresponding local retrieval coefficient. Violins, mean markers, and dataset colors follow Figure~\ref{fig:fusion-level-correlation}.}
\label{fig:fusion-channel-count}
\end{figure}

Figure~\ref{fig:fusion-channel-count} shows that larger systems are associated with different local coefficient patterns, while variable count alone does not determine the reading degree of either geometry. PEMS08 retains relatively high coefficients for both retrieval geometries despite its much larger variable count, whereas low-dimensional datasets also differ substantially. System scale, dataset dynamics, and forecast horizon jointly shape the evidence readout.

Together, Table~\ref{tab:fusion-retrieval-coefficients} and Figures~\ref{fig:fusion-level-correlation}--\ref{fig:fusion-channel-count} show conditional evidence reading by the two GeoRead modules. Their local retrieval coefficients vary with dataset structure and forecast horizon, and the two geometries follow different patterns. FixedMean then applies the symmetric $1/2$ scaling to combine their contributions in the final forecast.

\FloatBarrier

\clearpage

\subsection{RQ3: Do TimeGeo and RoleGeo Provide Differentiated Window-Level Gains Across Datasets and Forecast States?}\label{rq:branch-gains}

This section compares the gain patterns of TimeGeo and RoleGeo at the window and variable-pair levels. We use DLinear on ETTm1, ETTm2, Exchange, PEMS08, and Weather at horizons 96, 192, 336, and 720; all results use seed 2027. For test window $w$ and geometry $G\in\{\mathrm{TimeGeo},\mathrm{RoleGeo}\}$, we define the branch gain relative to Raw DLinear by
\begin{equation}
g_G(w)=\frac{\mathrm{MSE}_{\mathrm{Raw}}(w)-\mathrm{MSE}_G(w)}{\mathrm{MSE}_{\mathrm{Raw}}(w)}.
\end{equation}
Here, $\mathrm{MSE}_G(w)$ is the MSE of the branch-fused prediction retaining geometry $G$ on window $w$. A larger $g_G(w)$ indicates a larger error reduction by that branch. The window winner is the branch with the larger of $g_{\mathrm{TimeGeo}}(w)$ and $g_{\mathrm{RoleGeo}}(w)$.

\begin{figure}[!htbp]
\centering
\includegraphics[width=\textwidth]{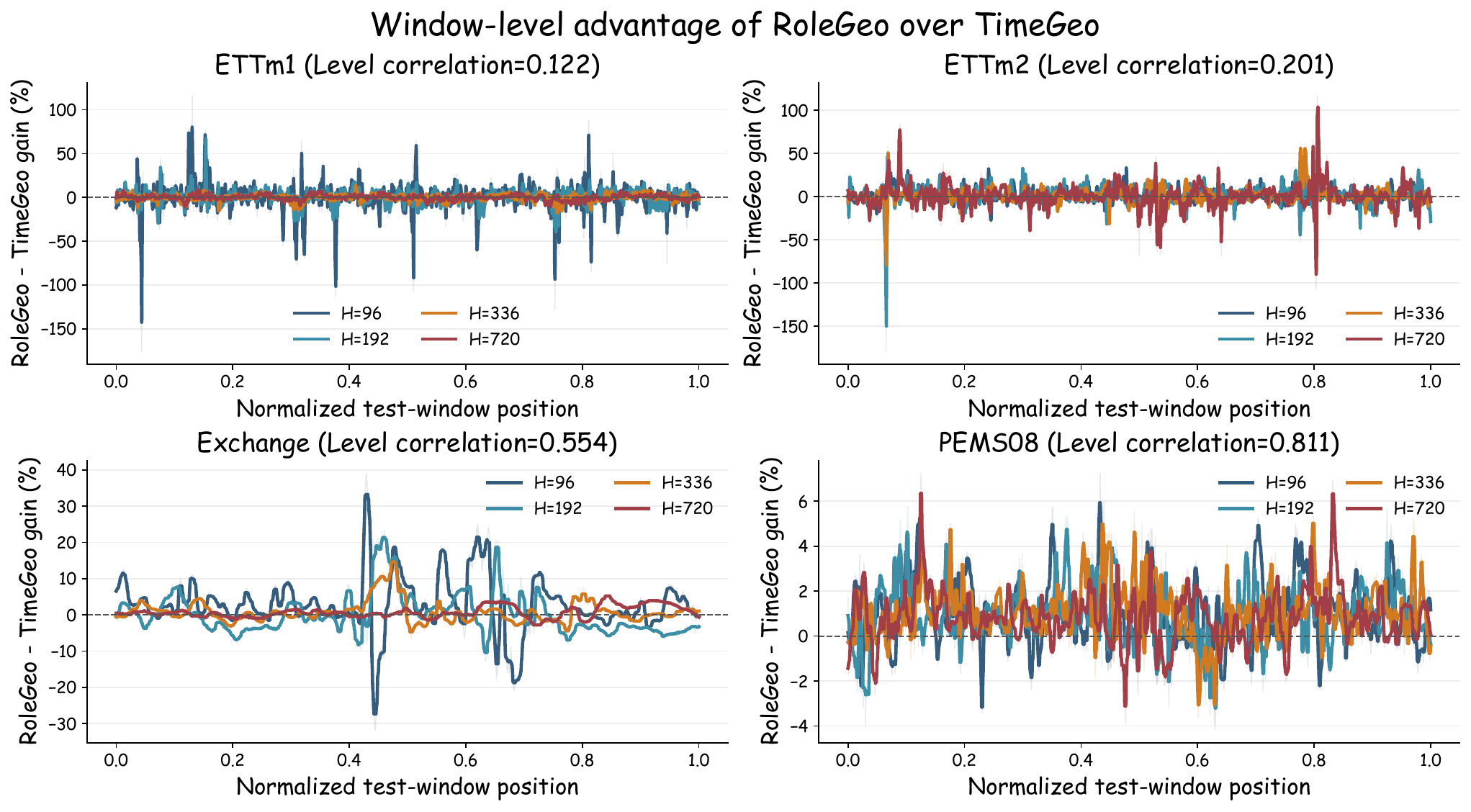}
\caption{Ordered window-level gain differences $g_{\mathrm{RoleGeo}}-g_{\mathrm{TimeGeo}}$ across ETTm1, ETTm2, Exchange, and PEMS08. Faint curves show per-window differences and thick curves show rolling medians; colors identify the four forecast horizons.}
\label{fig:window-ordered-delta-traces}
\end{figure}

Figure~\ref{fig:window-ordered-delta-traces} gives the ordered window-level difference $g_{\mathrm{RoleGeo}}(w)-g_{\mathrm{TimeGeo}}(w)$ for four datasets. Positive values favor RoleGeo and negative values favor TimeGeo. The traces repeatedly cross zero across horizons and local test-window intervals, showing that branch advantage changes with forecasting state. The smoothed traces are more positive for Exchange and PEMS08, while ETTm1 and ETTm2 remain closer to balanced competition.

\begin{figure}[!htbp]\centering
\includegraphics[width=\textwidth]{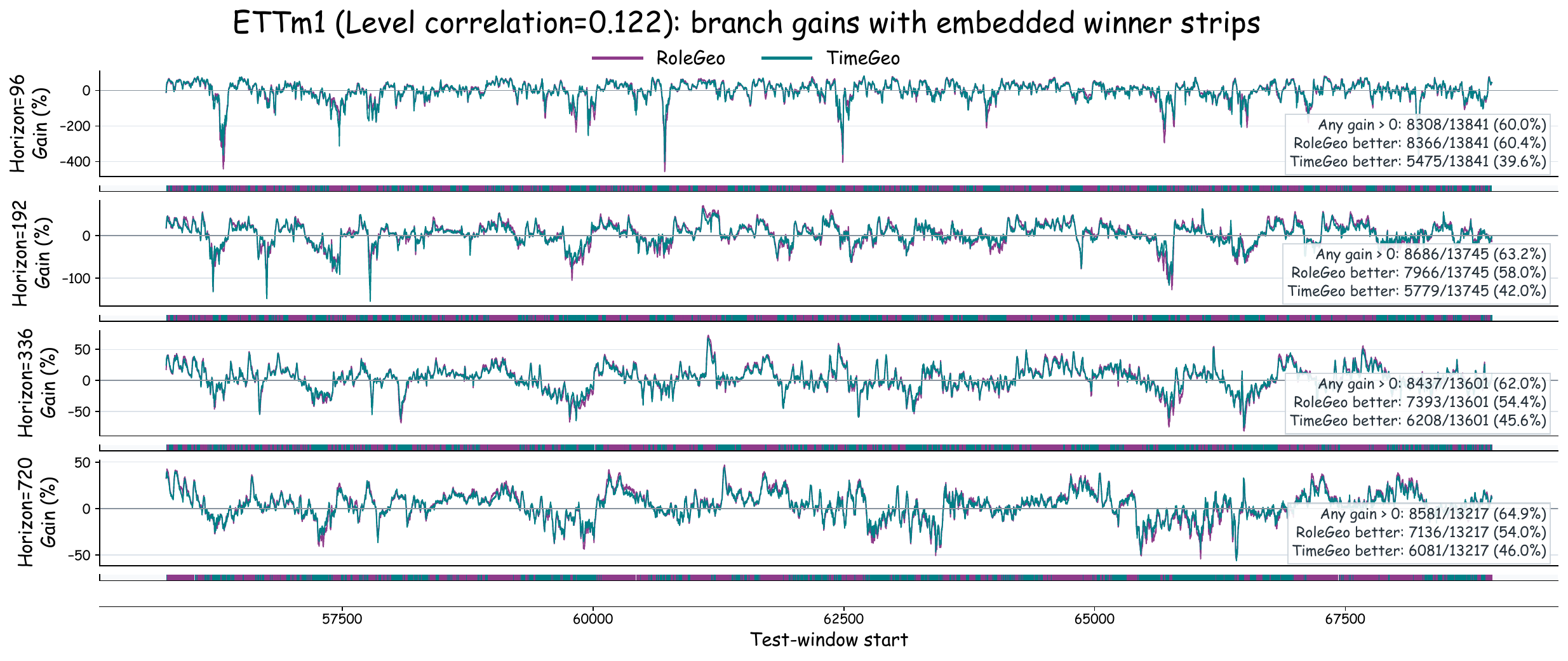}
\caption{Window-level branch gains and embedded winner strips on ETTm1. Each panel corresponds to one forecast horizon; the strip marks the branch with the larger gain and the annotation reports gain and winner fractions.}
\label{fig:winner-strips-ettm1}
\end{figure}

\begin{figure}[!htbp]\centering
\includegraphics[width=\textwidth]{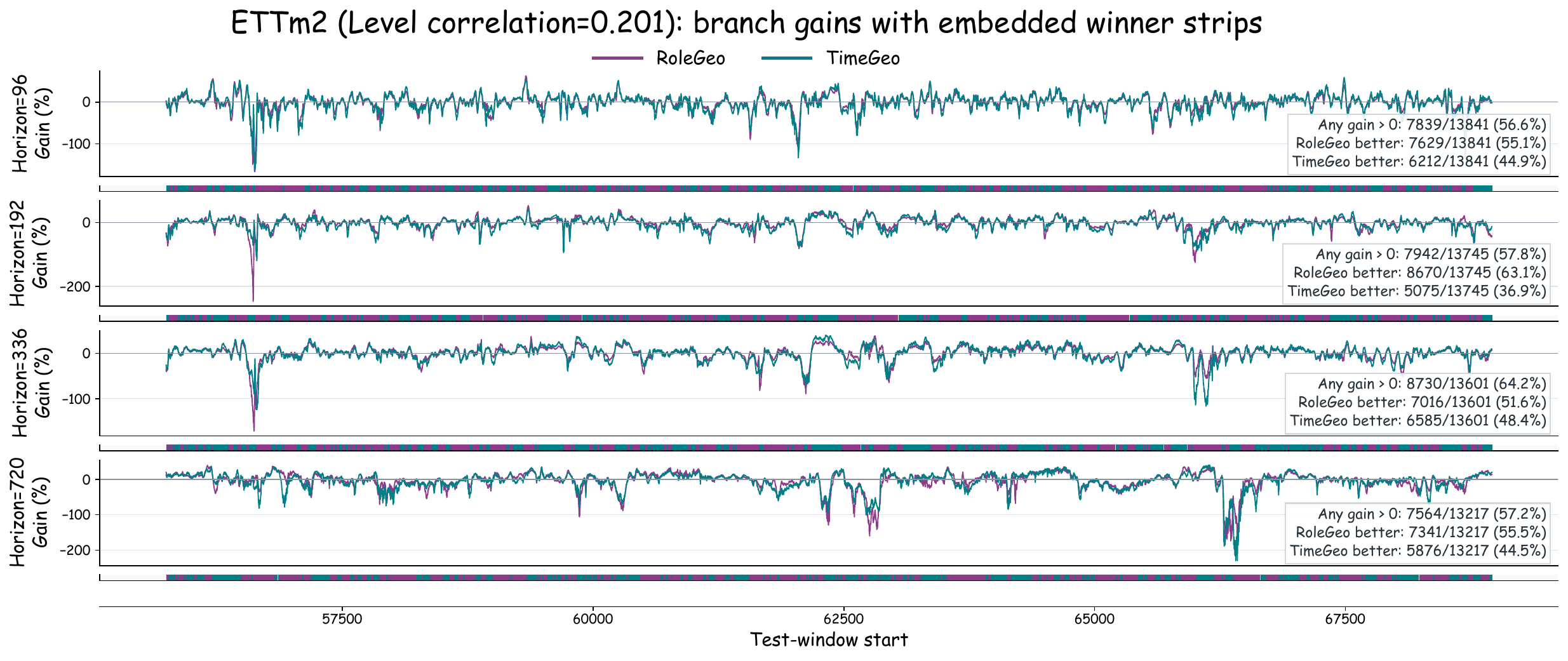}
\caption{Window-level branch gains and embedded winner strips on ETTm2. RoleGeo has its largest winner fraction at horizon 192, while the other horizons show closer branch competition.}
\label{fig:winner-strips-ettm2}
\end{figure}

\begin{figure}[!htbp]\centering
\includegraphics[width=\textwidth]{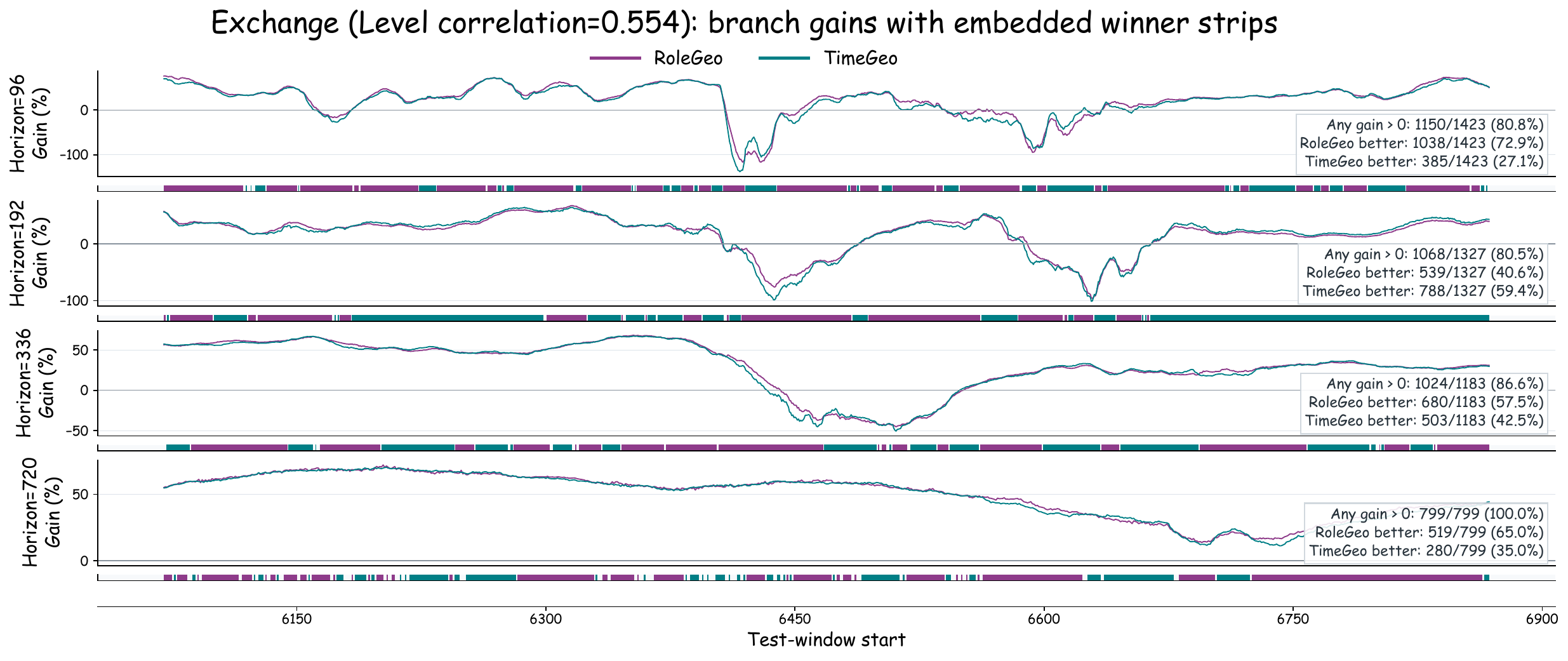}
\caption{Window-level branch gains and embedded winner strips on Exchange. RoleGeo leads at horizons 96, 336, and 720, while TimeGeo leads at horizon 192.}
\label{fig:winner-strips-exchange}
\end{figure}

\begin{figure}[!htbp]\centering
\includegraphics[width=\textwidth]{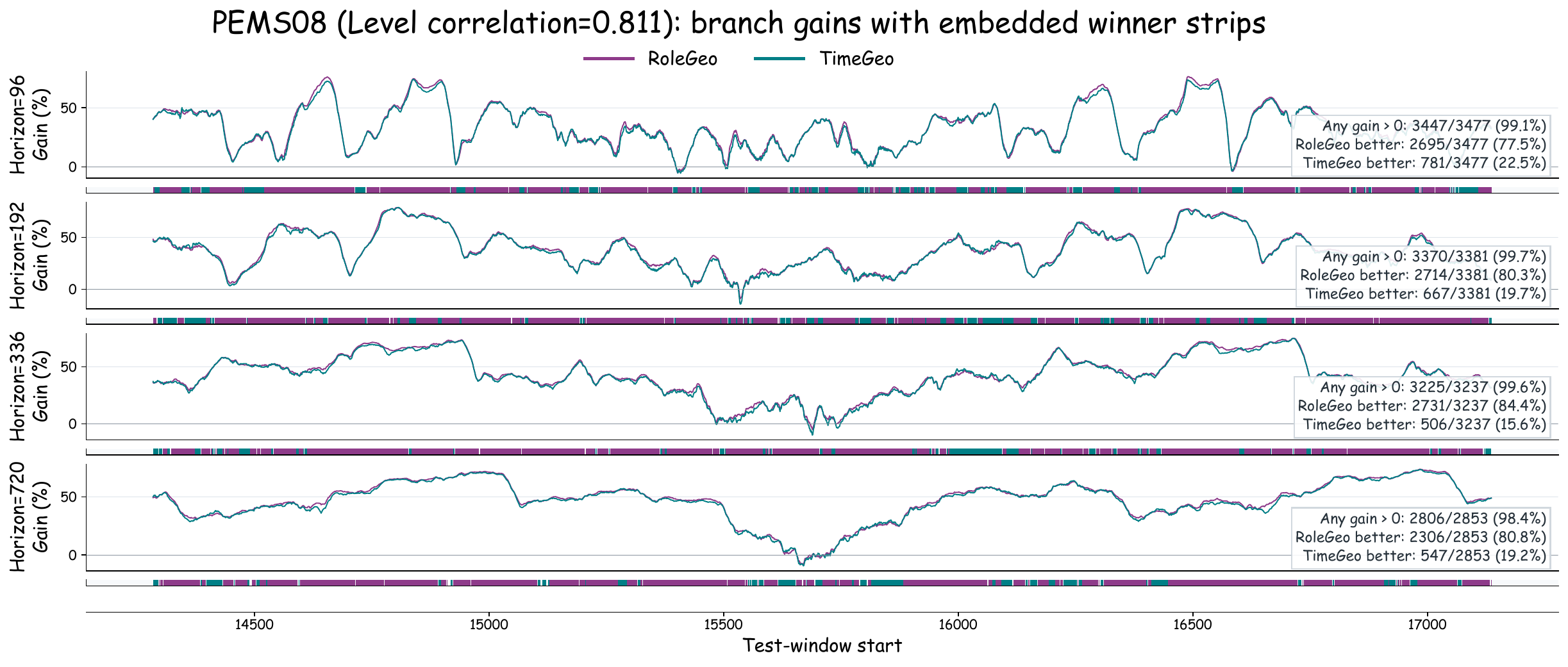}
\caption{Window-level branch gains and embedded winner strips on PEMS08. RoleGeo maintains a higher winner fraction at every horizon, indicating sustained value from system-state relations in this high-dimensional traffic dataset.}
\label{fig:winner-strips-pems08}
\end{figure}

\begin{figure}[!htbp]\centering
\includegraphics[width=\textwidth]{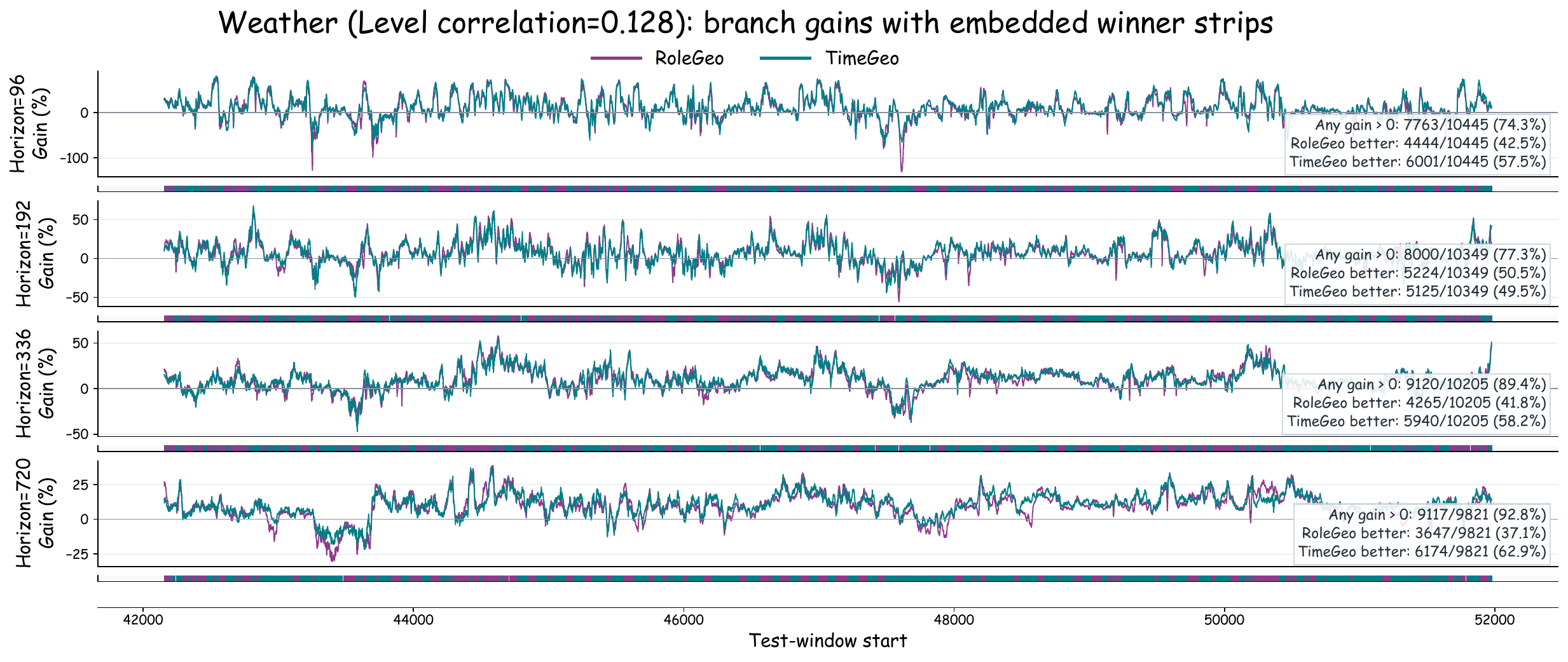}
\caption{Window-level branch gains and embedded winner strips on Weather. TimeGeo leads at horizons 96, 336, and 720, while the branches are nearly balanced at horizon 192.}
\label{fig:winner-strips-weather}
\end{figure}

Figures~\ref{fig:winner-strips-ettm1}--\ref{fig:winner-strips-weather} provide dataset-specific curves and embedded winner strips. RoleGeo wins 60.4\%, 58.0\%, 54.4\%, and 54.0\% of ETTm1 windows across the four horizons, and 55.1\%, 63.1\%, 51.6\%, and 55.5\% on ETTm2. Exchange shows stronger horizon dependence, with RoleGeo winning 72.9\%, 40.6\%, 57.5\%, and 65.0\% of windows. PEMS08 maintains a RoleGeo winner fraction of 77.5\%--84.4\%. Weather favors TimeGeo at horizons 96, 336, and 720, with TimeGeo winning 57.5\%, 58.2\%, and 62.9\% of windows, while the two branches are nearly balanced at horizon 192. The ``Any gain'' annotations show that these winner comparisons occur in windows where at least one branch improves over Raw DLinear.

\begin{figure}[!htbp]
\centering
\includegraphics[width=\textwidth]{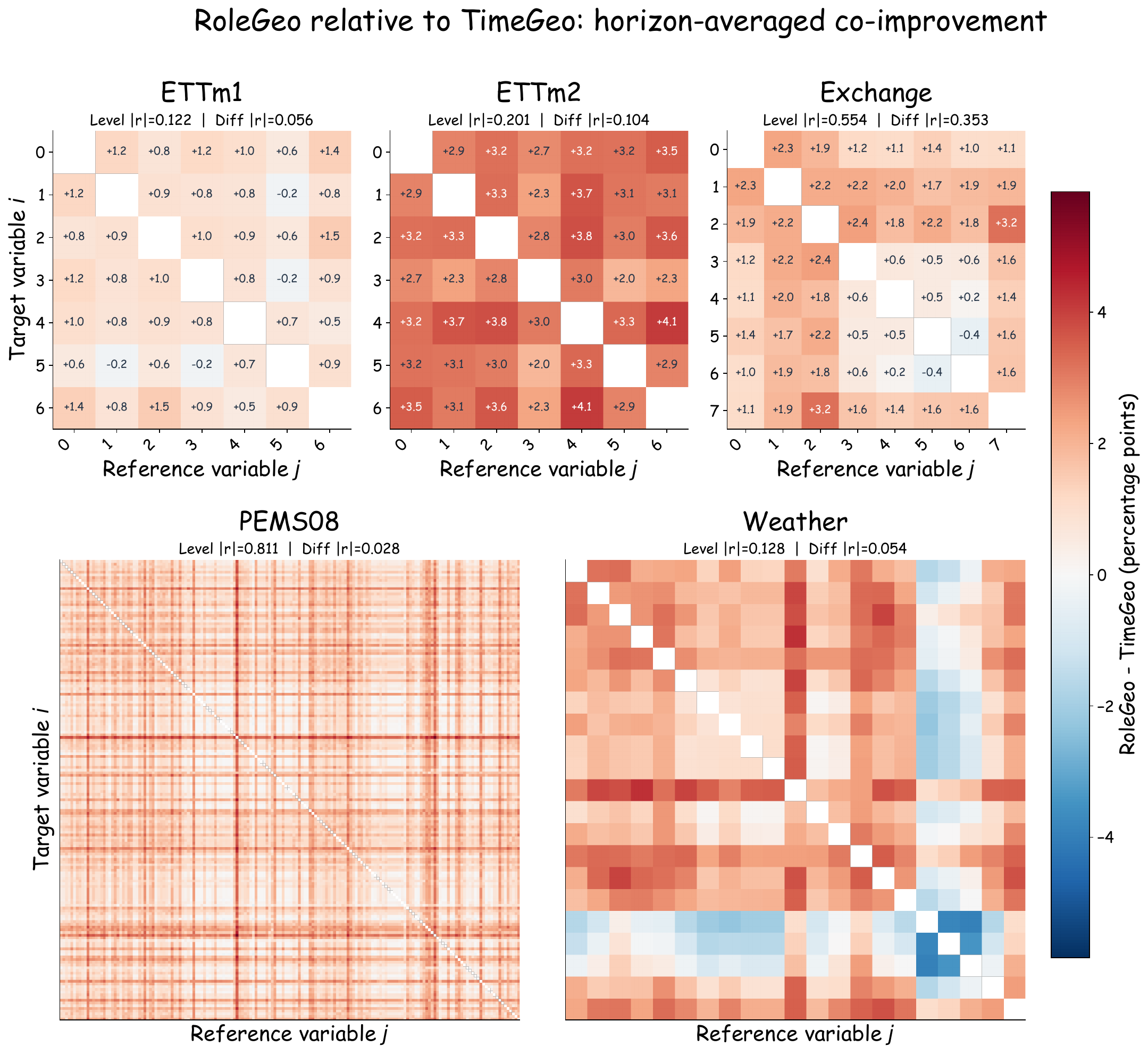}
\caption{Difference in variable-pair co-improvement rates between TimeGeo and RoleGeo. Rows and columns index variables $i$ and $j$, and diagonal entries are hidden. Each cell gives the horizon-averaged RoleGeo co-improvement rate minus the TimeGeo co-improvement rate in percentage points. Red indicates more frequent co-improvement under RoleGeo, while blue indicates more frequent co-improvement under TimeGeo.}
\label{fig:branch-coimprovement-difference}
\end{figure}

The window-level result compares temporal gain patterns, while the variable-pair analysis compares cross-variable improvement patterns. For variable pair $(i,j)$, the co-improvement rate is the fraction of real test windows in which both variables reduce MSE relative to Raw DLinear. Each cell in Figure~\ref{fig:branch-coimprovement-difference} gives the difference between the RoleGeo and TimeGeo co-improvement rates, averaged over the four horizons. A positive value means that RoleGeo more frequently produces simultaneous improvements for that variable pair, and a negative value means the same for TimeGeo.

Figure~\ref{fig:branch-coimprovement-difference} contains broad positive regions for ETTm2, Exchange, and PEMS08, where RoleGeo more frequently produces simultaneous improvements for variable pairs. Weather contains distinct positive and negative blocks, with TimeGeo attaining higher co-improvement rates for some pairs. Together with the window-level comparison, these results establish distinct gain profiles: TimeGeo is more effective in particular local windows and variable pairs, whereas RoleGeo has broader window-level advantages and stronger grouped-variable improvements on datasets such as PEMS08. The two branches thus provide differentiated retrieval forecasts.

\clearpage

\clearpage

\subsection{RQ4: Does Cross-Variate Relation Information Provide Stable Predictive Gains for RoleGeo?}\label{rq:role-validity}

This section treats the relation matrix $W$ as the only intervened modeling factor. For each perturbed $W$, the RoleEncoder is retrained and the RoleGeo memory keys and memory bank are rebuilt from the resulting relational representations; relation residuals are recomputed using the current $W$, while the consistency coefficients $c_i$ are fixed to their Full StableRel values. The Anchor, Backbone, RoleGeo architecture, retrieval capacity, training protocol, fusion module, and random seed remain identical across variants, and the TimeGeo branch and its cache are not perturbed. The analysis covers ETTh1, ETTh2, ETTm1, ETTm2, Weather, Exchange, and PEMS08, averaged over horizons 96, 192, 336, and 720. Full StableRel uses the relation matrix estimated from the complete training period. Zero relation removes relation information; Single-half relation uses one training interval; Random relation preserves edge density and weight scale while randomly rewiring connections; Permuted relation reassigns variable identities; and Sign-inverted relation preserves connectivity and magnitude while reversing relation signs.

Table~\ref{tab:relation-validity} reports the four-horizon average error changes relative to Full StableRel. Positive values indicate higher error and negative values indicate lower error; each variant reports MSE and MAE separately.

\begin{table}[!htbp]
\centering
\caption{Relation-matrix variants relative to Full StableRel. Values are four-horizon average relative error changes (\%). Positive values indicate error increases and are shown in red; negative values indicate error decreases and are shown in green.}
\label{tab:relation-validity}
\small
\setlength{\tabcolsep}{4.2pt}
\renewcommand{\arraystretch}{1.15}
\newcommand{\oldrelpos}[1]{\textcolor{red!70!black}{#1}}
\newcommand{\oldrelneg}[1]{\textcolor{green!50!black}{#1}}
\resizebox{\textwidth}{!}{%
\begin{tabular}{l rr rr rr rr rr}
\toprule
Dataset & \multicolumn{2}{c}{Zero relation} & \multicolumn{2}{c}{Single-half relation} & \multicolumn{2}{c}{Random relation} & \multicolumn{2}{c}{Permuted relation} & \multicolumn{2}{c}{Sign-inverted relation} \\
\cmidrule(lr){2-3}\cmidrule(lr){4-5}\cmidrule(lr){6-7}\cmidrule(lr){8-9}\cmidrule(lr){10-11}
 & MSE & MAE & MSE & MAE & MSE & MAE & MSE & MAE & MSE & MAE \\
\midrule
ETTh1 & \oldrelpos{+0.029} & \oldrelpos{+0.004} & \oldrelneg{-0.031} & \oldrelpos{+0.010} & \oldrelpos{+0.095} & \oldrelpos{+0.047} & \oldrelpos{+0.003} & \oldrelpos{+0.021} & \oldrelpos{+0.040} & \oldrelpos{+0.014} \\
ETTh2 & \oldrelpos{+0.482} & \oldrelpos{+0.210} & \oldrelpos{+0.022} & \oldrelpos{+0.017} & \oldrelneg{-0.010} & \oldrelneg{-0.007} & \oldrelpos{+0.120} & \oldrelpos{+0.083} & \oldrelpos{+0.051} & \oldrelpos{+0.033} \\
ETTm1 & \oldrelpos{+0.066} & \oldrelpos{+0.057} & \oldrelpos{+0.028} & \oldrelpos{+0.011} & \oldrelpos{+0.095} & \oldrelpos{+0.041} & \oldrelpos{+0.061} & \oldrelpos{+0.074} & \oldrelpos{+0.053} & \oldrelpos{+0.034} \\
ETTm2 & \oldrelpos{+0.480} & \oldrelpos{+0.116} & \oldrelpos{+0.063} & \oldrelpos{+0.040} & \oldrelpos{+0.035} & \oldrelpos{+0.025} & \oldrelpos{+0.141} & \oldrelpos{+0.092} & \oldrelneg{-0.038} & \oldrelpos{+0.006} \\
Weather & \oldrelpos{+0.241} & \oldrelpos{+0.194} & \oldrelpos{+0.307} & \oldrelpos{+0.215} & \oldrelpos{+0.191} & \oldrelpos{+0.154} & \oldrelpos{+0.194} & \oldrelpos{+0.154} & \oldrelpos{+0.148} & \oldrelpos{+0.127} \\
Exchange & \oldrelpos{+5.947} & \oldrelpos{+2.180} & \oldrelpos{+0.078} & \oldrelpos{+0.082} & \oldrelpos{+0.608} & \oldrelpos{+0.222} & \oldrelpos{+0.661} & \oldrelpos{+0.359} & \oldrelpos{+0.000} & \oldrelpos{+0.000} \\
PEMS08 & \oldrelpos{+0.330} & \oldrelpos{+0.007} & \oldrelpos{+0.316} & \oldrelneg{-0.038} & \oldrelpos{+0.095} & \oldrelpos{+0.018} & \oldrelpos{+0.096} & \oldrelpos{+0.148} & \oldrelpos{+0.357} & \oldrelpos{+0.101} \\
Avg. & \oldrelpos{+1.082} & \oldrelpos{+0.395} & \oldrelpos{+0.112} & \oldrelpos{+0.048} & \oldrelpos{+0.158} & \oldrelpos{+0.071} & \oldrelpos{+0.182} & \oldrelpos{+0.133} & \oldrelpos{+0.087} & \oldrelpos{+0.045} \\
\bottomrule
\end{tabular}}
\end{table}

Zero relation produces the clearest degradation. Across 28 dataset--horizon settings, its average MSE and MAE increase by 1.08\% and 0.395\%, with increases in 21/28 MSE and 20/28 MAE entries. The largest effect appears on Exchange, where MSE and MAE rise by 5.947\% and 2.180\%; ETTh2 and ETTm2 also show MSE increases of approximately 0.48\%. These results indicate that cross-variate relation information contributes directly to RoleGeo's predictive geometry.

The other relation constructions remain close to Full StableRel overall. Their average MSE changes are +0.112\% for Single-half, +0.158\% for Random, +0.182\% for Permuted, and +0.087\% for Sign-inverted. RoleGeo retains stable behavior under changes to the relation partition, topology, variable ordering, and sign convention, while the magnitude of relation-conditioned gains varies with dataset dynamics.

\clearpage

\subsection{RQ5: Is a Simple Static Relation Residual Sufficient for RoleGeo's Predictive Gains?}\label{rq:role-sufficiency}

RoleGeo builds its relational representation from first differences, a split-half StableRel matrix, and a linear relation residual. This section tests whether this static residual is sufficient for forecasting, and whether window-level relations, current peer histories, or a wider memory candidate pool provide consistent additional gains.

All variants keep DLinear, input and prediction lengths, retrieval capacity, fusion modules, and the random seed fixed, changing one relational factor at a time. The analysis covers ETTh1, ETTh2, Exchange, ETTm1, ETTm2, and Weather at horizons 96, 192, 336, and 720. PEMS08 has Full and Backbone results only and is therefore excluded from the variant averages.

Table~\ref{tab:role-sufficiency-variants} reports four-horizon average error changes relative to Full. Negative values indicate lower error and positive values indicate higher error. The overall columns average the six datasets with complete variant results; Exchange, Weather, and ETTm1 illustrate distinct dataset-level patterns.

\begin{table}[!htbp]
\centering
\caption{RoleGeo mechanism variants relative to Full. Values are four-horizon average relative error changes (\%). Positive values indicate error increases and are shown in red; negative values indicate error decreases and are shown in green. Dataset groups follow the appendix order, with the six-dataset average in the final group.}
\label{tab:role-sufficiency-variants}
\small
\setlength{\tabcolsep}{4.2pt}
\renewcommand{\arraystretch}{1.15}
\newcommand{\relpos}[1]{\textcolor{red!70!black}{#1}}
\newcommand{\relneg}[1]{\textcolor{green!50!black}{#1}}
\resizebox{\textwidth}{!}{%
\begin{tabular}{l l rr rr rr rr rr rr rr}
\toprule
Variant & Changed factor & \multicolumn{2}{c}{ETTh1} & \multicolumn{2}{c}{ETTh2} & \multicolumn{2}{c}{Exchange} & \multicolumn{2}{c}{ETTm1} & \multicolumn{2}{c}{ETTm2} & \multicolumn{2}{c}{Weather} & \multicolumn{2}{c}{Overall} \\
\cmidrule(lr){3-4}\cmidrule(lr){5-6}\cmidrule(lr){7-8}\cmidrule(lr){9-10}\cmidrule(lr){11-12}\cmidrule(lr){13-14}\cmidrule(lr){15-16}
 &  & MSE & MAE & MSE & MAE & MSE & MAE & MSE & MAE & MSE & MAE & MSE & MAE & MSE & MAE \\
\midrule
First-half relation & relation interval & \relneg{-0.02} & \relpos{+0.01} & \relpos{+0.01} & \relpos{+0.01} & \relpos{+0.11} & \relpos{+0.09} & \relneg{-0.05} & \relneg{-0.02} & \relpos{+0.08} & \relneg{-0.03} & \relpos{+0.31} & \relpos{+0.21} & \relpos{+0.07} & \relpos{+0.05} \\
Second-half relation & relation interval & \relneg{-0.01} & \relpos{+0.02} & \relpos{+0.07} & \relpos{+0.03} & \relneg{-0.02} & \relneg{-0.15} & \relneg{-0.06} & \relneg{-0.05} & \relpos{+0.04} & \relpos{+0.02} & \relpos{+0.17} & \relpos{+0.07} & \relpos{+0.03} & \relneg{-0.01} \\
Global relation & remove split-half & \relpos{+0.00} & \relpos{+0.00} & \relpos{+0.06} & \relpos{+0.04} & \relpos{+1.87} & \relpos{+0.49} & \relneg{-0.01} & \relneg{-0.02} & \relpos{+0.24} & \relpos{+0.03} & \relneg{-0.04} & \relpos{+0.01} & \relpos{+0.36} & \relpos{+0.09} \\
Spearman relation & correlation estimator & \relpos{+0.03} & \relpos{+0.02} & \relpos{+0.06} & \relpos{+0.04} & \relpos{+0.57} & \relneg{-0.03} & \relneg{-0.06} & \relneg{-0.05} & \relpos{+0.12} & \relneg{-0.03} & \relpos{+0.34} & \relpos{+0.22} & \relpos{+0.18} & \relpos{+0.03} \\
Dynamic-W target-only & window relation & \relpos{+0.02} & \relpos{+0.01} & \relpos{+0.03} & \relpos{+0.01} & \relneg{-0.27} & \relneg{-0.05} & \relpos{+0.03} & \relneg{-0.01} & \relneg{-0.04} & \relneg{-0.02} & \relpos{+0.10} & \relpos{+0.02} & \relneg{-0.02} & \relneg{-0.01} \\
Static peer query & current peer histories & \relpos{+0.61} & \relpos{+0.52} & \relneg{-1.99} & \relneg{-0.92} & \relpos{+6.77} & \relpos{+4.14} & \relpos{+0.86} & \relpos{+0.29} & \relneg{-1.93} & \relneg{-0.85} & \relpos{+1.38} & \relpos{+1.71} & \relpos{+0.95} & \relpos{+0.81} \\
Dynamic peer query & dynamic relation and peers & \relpos{+0.67} & \relpos{+0.50} & \relneg{-2.32} & \relneg{-1.03} & \relpos{+6.28} & \relpos{+3.45} & \relpos{+0.74} & \relpos{+0.49} & \relneg{-1.98} & \relneg{-0.88} & \relpos{+1.30} & \relpos{+1.72} & \relpos{+0.78} & \relpos{+0.71} \\
Level role signal & relation signal & \relpos{+0.04} & \relpos{+0.03} & \relpos{+0.26} & \relpos{+0.13} & \relneg{-0.01} & \relneg{-0.13} & \relneg{-0.11} & \relneg{-0.02} & \relpos{+0.02} & \relneg{-0.02} & \relpos{+0.33} & \relpos{+0.20} & \relpos{+0.09} & \relpos{+0.03} \\
All-channel memory & candidate scope & \relneg{-0.01} & \relneg{-0.25} & \relpos{+0.12} & \relpos{+0.07} & \relpos{+2.51} & \relpos{+0.90} & \relpos{+0.01} & \relneg{-0.36} & \relneg{-0.09} & \relneg{-0.13} & \relpos{+0.50} & \relpos{+0.25} & \relpos{+0.51} & \relpos{+0.08} \\
Relation-peer memory & candidate scope & \relpos{+0.04} & \relneg{-0.24} & \relpos{+0.24} & \relpos{+0.15} & \relpos{+0.68} & \relpos{+0.18} & \relneg{-0.07} & \relneg{-0.49} & \relneg{-0.00} & \relneg{-0.09} & \relpos{+0.36} & \relpos{+0.22} & \relpos{+0.21} & \relneg{-0.04} \\
\bottomrule
\end{tabular}}
\end{table}

Replacing the relation estimator produces only small overall changes. First-half, second-half, global, and Spearman relation yield average MSE changes of +0.07\%, +0.03\%, +0.36\%, and +0.18\%, respectively. Exchange is more sensitive to the global relation, whereas Weather and ETTm1 remain close to zero. The predictive gain therefore does not depend on one particular correlation estimator; the static StableRel constraint remains effective across the tested datasets.

Query formation produces the clearest separation. Dynamic-W target-only nearly matches Full, with an overall MSE change of -0.02\%. Static peer query and dynamic peer query increase overall MSE by 0.95\% and 0.78\%, respectively. On Exchange, their MSE increases reach 6.77\% and 6.28\%; Weather and ETTm1 show the same positive direction. Injecting current peer histories into the query reduces RoleGeo retrieval stability, while window-level relation updates provide no consistent additional gain.

Signal form and candidate scope are secondary factors. Level role signal changes overall MSE by +0.09\%; all-channel and relation-peer memory change it by +0.51\% and +0.21\%. Neither a wider candidate set nor a hard peer restriction yields a consistent cross-dataset improvement. The relation matrix primarily guides retrieval and constructs the relational residual.

Together, Table~\ref{tab:role-sufficiency-variants} shows that static StableRel and the target-history relation residual can support RoleGeo's predictive gains across six datasets and four horizons. Window-level relation updates add no average benefit, and current peer histories can substantially reduce retrieval quality. The evidence supports describing RoleGeo as a relation-guided representation and retrieval mechanism. The experiment establishes predictive sufficiency for the tested relation representation; lead--lag, nonlinear, and finer-grained locally time-varying dependencies require dedicated modeling and experiments.

\clearpage

\subsection{RQ6: How Does Combining Target-Future and Role-Response Supervision Affect RoleGeo?}\label{rq:role-supervision}

RoleGeo constructs its predictive supervision signature by combining target futures and role responses with coherence weighting. We examine the contributions of the two supervision sources and their weighting. Target-Future Only sets $c=0$ and retains target-future supervision alone. Role-Response Only sets $c=1$ and retains role-response supervision alone. Equal Weighting sets $c=0.5$ to combine the two sources with fixed equal weights. All three variants use the same remaining architecture and training protocol and are compared with FULL, which uses variable-specific coherence.

\begin{table}[!htbp]
\centering
\caption{RoleGeo supervision ablation. Values are relative changes in four-horizon mean errors from FULL. Green and red denote decreased and non-decreased errors.}
\label{tab:role-supervision-summary}
\normalsize
\setlength{\tabcolsep}{4pt}
\renewcommand{\arraystretch}{1.08}
\begin{tabular*}{\textwidth}{@{\extracolsep{\fill}}l*{6}{r}@{}}
\toprule
Dataset & \multicolumn{2}{c}{Target-Future Only} & \multicolumn{2}{c}{Role-Response Only} & \multicolumn{2}{c}{Equal Weighting} \\
\cmidrule(lr){2-3}\cmidrule(lr){4-5}\cmidrule(lr){6-7}
 & $\Delta$MSE & $\Delta$MAE & $\Delta$MSE & $\Delta$MAE & $\Delta$MSE & $\Delta$MAE \\
\midrule
ETTh1 & \textcolor{coregred}{+0.03\%} & \textcolor{coregred}{+0.00\%} & \textcolor{coregred}{+0.14\%} & \textcolor{coregred}{+0.09\%} & \textcolor{coregred}{+0.02\%} & \textcolor{coregred}{+0.01\%} \\
ETTh2 & \textcolor{coregred}{+0.58\%} & \textcolor{coregred}{+0.24\%} & \textcolor{coregred}{+0.09\%} & \textcolor{coregred}{+0.04\%} & \textcolor{coregred}{+0.14\%} & \textcolor{coregred}{+0.00\%} \\
ETTm1 & \textcolor{coregred}{+0.07\%} & \textcolor{coregred}{+0.06\%} & \textcolor{coreggreen}{-0.09\%} & \textcolor{coreggreen}{-0.17\%} & \textcolor{coreggreen}{-0.01\%} & \textcolor{coregred}{+0.03\%} \\
ETTm2 & \textcolor{coregred}{+0.51\%} & \textcolor{coregred}{+0.11\%} & \textcolor{coreggreen}{-0.16\%} & \textcolor{coreggreen}{-0.16\%} & \textcolor{coregred}{+0.49\%} & \textcolor{coregred}{+0.12\%} \\
Weather & \textcolor{coregred}{+0.11\%} & \textcolor{coregred}{+0.12\%} & \textcolor{coregred}{+0.12\%} & \textcolor{coregred}{+0.14\%} & \textcolor{coregred}{+0.07\%} & \textcolor{coregred}{+0.07\%} \\
Exchange & \textcolor{coregred}{+2.94\%} & \textcolor{coregred}{+2.18\%} & \textcolor{coregred}{+0.85\%} & \textcolor{coregred}{+0.15\%} & \textcolor{coregred}{+2.79\%} & \textcolor{coregred}{+2.03\%} \\
PEMS08 & \textcolor{coregred}{+0.29\%} & \textcolor{coregred}{+0.01\%} & \textcolor{coregred}{+0.43\%} & \textcolor{coregred}{+1.03\%} & \textcolor{coreggreen}{-0.75\%} & \textcolor{coreggreen}{-0.46\%} \\
PEMS04 & \textcolor{coregred}{+0.24\%} & \textcolor{coregred}{+0.12\%} & \textcolor{coregred}{+0.82\%} & \textcolor{coregred}{+0.56\%} & \textcolor{coregred}{+0.07\%} & \textcolor{coreggreen}{-0.02\%} \\
\bottomrule
\end{tabular*}
\end{table}

Table~\ref{tab:role-supervision-summary} shows that Target-Future Only has higher mean MSE than FULL on all eight datasets, supporting the contribution of role-response supervision. Role-Response Only slightly improves errors on ETTm1 and ETTm2 but has higher mean MSE on the remaining datasets. Equal Weighting improves both metrics on PEMS08, while increasing MSE and MAE by 2.79\% and 2.03\% on Exchange. These results show that the effective balance between the two supervision sources varies across datasets.

On PEMS08, Equal Weighting reduces four-horizon mean MSE and MAE by 0.75\% and 0.46\% relative to FULL, with lower horizon-averaged MSE on 153 of 170 channels. Diagnostics reveal that 143 channels have coherence below 0.5, with a mean of 0.077. FULL consequently emphasizes target-future shape in the supervision signatures of these channels. Giving role-response shape an equal contribution reduces this group's mean MSE by 0.74\%, while either supervision source alone yields higher group-level MSE than FULL. This pattern supports the value of combining the two signals and indicates that stable relation strength does not fully capture their effective predictive balance. Equal Weighting also removes the distance differences induced by channel-specific coefficients, providing a common supervision geometry for cross-channel positive selection. Together, these findings support a dataset-specific mismatch between relation strength and supervision utility as an explanation for the PEMS08 result. Complete forecasting results appear in Table~\ref{tab:role-supervision-detailed}.

\FloatBarrier
\clearpage

\subsection{RQ7: How Sensitive Is CoReG to Its Key Retrieval and Geometry Hyperparameters?}\label{rq:hyperparam}

CoReG shows stronger performance sensitivity to retrieval-capacity parameters and flatter responses to TimeGeo scales and StableRel peers. The analysis sweeps five component groups on DLinear and xPatch across ETTh1, ETTh2, ETTm1, ETTm2, and Exchange at horizons 96, 192, 336, and 720. Each sweep changes one component; MSE and MAE are reported as relative changes from the reference value within the same Dataset--Horizon setting. The Top-K reference is $K=50$ with a candidate pool of 100, while the remaining reference values appear in Table~\ref{tab:hyperparameter-reference-values}. Negative and positive changes indicate lower and higher error, respectively. All results use seed 2027.

\begin{table}[!htbp]
\centering
\caption{Candidate values and reference values for the hyperparameter sensitivity analysis.}
\label{tab:hyperparameter-reference-values}
\small
\setlength{\tabcolsep}{11pt}
\renewcommand{\arraystretch}{1.08}
\begin{tabular}{lll}
\toprule
Parameter group & Candidate values & Reference value \\
\midrule
Top-K & 10, 25, 50, 100 & 50 \\
Memory size & 250, 500, 1000, 1500, 2000 & 1000 \\
Embedding dimension & 8, 16, 32 & 16 \\
TimeGeo scales & 1; 2--1; 4--2--1; 8--4--2--1 & 4--2--1 \\
StableRel peers & 1, 2, 4, all & all \\
\bottomrule
\end{tabular}
\end{table}

\begin{figure}[!htbp]
\centering
\includegraphics[width=\textwidth]{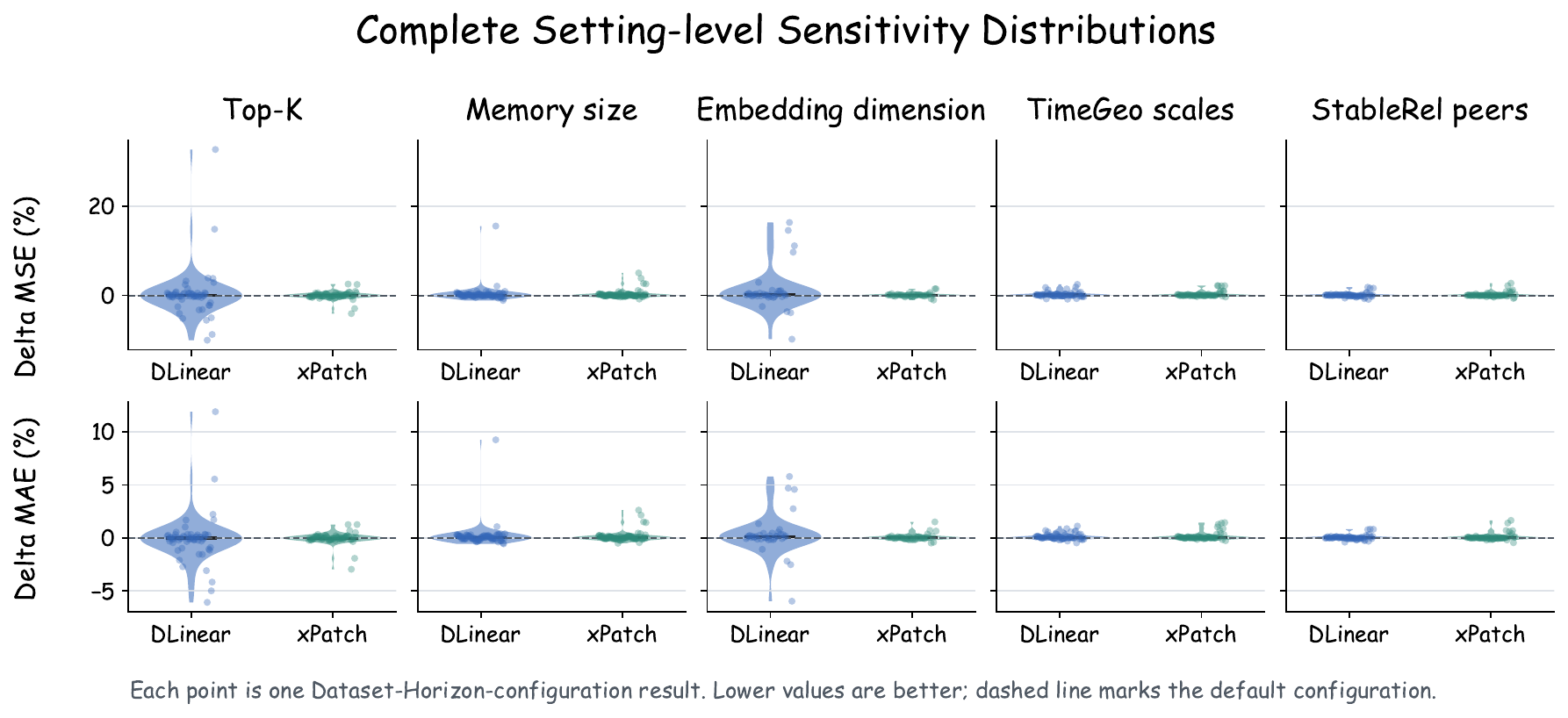}
\caption{Complete setting-level hyperparameter sensitivity distributions. Columns correspond to Top-K, memory size, embedding dimension, TimeGeo scales, and StableRel peers; rows report relative MSE and MAE changes from the reference value, respectively. Each point is one Dataset--Horizon--configuration result. The dashed line denotes zero change, and lower values are better.}
\label{fig:hyperparameter-sensitivity-distributions}
\end{figure}

Figure~\ref{fig:hyperparameter-sensitivity-distributions} shows that Top-K, memory size, and embedding dimension have broader MSE and MAE change distributions, with especially pronounced tails for DLinear. The distributions for TimeGeo scales and StableRel peers concentrate closer to zero. This complete-setting summary associates retrieval candidate count, memory size, and matching representation capacity with larger error-response ranges, while the scale composition of the geometry views and the StableRel peer range have flatter responses over the tested candidates.

\begin{figure}[!htbp]
\centering
\includegraphics[width=\textwidth]{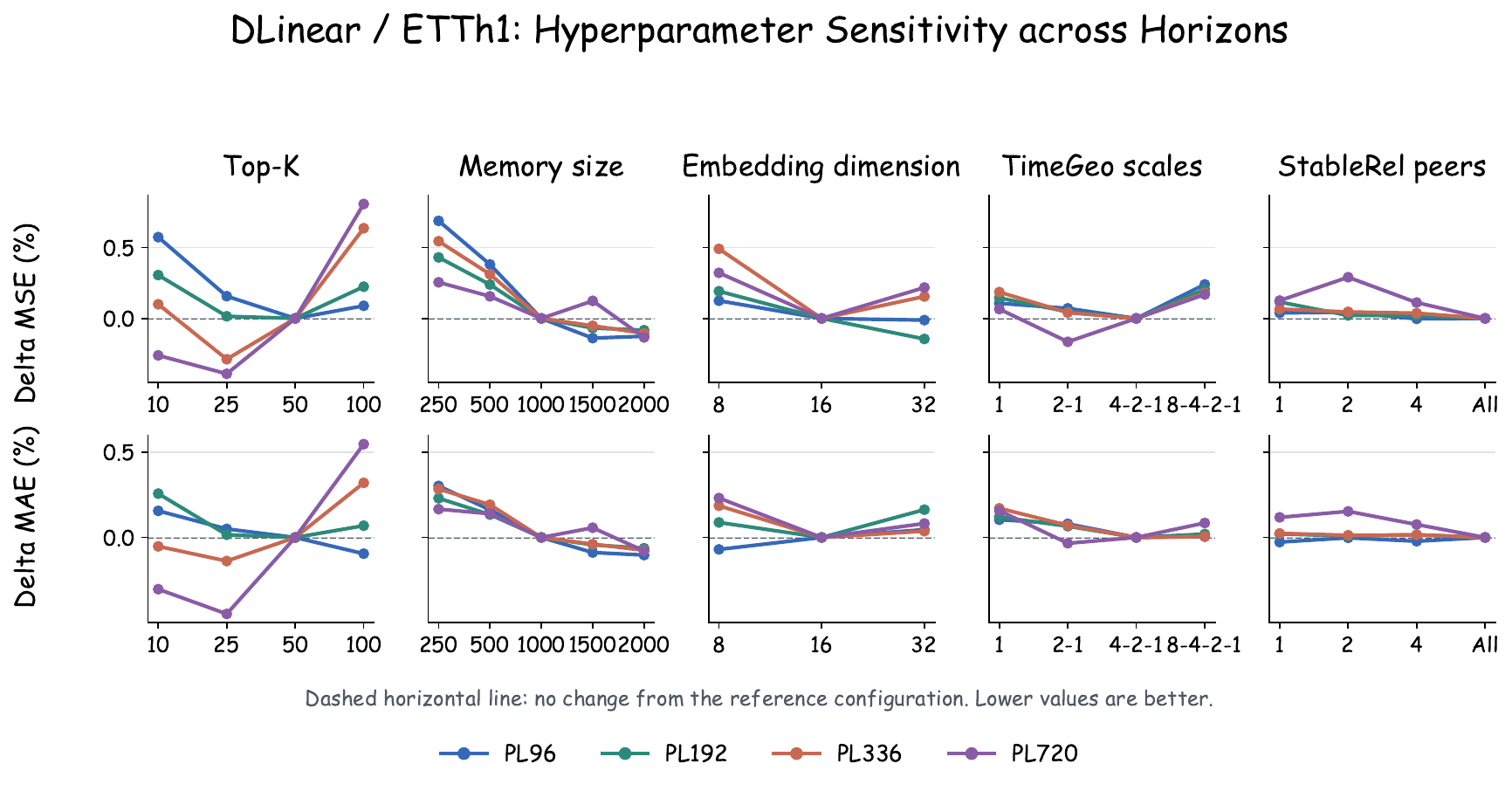}
\caption{Horizon-wise hyperparameter sensitivity of DLinear on ETTh1. Columns correspond to the five parameter-group sweeps; rows report relative MSE and MAE changes from the reference value. Colors identify the four horizons, and the dashed line denotes zero change.}
\label{fig:hyperparameter-dlinear-etth1}
\end{figure}

\begin{figure}[!htbp]
\centering
\includegraphics[width=\textwidth]{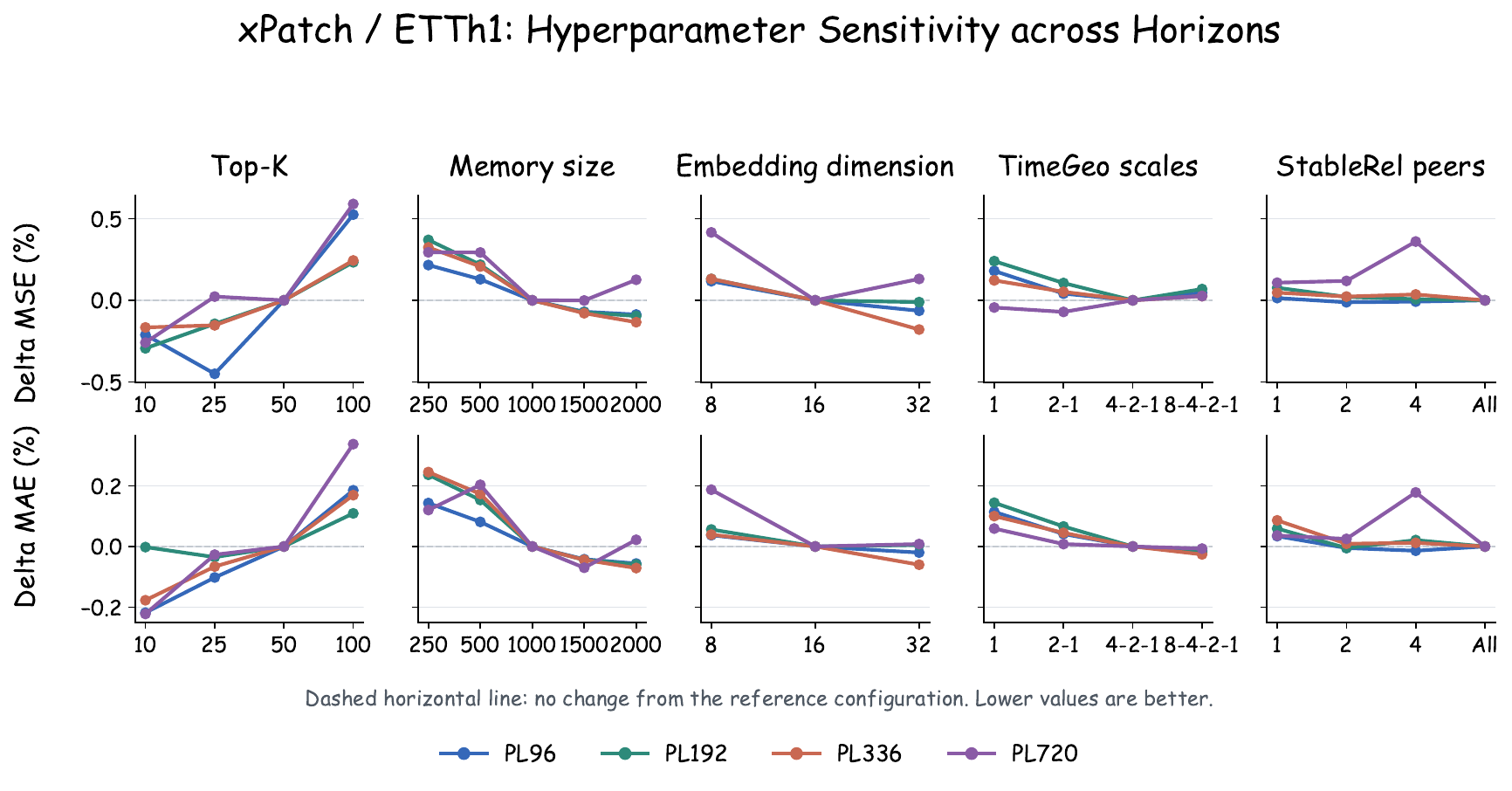}
\caption{Horizon-wise hyperparameter sensitivity of xPatch on ETTh1. The fields, colors, and reference line follow Figure~\ref{fig:hyperparameter-dlinear-etth1}.}
\label{fig:hyperparameter-xpatch-etth1}
\end{figure}

\begin{figure}[!htbp]
\centering
\includegraphics[width=\textwidth]{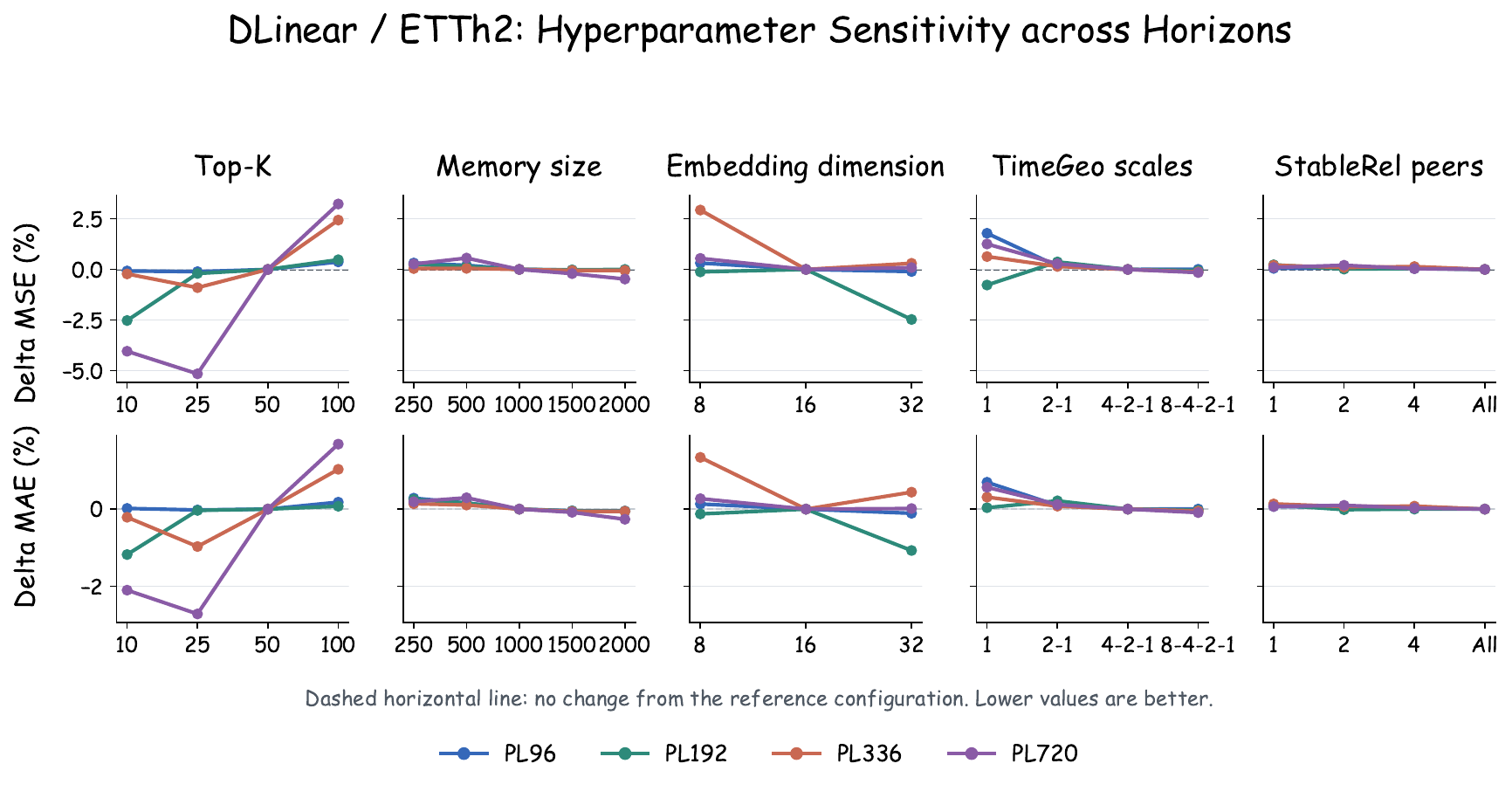}
\caption{Horizon-wise hyperparameter sensitivity of DLinear on ETTh2. Columns correspond to the five parameter-group sweeps; rows report relative MSE and MAE changes from the reference value. Colors identify the four horizons, and the dashed line denotes zero change.}
\label{fig:hyperparameter-dlinear-etth2}
\end{figure}

\begin{figure}[!htbp]
\centering
\includegraphics[width=\textwidth]{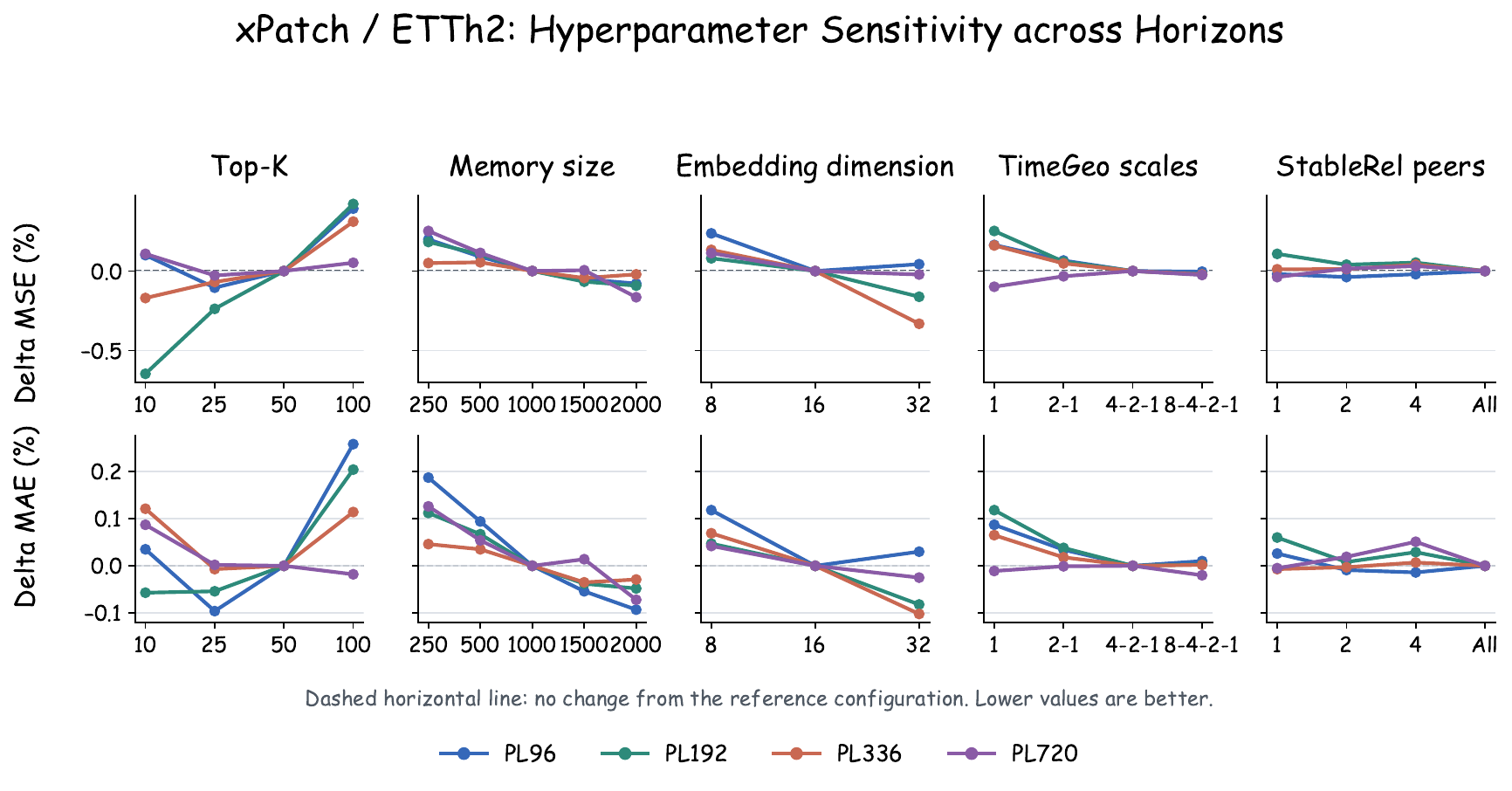}
\caption{Horizon-wise hyperparameter sensitivity of xPatch on ETTh2. The fields, colors, and reference line follow Figure~\ref{fig:hyperparameter-dlinear-etth2}.}
\label{fig:hyperparameter-xpatch-etth2}
\end{figure}

Figures~\ref{fig:hyperparameter-dlinear-etth1}--\ref{fig:hyperparameter-xpatch-etth2} expand the horizon-wise trajectories on ETTh1 and ETTh2 and compare the same parameter groups across DLinear and xPatch. The ETTh1 curves remain close to zero across the five groups. On ETTh2, DLinear shows larger horizon-dependent responses to Top-K and embedding dimension: small Top-K values yield pronounced negative changes in some long-horizon settings, whereas larger Top-K values produce positive changes in other settings. The corresponding xPatch trajectories are more compact. Together, the two Dataset--Backbone comparisons show that hyperparameter effects depend jointly on component type, Dataset, Backbone, and horizon.

\FloatBarrier

\clearpage

\subsection{RQ8: Does CoReG Remain Stable Across Random Seeds?}\label{rq:seeds}

CoReG maintains lower forecasting errors than Raw across five random seeds. The multi-seed study covers ETTh1 and ETTh2 with DLinear, iTransformer, and MICN at horizons 96, 192, 336, and 720. Each Dataset--Backbone--Horizon configuration includes seeds 2025--2029. We retain the five seeds as independent paired observations and conduct two-sided paired Wilcoxon and paired $t$ tests on 120 configuration--seed observations, with Holm correction for multiple comparisons.

Table~\ref{tab:multiseed-significance} reports the seed-level paired effects and Holm-corrected significance tests. CoReG is lower than Raw in all 120 paired observations for both metrics, while comparisons with other plug-in modules quantify their relative differences against both references.

\begin{table}[!htbp]
\centering
\caption{Seed-level paired effects and Holm-corrected significance tests. Raw and CoReG are the top-level references. Each comparison uses 120 unaggregated Dataset--Backbone--Horizon--seed observations. $\Delta$, Rel., and Wins denote mean error difference, relative change, and lower-error observations. Each Holm $p$ cell lists the paired Wilcoxon ($W$) and paired $t$-test ($t$) results.}
\label{tab:multiseed-significance}
\scriptsize
\setlength{\tabcolsep}{2.6pt}
\renewcommand{\arraystretch}{1.10}
\newcommand{\holmptwo}[2]{\begin{gathered}\displaystyle W:#1\\[-1pt]\displaystyle t:#2\end{gathered}}
\begin{tabular}{@{}llcccccccc@{}}
\toprule
Method & Metric & \multicolumn{4}{c}{Reference Raw} & \multicolumn{4}{c}{Reference CoReG}\\
\cmidrule(lr){3-6}\cmidrule(lr){7-10}
 & & $\Delta$ & Rel. & Wins & Holm $p$ & $\Delta$ & Rel. & Wins & Holm $p$\\
\midrule
\multirow{2}{*}{CoReG} & MSE & -0.022589 & -5.67\% & 120/120 & $\holmptwo{9.86\mathrm{e}{-21}}{1.86\mathrm{e}{-26}}$ & \multicolumn{4}{c}{--}\\
 & MAE & -0.016043 & -3.59\% & 120/120 & $\holmptwo{9.86\mathrm{e}{-21}}{9.38\mathrm{e}{-31}}$ & \multicolumn{4}{c}{--}\\
\cmidrule(lr){2-10}
\multirow{2}{*}{SARAF} & MSE & -0.000406 & -0.46\% & 62/120 & $\holmptwo{0.895}{0.796}$ & +0.022183 & +5.61\% & 5/120 & $\holmptwo{2.29\mathrm{e}{-20}}{7.23\mathrm{e}{-27}}$\\
 & MAE & -0.005448 & -1.32\% & 77/120 & $\holmptwo{2.38\mathrm{e}{-4}}{5.08\mathrm{e}{-5}}$ & +0.010595 & +2.37\% & 12/120 & $\holmptwo{8.82\mathrm{e}{-19}}{4.75\mathrm{e}{-24}}$\\
\cmidrule(lr){2-10}
\multirow{2}{*}{GTR} & MSE & +0.068077 & +19.47\% & 34/120 & $\holmptwo{7.76\mathrm{e}{-7}}{8.02\mathrm{e}{-4}}$ & +0.090666 & +26.68\% & 5/120 & $\holmptwo{1.61\mathrm{e}{-20}}{1.73\mathrm{e}{-6}}$\\
 & MAE & +0.039114 & +9.41\% & 36/120 & $\holmptwo{1.77\mathrm{e}{-6}}{5.08\mathrm{e}{-5}}$ & +0.055157 & +13.53\% & 5/120 & $\holmptwo{3.56\mathrm{e}{-20}}{2.43\mathrm{e}{-9}}$\\
\cmidrule(lr){2-10}
\multirow{2}{*}{$\delta$-Adapter} & MSE & +0.007739 & +2.35\% & 23/120 & $\holmptwo{6.30\mathrm{e}{-10}}{3.26\mathrm{e}{-9}}$ & +0.030328 & +8.74\% & 6/120 & $\holmptwo{3.66\mathrm{e}{-20}}{3.19\mathrm{e}{-30}}$\\
 & MAE & +0.002916 & +0.79\% & 41/120 & $\holmptwo{2.38\mathrm{e}{-4}}{8.15\mathrm{e}{-4}}$ & +0.018959 & +4.62\% & 6/120 & $\holmptwo{1.31\mathrm{e}{-19}}{9.67\mathrm{e}{-29}}$\\
\cmidrule(lr){2-10}
\multirow{2}{*}{GLAFF} & MSE & +0.024834 & +7.87\% & 35/120 & $\holmptwo{4.33\mathrm{e}{-6}}{9.56\mathrm{e}{-4}}$ & +0.047423 & +15.08\% & 2/120 & $\holmptwo{1.27\mathrm{e}{-20}}{4.84\mathrm{e}{-9}}$\\
 & MAE & +0.013480 & +3.43\% & 47/120 & $\holmptwo{1.48\mathrm{e}{-3}}{8.15\mathrm{e}{-4}}$ & +0.029523 & +7.50\% & 3/120 & $\holmptwo{1.15\mathrm{e}{-20}}{8.93\mathrm{e}{-10}}$\\
\bottomrule
\end{tabular}
\end{table}

\begin{figure}[!htbp]
\centering
\includegraphics[width=0.9\textwidth]{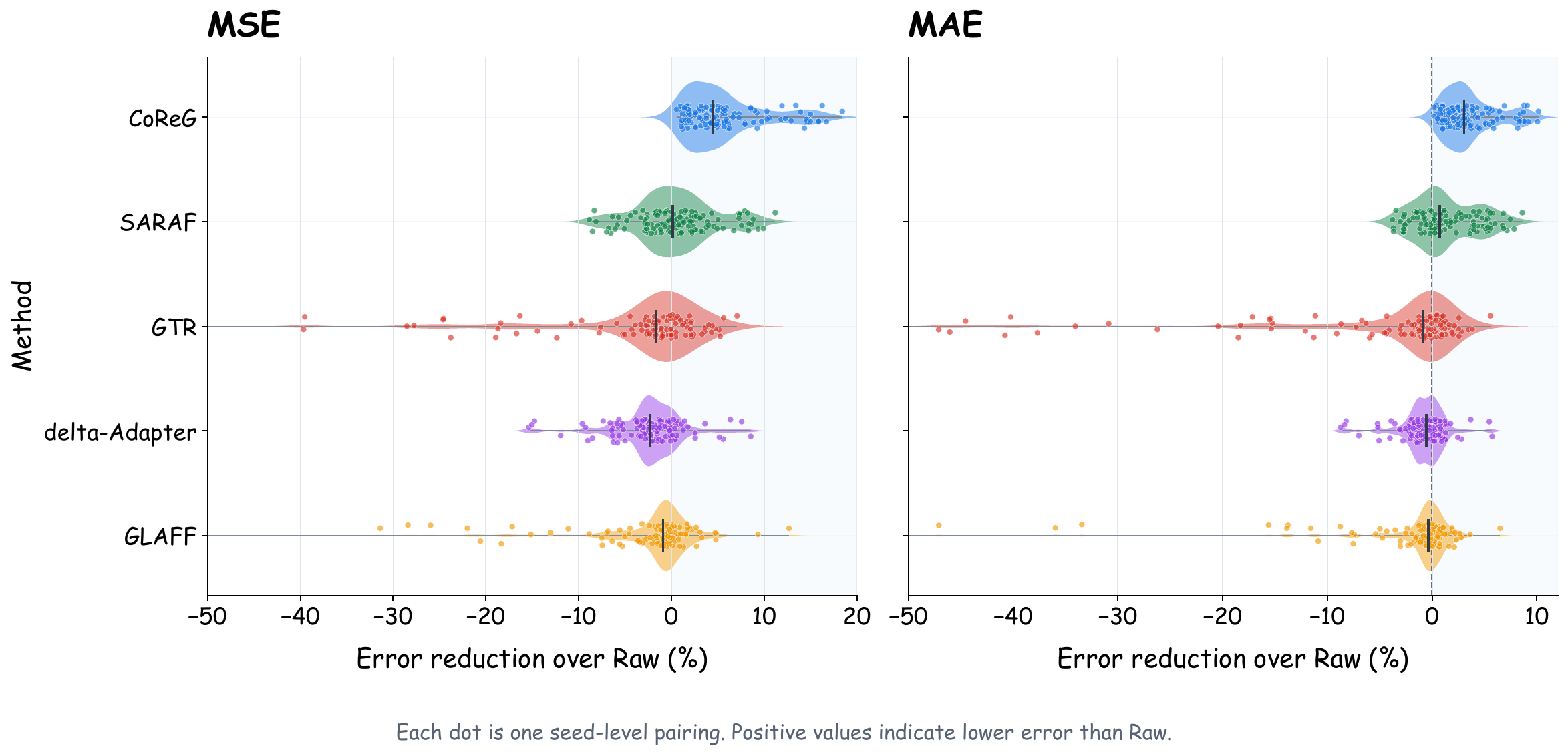}
\caption{Distribution of seed-level relative error reductions over Raw across all modules and forecasting configurations. Each point corresponds to one Dataset--Backbone--Horizon--seed observation. Positive values indicate lower error than Raw.}
\label{fig:multiseed-all-modules}
\end{figure}

Figure~\ref{fig:multiseed-all-modules} visualizes the distribution of these seed-level effects across all modules and configurations.

Complete per-configuration five-seed means and sample standard deviations are listed in Tables~\ref{tab:multiseed-dlinear}--\ref{tab:multiseed-micn}.
\FloatBarrier

\clearpage

\subsection{RQ9: How Does CoReG Respond to Reduced Training Data Across Dataset Structures and Backbones?}\label{rq:sparsity}

This section analyzes how CoReG responds as the available training data is progressively reduced, and how the response varies with dataset structure and host backbone. We evaluate ETTm1, ETTm2, Exchange, and PEMS08 with DLinear, iTransformer, PatchMLP, and Amplifier at horizons 96, 192, 336, and 720. For each dataset, nested training-window subsets retain 100\%, 50\%, 25\%, and 10\% of the training data, while validation and test windows, input length, forecasting horizon, CoReG configuration, and random seed remain fixed. All changes are measured relative to the corresponding 100\% setting for the same dataset, backbone, and horizon.

Table~\ref{tab:data-regime-characteristics} summarizes the dataset characteristics used to contextualize the comparison. ETTm1 and ETTm2 have the same time-point count, variable count, and dominant period, but differ in seasonality, trend strength, and cross-variable correlation. Exchange has the fewest time points and the longest dominant period, whereas PEMS08 has the largest variable count and strongest level correlation together with low differenced correlation and effective-rank ratio. The table reports the definitions of all eight features used by the plots.

\begin{table}[!htbp]
\centering
\caption{Time-scale, variable-structure, and correlation characteristics of the four datasets used in the data-sparsity experiment.}
\label{tab:data-regime-characteristics}
\small
\resizebox{\textwidth}{!}{%
\begin{tabular}{lrrrrrrrr}\toprule
Dataset & $T$ & $C$ & Period & Seasonality & Trend & Level Corr. & Diff Corr. & Corr. Eff. Rank \\ \midrule
ETTm1 & 69,680 & 7 & 96 & 0.924709 & 0.024729 & 0.121568 & 0.055520 & 0.649875 \\ 
ETTm2 & 69,680 & 7 & 96 & 0.955785 & 0.229625 & 0.201076 & 0.104373 & 0.618859 \\ 
Exchange & 7,588 & 8 & 690 & 0.950949 & 0.232419 & 0.553930 & 0.353110 & 0.406098 \\ 
PEMS08 & 17,856 & 170 & 288 & 0.914021 & 0.000451 & 0.810796 & 0.028456 & 0.020390 \\ \bottomrule
\end{tabular}}
\par\smallskip
\parbox{0.98\textwidth}{\footnotesize $T$ is the number of observed time points and $C$ is the number of jointly observed variables. Period is the median dominant period identified from detrended FFT spectra. Seasonality is the median detrended lag correlation at the corresponding dominant period. Trend is the median normalized low-frequency trend strength. Level Corr. and Diff Corr. are the median absolute Pearson correlations for level and first-differenced variables, respectively. Corr. Eff. Rank is the effective-rank ratio of the cross-variable correlation structure; lower values indicate a more concentrated low-rank structure.}
\end{table}

\begin{figure}[!htbp]\centering
\includegraphics[width=\textwidth]{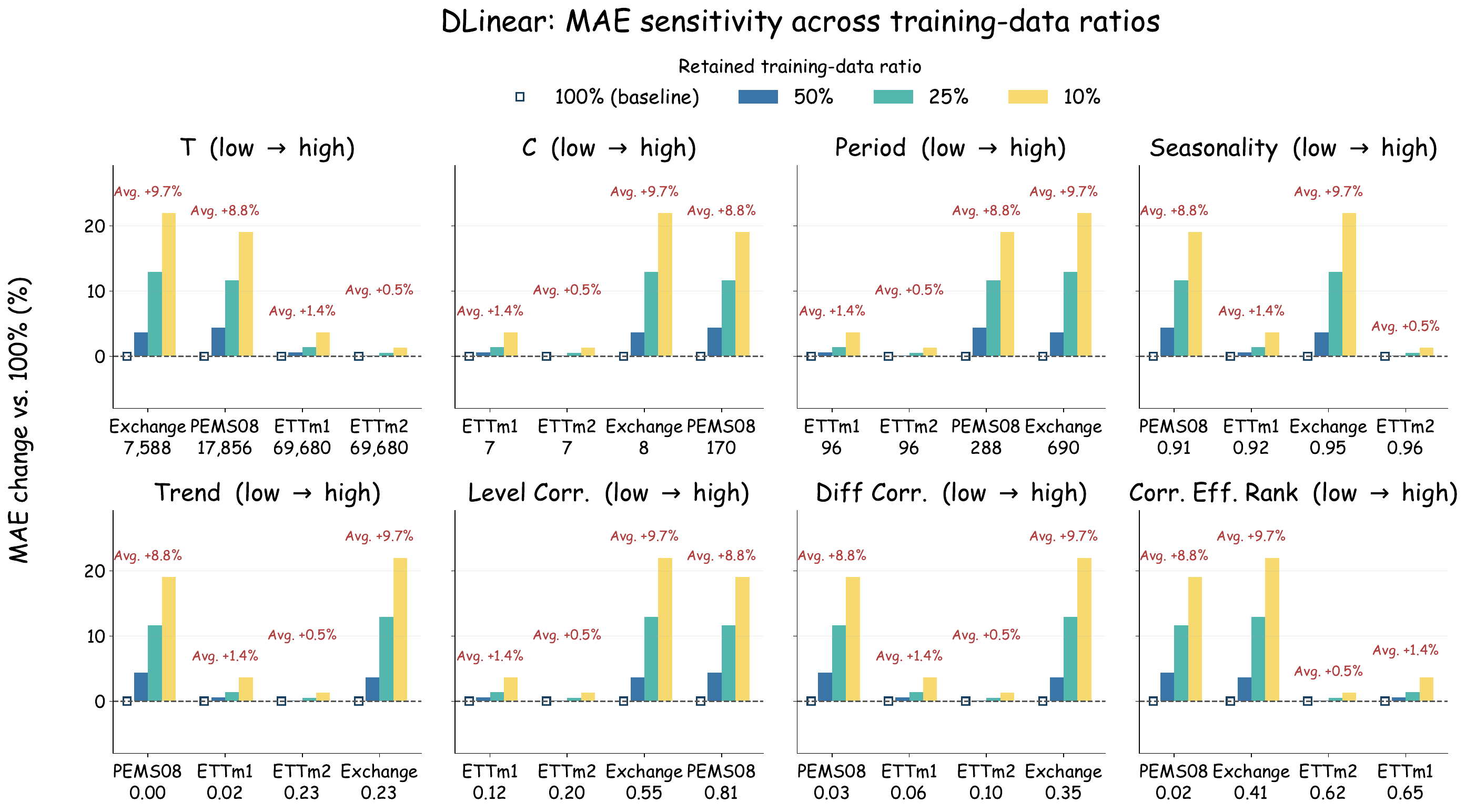}
\caption{DLinear MAE response across retained training-data ratios. The eight panels sort datasets by $T$, $C$, Period, seasonality, trend, Level Corr., Diff Corr., and Corr. Eff. Rank; bars show changes relative to the corresponding 100\% setting, with Avg. denoting the four-horizon mean.}
\label{fig:data-sparse-dlinear-mae}
\end{figure}

\begin{figure}[!htbp]\centering
\includegraphics[width=\textwidth]{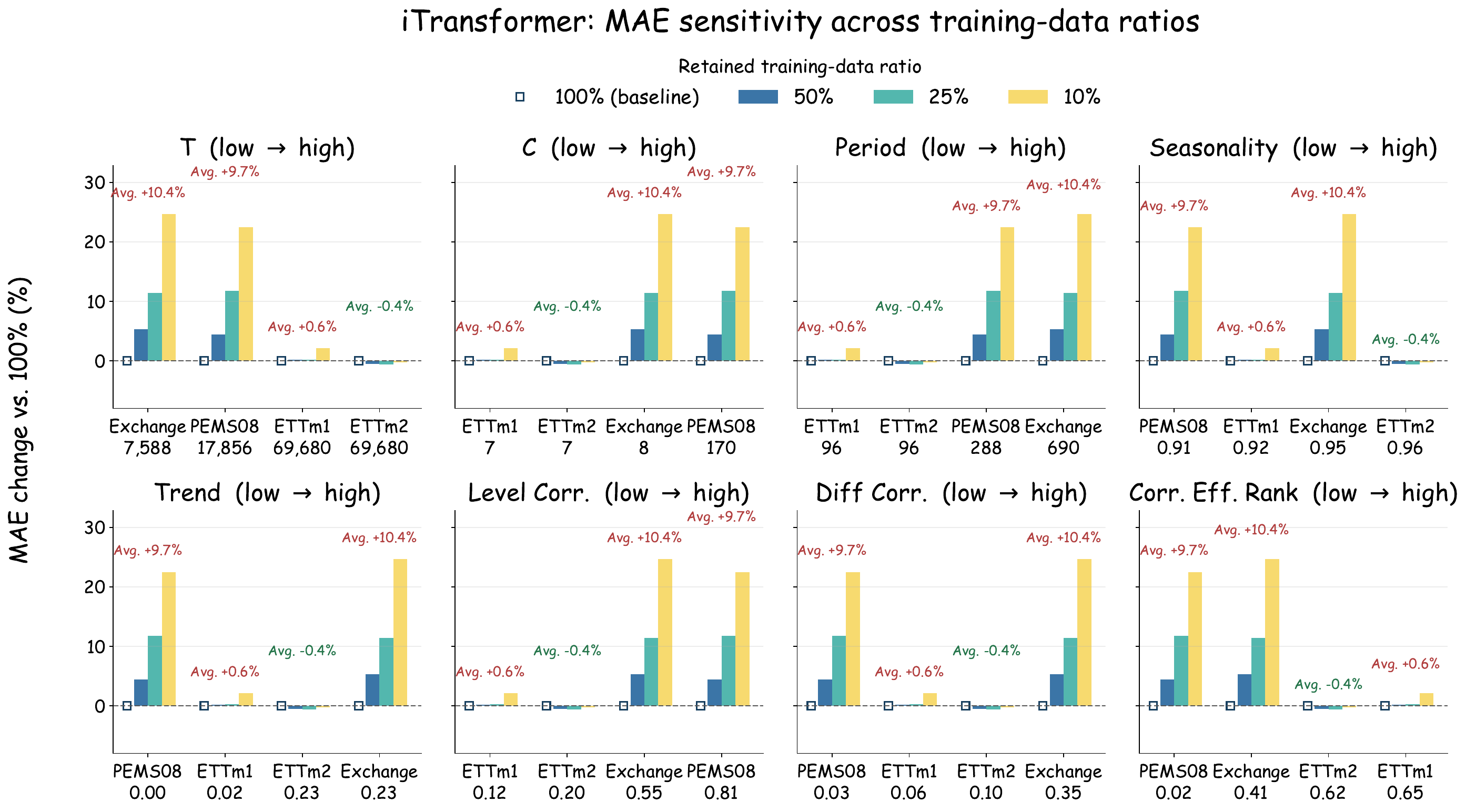}
\caption{iTransformer MAE response across retained training-data ratios. The eight panels sort datasets by $T$, $C$, Period, seasonality, trend, Level Corr., Diff Corr., and Corr. Eff. Rank; bars show changes relative to the corresponding 100\% setting, with Avg. denoting the four-horizon mean.}
\label{fig:data-sparse-itransformer-mae}
\end{figure}

\begin{figure}[!htbp]\centering
\includegraphics[width=\textwidth]{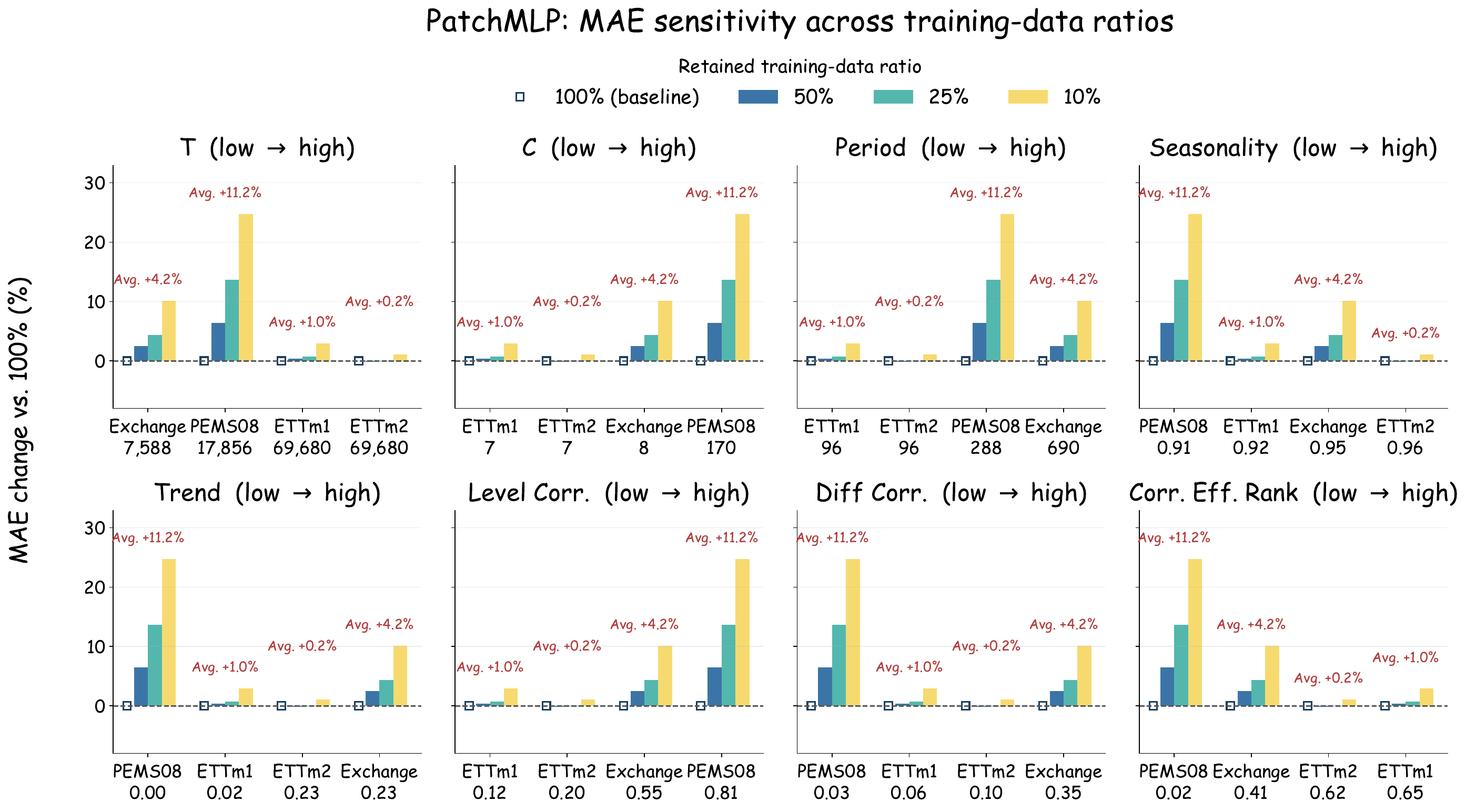}
\caption{PatchMLP MAE response across retained training-data ratios. The eight panels sort datasets by $T$, $C$, Period, seasonality, trend, Level Corr., Diff Corr., and Corr. Eff. Rank; bars show changes relative to the corresponding 100\% setting, with Avg. denoting the four-horizon mean.}
\label{fig:data-sparse-patchmlp-mae}
\end{figure}

\begin{figure}[!htbp]\centering
\includegraphics[width=\textwidth]{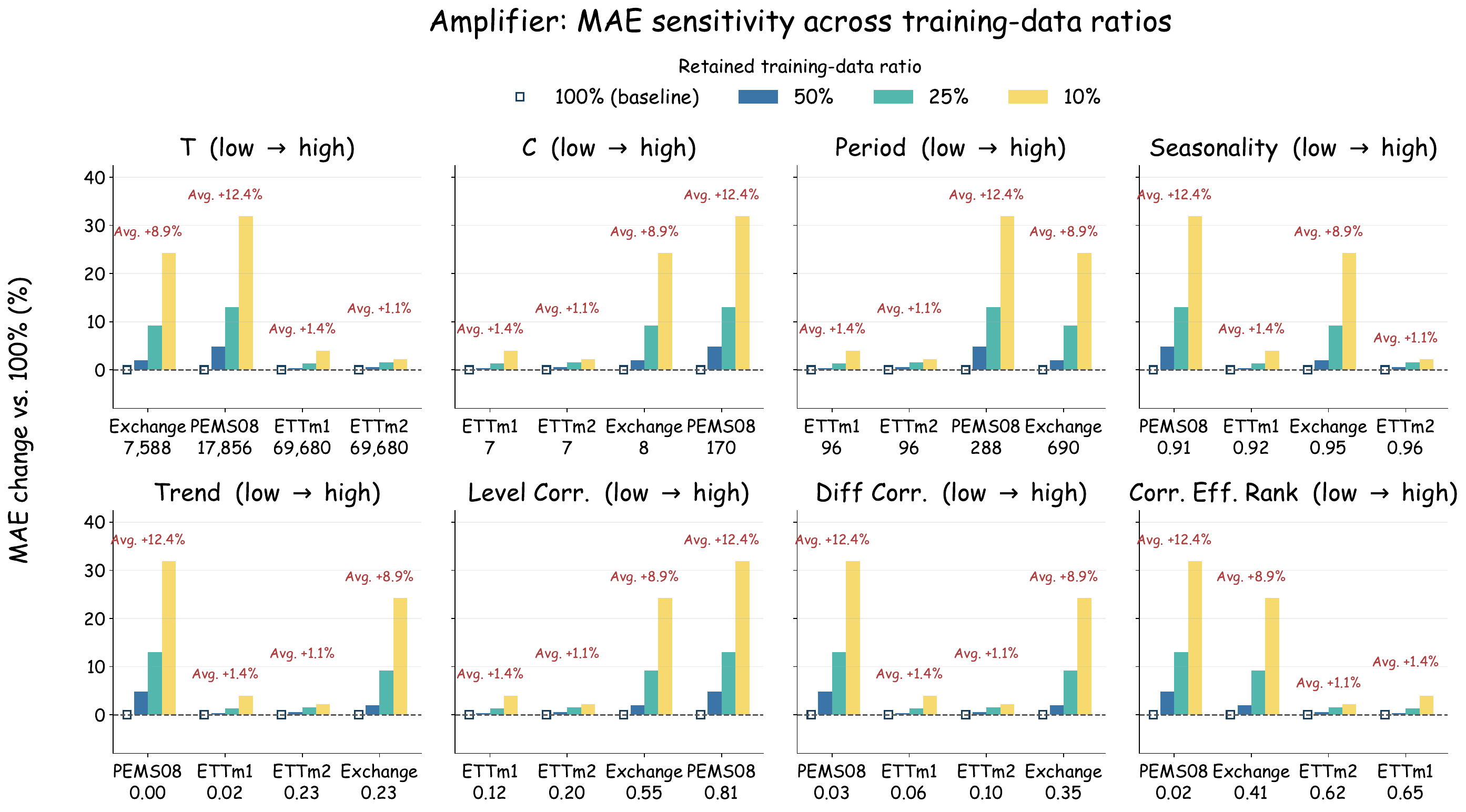}
\caption{Amplifier MAE response across retained training-data ratios. The eight panels sort datasets by $T$, $C$, Period, seasonality, trend, Level Corr., Diff Corr., and Corr. Eff. Rank; bars show changes relative to the corresponding 100\% setting, with Avg. denoting the four-horizon mean.}
\label{fig:data-sparse-amplifier-mae}
\end{figure}

Figures~\ref{fig:data-sparse-dlinear-mae}--\ref{fig:data-sparse-amplifier-mae} show the MAE response at 100\%, 50\%, 25\%, and 10\% training data. Each figure contains eight feature panels, with datasets reordered from low to high according to the feature shown in that panel. The open square marks the 100\% baseline, and the three filled bars show changes from that baseline at the reduced training ratios. Avg. reports the arithmetic mean over the four horizons. The panels provide alternative dataset-ordering views of the same sparsity response.

Across the four backbone groups, the MAE response shows clear dataset and architecture differences as training data is reduced. The overall change tends to grow at lower retained ratios, while individual dataset--horizon combinations can fluctuate around this trend. Exchange and PEMS08 usually show larger responses across several ratios and horizons, whereas ETTm1 and ETTm2 follow different response trajectories despite their similar time-point and variable counts. Dataset orderings also vary across feature panels, backbones, and ratios. These observations support a joint view in which data coverage, dataset structure, forecasting horizon, and the host backbone shape CoReG's sample efficiency.

Tables~\ref{tab:data-sparse-dlinear}--\ref{tab:data-sparse-amplifier} provide the complete Dataset--Horizon--Ratio results. Raw columns give the original backbone reference, and the remaining columns report CoReG at 100\%, 50\%, 25\%, and 10\% training ratios.

\FloatBarrier

\clearpage

\subsection{RQ10: Does Final-View Merging Require Complex Learnable Weights?}\label{rq:merge}

FixedMean provides a reasonable, lightweight, and stable default rule for merging the two prediction views. CoReG produces two views through the independent GeoRead modules of TimeGeo and RoleGeo, and combines them as $\hat{Y}=0.5Y_T+0.5Y_R$. Single-geometry ablations show that TimeGeo Only and RoleGeo Only each retain an effective retrieval prediction path, while FULL achieves the most consistent low errors by combining both paths. We therefore test whether input-dependent or fine-grained weights deliver consistent additional gains after the two geometries have independently read their retrieval evidence.

To isolate the final merging rule, we use the Post-hoc protocol: the Backbone, retrieval representations, and two trained GeoRead modules are fixed, while only the parameterization of the mixing coefficient $\eta$ changes. FixedMean uses $\eta=0.5$ throughout. GlobalScalar learns one task-level scalar, ChannelGate learns one scalar per variable channel, HorizonGate learns one scalar per forecast position, and EvidenceGate dynamically produces one weight per sample and variable channel from retrieval scores and disagreement features. All learnable variants initialize at $\eta=0.5$. We evaluate ETTh1, ETTh2, ETTm1, ETTm2, Weather, and Exchange with DLinear, PatchMLP, iTransformer, and MICN at horizons 96 and 720.

\begin{figure}[!htbp]
\centering
\includegraphics[width=\textwidth]{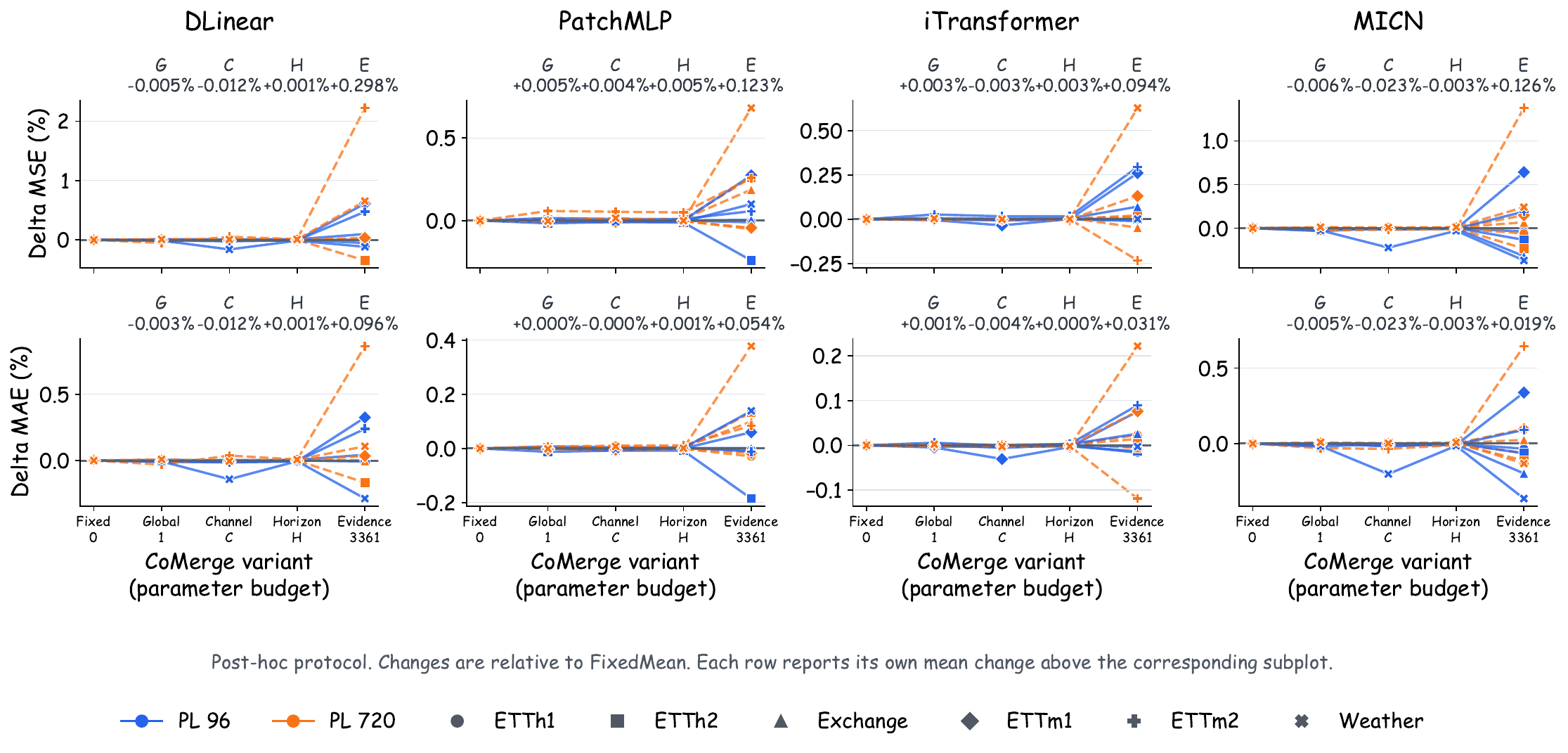}
\caption{Post-hoc error changes of final-view merging rules relative to FixedMean. Columns correspond to DLinear, PatchMLP, iTransformer, and MICN; rows report MSE and MAE, respectively. The horizontal axis orders FixedMean, GlobalScalar, ChannelGate, HorizonGate, and EvidenceGate and gives their CoMerge parameter budgets. Color and line style distinguish horizons 96 and 720, and marker shapes distinguish datasets. The vertical axis reports the error change for the same setting relative to FixedMean; the zero line denotes parity. The annotations above each subplot give the average change for the corresponding rule and Backbone.}
\label{fig:comerge-merging-sensitivity}
\end{figure}

Figure~\ref{fig:comerge-merging-sensitivity} shows that the learnable rules induce only near-zero changes across Backbones, with directions that vary by setting. EvidenceGate produces no additional average error reduction on any of the four Backbones. Complex final weighting therefore yields no consistent cross-architecture gain. FixedMean directly integrates the two read prediction views with no additional gate parameters, providing a reasonable, lightweight, and stable default merging rule for CoReG. Complete per-configuration results for the merging rules are listed in Tables~\ref{tab:comerge-merging-sensitivity}--\ref{tab:comerge-merging-sensitivity-micn}.

\FloatBarrier

\clearpage

\subsection{RQ11: Which Online Paths Account for CoReG's Computation?}\label{rq:compute}

This section uses isolated FP32 CUDA-forward timing to attribute CoReG's online computation across its execution paths. We select three configurations with clearly visible incremental costs to expose the time composition of Shared, TimeGeo, RoleGeo, and Merge/output: Exchange/DLinear/96, Weather/iTransformer/336, and PEMS08/MICN/720. The three configurations span low, intermediate, and high absolute CUDA workloads. Each case uses paired Raw inputs, the matched Backbone checkpoint, retrieval caches, batch size 64, and seed 2027, with 5 warmup and 20 measurement iterations.

\begin{table}[!htbp]
\centering
\caption{Online CUDA-time attribution in three representative configurations. Values report isolated-forward CUDA time in ms per batch. Shared includes input preparation, H2D transfer, and Backbone forward computation; Merge/output includes FixedMean merging, test diagnostic synchronization, and output handling. RoleGeo relation construction is completed offline and excluded from the online paths.}
\label{tab:compute-path-attribution}
\small
\setlength{\tabcolsep}{7pt}
\renewcommand{\arraystretch}{1.08}
\begin{tabular}{lrrrrrr}
\toprule
Case & Raw & CoReG & Shared & TimeGeo & RoleGeo & Merge/output \\
\midrule
Exchange / DLinear / 96 & 0.518 & 5.438 & 0.442 & 3.381 & 1.310 & 0.305 \\
Weather / iTransformer / 336 & 1.886 & 13.563 & 1.924 & 8.715 & 2.452 & 0.471 \\
PEMS08 / MICN / 720 & 82.757 & 235.205 & 79.472 & 123.761 & 27.173 & 4.800 \\
\bottomrule
\end{tabular}
\end{table}

\begin{figure}[!htbp]
\centering
\includegraphics[width=\textwidth]{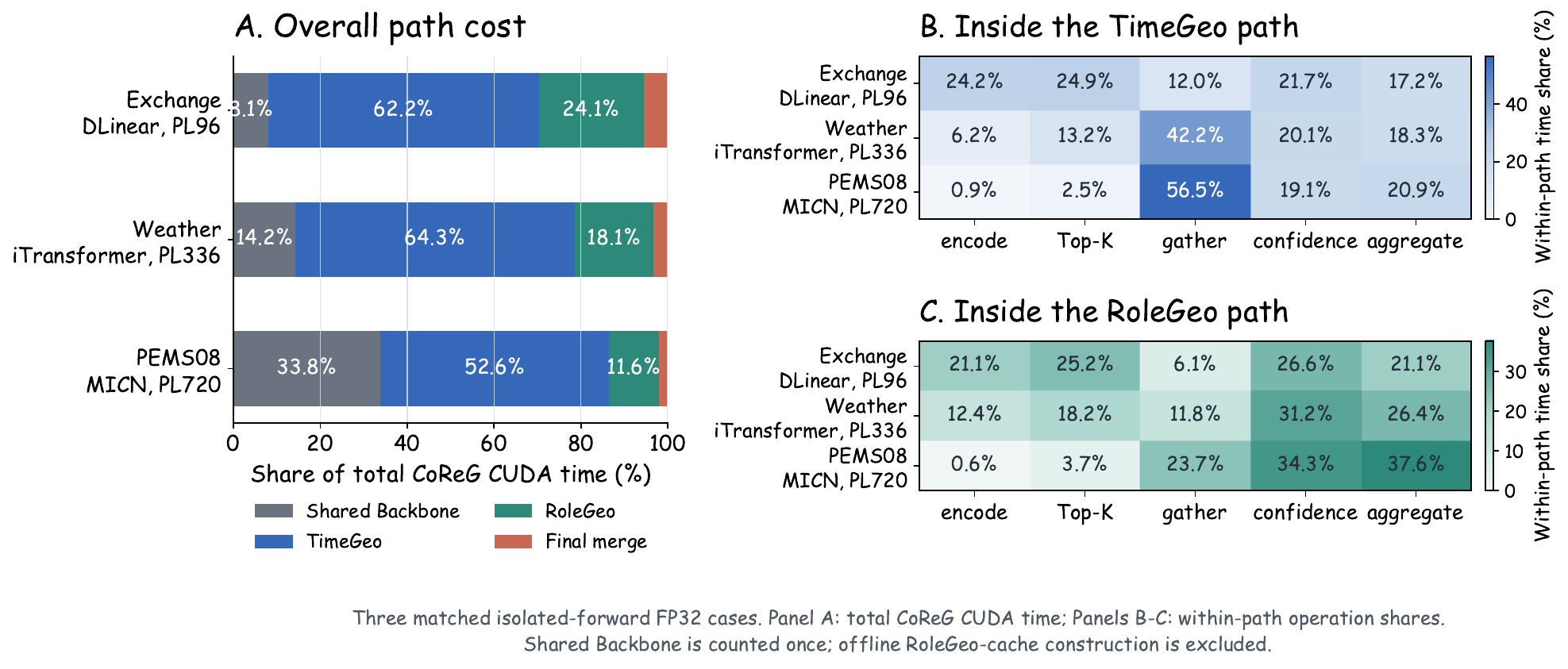}
\caption{Hierarchical online CUDA-time attribution for three representative CoReG cases. Panel A reports the shares of Shared Backbone, TimeGeo, RoleGeo, and Final merge in total CoReG CUDA time. Panels B and C aggregate the within-path shares of encode, Top-K, gather, confidence, and aggregate operations for TimeGeo and RoleGeo, respectively. Shared Backbone is counted once, and offline RoleGeo-cache construction is excluded.}
\label{fig:compute-hierarchical-attribution}
\end{figure}

The CoReG-to-Raw CUDA-forward time ratios are $10.50\times$, $7.19\times$, and $2.84\times$ for the three configurations, respectively. These ratios characterize path-level increments in the selected diagnostic cases and locate their computational sources. Table~\ref{tab:compute-path-attribution} and Figure~\ref{fig:compute-hierarchical-attribution} show that TimeGeo is the largest online path in all three cases, accounting for 62.2\%, 64.3\%, and 52.6\% of total CoReG CUDA time. RoleGeo accounts for 24.1\%, 18.1\%, and 11.6\%, respectively. Final merging and output handling contribute only 2.0\%--5.6\% across the settings, so FixedMean remains a small online component.

Figure~\ref{fig:compute-hierarchical-attribution} further identifies the within-path hotspot structure. TimeGeo cost on Exchange is distributed across encoding, Top-K, confidence, and aggregation, whereas future gather accounts for 42.2\% and 56.5\% of the TimeGeo path on Weather and PEMS08, respectively. RoleGeo cost concentrates on confidence and aggregation, which account for 34.3\% and 37.6\% of the RoleGeo path in the PEMS08/MICN/720 case. Multiscale candidate access and the subsequent evidence readout provide the principal optimization targets for CoReG's online implementation.

\begin{figure}[!htbp]
\centering
\includegraphics[width=\textwidth]{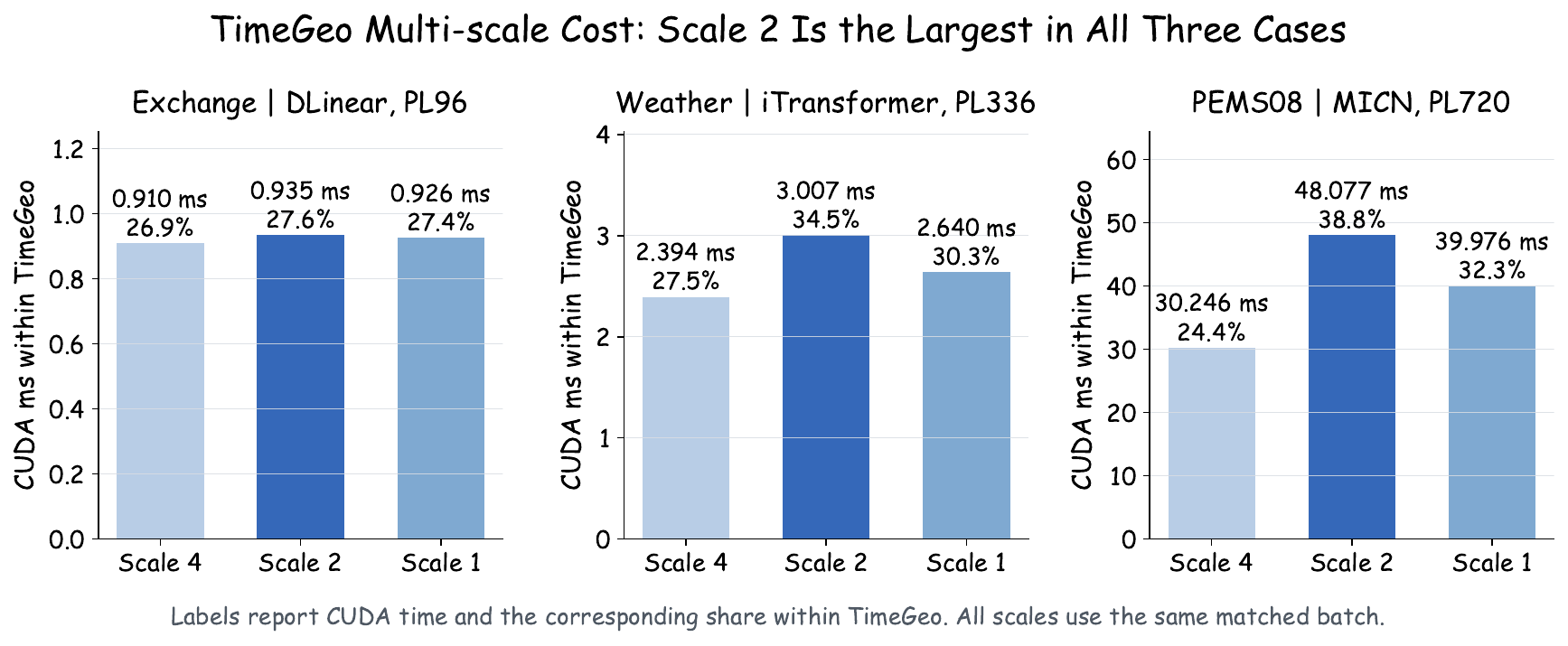}
\caption{Online CUDA-time decomposition of TimeGeo's multiscale path. The panels correspond to Exchange/DLinear/96, Weather/iTransformer/336, and PEMS08/MICN/720. Each bar reports CUDA time for one scale under the same paired batch, along with its share within the TimeGeo path. Scale 2 is the highest-time scale in all profiled cases.}
\label{fig:compute-timegeo-scale}
\end{figure}

Figure~\ref{fig:compute-timegeo-scale} decomposes TimeGeo by scale. Scale 2 has the highest measured CUDA time in each profiled case, with the largest separation from adjacent scales in the heavy case. This pattern identifies Scale 2 candidate access and readout as a priority for further implementation optimization.

This path-level decomposition complements the end-to-end latency distribution over the complete matched-setting collection: the end-to-end measurement describes overall latency across datasets and horizons, while the isolated CUDA profiler exposes how incremental computation is allocated across online paths. The three appendix cases therefore provide computation attribution at selected diagnostic settings. CoReG's main online costs are TimeGeo multiscale retrieval, particularly Scale 2 candidate access and future gather, together with RoleGeo confidence computation and neighbor aggregation. FixedMean combines the two prediction views with fixed weights and contributes a small online time share.
\FloatBarrier

\clearpage

\FloatBarrier
\clearpage
\section{Additional Experimental Results}\label{app:additional}
\setcounter{figure}{0}
\renewcommand{\thefigure}{\thesection.\arabic{figure}}
\subsection{Complete Paired Results}

\setcounter{table}{0}
\renewcommand{\thetable}{\thesection.\arabic{table}}

\definecolor{coreggreen}{RGB}{0,120,65}
\definecolor{coregred}{RGB}{180,35,35}

Tables~\ref{tab:complete-mse-results} and~\ref{tab:complete-mae-results} report complete paired results for seven Backbones on ten datasets and four forecasting horizons using MSE and MAE, respectively; Table~\ref{tab:main-results} summarizes the corresponding four-horizon averages. Each pair uses the same trained Backbone checkpoint as the original forecaster and the frozen Anchor in CoReG. Errors are reported to four decimal places, and relative changes use the same source values as the main results.

\begin{table}[!htbp]
\centering
\caption{Complete paired MSE results of CoReG across seven forecasting Backbones and ten datasets. Lower is better. Green indicates a decrease after adding CoReG, while red indicates an unchanged or increased error. Avg. is computed over four forecasting horizons, with the relative change shown below each CoReG average.}
\label{tab:complete-mse-results}
\scriptsize
\setlength{\tabcolsep}{2pt}
\renewcommand{\arraystretch}{0.90}
\resizebox{\textwidth}{!}{%
\begin{tabular}{@{}ll*{14}{c}@{}}
\toprule
Dataset & Horizon & \multicolumn{2}{c}{\shortstack{DLinear\\(2023)}} & \multicolumn{2}{c}{\shortstack{MICN\\(2023)}} & \multicolumn{2}{c}{\shortstack{iTransformer\\(2024)}} & \multicolumn{2}{c}{\shortstack{PatchMLP\\(2025)}} & \multicolumn{2}{c}{\shortstack{xPatch\\(2025)}} & \multicolumn{2}{c}{\shortstack{Amplifier\\(2025)}} & \multicolumn{2}{c}{\shortstack{DTAF\\(2026)}} \\
\cmidrule(lr){3-4}\cmidrule(lr){5-6}\cmidrule(lr){7-8}\cmidrule(lr){9-10}\cmidrule(lr){11-12}\cmidrule(lr){13-14}\cmidrule(lr){15-16}
 &  & Original & +CoReG & Original & +CoReG & Original & +CoReG & Original & +CoReG & Original & +CoReG & Original & +CoReG & Original & +CoReG \\
\midrule
ETTh1 & 96 & 0.4302 & \textcolor{coreggreen}{0.4223} & 0.4895 & \textcolor{coreggreen}{0.4606} & 0.4421 & \textcolor{coreggreen}{0.4229} & 0.4798 & \textcolor{coreggreen}{0.4356} & 0.4227 & \textcolor{coreggreen}{0.4159} & 0.5720 & \textcolor{coreggreen}{0.4285} & 0.4349 & \textcolor{coreggreen}{0.4252} \\
 & 192 & 0.4711 & \textcolor{coreggreen}{0.4628} & 0.5041 & \textcolor{coreggreen}{0.4869} & 0.4995 & \textcolor{coreggreen}{0.4710} & 0.5270 & \textcolor{coreggreen}{0.4841} & 0.4731 & \textcolor{coreggreen}{0.4653} & 0.5855 & \textcolor{coreggreen}{0.4783} & 0.4831 & \textcolor{coreggreen}{0.4705} \\
 & 336 & 0.5202 & \textcolor{coreggreen}{0.5067} & 0.5273 & \textcolor{coreggreen}{0.5183} & 0.5392 & \textcolor{coreggreen}{0.5146} & 0.5854 & \textcolor{coreggreen}{0.5341} & 0.5262 & \textcolor{coreggreen}{0.5147} & 0.6133 & \textcolor{coreggreen}{0.5213} & 0.5290 & \textcolor{coreggreen}{0.5184} \\
 & 720 & 0.6278 & \textcolor{coreggreen}{0.6163} & 0.6141 & \textcolor{coreggreen}{0.6072} & 0.6745 & \textcolor{coreggreen}{0.6488} & 0.7119 & \textcolor{coreggreen}{0.6739} & 0.6555 & \textcolor{coreggreen}{0.6496} & 0.6808 & \textcolor{coreggreen}{0.6591} & 0.6671 & \textcolor{coregred}{0.6693} \\
 & Avg. & 0.5123 & \textcolor{coreggreen}{$\substack{\displaystyle 0.5020\\[-1pt]\scriptstyle \downarrow\,2.01\%}$} & 0.5337 & \textcolor{coreggreen}{$\substack{\displaystyle 0.5182\\[-1pt]\scriptstyle \downarrow\,2.90\%}$} & 0.5388 & \textcolor{coreggreen}{$\substack{\displaystyle 0.5143\\[-1pt]\scriptstyle \downarrow\,4.55\%}$} & 0.5761 & \textcolor{coreggreen}{$\substack{\displaystyle 0.5319\\[-1pt]\scriptstyle \downarrow\,7.66\%}$} & 0.5194 & \textcolor{coreggreen}{$\substack{\displaystyle 0.5114\\[-1pt]\scriptstyle \downarrow\,1.54\%}$} & 0.6129 & \textcolor{coreggreen}{$\substack{\displaystyle 0.5218\\[-1pt]\scriptstyle \downarrow\,14.86\%}$} & 0.5285 & \textcolor{coreggreen}{$\substack{\displaystyle 0.5208\\[-1pt]\scriptstyle \downarrow\,1.46\%}$} \\
\midrule
ETTh2 & 96 & 0.2275 & \textcolor{coreggreen}{0.2232} & 0.2597 & \textcolor{coreggreen}{0.2249} & 0.2426 & \textcolor{coreggreen}{0.2287} & 0.2772 & \textcolor{coreggreen}{0.2464} & 0.2167 & \textcolor{coreggreen}{0.2138} & 0.3066 & \textcolor{coreggreen}{0.2304} & 0.2219 & \textcolor{coreggreen}{0.2165} \\
 & 192 & 0.2867 & \textcolor{coreggreen}{0.2723} & 0.3020 & \textcolor{coreggreen}{0.2701} & 0.2943 & \textcolor{coreggreen}{0.2855} & 0.3366 & \textcolor{coreggreen}{0.2983} & 0.2738 & \textcolor{coreggreen}{0.2696} & 0.3312 & \textcolor{coreggreen}{0.2828} & 0.2750 & \textcolor{coreggreen}{0.2702} \\
 & 336 & 0.3261 & \textcolor{coreggreen}{0.2969} & 0.3361 & \textcolor{coreggreen}{0.3015} & 0.3560 & \textcolor{coreggreen}{0.3256} & 0.4141 & \textcolor{coreggreen}{0.3907} & 0.3163 & \textcolor{coreggreen}{0.3101} & 0.3648 & \textcolor{coreggreen}{0.3278} & 0.3200 & \textcolor{coreggreen}{0.3133} \\
 & 720 & 0.4522 & \textcolor{coreggreen}{0.3804} & 0.4414 & \textcolor{coreggreen}{0.3772} & 0.4183 & \textcolor{coreggreen}{0.4077} & 0.5395 & \textcolor{coreggreen}{0.5000} & 0.4063 & \textcolor{coreggreen}{0.3922} & 0.4459 & \textcolor{coreggreen}{0.4215} & 0.3949 & \textcolor{coreggreen}{0.3935} \\
 & Avg. & 0.3231 & \textcolor{coreggreen}{$\substack{\displaystyle 0.2932\\[-1pt]\scriptstyle \downarrow\,9.27\%}$} & 0.3348 & \textcolor{coreggreen}{$\substack{\displaystyle 0.2934\\[-1pt]\scriptstyle \downarrow\,12.36\%}$} & 0.3278 & \textcolor{coreggreen}{$\substack{\displaystyle 0.3119\\[-1pt]\scriptstyle \downarrow\,4.87\%}$} & 0.3918 & \textcolor{coreggreen}{$\substack{\displaystyle 0.3589\\[-1pt]\scriptstyle \downarrow\,8.42\%}$} & 0.3033 & \textcolor{coreggreen}{$\substack{\displaystyle 0.2964\\[-1pt]\scriptstyle \downarrow\,2.26\%}$} & 0.3621 & \textcolor{coreggreen}{$\substack{\displaystyle 0.3156\\[-1pt]\scriptstyle \downarrow\,12.84\%}$} & 0.3029 & \textcolor{coreggreen}{$\substack{\displaystyle 0.2984\\[-1pt]\scriptstyle \downarrow\,1.50\%}$} \\
\midrule
ETTm1 & 96 & 0.3274 & \textcolor{coreggreen}{0.3132} & 0.3395 & \textcolor{coreggreen}{0.3164} & 0.3343 & \textcolor{coreggreen}{0.3193} & 0.3414 & \textcolor{coreggreen}{0.3234} & 0.3189 & \textcolor{coreggreen}{0.3114} & 0.3308 & \textcolor{coreggreen}{0.3188} & 0.3177 & \textcolor{coreggreen}{0.3094} \\
 & 192 & 0.3760 & \textcolor{coreggreen}{0.3563} & 0.3807 & \textcolor{coreggreen}{0.3614} & 0.3894 & \textcolor{coreggreen}{0.3677} & 0.3968 & \textcolor{coreggreen}{0.3784} & 0.3728 & \textcolor{coreggreen}{0.3671} & 0.3775 & \textcolor{coreggreen}{0.3665} & 0.3715 & \textcolor{coreggreen}{0.3652} \\
 & 336 & 0.4181 & \textcolor{coreggreen}{0.4027} & 0.4202 & \textcolor{coreggreen}{0.4026} & 0.4318 & \textcolor{coreggreen}{0.4120} & 0.4432 & \textcolor{coreggreen}{0.4195} & 0.4196 & \textcolor{coreggreen}{0.4112} & 0.4218 & \textcolor{coreggreen}{0.4095} & 0.4207 & \textcolor{coreggreen}{0.4128} \\
 & 720 & 0.4639 & \textcolor{coreggreen}{0.4518} & 0.4670 & \textcolor{coreggreen}{0.4528} & 0.4779 & \textcolor{coreggreen}{0.4667} & 0.4838 & \textcolor{coreggreen}{0.4647} & 0.4707 & \textcolor{coreggreen}{0.4684} & 0.4777 & \textcolor{coreggreen}{0.4652} & 0.4749 & \textcolor{coreggreen}{0.4652} \\
 & Avg. & 0.3964 & \textcolor{coreggreen}{$\substack{\displaystyle 0.3810\\[-1pt]\scriptstyle \downarrow\,3.88\%}$} & 0.4019 & \textcolor{coreggreen}{$\substack{\displaystyle 0.3833\\[-1pt]\scriptstyle \downarrow\,4.62\%}$} & 0.4083 & \textcolor{coreggreen}{$\substack{\displaystyle 0.3914\\[-1pt]\scriptstyle \downarrow\,4.14\%}$} & 0.4163 & \textcolor{coreggreen}{$\substack{\displaystyle 0.3965\\[-1pt]\scriptstyle \downarrow\,4.76\%}$} & 0.3955 & \textcolor{coreggreen}{$\substack{\displaystyle 0.3895\\[-1pt]\scriptstyle \downarrow\,1.52\%}$} & 0.4020 & \textcolor{coreggreen}{$\substack{\displaystyle 0.3900\\[-1pt]\scriptstyle \downarrow\,2.97\%}$} & 0.3962 & \textcolor{coreggreen}{$\substack{\displaystyle 0.3881\\[-1pt]\scriptstyle \downarrow\,2.03\%}$} \\
\midrule
ETTm2 & 96 & 0.1453 & \textcolor{coregred}{0.1462} & 0.1518 & \textcolor{coreggreen}{0.1487} & 0.1619 & \textcolor{coreggreen}{0.1522} & 0.1627 & \textcolor{coreggreen}{0.1571} & 0.1421 & \textcolor{coreggreen}{0.1403} & 0.1511 & \textcolor{coreggreen}{0.1462} & 0.1395 & \textcolor{coregred}{0.1404} \\
 & 192 & 0.1785 & \textcolor{coreggreen}{0.1781} & 0.1789 & \textcolor{coregred}{0.1810} & 0.1970 & \textcolor{coreggreen}{0.1877} & 0.2054 & \textcolor{coreggreen}{0.1901} & 0.1743 & \textcolor{coreggreen}{0.1728} & 0.1902 & \textcolor{coreggreen}{0.1814} & 0.1693 & \textcolor{coregred}{0.1723} \\
 & 336 & 0.2133 & \textcolor{coreggreen}{0.2101} & 0.2346 & \textcolor{coreggreen}{0.2163} & 0.2237 & \textcolor{coreggreen}{0.2163} & 0.2379 & \textcolor{coreggreen}{0.2326} & 0.2060 & \textcolor{coreggreen}{0.2050} & 0.2150 & \textcolor{coreggreen}{0.2093} & 0.2065 & \textcolor{coreggreen}{0.2051} \\
 & 720 & 0.2669 & \textcolor{coregred}{0.2698} & 0.2758 & \textcolor{coreggreen}{0.2688} & 0.2965 & \textcolor{coreggreen}{0.2830} & 0.3039 & \textcolor{coreggreen}{0.2846} & 0.2621 & \textcolor{coreggreen}{0.2591} & 0.2653 & \textcolor{coreggreen}{0.2629} & 0.2658 & \textcolor{coreggreen}{0.2629} \\
 & Avg. & 0.2010 & \textcolor{coregred}{$\substack{\displaystyle 0.2010\\[-1pt]\scriptstyle \uparrow\,0.02\%}$} & 0.2103 & \textcolor{coreggreen}{$\substack{\displaystyle 0.2037\\[-1pt]\scriptstyle \downarrow\,3.13\%}$} & 0.2198 & \textcolor{coreggreen}{$\substack{\displaystyle 0.2098\\[-1pt]\scriptstyle \downarrow\,4.53\%}$} & 0.2275 & \textcolor{coreggreen}{$\substack{\displaystyle 0.2161\\[-1pt]\scriptstyle \downarrow\,5.02\%}$} & 0.1961 & \textcolor{coreggreen}{$\substack{\displaystyle 0.1943\\[-1pt]\scriptstyle \downarrow\,0.92\%}$} & 0.2054 & \textcolor{coreggreen}{$\substack{\displaystyle 0.1999\\[-1pt]\scriptstyle \downarrow\,2.67\%}$} & 0.1953 & \textcolor{coreggreen}{$\substack{\displaystyle 0.1952\\[-1pt]\scriptstyle \downarrow\,0.05\%}$} \\
\midrule
Weather & 96 & 0.1688 & \textcolor{coreggreen}{0.1565} & 0.1741 & \textcolor{coreggreen}{0.1542} & 0.1613 & \textcolor{coreggreen}{0.1586} & 0.1536 & \textcolor{coreggreen}{0.1524} & 0.1434 & \textcolor{coreggreen}{0.1424} & 0.1702 & \textcolor{coreggreen}{0.1596} & 0.1540 & \textcolor{coreggreen}{0.1479} \\
 & 192 & 0.2116 & \textcolor{coreggreen}{0.2007} & 0.2139 & \textcolor{coreggreen}{0.2000} & 0.2093 & \textcolor{coreggreen}{0.2055} & 0.2061 & \textcolor{coreggreen}{0.2038} & 0.1863 & \textcolor{coreggreen}{0.1861} & 0.2114 & \textcolor{coreggreen}{0.2047} & 0.1964 & \textcolor{coreggreen}{0.1923} \\
 & 336 & 0.2563 & \textcolor{coreggreen}{0.2468} & 0.2585 & \textcolor{coreggreen}{0.2476} & 0.2615 & \textcolor{coreggreen}{0.2564} & 0.2436 & \textcolor{coregred}{0.2439} & 0.2378 & \textcolor{coregred}{0.2379} & 0.2554 & \textcolor{coreggreen}{0.2524} & 0.2471 & \textcolor{coreggreen}{0.2435} \\
 & 720 & 0.3152 & \textcolor{coreggreen}{0.3089} & 0.3220 & \textcolor{coreggreen}{0.3114} & 0.3236 & \textcolor{coreggreen}{0.3189} & 0.3153 & \textcolor{coregred}{0.3160} & 0.3174 & \textcolor{coreggreen}{0.3167} & 0.3180 & \textcolor{coreggreen}{0.3149} & 0.3157 & \textcolor{coreggreen}{0.3124} \\
 & Avg. & 0.2380 & \textcolor{coreggreen}{$\substack{\displaystyle 0.2282\\[-1pt]\scriptstyle \downarrow\,4.09\%}$} & 0.2421 & \textcolor{coreggreen}{$\substack{\displaystyle 0.2283\\[-1pt]\scriptstyle \downarrow\,5.69\%}$} & 0.2389 & \textcolor{coreggreen}{$\substack{\displaystyle 0.2349\\[-1pt]\scriptstyle \downarrow\,1.70\%}$} & 0.2297 & \textcolor{coreggreen}{$\substack{\displaystyle 0.2290\\[-1pt]\scriptstyle \downarrow\,0.28\%}$} & 0.2212 & \textcolor{coreggreen}{$\substack{\displaystyle 0.2208\\[-1pt]\scriptstyle \downarrow\,0.21\%}$} & 0.2388 & \textcolor{coreggreen}{$\substack{\displaystyle 0.2329\\[-1pt]\scriptstyle \downarrow\,2.46\%}$} & 0.2283 & \textcolor{coreggreen}{$\substack{\displaystyle 0.2240\\[-1pt]\scriptstyle \downarrow\,1.89\%}$} \\
\midrule
Exchange & 96 & 0.1559 & \textcolor{coreggreen}{0.1051} & 1.3625 & \textcolor{coreggreen}{0.1450} & 0.1284 & \textcolor{coreggreen}{0.1212} & 0.1470 & \textcolor{coreggreen}{0.1367} & 0.0931 & \textcolor{coregred}{0.0963} & 0.1809 & \textcolor{coreggreen}{0.1370} & 0.1170 & \textcolor{coreggreen}{0.1120} \\
 & 192 & 0.2700 & \textcolor{coreggreen}{0.1937} & 0.3236 & \textcolor{coreggreen}{0.2057} & 0.2488 & \textcolor{coreggreen}{0.2325} & 0.3369 & \textcolor{coreggreen}{0.2707} & 0.1911 & \textcolor{coregred}{0.1917} & 0.2157 & \textcolor{coregred}{0.2201} & 0.2075 & \textcolor{coregred}{0.2105} \\
 & 336 & 0.5119 & \textcolor{coreggreen}{0.2931} & 0.5493 & \textcolor{coreggreen}{0.3217} & 0.4118 & \textcolor{coreggreen}{0.3795} & 0.6113 & \textcolor{coreggreen}{0.5226} & 0.3754 & \textcolor{coreggreen}{0.3622} & 0.3663 & \textcolor{coregred}{0.3775} & 0.4271 & \textcolor{coreggreen}{0.3590} \\
 & 720 & 1.3767 & \textcolor{coreggreen}{0.5797} & 1.6588 & \textcolor{coreggreen}{0.6779} & 1.2182 & \textcolor{coreggreen}{1.0685} & 1.6860 & \textcolor{coreggreen}{1.3026} & 1.2230 & \textcolor{coreggreen}{1.1019} & 1.0668 & \textcolor{coregred}{1.0753} & 1.0735 & \textcolor{coreggreen}{1.0174} \\
 & Avg. & 0.5786 & \textcolor{coreggreen}{$\substack{\displaystyle 0.2929\\[-1pt]\scriptstyle \downarrow\,49.38\%}$} & 0.9735 & \textcolor{coreggreen}{$\substack{\displaystyle 0.3376\\[-1pt]\scriptstyle \downarrow\,65.32\%}$} & 0.5018 & \textcolor{coreggreen}{$\substack{\displaystyle 0.4504\\[-1pt]\scriptstyle \downarrow\,10.24\%}$} & 0.6953 & \textcolor{coreggreen}{$\substack{\displaystyle 0.5581\\[-1pt]\scriptstyle \downarrow\,19.72\%}$} & 0.4706 & \textcolor{coreggreen}{$\substack{\displaystyle 0.4380\\[-1pt]\scriptstyle \downarrow\,6.94\%}$} & 0.4574 & \textcolor{coreggreen}{$\substack{\displaystyle 0.4525\\[-1pt]\scriptstyle \downarrow\,1.08\%}$} & 0.4562 & \textcolor{coreggreen}{$\substack{\displaystyle 0.4248\\[-1pt]\scriptstyle \downarrow\,6.90\%}$} \\
\midrule
Electricity & 96 & 0.1438 & \textcolor{coreggreen}{0.1314} & 0.2090 & \textcolor{coreggreen}{0.1546} & 0.1383 & \textcolor{coreggreen}{0.1312} & 0.1434 & \textcolor{coreggreen}{0.1317} & 0.1473 & \textcolor{coreggreen}{0.1333} & 0.1560 & \textcolor{coreggreen}{0.1322} & 0.1470 & \textcolor{coreggreen}{0.1337} \\
 & 192 & 0.1574 & \textcolor{coreggreen}{0.1470} & 0.1828 & \textcolor{coreggreen}{0.1562} & 0.1565 & \textcolor{coreggreen}{0.1467} & 0.1622 & \textcolor{coreggreen}{0.1488} & 0.1591 & \textcolor{coreggreen}{0.1491} & 0.1596 & \textcolor{coreggreen}{0.1478} & 0.1597 & \textcolor{coreggreen}{0.1494} \\
 & 336 & 0.1721 & \textcolor{coreggreen}{0.1616} & 0.1933 & \textcolor{coreggreen}{0.1685} & 0.1728 & \textcolor{coreggreen}{0.1601} & 0.1817 & \textcolor{coreggreen}{0.1656} & 0.1718 & \textcolor{coreggreen}{0.1650} & 0.1785 & \textcolor{coreggreen}{0.1631} & 0.1762 & \textcolor{coreggreen}{0.1654} \\
 & 720 & 0.7528 & \textcolor{coreggreen}{0.1980} & 0.9798 & \textcolor{coreggreen}{0.2006} & 0.2116 & \textcolor{coreggreen}{0.1925} & 1.1770 & \textcolor{coreggreen}{0.2007} & 0.7797 & \textcolor{coreggreen}{0.2032} & 1.2438 & \textcolor{coreggreen}{0.2009} & 0.2183 & \textcolor{coreggreen}{0.2026} \\
 & Avg. & 0.3065 & \textcolor{coreggreen}{$\substack{\displaystyle 0.1595\\[-1pt]\scriptstyle \downarrow\,47.96\%}$} & 0.3913 & \textcolor{coreggreen}{$\substack{\displaystyle 0.1700\\[-1pt]\scriptstyle \downarrow\,56.55\%}$} & 0.1698 & \textcolor{coreggreen}{$\substack{\displaystyle 0.1576\\[-1pt]\scriptstyle \downarrow\,7.17\%}$} & 0.4161 & \textcolor{coreggreen}{$\substack{\displaystyle 0.1617\\[-1pt]\scriptstyle \downarrow\,61.13\%}$} & 0.3145 & \textcolor{coreggreen}{$\substack{\displaystyle 0.1626\\[-1pt]\scriptstyle \downarrow\,48.28\%}$} & 0.4345 & \textcolor{coreggreen}{$\substack{\displaystyle 0.1610\\[-1pt]\scriptstyle \downarrow\,62.94\%}$} & 0.1753 & \textcolor{coreggreen}{$\substack{\displaystyle 0.1628\\[-1pt]\scriptstyle \downarrow\,7.14\%}$} \\
\midrule
PEMS04 & 96 & 0.2203 & \textcolor{coreggreen}{0.1438} & 0.2329 & \textcolor{coreggreen}{0.1447} & 0.1384 & \textcolor{coreggreen}{0.1299} & 0.1399 & \textcolor{coreggreen}{0.1255} & 0.1577 & \textcolor{coreggreen}{0.1363} & 0.3224 & \textcolor{coreggreen}{0.1434} & 0.2130 & \textcolor{coreggreen}{0.1524} \\
 & 192 & 0.2304 & \textcolor{coreggreen}{0.1382} & 0.2370 & \textcolor{coreggreen}{0.1385} & 0.1587 & \textcolor{coreggreen}{0.1332} & 0.1569 & \textcolor{coreggreen}{0.1330} & 0.2085 & \textcolor{coreggreen}{0.1456} & 0.3079 & \textcolor{coreggreen}{0.1405} & 0.2294 & \textcolor{coreggreen}{0.1422} \\
 & 336 & 0.2512 & \textcolor{coreggreen}{0.1418} & 0.2500 & \textcolor{coreggreen}{0.1414} & 0.1785 & \textcolor{coreggreen}{0.1416} & 0.1634 & \textcolor{coreggreen}{0.1381} & 0.2203 & \textcolor{coreggreen}{0.1484} & 0.3138 & \textcolor{coreggreen}{0.1450} & 0.2456 & \textcolor{coreggreen}{0.1471} \\
 & 720 & 0.3192 & \textcolor{coreggreen}{0.1603} & 0.3236 & \textcolor{coreggreen}{0.1609} & 0.2280 & \textcolor{coreggreen}{0.1625} & 0.2050 & \textcolor{coreggreen}{0.1604} & 0.1859 & \textcolor{coreggreen}{0.1606} & 0.3386 & \textcolor{coreggreen}{0.1659} & 0.3310 & \textcolor{coreggreen}{0.1704} \\
 & Avg. & 0.2553 & \textcolor{coreggreen}{$\substack{\displaystyle 0.1460\\[-1pt]\scriptstyle \downarrow\,42.81\%}$} & 0.2609 & \textcolor{coreggreen}{$\substack{\displaystyle 0.1464\\[-1pt]\scriptstyle \downarrow\,43.89\%}$} & 0.1759 & \textcolor{coreggreen}{$\substack{\displaystyle 0.1418\\[-1pt]\scriptstyle \downarrow\,19.38\%}$} & 0.1663 & \textcolor{coreggreen}{$\substack{\displaystyle 0.1392\\[-1pt]\scriptstyle \downarrow\,16.27\%}$} & 0.1931 & \textcolor{coreggreen}{$\substack{\displaystyle 0.1477\\[-1pt]\scriptstyle \downarrow\,23.48\%}$} & 0.3207 & \textcolor{coreggreen}{$\substack{\displaystyle 0.1487\\[-1pt]\scriptstyle \downarrow\,53.63\%}$} & 0.2547 & \textcolor{coreggreen}{$\substack{\displaystyle 0.1530\\[-1pt]\scriptstyle \downarrow\,39.92\%}$} \\
\midrule
PEMS08 & 96 & 0.3656 & \textcolor{coreggreen}{0.2399} & 0.3198 & \textcolor{coreggreen}{0.2366} & 0.2230 & \textcolor{coreggreen}{0.2194} & 0.2292 & \textcolor{coreggreen}{0.2183} & 0.3255 & \textcolor{coreggreen}{0.2684} & 0.4914 & \textcolor{coreggreen}{0.2502} & 0.3581 & \textcolor{coreggreen}{0.2718} \\
 & 192 & 0.3967 & \textcolor{coreggreen}{0.2861} & 0.2498 & \textcolor{coreggreen}{0.2365} & 0.2921 & \textcolor{coreggreen}{0.2908} & 0.3038 & \textcolor{coreggreen}{0.2903} & 0.3751 & \textcolor{coreggreen}{0.3138} & 0.4704 & \textcolor{coreggreen}{0.3161} & 0.4224 & \textcolor{coreggreen}{0.3341} \\
 & 336 & 0.4219 & \textcolor{coreggreen}{0.3018} & 0.2595 & \textcolor{coreggreen}{0.2531} & 0.3217 & \textcolor{coreggreen}{0.3069} & 0.3573 & \textcolor{coreggreen}{0.3218} & 0.3987 & \textcolor{coreggreen}{0.3374} & 0.4671 & \textcolor{coreggreen}{0.3265} & 0.4465 & \textcolor{coreggreen}{0.3428} \\
 & 720 & 0.4844 & \textcolor{coreggreen}{0.3331} & 0.2737 & \textcolor{coreggreen}{0.2713} & 0.4029 & \textcolor{coreggreen}{0.3575} & 0.4082 & \textcolor{coreggreen}{0.3644} & 0.4071 & \textcolor{coreggreen}{0.3900} & 0.5026 & \textcolor{coreggreen}{0.3671} & 0.4753 & \textcolor{coreggreen}{0.3959} \\
 & Avg. & 0.4172 & \textcolor{coreggreen}{$\substack{\displaystyle 0.2902\\[-1pt]\scriptstyle \downarrow\,30.43\%}$} & 0.2757 & \textcolor{coreggreen}{$\substack{\displaystyle 0.2494\\[-1pt]\scriptstyle \downarrow\,9.54\%}$} & 0.3099 & \textcolor{coreggreen}{$\substack{\displaystyle 0.2937\\[-1pt]\scriptstyle \downarrow\,5.24\%}$} & 0.3247 & \textcolor{coreggreen}{$\substack{\displaystyle 0.2987\\[-1pt]\scriptstyle \downarrow\,8.00\%}$} & 0.3766 & \textcolor{coreggreen}{$\substack{\displaystyle 0.3274\\[-1pt]\scriptstyle \downarrow\,13.06\%}$} & 0.4829 & \textcolor{coreggreen}{$\substack{\displaystyle 0.3150\\[-1pt]\scriptstyle \downarrow\,34.78\%}$} & 0.4256 & \textcolor{coreggreen}{$\substack{\displaystyle 0.3362\\[-1pt]\scriptstyle \downarrow\,21.01\%}$} \\
\midrule
Solar & 96 & 0.1884 & \textcolor{coreggreen}{0.1747} & 0.1866 & \textcolor{coreggreen}{0.1723} & 0.1661 & \textcolor{coregred}{0.1678} & 0.1700 & \textcolor{coreggreen}{0.1672} & 0.1736 & \textcolor{coregred}{0.1817} & 0.1896 & \textcolor{coreggreen}{0.1742} & 0.1932 & \textcolor{coreggreen}{0.1833} \\
 & 192 & 0.2076 & \textcolor{coreggreen}{0.1868} & 0.2083 & \textcolor{coreggreen}{0.2070} & 0.1926 & \textcolor{coreggreen}{0.1846} & 0.1848 & \textcolor{coreggreen}{0.1834} & 0.1940 & \textcolor{coregred}{0.2017} & 0.2135 & \textcolor{coreggreen}{0.1869} & 0.2051 & \textcolor{coreggreen}{0.2006} \\
 & 336 & 0.2233 & \textcolor{coreggreen}{0.1994} & 0.2207 & \textcolor{coreggreen}{0.2191} & 0.2129 & \textcolor{coreggreen}{0.1958} & 0.1968 & \textcolor{coreggreen}{0.1943} & 0.2084 & \textcolor{coregred}{0.2097} & 0.2042 & \textcolor{coreggreen}{0.1970} & 0.2251 & \textcolor{coreggreen}{0.2099} \\
 & 720 & 0.2314 & \textcolor{coreggreen}{0.2043} & 0.2059 & \textcolor{coreggreen}{0.1994} & 0.2223 & \textcolor{coreggreen}{0.2037} & 0.2143 & \textcolor{coreggreen}{0.2059} & 0.1937 & \textcolor{coregred}{0.2045} & 0.2086 & \textcolor{coreggreen}{0.2043} & 0.2354 & \textcolor{coreggreen}{0.2131} \\
 & Avg. & 0.2127 & \textcolor{coreggreen}{$\substack{\displaystyle 0.1913\\[-1pt]\scriptstyle \downarrow\,10.06\%}$} & 0.2054 & \textcolor{coreggreen}{$\substack{\displaystyle 0.1994\\[-1pt]\scriptstyle \downarrow\,2.88\%}$} & 0.1985 & \textcolor{coreggreen}{$\substack{\displaystyle 0.1880\\[-1pt]\scriptstyle \downarrow\,5.29\%}$} & 0.1915 & \textcolor{coreggreen}{$\substack{\displaystyle 0.1877\\[-1pt]\scriptstyle \downarrow\,1.96\%}$} & 0.1924 & \textcolor{coregred}{$\substack{\displaystyle 0.1994\\[-1pt]\scriptstyle \uparrow\,3.63\%}$} & 0.2040 & \textcolor{coreggreen}{$\substack{\displaystyle 0.1906\\[-1pt]\scriptstyle \downarrow\,6.57\%}$} & 0.2147 & \textcolor{coreggreen}{$\substack{\displaystyle 0.2017\\[-1pt]\scriptstyle \downarrow\,6.04\%}$} \\
\bottomrule
\end{tabular}
}
\end{table}

\begin{table}[!htbp]
\centering
\caption{Complete paired MAE results of CoReG across seven forecasting Backbones and ten datasets. Lower is better. Green indicates a decrease after adding CoReG, while red indicates an unchanged or increased error. Avg. is computed over four forecasting horizons, with the relative change shown below each CoReG average.}
\label{tab:complete-mae-results}
\scriptsize
\setlength{\tabcolsep}{2pt}
\renewcommand{\arraystretch}{0.90}
\resizebox{\textwidth}{!}{%
\begin{tabular}{@{}ll*{14}{c}@{}}
\toprule
Dataset & Horizon & \multicolumn{2}{c}{\shortstack{DLinear\\(2023)}} & \multicolumn{2}{c}{\shortstack{MICN\\(2023)}} & \multicolumn{2}{c}{\shortstack{iTransformer\\(2024)}} & \multicolumn{2}{c}{\shortstack{PatchMLP\\(2025)}} & \multicolumn{2}{c}{\shortstack{xPatch\\(2025)}} & \multicolumn{2}{c}{\shortstack{Amplifier\\(2025)}} & \multicolumn{2}{c}{\shortstack{DTAF\\(2026)}} \\
\cmidrule(lr){3-4}\cmidrule(lr){5-6}\cmidrule(lr){7-8}\cmidrule(lr){9-10}\cmidrule(lr){11-12}\cmidrule(lr){13-14}\cmidrule(lr){15-16}
 &  & Original & +CoReG & Original & +CoReG & Original & +CoReG & Original & +CoReG & Original & +CoReG & Original & +CoReG & Original & +CoReG \\
\midrule
ETTh1 & 96 & 0.4528 & \textcolor{coreggreen}{0.4518} & 0.5142 & \textcolor{coreggreen}{0.4922} & 0.4710 & \textcolor{coreggreen}{0.4582} & 0.4935 & \textcolor{coreggreen}{0.4651} & 0.4414 & \textcolor{coreggreen}{0.4388} & 0.5436 & \textcolor{coreggreen}{0.4582} & 0.4558 & \textcolor{coreggreen}{0.4512} \\
 & 192 & 0.4851 & \textcolor{coreggreen}{0.4809} & 0.5225 & \textcolor{coreggreen}{0.5099} & 0.5091 & \textcolor{coreggreen}{0.4930} & 0.5278 & \textcolor{coreggreen}{0.4996} & 0.4809 & \textcolor{coreggreen}{0.4769} & 0.5549 & \textcolor{coreggreen}{0.4969} & 0.4903 & \textcolor{coreggreen}{0.4842} \\
 & 336 & 0.5229 & \textcolor{coreggreen}{0.5149} & 0.5396 & \textcolor{coreggreen}{0.5321} & 0.5356 & \textcolor{coreggreen}{0.5221} & 0.5598 & \textcolor{coreggreen}{0.5285} & 0.5183 & \textcolor{coreggreen}{0.5114} & 0.5735 & \textcolor{coreggreen}{0.5265} & 0.5194 & \textcolor{coreggreen}{0.5127} \\
 & 720 & 0.5959 & \textcolor{coreggreen}{0.5864} & 0.6001 & \textcolor{coreggreen}{0.5939} & 0.6194 & \textcolor{coreggreen}{0.6039} & 0.6353 & \textcolor{coreggreen}{0.6164} & 0.5990 & \textcolor{coreggreen}{0.5966} & 0.6164 & \textcolor{coreggreen}{0.6070} & 0.6054 & \textcolor{coregred}{0.6057} \\
 & Avg. & 0.5142 & \textcolor{coreggreen}{$\substack{\displaystyle 0.5085\\[-1pt]\scriptstyle \downarrow\,1.10\%}$} & 0.5441 & \textcolor{coreggreen}{$\substack{\displaystyle 0.5320\\[-1pt]\scriptstyle \downarrow\,2.22\%}$} & 0.5338 & \textcolor{coreggreen}{$\substack{\displaystyle 0.5193\\[-1pt]\scriptstyle \downarrow\,2.71\%}$} & 0.5541 & \textcolor{coreggreen}{$\substack{\displaystyle 0.5274\\[-1pt]\scriptstyle \downarrow\,4.82\%}$} & 0.5099 & \textcolor{coreggreen}{$\substack{\displaystyle 0.5059\\[-1pt]\scriptstyle \downarrow\,0.78\%}$} & 0.5721 & \textcolor{coreggreen}{$\substack{\displaystyle 0.5222\\[-1pt]\scriptstyle \downarrow\,8.73\%}$} & 0.5177 & \textcolor{coreggreen}{$\substack{\displaystyle 0.5135\\[-1pt]\scriptstyle \downarrow\,0.82\%}$} \\
\midrule
ETTh2 & 96 & 0.3273 & \textcolor{coreggreen}{0.3205} & 0.3548 & \textcolor{coreggreen}{0.3237} & 0.3386 & \textcolor{coreggreen}{0.3283} & 0.3616 & \textcolor{coreggreen}{0.3386} & 0.3121 & \textcolor{coreggreen}{0.3090} & 0.3875 & \textcolor{coreggreen}{0.3284} & 0.3160 & \textcolor{coreggreen}{0.3104} \\
 & 192 & 0.3742 & \textcolor{coreggreen}{0.3602} & 0.3867 & \textcolor{coreggreen}{0.3608} & 0.3761 & \textcolor{coreggreen}{0.3686} & 0.3974 & \textcolor{coreggreen}{0.3734} & 0.3494 & \textcolor{coreggreen}{0.3469} & 0.4008 & \textcolor{coreggreen}{0.3654} & 0.3535 & \textcolor{coreggreen}{0.3504} \\
 & 336 & 0.4072 & \textcolor{coreggreen}{0.3839} & 0.4154 & \textcolor{coreggreen}{0.3888} & 0.4130 & \textcolor{coreggreen}{0.3916} & 0.4477 & \textcolor{coreggreen}{0.4333} & 0.3780 & \textcolor{coreggreen}{0.3739} & 0.4193 & \textcolor{coreggreen}{0.3936} & 0.3821 & \textcolor{coreggreen}{0.3766} \\
 & 720 & 0.4867 & \textcolor{coreggreen}{0.4442} & 0.4834 & \textcolor{coreggreen}{0.4432} & 0.4493 & \textcolor{coreggreen}{0.4424} & 0.5088 & \textcolor{coreggreen}{0.4907} & 0.4315 & \textcolor{coreggreen}{0.4263} & 0.4654 & \textcolor{coreggreen}{0.4515} & 0.4312 & \textcolor{coreggreen}{0.4287} \\
 & Avg. & 0.3989 & \textcolor{coreggreen}{$\substack{\displaystyle 0.3772\\[-1pt]\scriptstyle \downarrow\,5.43\%}$} & 0.4101 & \textcolor{coreggreen}{$\substack{\displaystyle 0.3791\\[-1pt]\scriptstyle \downarrow\,7.55\%}$} & 0.3943 & \textcolor{coreggreen}{$\substack{\displaystyle 0.3827\\[-1pt]\scriptstyle \downarrow\,2.93\%}$} & 0.4289 & \textcolor{coreggreen}{$\substack{\displaystyle 0.4090\\[-1pt]\scriptstyle \downarrow\,4.62\%}$} & 0.3678 & \textcolor{coreggreen}{$\substack{\displaystyle 0.3640\\[-1pt]\scriptstyle \downarrow\,1.02\%}$} & 0.4182 & \textcolor{coreggreen}{$\substack{\displaystyle 0.3847\\[-1pt]\scriptstyle \downarrow\,8.02\%}$} & 0.3707 & \textcolor{coreggreen}{$\substack{\displaystyle 0.3665\\[-1pt]\scriptstyle \downarrow\,1.12\%}$} \\
\midrule
ETTm1 & 96 & 0.3732 & \textcolor{coreggreen}{0.3693} & 0.3860 & \textcolor{coreggreen}{0.3722} & 0.3875 & \textcolor{coreggreen}{0.3783} & 0.3929 & \textcolor{coreggreen}{0.3807} & 0.3655 & \textcolor{coreggreen}{0.3617} & 0.3811 & \textcolor{coreggreen}{0.3731} & 0.3661 & \textcolor{coreggreen}{0.3596} \\
 & 192 & 0.4034 & \textcolor{coreggreen}{0.3981} & 0.4085 & \textcolor{coreggreen}{0.4036} & 0.4229 & \textcolor{coreggreen}{0.4115} & 0.4314 & \textcolor{coreggreen}{0.4163} & 0.3989 & \textcolor{coreggreen}{0.3958} & 0.4102 & \textcolor{coreggreen}{0.4053} & 0.3990 & \textcolor{coreggreen}{0.3947} \\
 & 336 & 0.4317 & \textcolor{coreggreen}{0.4292} & 0.4351 & \textcolor{coreggreen}{0.4301} & 0.4494 & \textcolor{coreggreen}{0.4388} & 0.4586 & \textcolor{coreggreen}{0.4425} & 0.4318 & \textcolor{coreggreen}{0.4272} & 0.4395 & \textcolor{coreggreen}{0.4344} & 0.4311 & \textcolor{coreggreen}{0.4268} \\
 & 720 & 0.4689 & \textcolor{coreggreen}{0.4655} & 0.4725 & \textcolor{coreggreen}{0.4679} & 0.4855 & \textcolor{coreggreen}{0.4780} & 0.4855 & \textcolor{coreggreen}{0.4770} & 0.4693 & \textcolor{coreggreen}{0.4687} & 0.4799 & \textcolor{coreggreen}{0.4744} & 0.4697 & \textcolor{coreggreen}{0.4656} \\
 & Avg. & 0.4193 & \textcolor{coreggreen}{$\substack{\displaystyle 0.4155\\[-1pt]\scriptstyle \downarrow\,0.90\%}$} & 0.4255 & \textcolor{coreggreen}{$\substack{\displaystyle 0.4185\\[-1pt]\scriptstyle \downarrow\,1.66\%}$} & 0.4363 & \textcolor{coreggreen}{$\substack{\displaystyle 0.4267\\[-1pt]\scriptstyle \downarrow\,2.21\%}$} & 0.4421 & \textcolor{coreggreen}{$\substack{\displaystyle 0.4291\\[-1pt]\scriptstyle \downarrow\,2.94\%}$} & 0.4164 & \textcolor{coreggreen}{$\substack{\displaystyle 0.4134\\[-1pt]\scriptstyle \downarrow\,0.73\%}$} & 0.4277 & \textcolor{coreggreen}{$\substack{\displaystyle 0.4218\\[-1pt]\scriptstyle \downarrow\,1.37\%}$} & 0.4165 & \textcolor{coreggreen}{$\substack{\displaystyle 0.4117\\[-1pt]\scriptstyle \downarrow\,1.15\%}$} \\
\midrule
ETTm2 & 96 & 0.2508 & \textcolor{coreggreen}{0.2503} & 0.2597 & \textcolor{coreggreen}{0.2542} & 0.2686 & \textcolor{coreggreen}{0.2581} & 0.2665 & \textcolor{coreggreen}{0.2606} & 0.2438 & \textcolor{coreggreen}{0.2418} & 0.2582 & \textcolor{coreggreen}{0.2523} & 0.2429 & \textcolor{coreggreen}{0.2419} \\
 & 192 & 0.2805 & \textcolor{coreggreen}{0.2785} & 0.2819 & \textcolor{coreggreen}{0.2812} & 0.2972 & \textcolor{coreggreen}{0.2896} & 0.3016 & \textcolor{coreggreen}{0.2874} & 0.2729 & \textcolor{coreggreen}{0.2704} & 0.2893 & \textcolor{coreggreen}{0.2818} & 0.2693 & \textcolor{coregred}{0.2703} \\
 & 336 & 0.3100 & \textcolor{coreggreen}{0.3050} & 0.3303 & \textcolor{coreggreen}{0.3101} & 0.3178 & \textcolor{coreggreen}{0.3109} & 0.3246 & \textcolor{coreggreen}{0.3204} & 0.2978 & \textcolor{coreggreen}{0.2961} & 0.3110 & \textcolor{coreggreen}{0.3058} & 0.2976 & \textcolor{coreggreen}{0.2960} \\
 & 720 & 0.3521 & \textcolor{coreggreen}{0.3491} & 0.3598 & \textcolor{coreggreen}{0.3491} & 0.3684 & \textcolor{coreggreen}{0.3600} & 0.3703 & \textcolor{coreggreen}{0.3596} & 0.3391 & \textcolor{coreggreen}{0.3367} & 0.3487 & \textcolor{coreggreen}{0.3475} & 0.3409 & \textcolor{coreggreen}{0.3391} \\
 & Avg. & 0.2983 & \textcolor{coreggreen}{$\substack{\displaystyle 0.2957\\[-1pt]\scriptstyle \downarrow\,0.88\%}$} & 0.3079 & \textcolor{coreggreen}{$\substack{\displaystyle 0.2986\\[-1pt]\scriptstyle \downarrow\,3.01\%}$} & 0.3130 & \textcolor{coreggreen}{$\substack{\displaystyle 0.3047\\[-1pt]\scriptstyle \downarrow\,2.67\%}$} & 0.3157 & \textcolor{coreggreen}{$\substack{\displaystyle 0.3070\\[-1pt]\scriptstyle \downarrow\,2.76\%}$} & 0.2884 & \textcolor{coreggreen}{$\substack{\displaystyle 0.2862\\[-1pt]\scriptstyle \downarrow\,0.76\%}$} & 0.3018 & \textcolor{coreggreen}{$\substack{\displaystyle 0.2968\\[-1pt]\scriptstyle \downarrow\,1.65\%}$} & 0.2877 & \textcolor{coreggreen}{$\substack{\displaystyle 0.2868\\[-1pt]\scriptstyle \downarrow\,0.29\%}$} \\
\midrule
Weather & 96 & 0.2287 & \textcolor{coreggreen}{0.2112} & 0.2360 & \textcolor{coreggreen}{0.2082} & 0.2171 & \textcolor{coreggreen}{0.2128} & 0.2074 & \textcolor{coreggreen}{0.2056} & 0.1842 & \textcolor{coreggreen}{0.1831} & 0.2258 & \textcolor{coreggreen}{0.2129} & 0.1997 & \textcolor{coreggreen}{0.1895} \\
 & 192 & 0.2683 & \textcolor{coreggreen}{0.2545} & 0.2708 & \textcolor{coreggreen}{0.2538} & 0.2563 & \textcolor{coreggreen}{0.2543} & 0.2564 & \textcolor{coreggreen}{0.2545} & 0.2261 & \textcolor{coregred}{0.2263} & 0.2598 & \textcolor{coreggreen}{0.2541} & 0.2392 & \textcolor{coreggreen}{0.2316} \\
 & 336 & 0.3060 & \textcolor{coreggreen}{0.2916} & 0.3088 & \textcolor{coreggreen}{0.2924} & 0.2969 & \textcolor{coreggreen}{0.2940} & 0.2849 & \textcolor{coregred}{0.2858} & 0.2678 & \textcolor{coregred}{0.2683} & 0.2927 & \textcolor{coreggreen}{0.2913} & 0.2789 & \textcolor{coreggreen}{0.2738} \\
 & 720 & 0.3534 & \textcolor{coreggreen}{0.3416} & 0.3596 & \textcolor{coreggreen}{0.3443} & 0.3448 & \textcolor{coreggreen}{0.3400} & 0.3356 & \textcolor{coregred}{0.3361} & 0.3251 & \textcolor{coreggreen}{0.3244} & 0.3377 & \textcolor{coreggreen}{0.3352} & 0.3290 & \textcolor{coreggreen}{0.3253} \\
 & Avg. & 0.2891 & \textcolor{coreggreen}{$\substack{\displaystyle 0.2747\\[-1pt]\scriptstyle \downarrow\,4.97\%}$} & 0.2938 & \textcolor{coreggreen}{$\substack{\displaystyle 0.2747\\[-1pt]\scriptstyle \downarrow\,6.51\%}$} & 0.2788 & \textcolor{coreggreen}{$\substack{\displaystyle 0.2753\\[-1pt]\scriptstyle \downarrow\,1.26\%}$} & 0.2711 & \textcolor{coreggreen}{$\substack{\displaystyle 0.2705\\[-1pt]\scriptstyle \downarrow\,0.20\%}$} & 0.2508 & \textcolor{coreggreen}{$\substack{\displaystyle 0.2505\\[-1pt]\scriptstyle \downarrow\,0.11\%}$} & 0.2790 & \textcolor{coreggreen}{$\substack{\displaystyle 0.2734\\[-1pt]\scriptstyle \downarrow\,2.01\%}$} & 0.2617 & \textcolor{coreggreen}{$\substack{\displaystyle 0.2551\\[-1pt]\scriptstyle \downarrow\,2.54\%}$} \\
\midrule
Exchange & 96 & 0.3066 & \textcolor{coreggreen}{0.2421} & 0.9857 & \textcolor{coreggreen}{0.2800} & 0.2627 & \textcolor{coreggreen}{0.2509} & 0.2831 & \textcolor{coreggreen}{0.2715} & 0.2177 & \textcolor{coregred}{0.2215} & 0.3194 & \textcolor{coreggreen}{0.2731} & 0.2457 & \textcolor{coreggreen}{0.2386} \\
 & 192 & 0.4025 & \textcolor{coreggreen}{0.3318} & 0.4594 & \textcolor{coreggreen}{0.3508} & 0.3740 & \textcolor{coreggreen}{0.3546} & 0.4314 & \textcolor{coreggreen}{0.3837} & 0.3158 & \textcolor{coregred}{0.3168} & 0.3390 & \textcolor{coregred}{0.3421} & 0.3299 & \textcolor{coreggreen}{0.3285} \\
 & 336 & 0.5580 & \textcolor{coreggreen}{0.4187} & 0.5888 & \textcolor{coreggreen}{0.4488} & 0.4824 & \textcolor{coreggreen}{0.4570} & 0.5618 & \textcolor{coreggreen}{0.5240} & 0.4497 & \textcolor{coreggreen}{0.4411} & 0.4440 & \textcolor{coregred}{0.4519} & 0.4802 & \textcolor{coreggreen}{0.4414} \\
 & 720 & 0.9020 & \textcolor{coreggreen}{0.6122} & 1.0215 & \textcolor{coreggreen}{0.6662} & 0.8364 & \textcolor{coreggreen}{0.7842} & 0.9271 & \textcolor{coreggreen}{0.8398} & 0.8417 & \textcolor{coreggreen}{0.8017} & 0.7860 & \textcolor{coreggreen}{0.7831} & 0.7911 & \textcolor{coreggreen}{0.7669} \\
 & Avg. & 0.5423 & \textcolor{coreggreen}{$\substack{\displaystyle 0.4012\\[-1pt]\scriptstyle \downarrow\,26.02\%}$} & 0.7638 & \textcolor{coreggreen}{$\substack{\displaystyle 0.4364\\[-1pt]\scriptstyle \downarrow\,42.86\%}$} & 0.4888 & \textcolor{coreggreen}{$\substack{\displaystyle 0.4617\\[-1pt]\scriptstyle \downarrow\,5.56\%}$} & 0.5509 & \textcolor{coreggreen}{$\substack{\displaystyle 0.5048\\[-1pt]\scriptstyle \downarrow\,8.37\%}$} & 0.4562 & \textcolor{coreggreen}{$\substack{\displaystyle 0.4453\\[-1pt]\scriptstyle \downarrow\,2.40\%}$} & 0.4721 & \textcolor{coreggreen}{$\substack{\displaystyle 0.4626\\[-1pt]\scriptstyle \downarrow\,2.02\%}$} & 0.4617 & \textcolor{coreggreen}{$\substack{\displaystyle 0.4438\\[-1pt]\scriptstyle \downarrow\,3.88\%}$} \\
\midrule
Electricity & 96 & 0.2470 & \textcolor{coreggreen}{0.2284} & 0.3234 & \textcolor{coreggreen}{0.2665} & 0.2381 & \textcolor{coreggreen}{0.2283} & 0.2472 & \textcolor{coreggreen}{0.2305} & 0.2460 & \textcolor{coreggreen}{0.2280} & 0.2633 & \textcolor{coreggreen}{0.2287} & 0.2484 & \textcolor{coreggreen}{0.2287} \\
 & 192 & 0.2600 & \textcolor{coreggreen}{0.2432} & 0.2966 & \textcolor{coreggreen}{0.2641} & 0.2558 & \textcolor{coreggreen}{0.2418} & 0.2662 & \textcolor{coreggreen}{0.2470} & 0.2556 & \textcolor{coreggreen}{0.2424} & 0.2600 & \textcolor{coreggreen}{0.2428} & 0.2600 & \textcolor{coreggreen}{0.2429} \\
 & 336 & 0.2758 & \textcolor{coreggreen}{0.2598} & 0.3092 & \textcolor{coreggreen}{0.2799} & 0.2732 & \textcolor{coreggreen}{0.2561} & 0.2870 & \textcolor{coreggreen}{0.2657} & 0.2672 & \textcolor{coreggreen}{0.2588} & 0.2798 & \textcolor{coreggreen}{0.2588} & 0.2745 & \textcolor{coreggreen}{0.2592} \\
 & 720 & 0.7087 & \textcolor{coreggreen}{0.2908} & 0.7926 & \textcolor{coreggreen}{0.2912} & 0.3073 & \textcolor{coreggreen}{0.2844} & 0.8486 & \textcolor{coreggreen}{0.2911} & 0.7099 & \textcolor{coreggreen}{0.2907} & 0.8856 & \textcolor{coreggreen}{0.2914} & 0.3083 & \textcolor{coreggreen}{0.2900} \\
 & Avg. & 0.3729 & \textcolor{coreggreen}{$\substack{\displaystyle 0.2556\\[-1pt]\scriptstyle \downarrow\,31.46\%}$} & 0.4305 & \textcolor{coreggreen}{$\substack{\displaystyle 0.2754\\[-1pt]\scriptstyle \downarrow\,36.01\%}$} & 0.2686 & \textcolor{coreggreen}{$\substack{\displaystyle 0.2526\\[-1pt]\scriptstyle \downarrow\,5.94\%}$} & 0.4123 & \textcolor{coreggreen}{$\substack{\displaystyle 0.2586\\[-1pt]\scriptstyle \downarrow\,37.28\%}$} & 0.3697 & \textcolor{coreggreen}{$\substack{\displaystyle 0.2550\\[-1pt]\scriptstyle \downarrow\,31.03\%}$} & 0.4222 & \textcolor{coreggreen}{$\substack{\displaystyle 0.2554\\[-1pt]\scriptstyle \downarrow\,39.50\%}$} & 0.2728 & \textcolor{coreggreen}{$\substack{\displaystyle 0.2552\\[-1pt]\scriptstyle \downarrow\,6.44\%}$} \\
\midrule
PEMS04 & 96 & 0.3197 & \textcolor{coreggreen}{0.2546} & 0.3277 & \textcolor{coreggreen}{0.2545} & 0.2505 & \textcolor{coreggreen}{0.2402} & 0.2593 & \textcolor{coreggreen}{0.2404} & 0.2522 & \textcolor{coreggreen}{0.2360} & 0.4129 & \textcolor{coreggreen}{0.2524} & 0.3072 & \textcolor{coreggreen}{0.2510} \\
 & 192 & 0.3269 & \textcolor{coreggreen}{0.2469} & 0.3334 & \textcolor{coreggreen}{0.2473} & 0.2708 & \textcolor{coreggreen}{0.2427} & 0.2728 & \textcolor{coreggreen}{0.2432} & 0.2937 & \textcolor{coreggreen}{0.2481} & 0.4008 & \textcolor{coreggreen}{0.2482} & 0.3170 & \textcolor{coreggreen}{0.2446} \\
 & 336 & 0.3427 & \textcolor{coreggreen}{0.2495} & 0.3434 & \textcolor{coreggreen}{0.2495} & 0.2899 & \textcolor{coreggreen}{0.2509} & 0.2797 & \textcolor{coreggreen}{0.2479} & 0.3011 & \textcolor{coreggreen}{0.2512} & 0.4033 & \textcolor{coreggreen}{0.2520} & 0.3294 & \textcolor{coreggreen}{0.2492} \\
 & 720 & 0.3918 & \textcolor{coreggreen}{0.2685} & 0.3964 & \textcolor{coreggreen}{0.2692} & 0.3367 & \textcolor{coreggreen}{0.2689} & 0.3206 & \textcolor{coreggreen}{0.2678} & 0.2788 & \textcolor{coreggreen}{0.2582} & 0.4143 & \textcolor{coreggreen}{0.2719} & 0.3906 & \textcolor{coreggreen}{0.2737} \\
 & Avg. & 0.3453 & \textcolor{coreggreen}{$\substack{\displaystyle 0.2549\\[-1pt]\scriptstyle \downarrow\,26.17\%}$} & 0.3502 & \textcolor{coreggreen}{$\substack{\displaystyle 0.2551\\[-1pt]\scriptstyle \downarrow\,27.16\%}$} & 0.2870 & \textcolor{coreggreen}{$\substack{\displaystyle 0.2507\\[-1pt]\scriptstyle \downarrow\,12.64\%}$} & 0.2831 & \textcolor{coreggreen}{$\substack{\displaystyle 0.2498\\[-1pt]\scriptstyle \downarrow\,11.76\%}$} & 0.2815 & \textcolor{coreggreen}{$\substack{\displaystyle 0.2484\\[-1pt]\scriptstyle \downarrow\,11.76\%}$} & 0.4078 & \textcolor{coreggreen}{$\substack{\displaystyle 0.2561\\[-1pt]\scriptstyle \downarrow\,37.20\%}$} & 0.3360 & \textcolor{coreggreen}{$\substack{\displaystyle 0.2546\\[-1pt]\scriptstyle \downarrow\,24.23\%}$} \\
\midrule
PEMS08 & 96 & 0.3579 & \textcolor{coreggreen}{0.2700} & 0.3330 & \textcolor{coreggreen}{0.2650} & 0.2607 & \textcolor{coreggreen}{0.2513} & 0.2650 & \textcolor{coreggreen}{0.2512} & 0.3054 & \textcolor{coreggreen}{0.2690} & 0.4312 & \textcolor{coreggreen}{0.2615} & 0.3292 & \textcolor{coreggreen}{0.2647} \\
 & 192 & 0.3724 & \textcolor{coreggreen}{0.2759} & 0.2544 & \textcolor{coreggreen}{0.2475} & 0.2869 & \textcolor{coreggreen}{0.2653} & 0.2772 & \textcolor{coreggreen}{0.2613} & 0.3221 & \textcolor{coreggreen}{0.2761} & 0.4005 & \textcolor{coreggreen}{0.2752} & 0.3505 & \textcolor{coreggreen}{0.2725} \\
 & 336 & 0.3915 & \textcolor{coreggreen}{0.2811} & 0.2604 & \textcolor{coreggreen}{0.2566} & 0.3115 & \textcolor{coreggreen}{0.2840} & 0.3109 & \textcolor{coreggreen}{0.2792} & 0.3341 & \textcolor{coreggreen}{0.2817} & 0.4063 & \textcolor{coreggreen}{0.2823} & 0.3637 & \textcolor{coreggreen}{0.2767} \\
 & 720 & 0.4401 & \textcolor{coreggreen}{0.3078} & 0.2824 & \textcolor{coreggreen}{0.2791} & 0.3655 & \textcolor{coreggreen}{0.3009} & 0.3605 & \textcolor{coreggreen}{0.3042} & 0.3533 & \textcolor{coreggreen}{0.3070} & 0.4561 & \textcolor{coreggreen}{0.3080} & 0.4149 & \textcolor{coreggreen}{0.3048} \\
 & Avg. & 0.3905 & \textcolor{coreggreen}{$\substack{\displaystyle 0.2837\\[-1pt]\scriptstyle \downarrow\,27.34\%}$} & 0.2826 & \textcolor{coreggreen}{$\substack{\displaystyle 0.2620\\[-1pt]\scriptstyle \downarrow\,7.27\%}$} & 0.3062 & \textcolor{coreggreen}{$\substack{\displaystyle 0.2754\\[-1pt]\scriptstyle \downarrow\,10.05\%}$} & 0.3034 & \textcolor{coreggreen}{$\substack{\displaystyle 0.2740\\[-1pt]\scriptstyle \downarrow\,9.69\%}$} & 0.3287 & \textcolor{coreggreen}{$\substack{\displaystyle 0.2835\\[-1pt]\scriptstyle \downarrow\,13.77\%}$} & 0.4235 & \textcolor{coreggreen}{$\substack{\displaystyle 0.2818\\[-1pt]\scriptstyle \downarrow\,33.47\%}$} & 0.3646 & \textcolor{coreggreen}{$\substack{\displaystyle 0.2797\\[-1pt]\scriptstyle \downarrow\,23.28\%}$} \\
\midrule
Solar & 96 & 0.2550 & \textcolor{coreggreen}{0.2220} & 0.2601 & \textcolor{coreggreen}{0.2374} & 0.2360 & \textcolor{coreggreen}{0.2203} & 0.2281 & \textcolor{coreggreen}{0.2206} & 0.2131 & \textcolor{coreggreen}{0.2002} & 0.2557 & \textcolor{coreggreen}{0.2198} & 0.2359 & \textcolor{coreggreen}{0.1997} \\
 & 192 & 0.2704 & \textcolor{coreggreen}{0.2298} & 0.2451 & \textcolor{coreggreen}{0.2443} & 0.2607 & \textcolor{coreggreen}{0.2310} & 0.2475 & \textcolor{coreggreen}{0.2383} & 0.2229 & \textcolor{coreggreen}{0.2100} & 0.2714 & \textcolor{coreggreen}{0.2307} & 0.2386 & \textcolor{coreggreen}{0.2108} \\
 & 336 & 0.2836 & \textcolor{coreggreen}{0.2397} & 0.2652 & \textcolor{coreggreen}{0.2635} & 0.2762 & \textcolor{coreggreen}{0.2381} & 0.2681 & \textcolor{coreggreen}{0.2595} & 0.2274 & \textcolor{coreggreen}{0.2161} & 0.2576 & \textcolor{coreggreen}{0.2402} & 0.2507 & \textcolor{coreggreen}{0.2166} \\
 & 720 & 0.2899 & \textcolor{coreggreen}{0.2464} & 0.2691 & \textcolor{coreggreen}{0.2606} & 0.2875 & \textcolor{coreggreen}{0.2464} & 0.2581 & \textcolor{coreggreen}{0.2481} & 0.2217 & \textcolor{coreggreen}{0.2215} & 0.2632 & \textcolor{coreggreen}{0.2469} & 0.2558 & \textcolor{coreggreen}{0.2189} \\
 & Avg. & 0.2747 & \textcolor{coreggreen}{$\substack{\displaystyle 0.2345\\[-1pt]\scriptstyle \downarrow\,14.64\%}$} & 0.2599 & \textcolor{coreggreen}{$\substack{\displaystyle 0.2515\\[-1pt]\scriptstyle \downarrow\,3.23\%}$} & 0.2651 & \textcolor{coreggreen}{$\substack{\displaystyle 0.2339\\[-1pt]\scriptstyle \downarrow\,11.74\%}$} & 0.2505 & \textcolor{coreggreen}{$\substack{\displaystyle 0.2416\\[-1pt]\scriptstyle \downarrow\,3.53\%}$} & 0.2213 & \textcolor{coreggreen}{$\substack{\displaystyle 0.2120\\[-1pt]\scriptstyle \downarrow\,4.20\%}$} & 0.2620 & \textcolor{coreggreen}{$\substack{\displaystyle 0.2344\\[-1pt]\scriptstyle \downarrow\,10.53\%}$} & 0.2453 & \textcolor{coreggreen}{$\substack{\displaystyle 0.2115\\[-1pt]\scriptstyle \downarrow\,13.77\%}$} \\
\bottomrule
\end{tabular}
}
\end{table}

Tables~\ref{tab:complete-mse-results} and~\ref{tab:complete-mae-results} show how CoReG's gains vary across Backbones, datasets, and forecasting horizons.

\FloatBarrier

\subsection{Complete Ablation Results}

This section evaluates the independent capability and complementarity of the two retrieval geometries, the construction of RoleGeo, temporal alignment, and path-specific readout on DLinear. The experiments cover ETTm1, Weather, Exchange, and PEMS08. Each Dataset $\times$ Horizon cell uses the same frozen Anchor checkpoint for all variants; all variants share data splits, forecasting horizons, random seed $2027$, history length $720$, candidate-retrieval constraints, and evaluation implementation.

\paragraph{Backbone, single-view retrieval, and retrieval-only prediction.} Raw Backbone provides the original predictor reference. Retrieval-only CoReG averages the two retrieval predictions before readout. Same-channel Retrieval retrieves from the target variable's own historical memory and fuses the retrieved prediction with the Backbone output.

\paragraph{TimeGeo and RoleGeo.} TimeGeo Only uses the multi-scale temporal geometry and one GeoRead, while RoleGeo Only uses the stable relations and time-aligned peer responses defining the role geometry. Together with FULL, these variants present the individual capability and complementarity of the two geometries.

\paragraph{Temporal alignment and stable relations.} w/ Shifted Peer Responses replaces time-aligned peer responses with shifted responses, while w/o Stable Relations sets the relation matrix to zero. These variants correspond to the temporal-alignment and stable-relation designs.

\paragraph{Independent readouts.} w/ Shared Readout shares readout parameters across the two views, enabling comparison with path-specific readouts.

\begin{table*}[p]
\centering
\caption{Complete ablation MSE and MAE results for DLinear on ETTm1, Weather, Exchange, and PEMS08. Green indicates an error lower than FULL; red indicates an error equal to or higher than FULL. Avg. is the arithmetic mean across four horizons. For each horizon, the rightmost columns average relative changes from FULL across the four datasets; the Avg. row averages the four dataset-level Avg. changes. Percentages use the unrounded source values.}
\label{tab:ablation-dlinear}
\scriptsize
\setlength{\tabcolsep}{2pt}
\renewcommand{\arraystretch}{0.88}
\resizebox{\textwidth}{!}{%
\begin{tabular}{@{}ll*{10}{c}@{}}
\toprule
Variant & Horizon & \multicolumn{2}{c}{ETTm1} & \multicolumn{2}{c}{Weather} & \multicolumn{2}{c}{Exchange} & \multicolumn{2}{c}{PEMS08} & \multicolumn{2}{c}{Avg. Relative Change} \\\\
\cmidrule(lr){3-4}\cmidrule(lr){5-6}\cmidrule(lr){7-8}\cmidrule(lr){9-10}\cmidrule(lr){11-12}
 &  & MSE & MAE & MSE & MAE & MSE & MAE & MSE & MAE & $\Delta$MSE & $\Delta$MAE \\\\
\midrule
\multirow{5}{*}{FULL} & 96 & 0.3132 & 0.3693 & 0.1565 & 0.2112 & 0.1051 & 0.2421 & 0.2399 & 0.2700 & -- & -- \\
 & 192 & 0.3563 & 0.3981 & 0.2007 & 0.2545 & 0.1937 & 0.3318 & 0.2861 & 0.2759 & -- & -- \\
 & 336 & 0.4027 & 0.4292 & 0.2468 & 0.2916 & 0.2931 & 0.4187 & 0.3018 & 0.2811 & -- & -- \\
 & 720 & 0.4518 & 0.4655 & 0.3089 & 0.3416 & 0.5797 & 0.6122 & 0.3331 & 0.3078 & -- & -- \\
\cmidrule(lr){2-12}
 & Avg. & 0.3810 & 0.4155 & 0.2282 & 0.2747 & 0.2929 & 0.4012 & 0.2902 & 0.2837 & -- & -- \\
\midrule
\multirow{5}{*}{Raw Backbone} & 96 & \textcolor{coregred}{0.3274} & \textcolor{coregred}{0.3732} & \textcolor{coregred}{0.1688} & \textcolor{coregred}{0.2287} & \textcolor{coregred}{0.1559} & \textcolor{coregred}{0.3066} & \textcolor{coregred}{0.3656} & \textcolor{coregred}{0.3579} & \textcolor{coregred}{$\uparrow\,28.30\%$} & \textcolor{coregred}{$\uparrow\,17.14\%$} \\
 & 192 & \textcolor{coregred}{0.3760} & \textcolor{coregred}{0.4034} & \textcolor{coregred}{0.2116} & \textcolor{coregred}{0.2683} & \textcolor{coregred}{0.2700} & \textcolor{coregred}{0.4025} & \textcolor{coregred}{0.3967} & \textcolor{coregred}{0.3724} & \textcolor{coregred}{$\uparrow\,22.26\%$} & \textcolor{coregred}{$\uparrow\,15.75\%$} \\
 & 336 & \textcolor{coregred}{0.4181} & \textcolor{coregred}{0.4317} & \textcolor{coregred}{0.2563} & \textcolor{coregred}{0.3060} & \textcolor{coregred}{0.5119} & \textcolor{coregred}{0.5580} & \textcolor{coregred}{0.4219} & \textcolor{coregred}{0.3915} & \textcolor{coregred}{$\uparrow\,30.54\%$} & \textcolor{coregred}{$\uparrow\,19.51\%$} \\
 & 720 & \textcolor{coregred}{0.4639} & \textcolor{coregred}{0.4689} & \textcolor{coregred}{0.3152} & \textcolor{coregred}{0.3534} & \textcolor{coregred}{1.3767} & \textcolor{coregred}{0.9020} & \textcolor{coregred}{0.4844} & \textcolor{coregred}{0.4401} & \textcolor{coregred}{$\uparrow\,46.91\%$} & \textcolor{coregred}{$\uparrow\,23.63\%$} \\
\cmidrule(lr){2-12}
 & Avg. & \textcolor{coregred}{0.3964} & \textcolor{coregred}{0.4193} & \textcolor{coregred}{0.2380} & \textcolor{coregred}{0.2891} & \textcolor{coregred}{0.5786} & \textcolor{coregred}{0.5423} & \textcolor{coregred}{0.4172} & \textcolor{coregred}{0.3905} & \textcolor{coregred}{$\uparrow\,37.40\%$} & \textcolor{coregred}{$\uparrow\,19.73\%$} \\
\midrule
\multirow{5}{*}{Retrieval-only CoReG} & 96 & \textcolor{coregred}{0.4317} & \textcolor{coregred}{0.4634} & \textcolor{coregred}{0.2752} & \textcolor{coregred}{0.3167} & \textcolor{coregred}{0.6092} & \textcolor{coregred}{0.6008} & \textcolor{coregred}{1.1129} & \textcolor{coregred}{0.8234} & \textcolor{coregred}{$\uparrow\,239.35\%$} & \textcolor{coregred}{$\uparrow\,107.14\%$} \\
 & 192 & \textcolor{coregred}{0.4527} & \textcolor{coregred}{0.4761} & \textcolor{coregred}{0.2907} & \textcolor{coregred}{0.3253} & \textcolor{coregred}{0.7302} & \textcolor{coregred}{0.6617} & \textcolor{coregred}{0.5848} & \textcolor{coregred}{0.5323} & \textcolor{coregred}{$\uparrow\,113.33\%$} & \textcolor{coregred}{$\uparrow\,59.94\%$} \\
 & 336 & \textcolor{coregred}{0.4798} & \textcolor{coregred}{0.4934} & \textcolor{coregred}{0.3122} & \textcolor{coregred}{0.3378} & \textcolor{coregred}{0.9278} & \textcolor{coregred}{0.7482} & \textcolor{coregred}{0.4046} & \textcolor{coregred}{0.3816} & \textcolor{coregred}{$\uparrow\,74.07\%$} & \textcolor{coregred}{$\uparrow\,36.31\%$} \\
 & 720 & \textcolor{coregred}{0.5131} & \textcolor{coregred}{0.5169} & \textcolor{coregred}{0.3508} & \textcolor{coregred}{0.3642} & \textcolor{coregred}{1.5694} & \textcolor{coregred}{0.9294} & \textcolor{coregred}{0.4302} & \textcolor{coregred}{0.4023} & \textcolor{coregred}{$\uparrow\,56.76\%$} & \textcolor{coregred}{$\uparrow\,25.05\%$} \\
\cmidrule(lr){2-12}
 & Avg. & \textcolor{coregred}{0.4693} & \textcolor{coregred}{0.4874} & \textcolor{coregred}{0.3072} & \textcolor{coregred}{0.3360} & \textcolor{coregred}{0.9592} & \textcolor{coregred}{0.7350} & \textcolor{coregred}{0.6331} & \textcolor{coregred}{0.5349} & \textcolor{coregred}{$\uparrow\,100.86\%$} & \textcolor{coregred}{$\uparrow\,52.84\%$} \\
\midrule
\multirow{5}{*}{Same-channel Retrieval} & 96 & \textcolor{coregred}{0.3147} & \textcolor{coregred}{0.3699} & \textcolor{coregred}{0.1584} & \textcolor{coregred}{0.2133} & \textcolor{coregred}{0.1142} & \textcolor{coregred}{0.2529} & \textcolor{coregred}{0.2419} & \textcolor{coregred}{0.2719} & \textcolor{coregred}{$\uparrow\,2.79\%$} & \textcolor{coregred}{$\uparrow\,1.58\%$} \\
 & 192 & \textcolor{coregred}{0.3582} & \textcolor{coregred}{0.4002} & \textcolor{coregred}{0.2054} & \textcolor{coregred}{0.2590} & \textcolor{coregred}{0.1976} & \textcolor{coregred}{0.3337} & \textcolor{coregred}{0.2867} & \textcolor{coregred}{0.2786} & \textcolor{coregred}{$\uparrow\,1.26\%$} & \textcolor{coregred}{$\uparrow\,0.96\%$} \\
 & 336 & \textcolor{coregred}{0.4045} & \textcolor{coregred}{0.4309} & \textcolor{coregred}{0.2489} & \textcolor{coregred}{0.2930} & \textcolor{coreggreen}{0.2921} & \textcolor{coreggreen}{0.4181} & \textcolor{coregred}{0.3070} & \textcolor{coregred}{0.2831} & \textcolor{coregred}{$\uparrow\,0.67\%$} & \textcolor{coregred}{$\uparrow\,0.37\%$} \\
 & 720 & \textcolor{coregred}{0.4542} & \textcolor{coregred}{0.4668} & \textcolor{coregred}{0.3108} & \textcolor{coregred}{0.3424} & \textcolor{coregred}{0.6116} & \textcolor{coregred}{0.6262} & \textcolor{coregred}{0.3368} & \textcolor{coregred}{0.3096} & \textcolor{coregred}{$\uparrow\,1.94\%$} & \textcolor{coregred}{$\uparrow\,0.84\%$} \\
\cmidrule(lr){2-12}
 & Avg. & \textcolor{coregred}{0.3829} & \textcolor{coregred}{0.4169} & \textcolor{coregred}{0.2308} & \textcolor{coregred}{0.2769} & \textcolor{coregred}{0.3039} & \textcolor{coregred}{0.4077} & \textcolor{coregred}{0.2931} & \textcolor{coregred}{0.2858} & \textcolor{coregred}{$\uparrow\,1.59\%$} & \textcolor{coregred}{$\uparrow\,0.88\%$} \\
\midrule
\multirow{5}{*}{TimeGeo Only} & 96 & \textcolor{coregred}{0.3185} & \textcolor{coregred}{0.3733} & \textcolor{coregred}{0.1608} & \textcolor{coregred}{0.2151} & \textcolor{coregred}{0.1095} & \textcolor{coregred}{0.2467} & \textcolor{coregred}{0.2473} & \textcolor{coregred}{0.2730} & \textcolor{coregred}{$\uparrow\,2.92\%$} & \textcolor{coregred}{$\uparrow\,1.48\%$} \\
 & 192 & \textcolor{coregred}{0.3607} & \textcolor{coregred}{0.4003} & \textcolor{coregred}{0.2031} & \textcolor{coregred}{0.2568} & \textcolor{coreggreen}{0.1907} & \textcolor{coreggreen}{0.3296} & \textcolor{coregred}{0.2939} & \textcolor{coregred}{0.2778} & \textcolor{coregred}{$\uparrow\,0.90\%$} & \textcolor{coregred}{$\uparrow\,0.37\%$} \\
 & 336 & \textcolor{coregred}{0.4031} & \textcolor{coreggreen}{0.4289} & \textcolor{coregred}{0.2479} & \textcolor{coregred}{0.2922} & \textcolor{coregred}{0.2963} & \textcolor{coregred}{0.4220} & \textcolor{coregred}{0.3088} & \textcolor{coregred}{0.2839} & \textcolor{coregred}{$\uparrow\,0.99\%$} & \textcolor{coregred}{$\uparrow\,0.48\%$} \\
 & 720 & \textcolor{coregred}{0.4536} & \textcolor{coregred}{0.4663} & \textcolor{coreggreen}{0.3069} & \textcolor{coreggreen}{0.3397} & \textcolor{coregred}{0.5825} & \textcolor{coregred}{0.6130} & \textcolor{coregred}{0.3372} & \textcolor{coregred}{0.3105} & \textcolor{coregred}{$\uparrow\,0.36\%$} & \textcolor{coregred}{$\uparrow\,0.16\%$} \\
\cmidrule(lr){2-12}
 & Avg. & \textcolor{coregred}{0.3840} & \textcolor{coregred}{0.4172} & \textcolor{coregred}{0.2297} & \textcolor{coregred}{0.2760} & \textcolor{coregred}{0.2947} & \textcolor{coregred}{0.4028} & \textcolor{coregred}{0.2968} & \textcolor{coregred}{0.2863} & \textcolor{coregred}{$\uparrow\,1.08\%$} & \textcolor{coregred}{$\uparrow\,0.54\%$} \\
\midrule
\multirow{5}{*}{RoleGeo Only} & 96 & \textcolor{coregred}{0.3153} & \textcolor{coregred}{0.3703} & \textcolor{coregred}{0.1582} & \textcolor{coregred}{0.2134} & \textcolor{coreggreen}{0.1031} & \textcolor{coreggreen}{0.2400} & \textcolor{coreggreen}{0.2388} & \textcolor{coregred}{0.2723} & \textcolor{coreggreen}{$\downarrow\,0.15\%$} & \textcolor{coregred}{$\uparrow\,0.33\%$} \\
 & 192 & \textcolor{coregred}{0.3581} & \textcolor{coregred}{0.3997} & \textcolor{coregred}{0.2040} & \textcolor{coregred}{0.2581} & \textcolor{coregred}{0.1996} & \textcolor{coregred}{0.3366} & \textcolor{coreggreen}{0.2854} & \textcolor{coregred}{0.2793} & \textcolor{coregred}{$\uparrow\,1.25\%$} & \textcolor{coregred}{$\uparrow\,1.12\%$} \\
 & 336 & \textcolor{coregred}{0.4051} & \textcolor{coregred}{0.4309} & \textcolor{coregred}{0.2505} & \textcolor{coregred}{0.2946} & \textcolor{coregred}{0.3183} & \textcolor{coregred}{0.4277} & \textcolor{coregred}{0.3032} & \textcolor{coregred}{0.2838} & \textcolor{coregred}{$\uparrow\,2.79\%$} & \textcolor{coregred}{$\uparrow\,1.13\%$} \\
 & 720 & \textcolor{coregred}{0.4535} & \textcolor{coregred}{0.4664} & \textcolor{coregred}{0.3092} & \textcolor{coregred}{0.3440} & \textcolor{coregred}{0.5819} & \textcolor{coregred}{0.6129} & \textcolor{coregred}{0.3394} & \textcolor{coregred}{0.3115} & \textcolor{coregred}{$\uparrow\,0.69\%$} & \textcolor{coregred}{$\uparrow\,0.56\%$} \\
\cmidrule(lr){2-12}
 & Avg. & \textcolor{coregred}{0.3830} & \textcolor{coregred}{0.4168} & \textcolor{coregred}{0.2305} & \textcolor{coregred}{0.2775} & \textcolor{coregred}{0.3007} & \textcolor{coregred}{0.4043} & \textcolor{coregred}{0.2917} & \textcolor{coregred}{0.2867} & \textcolor{coregred}{$\uparrow\,1.18\%$} & \textcolor{coregred}{$\uparrow\,0.79\%$} \\
\midrule
\multirow{5}{*}{w/ Shifted Peer Responses} & 96 & \textcolor{coreggreen}{0.3125} & \textcolor{coreggreen}{0.3690} & \textcolor{coregred}{0.1576} & \textcolor{coregred}{0.2128} & \textcolor{coregred}{0.1071} & \textcolor{coregred}{0.2440} & \textcolor{coregred}{0.2413} & \textcolor{coregred}{0.2700} & \textcolor{coregred}{$\uparrow\,0.75\%$} & \textcolor{coregred}{$\uparrow\,0.37\%$} \\
 & 192 & \textcolor{coreggreen}{0.3559} & \textcolor{coreggreen}{0.3978} & \textcolor{coreggreen}{0.2007} & \textcolor{coreggreen}{0.2544} & \textcolor{coreggreen}{0.1933} & \textcolor{coregred}{0.3318} & \textcolor{coreggreen}{0.2817} & \textcolor{coreggreen}{0.2753} & \textcolor{coreggreen}{$\downarrow\,0.47\%$} & \textcolor{coreggreen}{$\downarrow\,0.09\%$} \\
 & 336 & \textcolor{coregred}{0.4029} & \textcolor{coregred}{0.4293} & \textcolor{coregred}{0.3097} & \textcolor{coregred}{0.3392} & \textcolor{coregred}{0.2946} & \textcolor{coregred}{0.4200} & \textcolor{coregred}{0.3041} & \textcolor{coregred}{0.2813} & \textcolor{coregred}{$\uparrow\,6.70\%$} & \textcolor{coregred}{$\uparrow\,4.18\%$} \\
 & 720 & \textcolor{coreggreen}{0.4516} & \textcolor{coreggreen}{0.4654} & \textcolor{coreggreen}{0.3084} & \textcolor{coreggreen}{0.3409} & \textcolor{coregred}{0.5816} & \textcolor{coregred}{0.6138} & \textcolor{coreggreen}{0.3326} & \textcolor{coreggreen}{0.3077} & \textcolor{coreggreen}{$\downarrow\,0.01\%$} & \textcolor{coregred}{$\uparrow\,0.00\%$} \\
\cmidrule(lr){2-12}
 & Avg. & \textcolor{coreggreen}{0.3807} & \textcolor{coreggreen}{0.4154} & \textcolor{coregred}{0.2441} & \textcolor{coregred}{0.2868} & \textcolor{coregred}{0.2942} & \textcolor{coregred}{0.4024} & \textcolor{coreggreen}{0.2899} & \textcolor{coreggreen}{0.2836} & \textcolor{coregred}{$\uparrow\,1.80\%$} & \textcolor{coregred}{$\uparrow\,1.15\%$} \\
\midrule
\multirow{5}{*}{w/o Stable Relations} & 96 & \textcolor{coregred}{0.3136} & \textcolor{coregred}{0.3695} & \textcolor{coregred}{0.1583} & \textcolor{coregred}{0.2132} & \textcolor{coregred}{0.1133} & \textcolor{coregred}{0.2518} & \textcolor{coregred}{0.2430} & \textcolor{coregred}{0.2709} & \textcolor{coregred}{$\uparrow\,2.59\%$} & \textcolor{coregred}{$\uparrow\,1.34\%$} \\
 & 192 & \textcolor{coregred}{0.3569} & \textcolor{coregred}{0.3984} & \textcolor{coregred}{0.2018} & \textcolor{coregred}{0.2554} & \textcolor{coregred}{0.1939} & \textcolor{coreggreen}{0.3314} & \textcolor{coregred}{0.2889} & \textcolor{coregred}{0.2773} & \textcolor{coregred}{$\uparrow\,0.45\%$} & \textcolor{coregred}{$\uparrow\,0.20\%$} \\
 & 336 & \textcolor{coregred}{0.4031} & \textcolor{coregred}{0.4295} & \textcolor{coreggreen}{0.2466} & \textcolor{coreggreen}{0.2915} & \textcolor{coregred}{0.2941} & \textcolor{coregred}{0.4200} & \textcolor{coregred}{0.3072} & \textcolor{coregred}{0.2829} & \textcolor{coregred}{$\uparrow\,0.53\%$} & \textcolor{coregred}{$\uparrow\,0.24\%$} \\
 & 720 & \textcolor{coregred}{0.4528} & \textcolor{coregred}{0.4659} & \textcolor{coreggreen}{0.3085} & \textcolor{coreggreen}{0.3409} & \textcolor{coregred}{0.5961} & \textcolor{coregred}{0.6193} & \textcolor{coregred}{0.3363} & \textcolor{coregred}{0.3095} & \textcolor{coregred}{$\uparrow\,0.97\%$} & \textcolor{coregred}{$\uparrow\,0.39\%$} \\
\cmidrule(lr){2-12}
 & Avg. & \textcolor{coregred}{0.3816} & \textcolor{coregred}{0.4158} & \textcolor{coregred}{0.2288} & \textcolor{coregred}{0.2752} & \textcolor{coregred}{0.2993} & \textcolor{coregred}{0.4056} & \textcolor{coregred}{0.2938} & \textcolor{coregred}{0.2851} & \textcolor{coregred}{$\uparrow\,0.96\%$} & \textcolor{coregred}{$\uparrow\,0.47\%$} \\
\midrule
\multirow{5}{*}{w/ Shared Readout} & 96 & \textcolor{coregred}{0.3141} & \textcolor{coregred}{0.3699} & \textcolor{coregred}{0.1579} & \textcolor{coregred}{0.2128} & \textcolor{coregred}{0.1051} & \textcolor{coregred}{0.2421} & \textcolor{coregred}{0.2406} & \textcolor{coregred}{0.2709} & \textcolor{coregred}{$\uparrow\,0.37\%$} & \textcolor{coregred}{$\uparrow\,0.32\%$} \\
 & 192 & \textcolor{coregred}{0.3570} & \textcolor{coregred}{0.3985} & \textcolor{coregred}{0.2016} & \textcolor{coregred}{0.2556} & \textcolor{coregred}{0.1942} & \textcolor{coregred}{0.3325} & \textcolor{coregred}{0.2877} & \textcolor{coregred}{0.2765} & \textcolor{coregred}{$\uparrow\,0.36\%$} & \textcolor{coregred}{$\uparrow\,0.23\%$} \\
 & 336 & \textcolor{coregred}{0.4029} & \textcolor{coregred}{0.4294} & \textcolor{coregred}{0.2473} & \textcolor{coregred}{0.2922} & \textcolor{coregred}{0.2932} & \textcolor{coregred}{0.4188} & \textcolor{coregred}{0.3022} & \textcolor{coregred}{0.2811} & \textcolor{coregred}{$\uparrow\,0.11\%$} & \textcolor{coregred}{$\uparrow\,0.06\%$} \\
 & 720 & \textcolor{coregred}{0.4519} & \textcolor{coregred}{0.4655} & \textcolor{coreggreen}{0.3081} & \textcolor{coreggreen}{0.3414} & \textcolor{coregred}{0.5806} & \textcolor{coregred}{0.6126} & \textcolor{coregred}{0.3332} & \textcolor{coregred}{0.3079} & \textcolor{coreggreen}{$\downarrow\,0.01\%$} & \textcolor{coregred}{$\uparrow\,0.01\%$} \\
\cmidrule(lr){2-12}
 & Avg. & \textcolor{coregred}{0.3815} & \textcolor{coregred}{0.4158} & \textcolor{coregred}{0.2287} & \textcolor{coregred}{0.2755} & \textcolor{coregred}{0.2933} & \textcolor{coregred}{0.4015} & \textcolor{coregred}{0.2909} & \textcolor{coregred}{0.2841} & \textcolor{coregred}{$\uparrow\,0.18\%$} & \textcolor{coregred}{$\uparrow\,0.14\%$} \\
\midrule
\bottomrule
\end{tabular}}
\end{table*}

\FloatBarrier

Joint single-retriever comparisons examine the combination of temporal shape and system role in one retrieval space. Joint-CM uses one encoder supervised by future shape and role prediction, selects neighbors in a shared space, and forms one retrieval forecast. Joint-CM-Large uses the same joint encoder, increasing the per-variable memory from 1000 to 2000 and Top-$K$ from 50 to 200. Concat concatenates pretrained temporal-band and role keys before selecting neighbors, using memory size 1000 and Top-$K$ 50. FULL performs Top-50 retrieval separately for each of the three temporal bands and the role path, for a sum of 200 nominal Top-$K$ selections.

All variants use their paired DLinear Anchor; common training and evaluation protocols are described in Appendix~\ref{app:settings}. FULL and Anchor use historical paired runs, while the single-retriever variants use the corresponding frozen checkpoints. Table~\ref{tab:joint-capacity-details} counts added module parameters excluding the shared Anchor; Table~\ref{tab:joint-detailed-results} reports results across seven datasets and forecast horizons.

\begin{table}[htbp]
\centering
\caption{Added parameter counts for FULL and the joint single-retriever variants at different forecast horizons. $\Delta$ denotes the relative parameter-count change from FULL.}
\label{tab:joint-capacity-details}
\small
\setlength{\tabcolsep}{4pt}
\begin{tabular}{@{}rrrrrrr@{}}
\toprule
Horizon & FULL & Joint-CM & $\Delta$ & Joint-CM-Large & $\Delta$ & Concat \\
\midrule
96 & 2,947,429 & 2,946,915 & $-0.01744\%$ & 2,946,948 & $-0.01632\%$ & 1,520,771 \\
192 & 3,525,445 & 3,524,643 & $-0.02275\%$ & 3,524,676 & $-0.02181\%$ & 1,809,731 \\
336 & 4,392,469 & 4,391,235 & $-0.02809\%$ & 4,391,268 & $-0.02734\%$ & 2,243,171 \\
720 & 6,704,533 & 6,702,147 & $-0.03559\%$ & 6,702,180 & $-0.03510\%$ & 3,399,011 \\
\bottomrule
\end{tabular}
\end{table}

\FloatBarrier

\begin{table*}[t]
\centering
\caption{Complete paired MSE and MAE results for FULL and the joint single-retriever variants with DLinear. Each variant reports the four forecast horizons and their mean error, Avg. Green and red indicate errors below and not below FULL, respectively; colors use unrounded values.}
\label{tab:joint-detailed-results}
\scriptsize
\setlength{\tabcolsep}{2pt}
\renewcommand{\arraystretch}{1.03}
\resizebox{\textwidth}{!}{%
\begin{tabular}{@{}ll*{14}{c}@{}}
\toprule
Variant & Horizon & \multicolumn{2}{c}{ETTh1} & \multicolumn{2}{c}{ETTh2} & \multicolumn{2}{c}{ETTm1} & \multicolumn{2}{c}{ETTm2} & \multicolumn{2}{c}{Weather} & \multicolumn{2}{c}{Exchange} & \multicolumn{2}{c}{PEMS08} \\
\cmidrule(lr){3-4}\cmidrule(lr){5-6}\cmidrule(lr){7-8}\cmidrule(lr){9-10}\cmidrule(lr){11-12}\cmidrule(lr){13-14}\cmidrule(lr){15-16}
 & & MSE & MAE & MSE & MAE & MSE & MAE & MSE & MAE & MSE & MAE & MSE & MAE & MSE & MAE \\
\midrule
FULL & 96 & 0.4223 & 0.4518 & 0.2232 & 0.3205 & 0.3132 & 0.3693 & 0.1462 & 0.2503 & 0.1565 & 0.2112 & 0.1051 & 0.2421 & 0.2399 & 0.2700 \\
 & 192 & 0.4628 & 0.4809 & 0.2723 & 0.3602 & 0.3563 & 0.3981 & 0.1781 & 0.2785 & 0.2007 & 0.2545 & 0.1937 & 0.3318 & 0.2861 & 0.2759 \\
 & 336 & 0.5067 & 0.5149 & 0.2969 & 0.3839 & 0.4027 & 0.4292 & 0.2101 & 0.3050 & 0.2468 & 0.2916 & 0.2931 & 0.4187 & 0.3018 & 0.2811 \\
 & 720 & 0.6163 & 0.5864 & 0.3804 & 0.4442 & 0.4518 & 0.4655 & 0.2698 & 0.3491 & 0.3089 & 0.3416 & 0.5797 & 0.6122 & 0.3331 & 0.3078 \\
 & Avg. & 0.5020 & 0.5085 & 0.2932 & 0.3772 & 0.3810 & 0.4155 & 0.2010 & 0.2957 & 0.2282 & 0.2747 & 0.2929 & 0.4012 & 0.2902 & 0.2837 \\
\midrule
Joint-CM & 96 & \textcolor{coregred}{0.4235} & \textcolor{coregred}{0.4528} & \textcolor{coregred}{0.2348} & \textcolor{coregred}{0.3272} & \textcolor{coreggreen}{0.3120} & \textcolor{coreggreen}{0.3669} & \textcolor{coregred}{0.1511} & \textcolor{coregred}{0.2541} & \textcolor{coregred}{0.1586} & \textcolor{coregred}{0.2157} & \textcolor{coregred}{0.1173} & \textcolor{coregred}{0.2569} & \textcolor{coreggreen}{0.2310} & \textcolor{coreggreen}{0.2667} \\
 & 192 & \textcolor{coregred}{0.4654} & \textcolor{coregred}{0.4827} & \textcolor{coregred}{0.2769} & \textcolor{coregred}{0.3637} & \textcolor{coregred}{0.3595} & \textcolor{coregred}{0.4004} & \textcolor{coregred}{0.1787} & \textcolor{coregred}{0.2792} & \textcolor{coregred}{0.2032} & \textcolor{coregred}{0.2572} & \textcolor{coregred}{0.2034} & \textcolor{coregred}{0.3397} & \textcolor{coreggreen}{0.2817} & \textcolor{coregred}{0.2767} \\
 & 336 & \textcolor{coregred}{0.5079} & \textcolor{coregred}{0.5158} & \textcolor{coregred}{0.3043} & \textcolor{coregred}{0.3892} & \textcolor{coregred}{0.4051} & \textcolor{coregred}{0.4304} & \textcolor{coregred}{0.2181} & \textcolor{coregred}{0.3121} & \textcolor{coregred}{0.2475} & \textcolor{coregred}{0.2939} & \textcolor{coregred}{0.3389} & \textcolor{coregred}{0.4358} & \textcolor{coreggreen}{0.3009} & \textcolor{coregred}{0.2838} \\
 & 720 & \textcolor{coregred}{0.6169} & \textcolor{coregred}{0.5878} & \textcolor{coregred}{0.3922} & \textcolor{coregred}{0.4497} & \textcolor{coregred}{0.4542} & \textcolor{coregred}{0.4674} & \textcolor{coregred}{0.2877} & \textcolor{coregred}{0.3636} & \textcolor{coregred}{0.3094} & \textcolor{coregred}{0.3447} & \textcolor{coregred}{0.7564} & \textcolor{coregred}{0.6766} & \textcolor{coregred}{0.3405} & \textcolor{coregred}{0.3124} \\
 & Avg. & \textcolor{coregred}{0.5034} & \textcolor{coregred}{0.5098} & \textcolor{coregred}{0.3020} & \textcolor{coregred}{0.3825} & \textcolor{coregred}{0.3827} & \textcolor{coregred}{0.4163} & \textcolor{coregred}{0.2089} & \textcolor{coregred}{0.3023} & \textcolor{coregred}{0.2297} & \textcolor{coregred}{0.2778} & \textcolor{coregred}{0.3540} & \textcolor{coregred}{0.4273} & \textcolor{coreggreen}{0.2885} & \textcolor{coregred}{0.2849} \\
\midrule
Joint-CM-Large & 96 & \textcolor{coregred}{0.4234} & \textcolor{coregred}{0.4529} & \textcolor{coregred}{0.2334} & \textcolor{coregred}{0.3272} & \textcolor{coreggreen}{0.3130} & \textcolor{coreggreen}{0.3680} & \textcolor{coregred}{0.1526} & \textcolor{coregred}{0.2554} & \textcolor{coreggreen}{0.1552} & \textcolor{coreggreen}{0.2105} & \textcolor{coregred}{0.1162} & \textcolor{coregred}{0.2564} & \textcolor{coreggreen}{0.2350} & \textcolor{coregred}{0.2713} \\
 & 192 & \textcolor{coregred}{0.4647} & \textcolor{coregred}{0.4824} & \textcolor{coregred}{0.2745} & \textcolor{coregred}{0.3629} & \textcolor{coregred}{0.3596} & \textcolor{coregred}{0.3991} & \textcolor{coregred}{0.1791} & \textcolor{coregred}{0.2800} & \textcolor{coregred}{0.2022} & \textcolor{coregred}{0.2565} & \textcolor{coregred}{0.2043} & \textcolor{coregred}{0.3407} & \textcolor{coreggreen}{0.2820} & \textcolor{coregred}{0.2813} \\
 & 336 & \textcolor{coregred}{0.5094} & \textcolor{coregred}{0.5169} & \textcolor{coregred}{0.3132} & \textcolor{coregred}{0.3956} & \textcolor{coregred}{0.4064} & \textcolor{coreggreen}{0.4282} & \textcolor{coregred}{0.2229} & \textcolor{coregred}{0.3148} & \textcolor{coregred}{0.2474} & \textcolor{coregred}{0.2939} & \textcolor{coregred}{0.3528} & \textcolor{coregred}{0.4492} & \textcolor{coregred}{0.3078} & \textcolor{coregred}{0.2890} \\
 & 720 & \textcolor{coregred}{0.6168} & \textcolor{coregred}{0.5875} & \textcolor{coregred}{0.3985} & \textcolor{coregred}{0.4541} & \textcolor{coregred}{0.4557} & \textcolor{coregred}{0.4669} & \textcolor{coregred}{0.2815} & \textcolor{coregred}{0.3582} & \textcolor{coregred}{0.3094} & \textcolor{coregred}{0.3439} & \textcolor{coreggreen}{0.5733} & \textcolor{coreggreen}{0.6062} & \textcolor{coregred}{0.3524} & \textcolor{coregred}{0.3235} \\
 & Avg. & \textcolor{coregred}{0.5036} & \textcolor{coregred}{0.5099} & \textcolor{coregred}{0.3049} & \textcolor{coregred}{0.3850} & \textcolor{coregred}{0.3837} & \textcolor{coregred}{0.4155} & \textcolor{coregred}{0.2090} & \textcolor{coregred}{0.3021} & \textcolor{coregred}{0.2285} & \textcolor{coregred}{0.2762} & \textcolor{coregred}{0.3117} & \textcolor{coregred}{0.4131} & \textcolor{coregred}{0.2943} & \textcolor{coregred}{0.2913} \\
\midrule
Concat & 96 & \textcolor{coregred}{0.4241} & \textcolor{coregred}{0.4529} & \textcolor{coregred}{0.2265} & \textcolor{coregred}{0.3223} & \textcolor{coregred}{0.3143} & \textcolor{coreggreen}{0.3692} & \textcolor{coregred}{0.1471} & \textcolor{coregred}{0.2514} & \textcolor{coregred}{0.1578} & \textcolor{coregred}{0.2129} & \textcolor{coregred}{0.1085} & \textcolor{coregred}{0.2464} & \textcolor{coregred}{0.2422} & \textcolor{coregred}{0.2734} \\
 & 192 & \textcolor{coregred}{0.4642} & \textcolor{coregred}{0.4821} & \textcolor{coregred}{0.2769} & \textcolor{coregred}{0.3630} & \textcolor{coregred}{0.3598} & \textcolor{coregred}{0.3999} & \textcolor{coregred}{0.1788} & \textcolor{coregred}{0.2792} & \textcolor{coregred}{0.2027} & \textcolor{coregred}{0.2568} & \textcolor{coregred}{0.1989} & \textcolor{coregred}{0.3363} & \textcolor{coregred}{0.2877} & \textcolor{coregred}{0.2816} \\
 & 336 & \textcolor{coregred}{0.5100} & \textcolor{coregred}{0.5167} & \textcolor{coregred}{0.3004} & \textcolor{coregred}{0.3869} & \textcolor{coregred}{0.4038} & \textcolor{coregred}{0.4306} & \textcolor{coregred}{0.2159} & \textcolor{coregred}{0.3103} & \textcolor{coregred}{0.2485} & \textcolor{coregred}{0.2945} & \textcolor{coregred}{0.3374} & \textcolor{coregred}{0.4362} & \textcolor{coregred}{0.3043} & \textcolor{coregred}{0.2848} \\
 & 720 & \textcolor{coregred}{0.6169} & \textcolor{coregred}{0.5877} & \textcolor{coregred}{0.3866} & \textcolor{coregred}{0.4474} & \textcolor{coregred}{0.4526} & \textcolor{coregred}{0.4669} & \textcolor{coreggreen}{0.2671} & \textcolor{coreggreen}{0.3478} & \textcolor{coregred}{0.3114} & \textcolor{coregred}{0.3442} & \textcolor{coregred}{0.6834} & \textcolor{coregred}{0.6515} & \textcolor{coregred}{0.3358} & \textcolor{coregred}{0.3102} \\
 & Avg. & \textcolor{coregred}{0.5038} & \textcolor{coregred}{0.5098} & \textcolor{coregred}{0.2976} & \textcolor{coregred}{0.3799} & \textcolor{coregred}{0.3826} & \textcolor{coregred}{0.4166} & \textcolor{coregred}{0.2022} & \textcolor{coregred}{0.2972} & \textcolor{coregred}{0.2301} & \textcolor{coregred}{0.2771} & \textcolor{coregred}{0.3320} & \textcolor{coregred}{0.4176} & \textcolor{coregred}{0.2925} & \textcolor{coregred}{0.2875} \\
\bottomrule
\end{tabular}}
\end{table*}

\FloatBarrier

\subsection{Complete Plug-in Comparisons}

CoReG provides competitive error reductions in comparisons with external enhancement modules across three Backbones, five datasets, and four forecasting horizons, while the relative strengths of the modules vary with the Backbone, dataset, and horizon. We compare CoReG with four external enhancement modules: the historical-segment retrieval module SARAF~\citep{zhou2026saraf}, the global temporal retrieval module GTR~\citep{cao2026gtr}, an online residual adapter, and the timestamp global-local fusion module GLAFF~\citep{wang2024glaff}. The comparison covers DLinear, iTransformer, and MICN on ETTh1, ETTh2, Exchange, Weather, and PEMS08, with horizons 96, 192, 336, and 720 under seed 2027.

Each module follows its original valid protocol. SARAF constructs and uses retrieval memory once per query; GTR is trained end to end through the host forecasting loss; the online residual adapter follows the official online X+Y additive protocol, producing a forecast before receiving delayed labels to update its corrector; and the joint training of GLAFF, SARAF, and GTR starts from independent initialization. Tables~\ref{tab:plugin-dlinear}, \ref{tab:plugin-itransformer}, and \ref{tab:plugin-micn} provide complete results for the three backbones and summarize each module's average relative change from Raw, count of error reductions, and count of lowest-error results.

\begin{table}[!htbp]
\centering
\caption{Detailed plug-and-play comparison on DLinear. Each entry reports MSE and MAE at the corresponding forecasting horizon. Avg. is the arithmetic mean across four horizons, with the relative change from Raw shown below each plug-in value. The summary rows average relative gains from Raw, count settings with lower error than Raw, and count the lowest-error results among all methods; each count is out of 20 dataset--horizon settings and is computed separately for MSE and MAE using the original precision. Green indicates lower error than Raw, while red indicates error equal to or higher than Raw. In the detailed rows, the lowest and second-lowest errors are bold and underlined; in the summary rows, the largest and second-largest statistics are bold and underlined.}
\label{tab:plugin-dlinear}
\scriptsize
\footnotesize
\setlength{\tabcolsep}{1.8pt}
\renewcommand{\arraystretch}{1.08}
\resizebox{\textwidth}{!}{%
\begin{tabular}{@{}l c *{12}{c}@{}}
\toprule
Dataset & Horizon & \multicolumn{2}{c}{Raw} & \multicolumn{2}{c}{CoReG} & \multicolumn{2}{c}{SARAF (2026)} & \multicolumn{2}{c}{GTR (2026)} & \multicolumn{2}{c}{$\delta$-Adapter (2026)} & \multicolumn{2}{c}{GLAFF (2024)} \\
\cmidrule(lr){3-4}\cmidrule(lr){5-6}\cmidrule(lr){7-8}\cmidrule(lr){9-10}\cmidrule(lr){11-12}\cmidrule(lr){13-14}
 &  & MSE & MAE & MSE & MAE & MSE & MAE & MSE & MAE & MSE & MAE & MSE & MAE \\
\midrule
\multirow{5}{*}{ETTh1} & 96 & \underline{0.4302} & 0.4528 & \textcolor{coreggreen}{\textbf{0.4223}} & \textcolor{coreggreen}{\underline{0.4518}} & \textcolor{coregred}{0.4417} & \textcolor{coregred}{0.4650} & \textcolor{coregred}{0.4307} & \textcolor{coregred}{0.4534} & \textcolor{coregred}{0.4400} & \textcolor{coregred}{0.4584} & \textcolor{coregred}{\underline{0.4302}} & \textcolor{coreggreen}{\textbf{0.4515}} \\
 & 192 & \underline{0.4711} & \underline{0.4851} & \textcolor{coreggreen}{\textbf{0.4628}} & \textcolor{coreggreen}{\textbf{0.4809}} & \textcolor{coregred}{0.4787} & \textcolor{coregred}{0.4924} & \textcolor{coregred}{0.4833} & \textcolor{coregred}{0.4935} & \textcolor{coregred}{0.4828} & \textcolor{coregred}{0.4900} & \textcolor{coregred}{0.4795} & \textcolor{coregred}{0.4892} \\
 & 336 & 0.5202 & 0.5229 & \textcolor{coreggreen}{\textbf{0.5067}} & \textcolor{coreggreen}{\textbf{0.5149}} & \textcolor{coregred}{0.5208} & \textcolor{coreggreen}{0.5217} & \textcolor{coregred}{0.5335} & \textcolor{coregred}{0.5296} & \textcolor{coregred}{0.5213} & \textcolor{coreggreen}{\underline{0.5179}} & \textcolor{coreggreen}{\underline{0.5197}} & \textcolor{coreggreen}{0.5191} \\
 & 720 & 0.6278 & 0.5959 & \textcolor{coreggreen}{\textbf{0.6163}} & \textcolor{coreggreen}{\textbf{0.5864}} & \textcolor{coregred}{0.6298} & \textcolor{coregred}{0.5962} & \textcolor{coreggreen}{0.6258} & \textcolor{coreggreen}{0.5907} & \textcolor{coreggreen}{\underline{0.6244}} & \textcolor{coreggreen}{\underline{0.5888}} & \textcolor{coregred}{0.6298} & \textcolor{coregred}{0.5973} \\
 & Avg. & \underline{0.5123} & 0.5142 & \textcolor{coreggreen}{$\substack{\displaystyle \textbf{0.5020}\\[-1pt]\scriptstyle \downarrow\,2.01\%}$} & \textcolor{coreggreen}{$\substack{\displaystyle \textbf{0.5085}\\[-1pt]\scriptstyle \downarrow\,1.10\%}$} & \textcolor{coregred}{$\substack{\displaystyle 0.5177\\[-1pt]\scriptstyle \uparrow\,1.05\%}$} & \textcolor{coregred}{$\substack{\displaystyle 0.5188\\[-1pt]\scriptstyle \uparrow\,0.89\%}$} & \textcolor{coregred}{$\substack{\displaystyle 0.5183\\[-1pt]\scriptstyle \uparrow\,1.17\%}$} & \textcolor{coregred}{$\substack{\displaystyle 0.5168\\[-1pt]\scriptstyle \uparrow\,0.51\%}$} & \textcolor{coregred}{$\substack{\displaystyle 0.5171\\[-1pt]\scriptstyle \uparrow\,0.94\%}$} & \textcolor{coreggreen}{$\substack{\displaystyle \underline{0.5138}\\[-1pt]\scriptstyle \downarrow\,0.08\%}$} & \textcolor{coregred}{$\substack{\displaystyle 0.5148\\[-1pt]\scriptstyle \uparrow\,0.49\%}$} & \textcolor{coregred}{$\substack{\displaystyle 0.5143\\[-1pt]\scriptstyle \uparrow\,0.02\%}$} \\
\cmidrule(lr){2-14}
\multirow{5}{*}{ETTh2} & 96 & 0.2275 & 0.3273 & \textcolor{coreggreen}{\underline{0.2232}} & \textcolor{coreggreen}{\textbf{0.3205}} & \textcolor{coreggreen}{0.2246} & \textcolor{coreggreen}{\underline{0.3216}} & \textcolor{coreggreen}{\textbf{0.2226}} & \textcolor{coreggreen}{0.3232} & \textcolor{coregred}{0.2306} & \textcolor{coregred}{0.3300} & \textcolor{coregred}{0.2389} & \textcolor{coregred}{0.3322} \\
 & 192 & 0.2867 & 0.3742 & \textcolor{coreggreen}{\textbf{0.2723}} & \textcolor{coreggreen}{\underline{0.3602}} & \textcolor{coreggreen}{\underline{0.2737}} & \textcolor{coreggreen}{\textbf{0.3556}} & \textcolor{coreggreen}{0.2805} & \textcolor{coreggreen}{0.3696} & \textcolor{coregred}{0.2895} & \textcolor{coreggreen}{0.3708} & \textcolor{coregred}{0.2909} & \textcolor{coregred}{0.3756} \\
 & 336 & 0.3261 & 0.4072 & \textcolor{coreggreen}{\textbf{0.2969}} & \textcolor{coreggreen}{\textbf{0.3839}} & \textcolor{coreggreen}{\underline{0.3161}} & \textcolor{coreggreen}{\underline{0.3856}} & \textcolor{coregred}{0.3277} & \textcolor{coregred}{0.4087} & \textcolor{coregred}{0.3476} & \textcolor{coregred}{0.4140} & \textcolor{coregred}{0.3309} & \textcolor{coregred}{0.4095} \\
 & 720 & 0.4522 & 0.4867 & \textcolor{coreggreen}{\textbf{0.3804}} & \textcolor{coreggreen}{\textbf{0.4442}} & \textcolor{coreggreen}{\underline{0.4123}} & \textcolor{coreggreen}{\underline{0.4504}} & \textcolor{coreggreen}{0.4323} & \textcolor{coreggreen}{0.4763} & \textcolor{coregred}{0.4522} & \textcolor{coreggreen}{0.4860} & \textcolor{coreggreen}{0.4304} & \textcolor{coreggreen}{0.4738} \\
 & Avg. & 0.3231 & 0.3989 & \textcolor{coreggreen}{$\substack{\displaystyle \textbf{0.2932}\\[-1pt]\scriptstyle \downarrow\,9.27\%}$} & \textcolor{coreggreen}{$\substack{\displaystyle \textbf{0.3772}\\[-1pt]\scriptstyle \downarrow\,5.43\%}$} & \textcolor{coreggreen}{$\substack{\displaystyle \underline{0.3067}\\[-1pt]\scriptstyle \downarrow\,5.08\%}$} & \textcolor{coreggreen}{$\substack{\displaystyle \underline{0.3783}\\[-1pt]\scriptstyle \downarrow\,5.16\%}$} & \textcolor{coreggreen}{$\substack{\displaystyle 0.3158\\[-1pt]\scriptstyle \downarrow\,2.26\%}$} & \textcolor{coreggreen}{$\substack{\displaystyle 0.3944\\[-1pt]\scriptstyle \downarrow\,1.13\%}$} & \textcolor{coregred}{$\substack{\displaystyle 0.3300\\[-1pt]\scriptstyle \uparrow\,2.14\%}$} & \textcolor{coregred}{$\substack{\displaystyle 0.4002\\[-1pt]\scriptstyle \uparrow\,0.33\%}$} & \textcolor{coreggreen}{$\substack{\displaystyle 0.3228\\[-1pt]\scriptstyle \downarrow\,0.09\%}$} & \textcolor{coreggreen}{$\substack{\displaystyle 0.3978\\[-1pt]\scriptstyle \downarrow\,0.28\%}$} \\
\cmidrule(lr){2-14}
\multirow{5}{*}{Exchange} & 96 & 0.1559 & 0.3066 & \textcolor{coreggreen}{\underline{0.1051}} & \textcolor{coreggreen}{\underline{0.2421}} & \textcolor{coreggreen}{\textbf{0.0872}} & \textcolor{coreggreen}{\textbf{0.2052}} & \textcolor{coreggreen}{0.1306} & \textcolor{coreggreen}{0.2817} & \textcolor{coregred}{0.1750} & \textcolor{coregred}{0.3204} & \textcolor{coregred}{0.1673} & \textcolor{coregred}{0.3217} \\
 & 192 & 0.2700 & 0.4025 & \textcolor{coreggreen}{\underline{0.1937}} & \textcolor{coreggreen}{\underline{0.3318}} & \textcolor{coreggreen}{\textbf{0.1895}} & \textcolor{coreggreen}{\textbf{0.3098}} & \textcolor{coreggreen}{0.2473} & \textcolor{coreggreen}{0.3898} & \textcolor{coregred}{0.2946} & \textcolor{coregred}{0.4182} & \textcolor{coregred}{0.3037} & \textcolor{coregred}{0.4272} \\
 & 336 & 0.5119 & 0.5580 & \textcolor{coreggreen}{\textbf{0.2931}} & \textcolor{coreggreen}{\textbf{0.4187}} & \textcolor{coreggreen}{\underline{0.3396}} & \textcolor{coreggreen}{\underline{0.4223}} & \textcolor{coreggreen}{0.4740} & \textcolor{coreggreen}{0.5557} & \textcolor{coreggreen}{0.4896} & \textcolor{coreggreen}{0.5423} & \textcolor{coreggreen}{0.5071} & \textcolor{coreggreen}{0.5393} \\
 & 720 & 1.3767 & 0.9020 & \textcolor{coreggreen}{\textbf{0.5797}} & \textcolor{coreggreen}{\textbf{0.6122}} & \textcolor{coreggreen}{\underline{0.8711}} & \textcolor{coreggreen}{\underline{0.6950}} & \textcolor{coreggreen}{1.2948} & \textcolor{coreggreen}{0.8697} & \textcolor{coreggreen}{1.3102} & \textcolor{coreggreen}{0.8635} & \textcolor{coreggreen}{1.0110} & \textcolor{coreggreen}{0.7420} \\
 & Avg. & 0.5786 & 0.5423 & \textcolor{coreggreen}{$\substack{\displaystyle \textbf{0.2929}\\[-1pt]\scriptstyle \downarrow\,49.38\%}$} & \textcolor{coreggreen}{$\substack{\displaystyle \textbf{0.4012}\\[-1pt]\scriptstyle \downarrow\,26.02\%}$} & \textcolor{coreggreen}{$\substack{\displaystyle \underline{0.3719}\\[-1pt]\scriptstyle \downarrow\,35.72\%}$} & \textcolor{coreggreen}{$\substack{\displaystyle \underline{0.4081}\\[-1pt]\scriptstyle \downarrow\,24.75\%}$} & \textcolor{coreggreen}{$\substack{\displaystyle 0.5367\\[-1pt]\scriptstyle \downarrow\,7.24\%}$} & \textcolor{coreggreen}{$\substack{\displaystyle 0.5242\\[-1pt]\scriptstyle \downarrow\,3.34\%}$} & \textcolor{coreggreen}{$\substack{\displaystyle 0.5673\\[-1pt]\scriptstyle \downarrow\,1.95\%}$} & \textcolor{coreggreen}{$\substack{\displaystyle 0.5361\\[-1pt]\scriptstyle \downarrow\,1.14\%}$} & \textcolor{coreggreen}{$\substack{\displaystyle 0.4973\\[-1pt]\scriptstyle \downarrow\,14.05\%}$} & \textcolor{coreggreen}{$\substack{\displaystyle 0.5075\\[-1pt]\scriptstyle \downarrow\,6.42\%}$} \\
\cmidrule(lr){2-14}
\multirow{5}{*}{Weather} & 96 & 0.1688 & 0.2287 & \textcolor{coreggreen}{\textbf{0.1565}} & \textcolor{coreggreen}{\textbf{0.2112}} & \textcolor{coregred}{0.1702} & \textcolor{coregred}{0.2333} & \textcolor{coregred}{0.1706} & \textcolor{coregred}{0.2330} & \textcolor{coreggreen}{0.1652} & \textcolor{coregred}{0.2298} & \textcolor{coreggreen}{\underline{0.1583}} & \textcolor{coreggreen}{\underline{0.2115}} \\
 & 192 & 0.2116 & 0.2683 & \textcolor{coreggreen}{\textbf{0.2007}} & \textcolor{coreggreen}{\textbf{0.2545}} & \textcolor{coregred}{0.2139} & \textcolor{coregred}{0.2709} & \textcolor{coregred}{0.2124} & \textcolor{coregred}{0.2689} & \textcolor{coreggreen}{0.2096} & \textcolor{coregred}{0.2702} & \textcolor{coreggreen}{\underline{0.2034}} & \textcolor{coreggreen}{\underline{0.2562}} \\
 & 336 & 0.2563 & 0.3060 & \textcolor{coreggreen}{\underline{0.2468}} & \textcolor{coreggreen}{\textbf{0.2916}} & \textcolor{coregred}{0.2622} & \textcolor{coregred}{0.3098} & \textcolor{coregred}{0.2578} & \textcolor{coregred}{0.3071} & \textcolor{coreggreen}{\textbf{0.2461}} & \textcolor{coreggreen}{0.2998} & \textcolor{coreggreen}{0.2486} & \textcolor{coreggreen}{\underline{0.2936}} \\
 & 720 & 0.3152 & 0.3534 & \textcolor{coreggreen}{\underline{0.3089}} & \textcolor{coreggreen}{\textbf{0.3416}} & \textcolor{coregred}{0.3294} & \textcolor{coregred}{0.3605} & \textcolor{coregred}{0.3226} & \textcolor{coregred}{0.3636} & \textcolor{coreggreen}{\textbf{0.3059}} & \textcolor{coreggreen}{\underline{0.3450}} & \textcolor{coreggreen}{0.3124} & \textcolor{coreggreen}{0.3473} \\
 & Avg. & 0.2380 & 0.2891 & \textcolor{coreggreen}{$\substack{\displaystyle \textbf{0.2282}\\[-1pt]\scriptstyle \downarrow\,4.09\%}$} & \textcolor{coreggreen}{$\substack{\displaystyle \textbf{0.2747}\\[-1pt]\scriptstyle \downarrow\,4.97\%}$} & \textcolor{coregred}{$\substack{\displaystyle 0.2439\\[-1pt]\scriptstyle \uparrow\,2.48\%}$} & \textcolor{coregred}{$\substack{\displaystyle 0.2936\\[-1pt]\scriptstyle \uparrow\,1.56\%}$} & \textcolor{coregred}{$\substack{\displaystyle 0.2409\\[-1pt]\scriptstyle \uparrow\,1.22\%}$} & \textcolor{coregred}{$\substack{\displaystyle 0.2931\\[-1pt]\scriptstyle \uparrow\,1.38\%}$} & \textcolor{coreggreen}{$\substack{\displaystyle 0.2317\\[-1pt]\scriptstyle \downarrow\,2.65\%}$} & \textcolor{coreggreen}{$\substack{\displaystyle 0.2862\\[-1pt]\scriptstyle \downarrow\,1.00\%}$} & \textcolor{coreggreen}{$\substack{\displaystyle \underline{0.2307}\\[-1pt]\scriptstyle \downarrow\,3.07\%}$} & \textcolor{coreggreen}{$\substack{\displaystyle \underline{0.2772}\\[-1pt]\scriptstyle \downarrow\,4.12\%}$} \\
\cmidrule(lr){2-14}
\multirow{5}{*}{PEMS08} & 96 & 0.3656 & 0.3579 & \textcolor{coreggreen}{\textbf{0.2399}} & \textcolor{coreggreen}{\textbf{0.2700}} & \textcolor{coreggreen}{\underline{0.2688}} & \textcolor{coreggreen}{0.3087} & \textcolor{coreggreen}{0.3597} & \textcolor{coreggreen}{0.3519} & \textcolor{coreggreen}{0.3014} & \textcolor{coreggreen}{\underline{0.2954}} & \textcolor{coreggreen}{0.3629} & \textcolor{coreggreen}{0.3553} \\
 & 192 & 0.3967 & 0.3724 & \textcolor{coreggreen}{\textbf{0.2861}} & \textcolor{coreggreen}{\textbf{0.2759}} & \textcolor{coreggreen}{\underline{0.3020}} & \textcolor{coreggreen}{0.3171} & \textcolor{coreggreen}{0.3932} & \textcolor{coreggreen}{0.3653} & \textcolor{coreggreen}{0.3371} & \textcolor{coreggreen}{\underline{0.3167}} & \textcolor{coregred}{0.3983} & \textcolor{coreggreen}{0.3709} \\
 & 336 & 0.4219 & 0.3915 & \textcolor{coreggreen}{\textbf{0.3018}} & \textcolor{coreggreen}{\textbf{0.2811}} & \textcolor{coreggreen}{\underline{0.3061}} & \textcolor{coreggreen}{\underline{0.3120}} & \textcolor{coregred}{0.4284} & \textcolor{coregred}{0.4008} & \textcolor{coreggreen}{0.3679} & \textcolor{coreggreen}{0.3432} & \textcolor{coreggreen}{0.4194} & \textcolor{coregred}{0.3935} \\
 & 720 & 0.4844 & 0.4401 & \textcolor{coreggreen}{\underline{0.3331}} & \textcolor{coreggreen}{\textbf{0.3078}} & \textcolor{coreggreen}{\textbf{0.3232}} & \textcolor{coreggreen}{\underline{0.3159}} & \textcolor{coreggreen}{0.4832} & \textcolor{coreggreen}{0.4364} & \textcolor{coreggreen}{0.4255} & \textcolor{coreggreen}{0.3895} & \textcolor{coreggreen}{0.4841} & \textcolor{coregred}{0.4406} \\
 & Avg. & 0.4172 & 0.3905 & \textcolor{coreggreen}{$\substack{\displaystyle \textbf{0.2902}\\[-1pt]\scriptstyle \downarrow\,30.43\%}$} & \textcolor{coreggreen}{$\substack{\displaystyle \textbf{0.2837}\\[-1pt]\scriptstyle \downarrow\,27.34\%}$} & \textcolor{coreggreen}{$\substack{\displaystyle \underline{0.3000}\\[-1pt]\scriptstyle \downarrow\,28.09\%}$} & \textcolor{coreggreen}{$\substack{\displaystyle \underline{0.3134}\\[-1pt]\scriptstyle \downarrow\,19.74\%}$} & \textcolor{coreggreen}{$\substack{\displaystyle 0.4161\\[-1pt]\scriptstyle \downarrow\,0.26\%}$} & \textcolor{coreggreen}{$\substack{\displaystyle 0.3886\\[-1pt]\scriptstyle \downarrow\,0.49\%}$} & \textcolor{coreggreen}{$\substack{\displaystyle 0.3579\\[-1pt]\scriptstyle \downarrow\,14.21\%}$} & \textcolor{coreggreen}{$\substack{\displaystyle 0.3362\\[-1pt]\scriptstyle \downarrow\,13.91\%}$} & \textcolor{coreggreen}{$\substack{\displaystyle 0.4162\\[-1pt]\scriptstyle \downarrow\,0.24\%}$} & \textcolor{coreggreen}{$\substack{\displaystyle 0.3901\\[-1pt]\scriptstyle \downarrow\,0.10\%}$} \\
\midrule
\multirow{3}{*}{\centering Sum.} & Mean relative gain & --- & --- & \textcolor{coreggreen}{\textbf{+17.07\%}} & \textcolor{coreggreen}{\textbf{+12.49\%}} & \textcolor{coreggreen}{\underline{+12.98\%}} & \textcolor{coreggreen}{\underline{+9.49\%}} & \textcolor{coreggreen}{+1.90\%} & \textcolor{coreggreen}{+0.70\%} & \textcolor{coreggreen}{+2.10\%} & \textcolor{coreggreen}{+2.83\%} & \textcolor{coreggreen}{+0.88\%} & \textcolor{coreggreen}{+1.42\%} \\
 & Improved cases & --- & --- & \textcolor{coreggreen}{\textbf{20/20}} & \textcolor{coreggreen}{\textbf{20/20}} & \textcolor{coreggreen}{\underline{12/20}} & \textcolor{coreggreen}{\underline{13/20}} & \textcolor{coreggreen}{11/20} & \textcolor{coreggreen}{11/20} & \textcolor{coreggreen}{11/20} & \textcolor{coreggreen}{12/20} & \textcolor{coreggreen}{11/20} & \textcolor{coreggreen}{11/20} \\
 & Best cases & 0/20 & 0/20 & \textbf{14/20} & \textbf{16/20} & \underline{3/20} & \underline{3/20} & 1/20 & 0/20 & 2/20 & 0/20 & 0/20 & 1/20 \\
\bottomrule
\end{tabular}
}
\end{table}

\begin{table}[!htbp]
\centering
\caption{Detailed plug-and-play comparison on iTransformer. Each entry reports MSE and MAE at the corresponding forecasting horizon. Avg. is the arithmetic mean across four horizons, with the relative change from Raw shown below each plug-in value. The summary rows average relative gains from Raw, count settings with lower error than Raw, and count the lowest-error results among all methods; each count is out of 20 dataset--horizon settings and is computed separately for MSE and MAE using the original precision. Green indicates lower error than Raw, while red indicates error equal to or higher than Raw. In the detailed rows, the lowest and second-lowest errors are bold and underlined; in the summary rows, the largest and second-largest statistics are bold and underlined.}
\label{tab:plugin-itransformer}
\scriptsize
\setlength{\tabcolsep}{1.6pt}
\renewcommand{\arraystretch}{0.93}
\resizebox{\textwidth}{!}{%
\begin{tabular}{@{}l c *{12}{c}@{}}
\toprule
Dataset & Horizon & \multicolumn{2}{c}{Raw} & \multicolumn{2}{c}{CoReG} & \multicolumn{2}{c}{SARAF (2026)} & \multicolumn{2}{c}{GTR (2026)} & \multicolumn{2}{c}{$\delta$-Adapter (2026)} & \multicolumn{2}{c}{GLAFF (2024)} \\
\cmidrule(lr){3-4}\cmidrule(lr){5-6}\cmidrule(lr){7-8}\cmidrule(lr){9-10}\cmidrule(lr){11-12}\cmidrule(lr){13-14}
 &  & MSE & MAE & MSE & MAE & MSE & MAE & MSE & MAE & MSE & MAE & MSE & MAE \\
\midrule
\multirow{5}{*}{ETTh1} & 96 & \underline{0.4421} & \underline{0.4710} & \textcolor{coreggreen}{\textbf{0.4229}} & \textcolor{coreggreen}{\textbf{0.4582}} & \textcolor{coregred}{0.4720} & \textcolor{coregred}{0.4884} & \textcolor{coregred}{0.5234} & \textcolor{coregred}{0.5429} & \textcolor{coregred}{0.4526} & \textcolor{coregred}{0.4785} & \textcolor{coregred}{0.4618} & \textcolor{coregred}{0.4821} \\
 & 192 & \underline{0.4995} & \underline{0.5091} & \textcolor{coreggreen}{\textbf{0.4710}} & \textcolor{coreggreen}{\textbf{0.4930}} & \textcolor{coregred}{0.5438} & \textcolor{coregred}{0.5284} & \textcolor{coregred}{0.5377} & \textcolor{coregred}{0.5461} & \textcolor{coregred}{0.5137} & \textcolor{coregred}{0.5190} & \textcolor{coregred}{0.5052} & \textcolor{coregred}{0.5126} \\
 & 336 & 0.5392 & 0.5356 & \textcolor{coreggreen}{\textbf{0.5146}} & \textcolor{coreggreen}{\textbf{0.5221}} & \textcolor{coreggreen}{\underline{0.5364}} & \textcolor{coreggreen}{\underline{0.5333}} & \textcolor{coregred}{0.6059} & \textcolor{coregred}{0.5675} & \textcolor{coregred}{0.5472} & \textcolor{coregred}{0.5421} & \textcolor{coregred}{0.5422} & \textcolor{coregred}{0.5372} \\
 & 720 & 0.6745 & 0.6194 & \textcolor{coreggreen}{\textbf{0.6488}} & \textcolor{coreggreen}{\textbf{0.6039}} & \textcolor{coreggreen}{0.6728} & \textcolor{coreggreen}{0.6143} & \textcolor{coregred}{0.6922} & \textcolor{coregred}{0.6314} & \textcolor{coreggreen}{\underline{0.6572}} & \textcolor{coreggreen}{\underline{0.6114}} & \textcolor{coregred}{0.6838} & \textcolor{coregred}{0.6209} \\
 & Avg. & \underline{0.5388} & \underline{0.5338} & \textcolor{coreggreen}{$\substack{\displaystyle \textbf{0.5143}\\[-1pt]\scriptstyle \downarrow\,4.55\%}$} & \textcolor{coreggreen}{$\substack{\displaystyle \textbf{0.5193}\\[-1pt]\scriptstyle \downarrow\,2.71\%}$} & \textcolor{coregred}{$\substack{\displaystyle 0.5563\\[-1pt]\scriptstyle \uparrow\,3.25\%}$} & \textcolor{coregred}{$\substack{\displaystyle 0.5411\\[-1pt]\scriptstyle \uparrow\,1.37\%}$} & \textcolor{coregred}{$\substack{\displaystyle 0.5898\\[-1pt]\scriptstyle \uparrow\,9.47\%}$} & \textcolor{coregred}{$\substack{\displaystyle 0.5720\\[-1pt]\scriptstyle \uparrow\,7.16\%}$} & \textcolor{coregred}{$\substack{\displaystyle 0.5427\\[-1pt]\scriptstyle \uparrow\,0.72\%}$} & \textcolor{coregred}{$\substack{\displaystyle 0.5377\\[-1pt]\scriptstyle \uparrow\,0.73\%}$} & \textcolor{coregred}{$\substack{\displaystyle 0.5483\\[-1pt]\scriptstyle \uparrow\,1.76\%}$} & \textcolor{coregred}{$\substack{\displaystyle 0.5382\\[-1pt]\scriptstyle \uparrow\,0.82\%}$} \\
\cmidrule(lr){2-14}
\multirow{5}{*}{ETTh2} & 96 & \underline{0.2426} & \underline{0.3386} & \textcolor{coreggreen}{\textbf{0.2287}} & \textcolor{coreggreen}{\textbf{0.3283}} & \textcolor{coregred}{0.2581} & \textcolor{coregred}{0.3478} & \textcolor{coregred}{0.6341} & \textcolor{coregred}{0.5890} & \textcolor{coregred}{0.2785} & \textcolor{coregred}{0.3664} & \textcolor{coregred}{0.2442} & \textcolor{coregred}{0.3395} \\
 & 192 & 0.2943 & \underline{0.3761} & \textcolor{coreggreen}{\textbf{0.2855}} & \textcolor{coreggreen}{\textbf{0.3686}} & \textcolor{coreggreen}{\underline{0.2933}} & \textcolor{coregred}{0.3767} & \textcolor{coregred}{0.4790} & \textcolor{coregred}{0.5043} & \textcolor{coregred}{0.3216} & \textcolor{coregred}{0.3956} & \textcolor{coregred}{0.3078} & \textcolor{coregred}{0.3834} \\
 & 336 & 0.3560 & 0.4130 & \textcolor{coreggreen}{\textbf{0.3256}} & \textcolor{coreggreen}{\textbf{0.3916}} & \textcolor{coreggreen}{\underline{0.3298}} & \textcolor{coreggreen}{\underline{0.4017}} & \textcolor{coregred}{0.4972} & \textcolor{coregred}{0.5214} & \textcolor{coreggreen}{0.3510} & \textcolor{coreggreen}{0.4099} & \textcolor{coreggreen}{0.3393} & \textcolor{coreggreen}{0.4040} \\
 & 720 & 0.4183 & 0.4493 & \textcolor{coreggreen}{\underline{0.4077}} & \textcolor{coreggreen}{\underline{0.4424}} & \textcolor{coreggreen}{0.4144} & \textcolor{coregred}{0.4527} & \textcolor{coregred}{0.4975} & \textcolor{coregred}{0.5001} & \textcolor{coreggreen}{\textbf{0.3949}} & \textcolor{coreggreen}{\textbf{0.4367}} & \textcolor{coreggreen}{0.4141} & \textcolor{coregred}{0.4500} \\
 & Avg. & 0.3278 & 0.3943 & \textcolor{coreggreen}{$\substack{\displaystyle \textbf{0.3119}\\[-1pt]\scriptstyle \downarrow\,4.87\%}$} & \textcolor{coreggreen}{$\substack{\displaystyle \textbf{0.3827}\\[-1pt]\scriptstyle \downarrow\,2.93\%}$} & \textcolor{coreggreen}{$\substack{\displaystyle \underline{0.3239}\\[-1pt]\scriptstyle \downarrow\,1.19\%}$} & \textcolor{coregred}{$\substack{\displaystyle 0.3947\\[-1pt]\scriptstyle \uparrow\,0.10\%}$} & \textcolor{coregred}{$\substack{\displaystyle 0.5270\\[-1pt]\scriptstyle \uparrow\,60.77\%}$} & \textcolor{coregred}{$\substack{\displaystyle 0.5287\\[-1pt]\scriptstyle \uparrow\,34.09\%}$} & \textcolor{coregred}{$\substack{\displaystyle 0.3365\\[-1pt]\scriptstyle \uparrow\,2.65\%}$} & \textcolor{coregred}{$\substack{\displaystyle 0.4021\\[-1pt]\scriptstyle \uparrow\,1.98\%}$} & \textcolor{coreggreen}{$\substack{\displaystyle 0.3263\\[-1pt]\scriptstyle \downarrow\,0.46\%}$} & \textcolor{coreggreen}{$\substack{\displaystyle \underline{0.3942}\\[-1pt]\scriptstyle \downarrow\,0.03\%}$} \\
\cmidrule(lr){2-14}
\multirow{5}{*}{Exchange} & 96 & 0.1284 & 0.2627 & \textcolor{coreggreen}{\underline{0.1212}} & \textcolor{coreggreen}{\underline{0.2509}} & \textcolor{coreggreen}{\textbf{0.0869}} & \textcolor{coreggreen}{\textbf{0.2074}} & \textcolor{coregred}{1.3031} & \textcolor{coregred}{0.9727} & \textcolor{coreggreen}{0.1254} & \textcolor{coreggreen}{0.2625} & \textcolor{coreggreen}{0.1244} & \textcolor{coreggreen}{0.2580} \\
 & 192 & 0.2488 & 0.3740 & \textcolor{coreggreen}{0.2325} & \textcolor{coreggreen}{0.3546} & \textcolor{coreggreen}{\textbf{0.1844}} & \textcolor{coreggreen}{\textbf{0.3070}} & \textcolor{coregred}{0.2498} & \textcolor{coreggreen}{0.3717} & \textcolor{coreggreen}{\underline{0.2155}} & \textcolor{coreggreen}{\underline{0.3526}} & \textcolor{coreggreen}{0.2449} & \textcolor{coreggreen}{0.3691} \\
 & 336 & 0.4118 & 0.4824 & \textcolor{coreggreen}{\underline{0.3795}} & \textcolor{coreggreen}{\underline{0.4570}} & \textcolor{coreggreen}{\textbf{0.3375}} & \textcolor{coreggreen}{\textbf{0.4225}} & \textcolor{coregred}{2.3541} & \textcolor{coregred}{1.3170} & \textcolor{coregred}{0.4142} & \textcolor{coreggreen}{0.4798} & \textcolor{coreggreen}{0.4013} & \textcolor{coreggreen}{0.4746} \\
 & 720 & 1.2182 & 0.8364 & \textcolor{coreggreen}{\textbf{1.0685}} & \textcolor{coreggreen}{\textbf{0.7842}} & \textcolor{coreggreen}{1.1426} & \textcolor{coreggreen}{\underline{0.7973}} & \textcolor{coregred}{1.3251} & \textcolor{coregred}{0.8777} & \textcolor{coreggreen}{\underline{1.1366}} & \textcolor{coreggreen}{0.8067} & \textcolor{coreggreen}{1.2052} & \textcolor{coreggreen}{0.8323} \\
 & Avg. & 0.5018 & 0.4888 & \textcolor{coreggreen}{$\substack{\displaystyle \underline{0.4504}\\[-1pt]\scriptstyle \downarrow\,10.24\%}$} & \textcolor{coreggreen}{$\substack{\displaystyle \underline{0.4617}\\[-1pt]\scriptstyle \downarrow\,5.56\%}$} & \textcolor{coreggreen}{$\substack{\displaystyle \textbf{0.4379}\\[-1pt]\scriptstyle \downarrow\,12.73\%}$} & \textcolor{coreggreen}{$\substack{\displaystyle \textbf{0.4335}\\[-1pt]\scriptstyle \downarrow\,11.31\%}$} & \textcolor{coregred}{$\substack{\displaystyle 1.3080\\[-1pt]\scriptstyle \uparrow\,160.66\%}$} & \textcolor{coregred}{$\substack{\displaystyle 0.8848\\[-1pt]\scriptstyle \uparrow\,81.01\%}$} & \textcolor{coreggreen}{$\substack{\displaystyle 0.4729\\[-1pt]\scriptstyle \downarrow\,5.76\%}$} & \textcolor{coreggreen}{$\substack{\displaystyle 0.4754\\[-1pt]\scriptstyle \downarrow\,2.74\%}$} & \textcolor{coreggreen}{$\substack{\displaystyle 0.4940\\[-1pt]\scriptstyle \downarrow\,1.55\%}$} & \textcolor{coreggreen}{$\substack{\displaystyle 0.4835\\[-1pt]\scriptstyle \downarrow\,1.08\%}$} \\
\cmidrule(lr){2-14}
\multirow{5}{*}{Weather} & 96 & 0.1613 & 0.2171 & \textcolor{coreggreen}{\underline{0.1586}} & \textcolor{coreggreen}{\textbf{0.2128}} & \textcolor{coregred}{0.1709} & \textcolor{coregred}{0.2320} & \textcolor{coreggreen}{\textbf{0.1531}} & \textcolor{coreggreen}{0.2169} & \textcolor{coreggreen}{0.1611} & \textcolor{coregred}{0.2227} & \textcolor{coreggreen}{0.1610} & \textcolor{coreggreen}{\underline{0.2133}} \\
 & 192 & 0.2093 & 0.2563 & \textcolor{coreggreen}{0.2055} & \textcolor{coreggreen}{\underline{0.2543}} & \textcolor{coregred}{0.2125} & \textcolor{coregred}{0.2702} & \textcolor{coreggreen}{\textbf{0.1979}} & \textcolor{coregred}{0.2568} & \textcolor{coreggreen}{0.2053} & \textcolor{coregred}{0.2636} & \textcolor{coreggreen}{\underline{0.2030}} & \textcolor{coreggreen}{\textbf{0.2497}} \\
 & 336 & 0.2615 & 0.2969 & \textcolor{coreggreen}{0.2564} & \textcolor{coreggreen}{\underline{0.2940}} & \textcolor{coregred}{0.2649} & \textcolor{coregred}{0.3146} & \textcolor{coregred}{0.2765} & \textcolor{coregred}{0.3225} & \textcolor{coreggreen}{\underline{0.2545}} & \textcolor{coregred}{0.3013} & \textcolor{coreggreen}{\textbf{0.2530}} & \textcolor{coreggreen}{\textbf{0.2908}} \\
 & 720 & 0.3236 & 0.3448 & \textcolor{coreggreen}{0.3189} & \textcolor{coreggreen}{\underline{0.3400}} & \textcolor{coregred}{0.3374} & \textcolor{coregred}{0.3666} & \textcolor{coreggreen}{\textbf{0.3015}} & \textcolor{coreggreen}{\textbf{0.3376}} & \textcolor{coreggreen}{\underline{0.3177}} & \textcolor{coregred}{0.3480} & \textcolor{coregred}{0.3300} & \textcolor{coreggreen}{0.3408} \\
 & Avg. & 0.2389 & 0.2788 & \textcolor{coreggreen}{$\substack{\displaystyle 0.2349\\[-1pt]\scriptstyle \downarrow\,1.70\%}$} & \textcolor{coreggreen}{$\substack{\displaystyle \underline{0.2753}\\[-1pt]\scriptstyle \downarrow\,1.26\%}$} & \textcolor{coregred}{$\substack{\displaystyle 0.2464\\[-1pt]\scriptstyle \uparrow\,3.14\%}$} & \textcolor{coregred}{$\substack{\displaystyle 0.2959\\[-1pt]\scriptstyle \uparrow\,6.13\%}$} & \textcolor{coreggreen}{$\substack{\displaystyle \textbf{0.2323}\\[-1pt]\scriptstyle \downarrow\,2.76\%}$} & \textcolor{coregred}{$\substack{\displaystyle 0.2834\\[-1pt]\scriptstyle \uparrow\,1.65\%}$} & \textcolor{coreggreen}{$\substack{\displaystyle \underline{0.2346}\\[-1pt]\scriptstyle \downarrow\,1.80\%}$} & \textcolor{coregred}{$\substack{\displaystyle 0.2839\\[-1pt]\scriptstyle \uparrow\,1.83\%}$} & \textcolor{coreggreen}{$\substack{\displaystyle 0.2367\\[-1pt]\scriptstyle \downarrow\,0.92\%}$} & \textcolor{coreggreen}{$\substack{\displaystyle \textbf{0.2736}\\[-1pt]\scriptstyle \downarrow\,1.87\%}$} \\
\cmidrule(lr){2-14}
\multirow{5}{*}{PEMS08} & 96 & 0.2230 & 0.2607 & \textcolor{coreggreen}{0.2194} & \textcolor{coreggreen}{0.2513} & \textcolor{coreggreen}{\textbf{0.1886}} & \textcolor{coreggreen}{\underline{0.2372}} & \textcolor{coreggreen}{0.2190} & \textcolor{coreggreen}{0.2596} & \textcolor{coreggreen}{\underline{0.2022}} & \textcolor{coreggreen}{\textbf{0.2371}} & \textcolor{coregred}{0.2230} & \textcolor{coregred}{0.2609} \\
 & 192 & 0.2921 & 0.2869 & \textcolor{coreggreen}{0.2908} & \textcolor{coreggreen}{0.2653} & \textcolor{coreggreen}{\textbf{0.2394}} & \textcolor{coreggreen}{\textbf{0.2551}} & \textcolor{coregred}{0.3693} & \textcolor{coregred}{0.3210} & \textcolor{coreggreen}{\underline{0.2695}} & \textcolor{coreggreen}{\underline{0.2605}} & \textcolor{coreggreen}{0.2906} & \textcolor{coreggreen}{0.2854} \\
 & 336 & 0.3217 & 0.3115 & \textcolor{coreggreen}{0.3069} & \textcolor{coreggreen}{\underline{0.2840}} & \textcolor{coreggreen}{\textbf{0.2718}} & \textcolor{coreggreen}{\textbf{0.2721}} & \textcolor{coreggreen}{0.3059} & \textcolor{coreggreen}{0.3079} & \textcolor{coreggreen}{\underline{0.2967}} & \textcolor{coreggreen}{0.2855} & \textcolor{coreggreen}{0.3137} & \textcolor{coreggreen}{0.3071} \\
 & 720 & 0.4029 & 0.3655 & \textcolor{coreggreen}{\underline{0.3575}} & \textcolor{coreggreen}{\underline{0.3009}} & \textcolor{coreggreen}{\textbf{0.3038}} & \textcolor{coreggreen}{\textbf{0.2935}} & \textcolor{coreggreen}{0.3946} & \textcolor{coreggreen}{0.3649} & \textcolor{coreggreen}{0.3645} & \textcolor{coreggreen}{0.3326} & \textcolor{coreggreen}{0.3994} & \textcolor{coreggreen}{0.3633} \\
 & Avg. & 0.3099 & 0.3062 & \textcolor{coreggreen}{$\substack{\displaystyle 0.2937\\[-1pt]\scriptstyle \downarrow\,5.24\%}$} & \textcolor{coreggreen}{$\substack{\displaystyle \underline{0.2754}\\[-1pt]\scriptstyle \downarrow\,10.05\%}$} & \textcolor{coreggreen}{$\substack{\displaystyle \textbf{0.2509}\\[-1pt]\scriptstyle \downarrow\,19.04\%}$} & \textcolor{coreggreen}{$\substack{\displaystyle \textbf{0.2645}\\[-1pt]\scriptstyle \downarrow\,13.62\%}$} & \textcolor{coregred}{$\substack{\displaystyle 0.3222\\[-1pt]\scriptstyle \uparrow\,3.97\%}$} & \textcolor{coregred}{$\substack{\displaystyle 0.3133\\[-1pt]\scriptstyle \uparrow\,2.32\%}$} & \textcolor{coreggreen}{$\substack{\displaystyle \underline{0.2832}\\[-1pt]\scriptstyle \downarrow\,8.62\%}$} & \textcolor{coreggreen}{$\substack{\displaystyle 0.2789\\[-1pt]\scriptstyle \downarrow\,8.92\%}$} & \textcolor{coreggreen}{$\substack{\displaystyle 0.3067\\[-1pt]\scriptstyle \downarrow\,1.03\%}$} & \textcolor{coreggreen}{$\substack{\displaystyle 0.3042\\[-1pt]\scriptstyle \downarrow\,0.65\%}$} \\
\midrule
\multirow{3}{*}{\centering Sum.} & Mean relative gain & --- & --- & \textcolor{coreggreen}{\underline{+4.77\%}} & \textcolor{coreggreen}{\textbf{+4.33\%}} & \textcolor{coreggreen}{\textbf{+6.52\%}} & \textcolor{coreggreen}{\underline{+3.84\%}} & \textcolor{coregred}{-86.28\%} & \textcolor{coregred}{-32.02\%} & \textcolor{coreggreen}{+2.08\%} & \textcolor{coreggreen}{+1.22\%} & \textcolor{coreggreen}{+0.48\%} & \textcolor{coreggreen}{+0.57\%} \\
 & Improved cases & --- & --- & \textcolor{coreggreen}{\textbf{20/20}} & \textcolor{coreggreen}{\textbf{20/20}} & \textcolor{coreggreen}{13/20} & \textcolor{coreggreen}{11/20} & \textcolor{coreggreen}{6/20} & \textcolor{coreggreen}{6/20} & \textcolor{coreggreen}{\underline{14/20}} & \textcolor{coreggreen}{11/20} & \textcolor{coreggreen}{12/20} & \textcolor{coreggreen}{\underline{12/20}} \\
 & Best cases & 0/20 & 0/20 & \textbf{8/20} & \textbf{9/20} & \underline{7/20} & \underline{6/20} & 3/20 & 1/20 & 1/20 & 2/20 & 1/20 & 2/20 \\
\bottomrule
\end{tabular}
}
\end{table}

\begin{table}[!htbp]
\centering
\caption{Detailed plug-and-play comparison on MICN. Each entry reports MSE and MAE at the corresponding forecasting horizon. Avg. is the arithmetic mean across four horizons, with the relative change from Raw shown below each plug-in value. The summary rows average relative gains from Raw, count settings with lower error than Raw, and count the lowest-error results among all methods; each count is out of 20 dataset--horizon settings and is computed separately for MSE and MAE using the original precision. Green indicates lower error than Raw, while red indicates error equal to or higher than Raw. In the detailed rows, the lowest and second-lowest errors are bold and underlined; in the summary rows, the largest and second-largest statistics are bold and underlined.}
\label{tab:plugin-micn}
\scriptsize
\setlength{\tabcolsep}{1.6pt}
\renewcommand{\arraystretch}{0.93}
\resizebox{\textwidth}{!}{%
\begin{tabular}{@{}l c *{12}{c}@{}}
\toprule
Dataset & Horizon & \multicolumn{2}{c}{Raw} & \multicolumn{2}{c}{CoReG} & \multicolumn{2}{c}{SARAF (2026)} & \multicolumn{2}{c}{GTR (2026)} & \multicolumn{2}{c}{$\delta$-Adapter (2026)} & \multicolumn{2}{c}{GLAFF (2024)} \\
\cmidrule(lr){3-4}\cmidrule(lr){5-6}\cmidrule(lr){7-8}\cmidrule(lr){9-10}\cmidrule(lr){11-12}\cmidrule(lr){13-14}
 &  & MSE & MAE & MSE & MAE & MSE & MAE & MSE & MAE & MSE & MAE & MSE & MAE \\
\midrule
\multirow{5}{*}{ETTh1} & 96 & \underline{0.4895} & 0.5142 & \textcolor{coreggreen}{\textbf{0.4606}} & \textcolor{coreggreen}{\textbf{0.4922}} & \textcolor{coregred}{0.4957} & \textcolor{coreggreen}{\underline{0.5074}} & \textcolor{coregred}{0.5028} & \textcolor{coregred}{0.5294} & \textcolor{coregred}{0.5010} & \textcolor{coregred}{0.5150} & \textcolor{coregred}{0.6285} & \textcolor{coregred}{0.5945} \\
 & 192 & 0.5041 & 0.5225 & \textcolor{coreggreen}{\textbf{0.4869}} & \textcolor{coreggreen}{\textbf{0.5099}} & \textcolor{coregred}{0.5185} & \textcolor{coregred}{0.5226} & \textcolor{coregred}{0.5128} & \textcolor{coregred}{0.5295} & \textcolor{coregred}{0.5178} & \textcolor{coregred}{0.5258} & \textcolor{coreggreen}{\underline{0.4942}} & \textcolor{coreggreen}{\underline{0.5126}} \\
 & 336 & 0.5273 & 0.5396 & \textcolor{coreggreen}{\textbf{0.5183}} & \textcolor{coreggreen}{\textbf{0.5321}} & \textcolor{coregred}{0.5360} & \textcolor{coreggreen}{0.5380} & \textcolor{coregred}{0.5348} & \textcolor{coregred}{0.5451} & \textcolor{coregred}{0.5370} & \textcolor{coregred}{0.5397} & \textcolor{coreggreen}{\underline{0.5224}} & \textcolor{coreggreen}{\underline{0.5359}} \\
 & 720 & \underline{0.6141} & 0.6001 & \textcolor{coreggreen}{\textbf{0.6072}} & \textcolor{coreggreen}{\textbf{0.5939}} & \textcolor{coregred}{0.6232} & \textcolor{coreggreen}{0.5953} & \textcolor{coregred}{0.6146} & \textcolor{coregred}{0.6010} & \textcolor{coregred}{0.6148} & \textcolor{coreggreen}{\underline{0.5940}} & \textcolor{coregred}{0.6309} & \textcolor{coregred}{0.6090} \\
 & Avg. & \underline{0.5337} & 0.5441 & \textcolor{coreggreen}{$\substack{\displaystyle \textbf{0.5182}\\[-1pt]\scriptstyle \downarrow\,2.90\%}$} & \textcolor{coreggreen}{$\substack{\displaystyle \textbf{0.5320}\\[-1pt]\scriptstyle \downarrow\,2.22\%}$} & \textcolor{coregred}{$\substack{\displaystyle 0.5433\\[-1pt]\scriptstyle \uparrow\,1.80\%}$} & \textcolor{coreggreen}{$\substack{\displaystyle \underline{0.5408}\\[-1pt]\scriptstyle \downarrow\,0.61\%}$} & \textcolor{coregred}{$\substack{\displaystyle 0.5412\\[-1pt]\scriptstyle \uparrow\,1.41\%}$} & \textcolor{coregred}{$\substack{\displaystyle 0.5512\\[-1pt]\scriptstyle \uparrow\,1.30\%}$} & \textcolor{coregred}{$\substack{\displaystyle 0.5427\\[-1pt]\scriptstyle \uparrow\,1.69\%}$} & \textcolor{coreggreen}{$\substack{\displaystyle 0.5436\\[-1pt]\scriptstyle \downarrow\,0.09\%}$} & \textcolor{coregred}{$\substack{\displaystyle 0.5690\\[-1pt]\scriptstyle \uparrow\,6.61\%}$} & \textcolor{coregred}{$\substack{\displaystyle 0.5630\\[-1pt]\scriptstyle \uparrow\,3.47\%}$} \\
\cmidrule(lr){2-14}
\multirow{5}{*}{ETTh2} & 96 & 0.2597 & 0.3548 & \textcolor{coreggreen}{\textbf{0.2249}} & \textcolor{coreggreen}{\textbf{0.3237}} & \textcolor{coreggreen}{\underline{0.2373}} & \textcolor{coreggreen}{\underline{0.3347}} & \textcolor{coregred}{0.2680} & \textcolor{coregred}{0.3694} & \textcolor{coregred}{0.2601} & \textcolor{coreggreen}{0.3535} & \textcolor{coregred}{0.6019} & \textcolor{coregred}{0.5485} \\
 & 192 & 0.3020 & 0.3867 & \textcolor{coreggreen}{\textbf{0.2701}} & \textcolor{coreggreen}{\textbf{0.3608}} & \textcolor{coreggreen}{\underline{0.2902}} & \textcolor{coreggreen}{\underline{0.3713}} & \textcolor{coregred}{0.3172} & \textcolor{coregred}{0.4089} & \textcolor{coregred}{0.3123} & \textcolor{coregred}{0.3889} & \textcolor{coregred}{0.3413} & \textcolor{coregred}{0.4164} \\
 & 336 & 0.3361 & 0.4154 & \textcolor{coreggreen}{\textbf{0.3015}} & \textcolor{coreggreen}{\textbf{0.3888}} & \textcolor{coreggreen}{0.3281} & \textcolor{coreggreen}{\underline{0.3957}} & \textcolor{coreggreen}{0.3320} & \textcolor{coreggreen}{0.4120} & \textcolor{coregred}{0.3539} & \textcolor{coregred}{0.4214} & \textcolor{coreggreen}{\underline{0.3270}} & \textcolor{coreggreen}{0.4087} \\
 & 720 & 0.4414 & 0.4834 & \textcolor{coreggreen}{\textbf{0.3772}} & \textcolor{coreggreen}{\textbf{0.4432}} & \textcolor{coreggreen}{\underline{0.4277}} & \textcolor{coreggreen}{\underline{0.4603}} & \textcolor{coreggreen}{0.4320} & \textcolor{coreggreen}{0.4789} & \textcolor{coreggreen}{0.4404} & \textcolor{coreggreen}{0.4820} & \textcolor{coreggreen}{0.4379} & \textcolor{coregred}{0.4839} \\
 & Avg. & 0.3348 & 0.4101 & \textcolor{coreggreen}{$\substack{\displaystyle \textbf{0.2934}\\[-1pt]\scriptstyle \downarrow\,12.36\%}$} & \textcolor{coreggreen}{$\substack{\displaystyle \textbf{0.3791}\\[-1pt]\scriptstyle \downarrow\,7.55\%}$} & \textcolor{coreggreen}{$\substack{\displaystyle \underline{0.3208}\\[-1pt]\scriptstyle \downarrow\,4.18\%}$} & \textcolor{coreggreen}{$\substack{\displaystyle \underline{0.3905}\\[-1pt]\scriptstyle \downarrow\,4.78\%}$} & \textcolor{coregred}{$\substack{\displaystyle 0.3373\\[-1pt]\scriptstyle \uparrow\,0.75\%}$} & \textcolor{coregred}{$\substack{\displaystyle 0.4173\\[-1pt]\scriptstyle \uparrow\,1.76\%}$} & \textcolor{coregred}{$\substack{\displaystyle 0.3417\\[-1pt]\scriptstyle \uparrow\,2.06\%}$} & \textcolor{coregred}{$\substack{\displaystyle 0.4114\\[-1pt]\scriptstyle \uparrow\,0.32\%}$} & \textcolor{coregred}{$\substack{\displaystyle 0.4270\\[-1pt]\scriptstyle \uparrow\,27.54\%}$} & \textcolor{coregred}{$\substack{\displaystyle 0.4644\\[-1pt]\scriptstyle \uparrow\,13.24\%}$} \\
\cmidrule(lr){2-14}
\multirow{5}{*}{Exchange} & 96 & 1.3625 & 0.9857 & \textcolor{coreggreen}{\underline{0.1450}} & \textcolor{coreggreen}{\underline{0.2800}} & \textcolor{coreggreen}{\textbf{0.0888}} & \textcolor{coreggreen}{\textbf{0.2069}} & \textcolor{coreggreen}{0.3491} & \textcolor{coreggreen}{0.4428} & \textcolor{coreggreen}{1.1571} & \textcolor{coreggreen}{0.8871} & \textcolor{coregred}{2.2098} & \textcolor{coregred}{1.1999} \\
 & 192 & 0.3236 & 0.4594 & \textcolor{coreggreen}{\textbf{0.2057}} & \textcolor{coreggreen}{\underline{0.3508}} & \textcolor{coreggreen}{\underline{0.2067}} & \textcolor{coreggreen}{\textbf{0.3220}} & \textcolor{coregred}{0.3514} & \textcolor{coreggreen}{0.4575} & \textcolor{coreggreen}{0.3098} & \textcolor{coreggreen}{0.4402} & \textcolor{coregred}{1.2756} & \textcolor{coregred}{0.8891} \\
 & 336 & 0.5493 & 0.5888 & \textcolor{coreggreen}{\textbf{0.3217}} & \textcolor{coreggreen}{\textbf{0.4488}} & \textcolor{coreggreen}{\underline{0.3891}} & \textcolor{coreggreen}{\underline{0.4510}} & \textcolor{coregred}{0.6668} & \textcolor{coregred}{0.6471} & \textcolor{coreggreen}{0.4975} & \textcolor{coreggreen}{0.5636} & \textcolor{coreggreen}{0.5475} & \textcolor{coreggreen}{0.5776} \\
 & 720 & 1.6588 & 1.0215 & \textcolor{coreggreen}{\textbf{0.6779}} & \textcolor{coreggreen}{\textbf{0.6662}} & \textcolor{coreggreen}{1.1452} & \textcolor{coreggreen}{0.8169} & \textcolor{coregred}{2.7541} & \textcolor{coregred}{1.2719} & \textcolor{coreggreen}{1.5326} & \textcolor{coreggreen}{0.9554} & \textcolor{coreggreen}{\underline{1.1378}} & \textcolor{coreggreen}{\underline{0.7914}} \\
 & Avg. & 0.9735 & 0.7638 & \textcolor{coreggreen}{$\substack{\displaystyle \textbf{0.3376}\\[-1pt]\scriptstyle \downarrow\,65.32\%}$} & \textcolor{coreggreen}{$\substack{\displaystyle \textbf{0.4364}\\[-1pt]\scriptstyle \downarrow\,42.86\%}$} & \textcolor{coreggreen}{$\substack{\displaystyle \underline{0.4574}\\[-1pt]\scriptstyle \downarrow\,53.01\%}$} & \textcolor{coreggreen}{$\substack{\displaystyle \underline{0.4492}\\[-1pt]\scriptstyle \downarrow\,41.19\%}$} & \textcolor{coregred}{$\substack{\displaystyle 1.0303\\[-1pt]\scriptstyle \uparrow\,5.83\%}$} & \textcolor{coreggreen}{$\substack{\displaystyle 0.7048\\[-1pt]\scriptstyle \downarrow\,7.72\%}$} & \textcolor{coreggreen}{$\substack{\displaystyle 0.8743\\[-1pt]\scriptstyle \downarrow\,10.19\%}$} & \textcolor{coreggreen}{$\substack{\displaystyle 0.7116\\[-1pt]\scriptstyle \downarrow\,6.83\%}$} & \textcolor{coregred}{$\substack{\displaystyle 1.2927\\[-1pt]\scriptstyle \uparrow\,32.79\%}$} & \textcolor{coregred}{$\substack{\displaystyle 0.8645\\[-1pt]\scriptstyle \uparrow\,13.18\%}$} \\
\cmidrule(lr){2-14}
\multirow{5}{*}{Weather} & 96 & 0.1741 & 0.2360 & \textcolor{coreggreen}{\textbf{0.1542}} & \textcolor{coreggreen}{\textbf{0.2082}} & \textcolor{coregred}{0.1762} & \textcolor{coregred}{0.2410} & \textcolor{coreggreen}{0.1725} & \textcolor{coreggreen}{0.2335} & \textcolor{coreggreen}{0.1680} & \textcolor{coreggreen}{0.2336} & \textcolor{coreggreen}{\underline{0.1611}} & \textcolor{coreggreen}{\underline{0.2228}} \\
 & 192 & 0.2139 & 0.2708 & \textcolor{coreggreen}{\textbf{0.2000}} & \textcolor{coreggreen}{\textbf{0.2538}} & \textcolor{coregred}{0.2168} & \textcolor{coregred}{0.2744} & \textcolor{coreggreen}{0.2128} & \textcolor{coreggreen}{0.2688} & \textcolor{coreggreen}{0.2075} & \textcolor{coreggreen}{0.2684} & \textcolor{coreggreen}{\underline{0.2034}} & \textcolor{coreggreen}{\underline{0.2610}} \\
 & 336 & 0.2585 & 0.3088 & \textcolor{coreggreen}{\textbf{0.2476}} & \textcolor{coreggreen}{\textbf{0.2924}} & \textcolor{coregred}{0.2633} & \textcolor{coregred}{0.3111} & \textcolor{coreggreen}{0.2577} & \textcolor{coreggreen}{0.3066} & \textcolor{coreggreen}{\underline{0.2479}} & \textcolor{coreggreen}{\underline{0.3008}} & \textcolor{coreggreen}{0.2517} & \textcolor{coreggreen}{0.3037} \\
 & 720 & 0.3220 & 0.3596 & \textcolor{coreggreen}{\underline{0.3114}} & \textcolor{coreggreen}{\textbf{0.3443}} & \textcolor{coregred}{0.3403} & \textcolor{coregred}{0.3734} & \textcolor{coregred}{0.3312} & \textcolor{coregred}{0.3693} & \textcolor{coreggreen}{\textbf{0.3070}} & \textcolor{coreggreen}{\underline{0.3467}} & \textcolor{coreggreen}{0.3147} & \textcolor{coreggreen}{0.3497} \\
 & Avg. & 0.2421 & 0.2938 & \textcolor{coreggreen}{$\substack{\displaystyle \textbf{0.2283}\\[-1pt]\scriptstyle \downarrow\,5.69\%}$} & \textcolor{coreggreen}{$\substack{\displaystyle \textbf{0.2747}\\[-1pt]\scriptstyle \downarrow\,6.51\%}$} & \textcolor{coregred}{$\substack{\displaystyle 0.2491\\[-1pt]\scriptstyle \uparrow\,2.89\%}$} & \textcolor{coregred}{$\substack{\displaystyle 0.3000\\[-1pt]\scriptstyle \uparrow\,2.11\%}$} & \textcolor{coregred}{$\substack{\displaystyle 0.2435\\[-1pt]\scriptstyle \uparrow\,0.58\%}$} & \textcolor{coregred}{$\substack{\displaystyle 0.2946\\[-1pt]\scriptstyle \uparrow\,0.27\%}$} & \textcolor{coreggreen}{$\substack{\displaystyle \underline{0.2326}\\[-1pt]\scriptstyle \downarrow\,3.92\%}$} & \textcolor{coreggreen}{$\substack{\displaystyle 0.2874\\[-1pt]\scriptstyle \downarrow\,2.18\%}$} & \textcolor{coreggreen}{$\substack{\displaystyle 0.2327\\[-1pt]\scriptstyle \downarrow\,3.88\%}$} & \textcolor{coreggreen}{$\substack{\displaystyle \underline{0.2843}\\[-1pt]\scriptstyle \downarrow\,3.23\%}$} \\
\cmidrule(lr){2-14}
\multirow{5}{*}{PEMS08} & 96 & 0.3198 & 0.3330 & \textcolor{coreggreen}{0.2366} & \textcolor{coreggreen}{0.2650} & \textcolor{coreggreen}{\textbf{0.2244}} & \textcolor{coreggreen}{\underline{0.2644}} & \textcolor{coreggreen}{0.2648} & \textcolor{coreggreen}{0.2848} & \textcolor{coreggreen}{\underline{0.2357}} & \textcolor{coreggreen}{\textbf{0.2528}} & \textcolor{coreggreen}{0.2411} & \textcolor{coreggreen}{0.2712} \\
 & 192 & 0.2498 & 0.2544 & \textcolor{coreggreen}{\textbf{0.2365}} & \textcolor{coreggreen}{\textbf{0.2475}} & \textcolor{coregred}{0.2642} & \textcolor{coregred}{0.2780} & \textcolor{coregred}{0.2523} & \textcolor{coregred}{0.2626} & \textcolor{coreggreen}{\underline{0.2474}} & \textcolor{coreggreen}{\underline{0.2502}} & \textcolor{coreggreen}{0.2486} & \textcolor{coregred}{0.2625} \\
 & 336 & 0.2595 & 0.2604 & \textcolor{coreggreen}{\textbf{0.2531}} & \textcolor{coreggreen}{\textbf{0.2566}} & \textcolor{coregred}{0.2689} & \textcolor{coregred}{0.2709} & \textcolor{coreggreen}{\underline{0.2563}} & \textcolor{coregred}{0.2608} & \textcolor{coreggreen}{0.2591} & \textcolor{coreggreen}{\underline{0.2601}} & \textcolor{coregred}{0.2694} & \textcolor{coregred}{0.2710} \\
 & 720 & 0.2737 & 0.2824 & \textcolor{coreggreen}{\textbf{0.2713}} & \textcolor{coreggreen}{\textbf{0.2791}} & \textcolor{coregred}{0.2846} & \textcolor{coregred}{0.2865} & \textcolor{coreggreen}{\underline{0.2734}} & \textcolor{coreggreen}{\underline{0.2816}} & \textcolor{coreggreen}{0.2736} & \textcolor{coregred}{0.2828} & \textcolor{coregred}{0.2794} & \textcolor{coregred}{0.2851} \\
 & Avg. & 0.2757 & 0.2826 & \textcolor{coreggreen}{$\substack{\displaystyle \textbf{0.2494}\\[-1pt]\scriptstyle \downarrow\,9.54\%}$} & \textcolor{coreggreen}{$\substack{\displaystyle \underline{0.2620}\\[-1pt]\scriptstyle \downarrow\,7.27\%}$} & \textcolor{coreggreen}{$\substack{\displaystyle 0.2605\\[-1pt]\scriptstyle \downarrow\,5.51\%}$} & \textcolor{coreggreen}{$\substack{\displaystyle 0.2750\\[-1pt]\scriptstyle \downarrow\,2.69\%}$} & \textcolor{coreggreen}{$\substack{\displaystyle 0.2617\\[-1pt]\scriptstyle \downarrow\,5.08\%}$} & \textcolor{coreggreen}{$\substack{\displaystyle 0.2725\\[-1pt]\scriptstyle \downarrow\,3.57\%}$} & \textcolor{coreggreen}{$\substack{\displaystyle \underline{0.2540}\\[-1pt]\scriptstyle \downarrow\,7.87\%}$} & \textcolor{coreggreen}{$\substack{\displaystyle \textbf{0.2615}\\[-1pt]\scriptstyle \downarrow\,7.47\%}$} & \textcolor{coreggreen}{$\substack{\displaystyle 0.2596\\[-1pt]\scriptstyle \downarrow\,5.84\%}$} & \textcolor{coreggreen}{$\substack{\displaystyle 0.2725\\[-1pt]\scriptstyle \downarrow\,3.57\%}$} \\
\midrule
\multirow{3}{*}{\centering Sum.} & Mean relative gain & --- & --- & \textcolor{coreggreen}{\textbf{+17.37\%}} & \textcolor{coreggreen}{\textbf{+12.32\%}} & \textcolor{coreggreen}{\underline{+10.34\%}} & \textcolor{coreggreen}{\underline{+8.59\%}} & \textcolor{coregred}{-0.80\%} & \textcolor{coreggreen}{+0.93\%} & \textcolor{coreggreen}{+3.17\%} & \textcolor{coreggreen}{+2.88\%} & \textcolor{coregred}{-22.88\%} & \textcolor{coregred}{-7.11\%} \\
 & Improved cases & --- & --- & \textcolor{coreggreen}{\textbf{20/20}} & \textcolor{coreggreen}{\textbf{20/20}} & \textcolor{coreggreen}{9/20} & \textcolor{coreggreen}{12/20} & \textcolor{coreggreen}{9/20} & \textcolor{coreggreen}{9/20} & \textcolor{coreggreen}{\underline{13/20}} & \textcolor{coreggreen}{\underline{14/20}} & \textcolor{coreggreen}{12/20} & \textcolor{coreggreen}{10/20} \\
 & Best cases & 0/20 & 0/20 & \textbf{17/20} & \textbf{17/20} & \underline{2/20} & \underline{2/20} & 0/20 & 0/20 & 1/20 & 1/20 & 0/20 & 0/20 \\
\bottomrule
\end{tabular}
}
\end{table}

CoReG maintains the lowest error in most paired settings for DLinear and MICN, and shows stable advantages on ETTh1 and ETTh2 with iTransformer. SARAF, GTR, the online residual adapter, and GLAFF attain lower individual metrics for a small number of Backbone--Dataset combinations, reflecting the distinct operating conditions of external enhancement mechanisms.

\begin{figure}[!htbp]
\centering
\includegraphics[width=\textwidth]{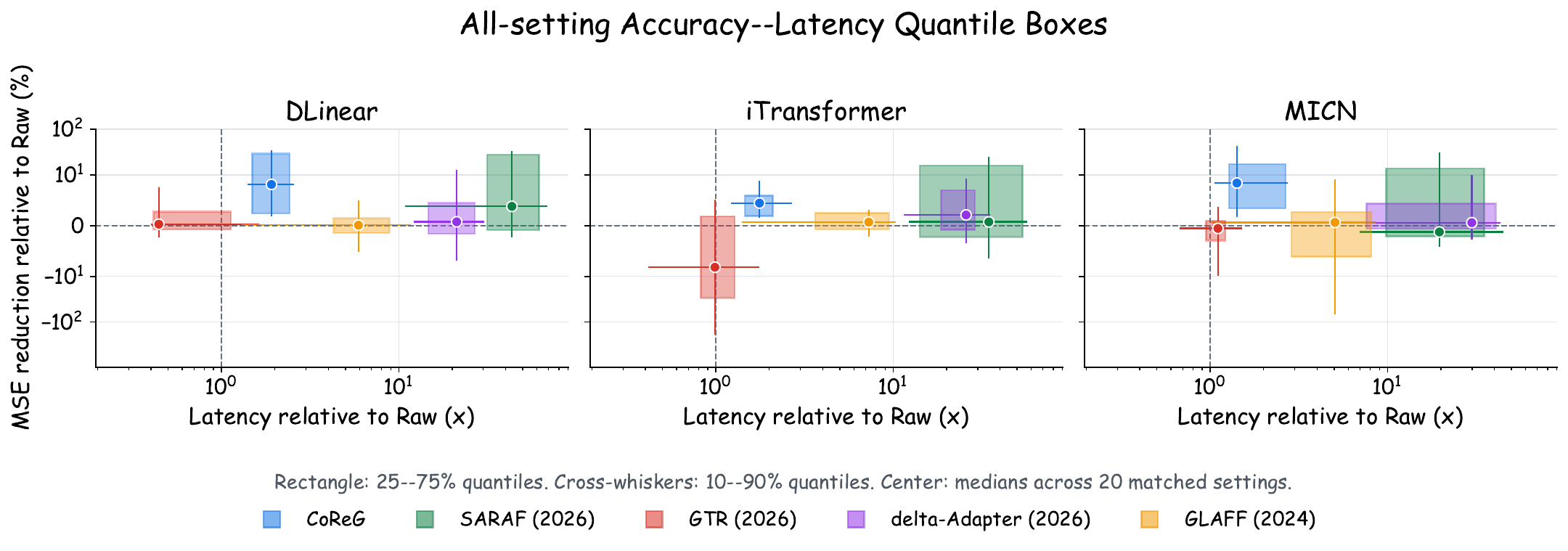}
\caption{All-setting accuracy--latency quantile boxes for plug-in enhancement modules. The panels correspond to DLinear, iTransformer, and MICN. The horizontal axis is the end-to-end inference latency relative to the matched Raw Backbone, and the vertical axis is the MSE reduction relative to Raw. Each rectangle spans the 25th--75th percentiles across 20 matched dataset--horizon settings, cross-whiskers span the 10th--90th percentiles, and the center dot is the median. The vertical and horizontal zero lines denote the Raw MSE and latency reference, respectively.}
\label{fig:plugin-all-setting-tradeoff}
\end{figure}

Figure~\ref{fig:plugin-all-setting-tradeoff} summarizes the accuracy--latency distribution of each plug-in across all matched settings. It compresses the setting-level comparisons in the complete tables into Backbone-specific quantile statistics, allowing typical gains and variation across datasets and horizons to be examined jointly.

Figure~\ref{fig:plugin-all-setting-tradeoff} shows that CoReG achieves positive median MSE reductions on DLinear, iTransformer, and MICN while maintaining a stable accuracy--latency trade-off across all three Backbones. The gain and latency distributions of the other plug-ins vary substantially with the host architecture; CoReG therefore exhibits more consistent enhancement across matched settings.

\begin{figure}[!htbp]
\centering
\includegraphics[width=\textwidth]{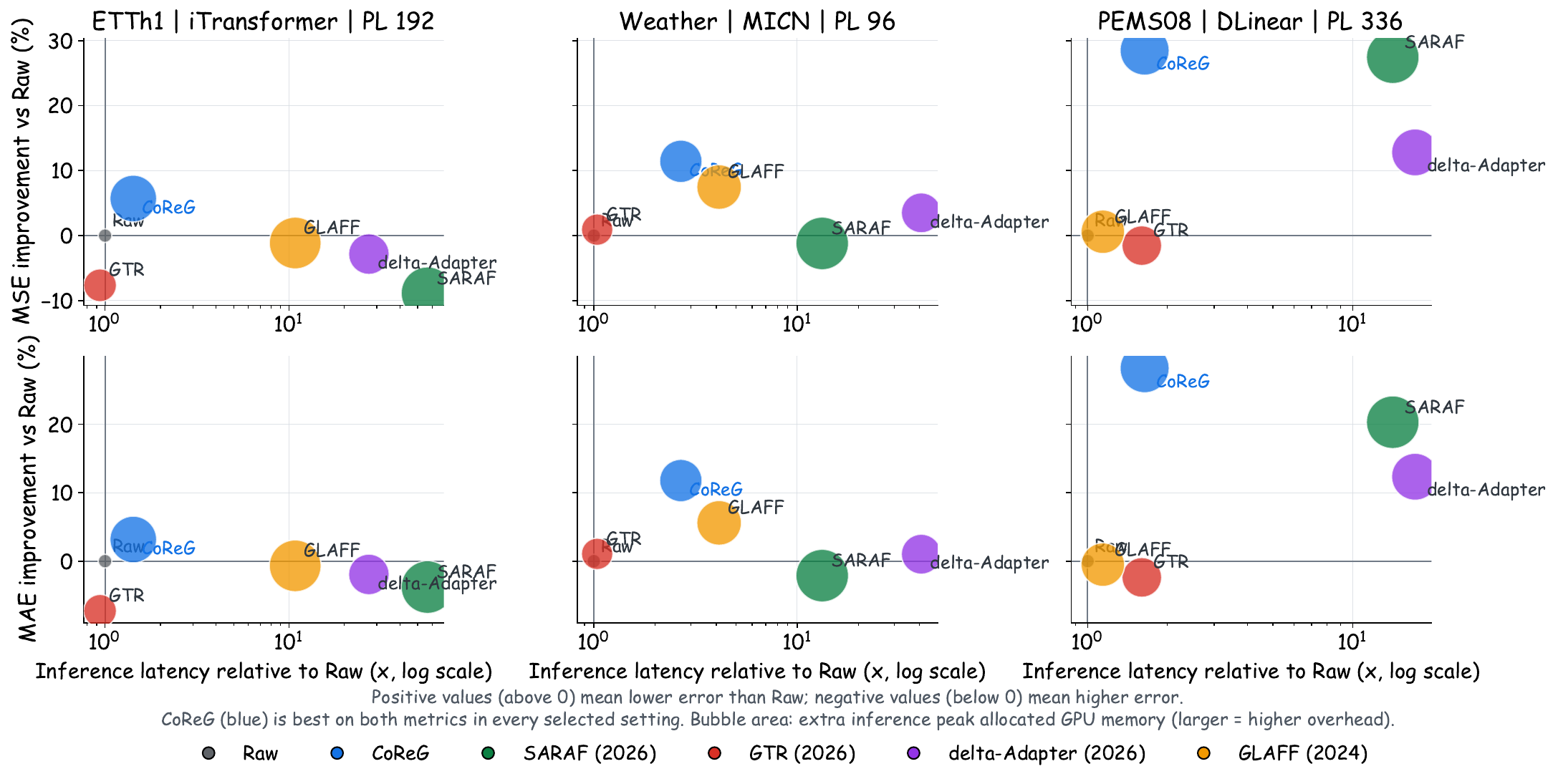}
\caption{Accuracy--resource comparison in three representative forecasting settings. Columns correspond to iTransformer on ETTh1, MICN on Weather, and DLinear on PEMS08; rows report MSE and MAE improvement relative to Raw. The horizontal axis is the end-to-end inference latency relative to Raw on a logarithmic scale, and the vertical axis is the relative error improvement, where positive values indicate lower error. Bubble area denotes the additional inference peak allocated GPU memory relative to the matched Raw setting, and color identifies the plug-in module.}
\label{fig:plugin-case-studies}
\end{figure}

Figure~\ref{fig:plugin-case-studies} further presents the relationship among accuracy, inference latency, and additional GPU memory in three representative configurations. Each case retains the measured results of every module, showing their resource--accuracy locations for the same forecasting task.

In these cases, CoReG achieves the largest improvements in both MSE and MAE while maintaining smaller additional inference-memory bubbles. This figure complements the distributional evidence in Figure~\ref{fig:plugin-all-setting-tradeoff} by showing the concrete accuracy, latency, and memory trade-offs within individual forecasting tasks.

\FloatBarrier

\

\

\subsection{Complete CoMerge Tables}

\begin{table}[!htbp]
\centering
\caption{Post-hoc sensitivity of final-view merging rules, DLinear panel. Datasets form the primary row groups and each group covers horizons 96 and 720. FixedMean reports raw MSE and MAE. The remaining entries report the relative error change (\%) from FixedMean for the same dataset--horizon setting; negative and positive values indicate lower and higher errors, respectively. Metrics retain four decimal places to expose the small differences in this sensitivity analysis.}
\label{tab:comerge-merging-sensitivity}
\scriptsize
\setlength{\tabcolsep}{2.15pt}
\renewcommand{\arraystretch}{0.95}
\resizebox{\textwidth}{!}{%
\begin{tabular}{@{}lc*{10}{r}@{}}
\toprule
Dataset & Horizon & \multicolumn{2}{c}{FixedMean} & \multicolumn{2}{c}{GlobalScalar $\Delta$ (\%)} & \multicolumn{2}{c}{ChannelGate $\Delta$ (\%)} & \multicolumn{2}{c}{HorizonGate $\Delta$ (\%)} & \multicolumn{2}{c}{EvidenceGate $\Delta$ (\%)} \\
\cmidrule(lr){3-4}\cmidrule(lr){5-6}\cmidrule(lr){7-8}\cmidrule(lr){9-10}\cmidrule(lr){11-12}
 & & MSE & MAE & MSE & MAE & MSE & MAE & MSE & MAE & MSE & MAE \\
\midrule
ETTh1 & 96 & 0.4223 & 0.4518 & -0.0002 & -0.0004 & -0.0007 & -0.0007 & -0.0002 & -0.0002 & +0.0038 & -0.0024 \\
 & 720 & 0.6163 & 0.5864 & +0.0002 & +0.0002 & -0.0016 & -0.0014 & +0.0000 & +0.0002 & +0.0018 & +0.0022 \\
ETTh2 & 96 & 0.2232 & 0.3205 & +0.0013 & +0.0006 & -0.0004 & -0.0016 & +0.0031 & +0.0012 & -0.0515 & -0.0072 \\
 & 720 & 0.3804 & 0.4442 & -0.0050 & -0.0018 & -0.0084 & -0.0032 & +0.0011 & +0.0005 & -0.3460 & -0.1661 \\
ETTm1 & 96 & 0.3132 & 0.3693 & -0.0112 & -0.0092 & -0.0160 & -0.0133 & -0.0067 & -0.0065 & +0.6115 & +0.3246 \\
 & 720 & 0.4518 & 0.4655 & +0.0000 & +0.0000 & -0.0071 & -0.0045 & -0.0002 & +0.0004 & +0.0334 & +0.0350 \\
ETTm2 & 96 & 0.1462 & 0.2503 & -0.0068 & -0.0040 & -0.0212 & -0.0128 & -0.0055 & -0.0040 & +0.4748 & +0.2397 \\
 & 720 & 0.2698 & 0.3491 & -0.0508 & -0.0307 & +0.0534 & +0.0375 & +0.0122 & +0.0077 & +2.2210 & +0.8626 \\
Weather & 96 & 0.1565 & 0.2112 & -0.0115 & -0.0062 & -0.1597 & -0.1406 & -0.0121 & -0.0047 & -0.1156 & -0.2865 \\
 & 720 & 0.3089 & 0.3416 & +0.0110 & +0.0091 & +0.0084 & -0.0044 & +0.0087 & +0.0070 & +0.6532 & +0.1074 \\
Exchange & 96 & 0.1051 & 0.2421 & +0.0114 & +0.0050 & +0.0086 & +0.0033 & +0.0114 & +0.0050 & +0.0990 & +0.0438 \\
 & 720 & 0.5797 & 0.6122 & +0.0002 & +0.0000 & -0.0033 & -0.0018 & +0.0047 & +0.0018 & -0.0040 & -0.0025 \\
\bottomrule
\end{tabular}}
\end{table}

\begin{table}[!htbp]
\centering
\scriptsize
\caption{Post-hoc sensitivity of final-view merging rules, PatchMLP panel. Datasets form the primary row groups and each group covers horizons 96 and 720. FixedMean reports raw MSE and MAE. The remaining entries report the relative error change (\%) from FixedMean for the same dataset--horizon setting; negative and positive values indicate lower and higher errors, respectively.}
\label{tab:comerge-merging-sensitivity-patchmlp}
\setlength{\tabcolsep}{2.15pt}
\renewcommand{\arraystretch}{0.95}
\resizebox{\textwidth}{!}{%
\begin{tabular}{@{}lc*{10}{r}@{}}
\toprule
Dataset & Horizon & \multicolumn{2}{c}{FixedMean} & \multicolumn{2}{c}{GlobalScalar $\Delta$ (\%)} & \multicolumn{2}{c}{ChannelGate $\Delta$ (\%)} & \multicolumn{2}{c}{HorizonGate $\Delta$ (\%)} & \multicolumn{2}{c}{EvidenceGate $\Delta$ (\%)} \\
\cmidrule(lr){3-4}\cmidrule(lr){5-6}\cmidrule(lr){7-8}\cmidrule(lr){9-10}\cmidrule(lr){11-12}
 & & MSE & MAE & MSE & MAE & MSE & MAE & MSE & MAE & MSE & MAE \\
\midrule
ETTh1 & 96 & 0.4356 & 0.4651 & -0.0021 & -0.0009 & -0.0023 & -0.0015 & +0.0000 & +0.0002 & -0.0103 & -0.0054 \\
 & 720 & 0.6739 & 0.6164 & -0.0030 & -0.0018 & -0.0105 & -0.0067 & -0.0018 & -0.0011 & -0.0513 & -0.0292 \\
ETTh2 & 96 & 0.2464 & 0.3386 & -0.0162 & -0.0127 & -0.0081 & -0.0077 & -0.0114 & -0.0083 & -0.2411 & -0.1852 \\
 & 720 & 0.5000 & 0.4907 & +0.0074 & +0.0037 & +0.0026 & +0.0016 & +0.0054 & +0.0024 & +0.2618 & +0.1329 \\
ETTm1 & 96 & 0.3234 & 0.3807 & +0.0003 & -0.0003 & -0.0022 & -0.0076 & +0.0012 & +0.0000 & +0.2733 & +0.0599 \\
 & 720 & 0.4647 & 0.4770 & -0.0047 & -0.0027 & -0.0073 & -0.0046 & -0.0028 & -0.0019 & -0.0439 & -0.0168 \\
ETTm2 & 96 & 0.1571 & 0.2606 & +0.0153 & +0.0073 & +0.0096 & +0.0042 & +0.0096 & +0.0038 & +0.0573 & -0.0115 \\
 & 720 & 0.2846 & 0.3596 & +0.0583 & +0.0072 & +0.0534 & +0.0100 & +0.0492 & +0.0117 & +0.2576 & +0.0834 \\
Weather & 96 & 0.1524 & 0.2056 & -0.0066 & +0.0005 & -0.0079 & -0.0029 & -0.0053 & +0.0015 & +0.0998 & +0.1386 \\
 & 720 & 0.3160 & 0.3361 & -0.0025 & -0.0015 & +0.0152 & +0.0074 & -0.0006 & +0.0012 & +0.6807 & +0.3779 \\
Exchange & 96 & 0.1367 & 0.2715 & +0.0007 & +0.0004 & +0.0007 & +0.0000 & +0.0015 & +0.0007 & +0.0044 & +0.0015 \\
 & 720 & 1.3026 & 0.8398 & +0.0097 & +0.0051 & +0.0090 & +0.0038 & +0.0093 & +0.0045 & +0.1874 & +0.0992 \\
\bottomrule
\end{tabular}}
\end{table}

\begin{table}[!htbp]
\centering
\scriptsize
\caption{Post-hoc sensitivity of final-view merging rules, iTransformer panel. Datasets form the primary row groups and each group covers horizons 96 and 720. FixedMean reports raw MSE and MAE. The remaining entries report the relative error change (\%) from FixedMean for the same dataset--horizon setting; negative and positive values indicate lower and higher errors, respectively.}
\label{tab:comerge-merging-sensitivity-itransformer}
\setlength{\tabcolsep}{2.15pt}
\renewcommand{\arraystretch}{0.95}
\resizebox{\textwidth}{!}{%
\begin{tabular}{@{}lc*{10}{r}@{}}
\toprule
Dataset & Horizon & \multicolumn{2}{c}{FixedMean} & \multicolumn{2}{c}{GlobalScalar $\Delta$ (\%)} & \multicolumn{2}{c}{ChannelGate $\Delta$ (\%)} & \multicolumn{2}{c}{HorizonGate $\Delta$ (\%)} & \multicolumn{2}{c}{EvidenceGate $\Delta$ (\%)} \\
\cmidrule(lr){3-4}\cmidrule(lr){5-6}\cmidrule(lr){7-8}\cmidrule(lr){9-10}\cmidrule(lr){11-12}
 & & MSE & MAE & MSE & MAE & MSE & MAE & MSE & MAE & MSE & MAE \\
\midrule
ETTh1 & 96 & 0.4229 & 0.4582 & -0.0005 & -0.0009 & -0.0026 & -0.0017 & -0.0002 & -0.0004 & -0.0104 & -0.0164 \\
 & 720 & 0.6488 & 0.6039 & +0.0025 & +0.0031 & +0.0000 & +0.0003 & +0.0008 & +0.0012 & +0.0148 & +0.0230 \\
ETTh2 & 96 & 0.2287 & 0.3283 & -0.0013 & -0.0027 & -0.0061 & -0.0034 & -0.0013 & -0.0021 & -0.0009 & -0.0134 \\
 & 720 & 0.4077 & 0.4424 & +0.0012 & +0.0007 & +0.0005 & -0.0002 & +0.0022 & +0.0014 & +0.0213 & +0.0142 \\
ETTm1 & 96 & 0.3193 & 0.3783 & -0.0050 & -0.0048 & -0.0348 & -0.0307 & +0.0009 & -0.0037 & +0.2602 & +0.0756 \\
 & 720 & 0.4667 & 0.4780 & -0.0004 & +0.0000 & -0.0004 & -0.0015 & -0.0004 & +0.0000 & +0.1307 & +0.0759 \\
ETTm2 & 96 & 0.1522 & 0.2581 & +0.0269 & +0.0058 & +0.0164 & -0.0012 & +0.0164 & +0.0031 & +0.2943 & +0.0895 \\
 & 720 & 0.2830 & 0.3600 & -0.0025 & -0.0025 & -0.0032 & -0.0014 & -0.0004 & -0.0019 & -0.2325 & -0.1189 \\
Weather & 96 & 0.1586 & 0.2128 & +0.0032 & +0.0014 & -0.0038 & -0.0056 & +0.0025 & +0.0005 & +0.0013 & -0.0028 \\
 & 720 & 0.3189 & 0.3400 & +0.0044 & +0.0024 & +0.0000 & -0.0026 & +0.0009 & -0.0021 & +0.6271 & +0.2215 \\
Exchange & 96 & 0.1212 & 0.2509 & +0.0058 & +0.0024 & +0.0025 & +0.0012 & +0.0050 & +0.0024 & +0.0710 & +0.0259 \\
 & 720 & 1.0685 & 0.7842 & -0.0001 & +0.0013 & +0.0004 & +0.0003 & +0.0073 & +0.0031 & -0.0474 & -0.0057 \\
\bottomrule
\end{tabular}}
\end{table}

\begin{table}[!htbp]
\centering
\scriptsize
\caption{Post-hoc sensitivity of final-view merging rules, MICN panel. Datasets form the primary row groups and each group covers horizons 96 and 720. FixedMean reports raw MSE and MAE. The remaining entries report the relative error change (\%) from FixedMean for the same dataset--horizon setting; negative and positive values indicate lower and higher errors, respectively.}
\label{tab:comerge-merging-sensitivity-micn}
\setlength{\tabcolsep}{2.15pt}
\renewcommand{\arraystretch}{0.95}
\resizebox{\textwidth}{!}{%
\begin{tabular}{@{}lc*{10}{r}@{}}
\toprule
Dataset & Horizon & \multicolumn{2}{c}{FixedMean} & \multicolumn{2}{c}{GlobalScalar $\Delta$ (\%)} & \multicolumn{2}{c}{ChannelGate $\Delta$ (\%)} & \multicolumn{2}{c}{HorizonGate $\Delta$ (\%)} & \multicolumn{2}{c}{EvidenceGate $\Delta$ (\%)} \\
\cmidrule(lr){3-4}\cmidrule(lr){5-6}\cmidrule(lr){7-8}\cmidrule(lr){9-10}\cmidrule(lr){11-12}
 & & MSE & MAE & MSE & MAE & MSE & MAE & MSE & MAE & MSE & MAE \\
\midrule
ETTh1 & 96 & 0.4606 & 0.4922 & +0.0000 & +0.0000 & -0.0020 & -0.0010 & -0.0002 & -0.0002 & -0.0382 & -0.0341 \\
 & 720 & 0.6072 & 0.5939 & -0.0023 & -0.0022 & +0.0013 & +0.0002 & -0.0018 & -0.0010 & -0.0601 & -0.0623 \\
ETTh2 & 96 & 0.2249 & 0.3237 & +0.0031 & +0.0022 & -0.0151 & -0.0188 & +0.0040 & +0.0019 & -0.1334 & -0.0646 \\
 & 720 & 0.3772 & 0.4432 & -0.0005 & +0.0009 & -0.0005 & +0.0014 & +0.0003 & +0.0002 & -0.2336 & -0.1126 \\
ETTm1 & 96 & 0.3164 & 0.3722 & -0.0013 & -0.0011 & -0.0149 & -0.0134 & -0.0082 & -0.0089 & +0.6423 & +0.3380 \\
 & 720 & 0.4528 & 0.4679 & +0.0002 & +0.0002 & -0.0038 & -0.0024 & -0.0013 & +0.0009 & +0.1495 & +0.0964 \\
ETTm2 & 96 & 0.1487 & 0.2542 & -0.0013 & -0.0008 & -0.0034 & -0.0043 & -0.0047 & -0.0055 & +0.1903 & +0.0905 \\
 & 720 & 0.2688 & 0.3491 & -0.0268 & -0.0304 & -0.0156 & -0.0349 & -0.0097 & -0.0097 & +1.3774 & +0.6456 \\
Weather & 96 & 0.1542 & 0.2082 & -0.0246 & -0.0159 & -0.2224 & -0.2013 & -0.0292 & -0.0144 & -0.3696 & -0.3641 \\
 & 720 & 0.3114 & 0.3443 & +0.0119 & +0.0081 & +0.0090 & +0.0020 & +0.0119 & +0.0076 & +0.2415 & -0.1322 \\
Exchange & 96 & 0.1450 & 0.2800 & -0.0324 & -0.0200 & +0.0021 & +0.0004 & -0.0062 & -0.0064 & -0.3201 & -0.1975 \\
 & 720 & 0.6779 & 0.6662 & +0.0040 & +0.0012 & -0.0055 & -0.0020 & +0.0091 & +0.0032 & +0.0674 & +0.0248 \\
\bottomrule
\end{tabular}}
\end{table}

\FloatBarrier

\subsection{Complete Multi-Seed Tables}

\begin{table}[!htbp]
\centering
\caption{DLinear results across five random seeds. Each cell reports the five-seed mean on the first line and sample standard deviation on the second line; MSE and MAE are separated.}
\label{tab:multiseed-dlinear}
\footnotesize
\setlength{\tabcolsep}{1.6pt}
\renewcommand{\arraystretch}{1.05}
\resizebox{\textwidth}{!}{%
\begin{tabular}{@{}l c *{12}{c}@{}}
\toprule
Dataset & Horizon & \multicolumn{2}{c}{Raw} & \multicolumn{2}{c}{CoReG} & \multicolumn{2}{c}{SARAF (2026)} & \multicolumn{2}{c}{GTR (2026)} & \multicolumn{2}{c}{$\delta$-Adapter (2026)} & \multicolumn{2}{c}{GLAFF (2024)}\\
 & & MSE & MAE & MSE & MAE & MSE & MAE & MSE & MAE & MSE & MAE & MSE & MAE\\
\midrule
 \multirow{4}{*}{ETTh1} & 96 & $\substack{0.4302\\[-1pt]\pm 0.0002}$ & $\substack{0.4528\\[-1pt]\pm 0.0004}$ & $\substack{0.4223\\[-1pt]\pm 0.0005}$ & $\substack{0.4512\\[-1pt]\pm 0.0005}$ & $\substack{0.4414\\[-1pt]\pm 0.0003}$ & $\substack{0.4649\\[-1pt]\pm 0.0002}$ & $\substack{0.4345\\[-1pt]\pm 0.0033}$ & $\substack{0.4547\\[-1pt]\pm 0.0028}$ & $\substack{0.4404\\[-1pt]\pm 0.0008}$ & $\substack{0.4588\\[-1pt]\pm 0.0006}$ & $\substack{0.4327\\[-1pt]\pm 0.0030}$ & $\substack{0.4531\\[-1pt]\pm 0.0019}$ \\
  & 192 & $\substack{0.4716\\[-1pt]\pm 0.0008}$ & $\substack{0.4856\\[-1pt]\pm 0.0007}$ & $\substack{0.4638\\[-1pt]\pm 0.0006}$ & $\substack{0.4820\\[-1pt]\pm 0.0007}$ & $\substack{0.4793\\[-1pt]\pm 0.0005}$ & $\substack{0.4929\\[-1pt]\pm 0.0003}$ & $\substack{0.4775\\[-1pt]\pm 0.0077}$ & $\substack{0.4884\\[-1pt]\pm 0.0054}$ & $\substack{0.4839\\[-1pt]\pm 0.0010}$ & $\substack{0.4908\\[-1pt]\pm 0.0007}$ & $\substack{0.4740\\[-1pt]\pm 0.0036}$ & $\substack{0.4860\\[-1pt]\pm 0.0027}$ \\
  & 336 & $\substack{0.5174\\[-1pt]\pm 0.0022}$ & $\substack{0.5201\\[-1pt]\pm 0.0021}$ & $\substack{0.5073\\[-1pt]\pm 0.0012}$ & $\substack{0.5142\\[-1pt]\pm 0.0010}$ & $\substack{0.5210\\[-1pt]\pm 0.0003}$ & $\substack{0.5219\\[-1pt]\pm 0.0002}$ & $\substack{0.5222\\[-1pt]\pm 0.0070}$ & $\substack{0.5213\\[-1pt]\pm 0.0050}$ & $\substack{0.5230\\[-1pt]\pm 0.0019}$ & $\substack{0.5191\\[-1pt]\pm 0.0016}$ & $\substack{0.5218\\[-1pt]\pm 0.0060}$ & $\substack{0.5208\\[-1pt]\pm 0.0027}$ \\
  & 720 & $\substack{0.6280\\[-1pt]\pm 0.0010}$ & $\substack{0.5963\\[-1pt]\pm 0.0012}$ & $\substack{0.6178\\[-1pt]\pm 0.0028}$ & $\substack{0.5875\\[-1pt]\pm 0.0015}$ & $\substack{0.6298\\[-1pt]\pm 0.0001}$ & $\substack{0.5962\\[-1pt]\pm 0.0001}$ & $\substack{0.6336\\[-1pt]\pm 0.0101}$ & $\substack{0.5944\\[-1pt]\pm 0.0046}$ & $\substack{0.6250\\[-1pt]\pm 0.0011}$ & $\substack{0.5887\\[-1pt]\pm 0.0008}$ & $\substack{0.6307\\[-1pt]\pm 0.0029}$ & $\substack{0.5964\\[-1pt]\pm 0.0024}$ \\

 \multirow{4}{*}{ETTh2} & 96 & $\substack{0.2286\\[-1pt]\pm 0.0015}$ & $\substack{0.3280\\[-1pt]\pm 0.0014}$ & $\substack{0.2245\\[-1pt]\pm 0.0015}$ & $\substack{0.3211\\[-1pt]\pm 0.0008}$ & $\substack{0.2242\\[-1pt]\pm 0.0002}$ & $\substack{0.3212\\[-1pt]\pm 0.0003}$ & $\substack{0.2256\\[-1pt]\pm 0.0023}$ & $\substack{0.3260\\[-1pt]\pm 0.0024}$ & $\substack{0.2318\\[-1pt]\pm 0.0015}$ & $\substack{0.3307\\[-1pt]\pm 0.0012}$ & $\substack{0.2313\\[-1pt]\pm 0.0047}$ & $\substack{0.3276\\[-1pt]\pm 0.0028}$ \\
  & 192 & $\substack{0.2830\\[-1pt]\pm 0.0025}$ & $\substack{0.3712\\[-1pt]\pm 0.0022}$ & $\substack{0.2712\\[-1pt]\pm 0.0020}$ & $\substack{0.3587\\[-1pt]\pm 0.0013}$ & $\substack{0.2737\\[-1pt]\pm 0.0001}$ & $\substack{0.3557\\[-1pt]\pm 0.0001}$ & $\substack{0.2802\\[-1pt]\pm 0.0027}$ & $\substack{0.3699\\[-1pt]\pm 0.0021}$ & $\substack{0.2901\\[-1pt]\pm 0.0011}$ & $\substack{0.3714\\[-1pt]\pm 0.0010}$ & $\substack{0.2898\\[-1pt]\pm 0.0046}$ & $\substack{0.3749\\[-1pt]\pm 0.0035}$ \\
  & 336 & $\substack{0.3285\\[-1pt]\pm 0.0074}$ & $\substack{0.4082\\[-1pt]\pm 0.0050}$ & $\substack{0.2979\\[-1pt]\pm 0.0009}$ & $\substack{0.3854\\[-1pt]\pm 0.0011}$ & $\substack{0.3165\\[-1pt]\pm 0.0006}$ & $\substack{0.3858\\[-1pt]\pm 0.0005}$ & $\substack{0.3247\\[-1pt]\pm 0.0019}$ & $\substack{0.4064\\[-1pt]\pm 0.0015}$ & $\substack{0.3485\\[-1pt]\pm 0.0078}$ & $\substack{0.4145\\[-1pt]\pm 0.0056}$ & $\substack{0.3277\\[-1pt]\pm 0.0032}$ & $\substack{0.4070\\[-1pt]\pm 0.0018}$ \\
  & 720 & $\substack{0.4532\\[-1pt]\pm 0.0081}$ & $\substack{0.4871\\[-1pt]\pm 0.0042}$ & $\substack{0.3799\\[-1pt]\pm 0.0005}$ & $\substack{0.4436\\[-1pt]\pm 0.0008}$ & $\substack{0.4131\\[-1pt]\pm 0.0006}$ & $\substack{0.4506\\[-1pt]\pm 0.0002}$ & $\substack{0.4396\\[-1pt]\pm 0.0064}$ & $\substack{0.4808\\[-1pt]\pm 0.0037}$ & $\substack{0.4537\\[-1pt]\pm 0.0101}$ & $\substack{0.4869\\[-1pt]\pm 0.0053}$ & $\substack{0.4737\\[-1pt]\pm 0.0354}$ & $\substack{0.4972\\[-1pt]\pm 0.0189}$ \\

\bottomrule
\end{tabular}}
\end{table}

\begin{table}[!htbp]
\centering
\caption{iTransformer (2024) results across five random seeds. Each cell reports the five-seed mean on the first line and sample standard deviation on the second line; MSE and MAE are separated.}
\label{tab:multiseed-itransformer}
\footnotesize
\setlength{\tabcolsep}{1.8pt}
\renewcommand{\arraystretch}{1.05}
\resizebox{\textwidth}{!}{%
\begin{tabular}{@{}l c *{12}{c}@{}}
\toprule
Dataset & Horizon & \multicolumn{2}{c}{Raw} & \multicolumn{2}{c}{CoReG} & \multicolumn{2}{c}{SARAF (2026)} & \multicolumn{2}{c}{GTR (2026)} & \multicolumn{2}{c}{$\delta$-Adapter (2026)} & \multicolumn{2}{c}{GLAFF (2024)}\\
 & & MSE & MAE & MSE & MAE & MSE & MAE & MSE & MAE & MSE & MAE & MSE & MAE\\
\midrule
 \multirow{4}{*}{ETTh1} & 96 & $\substack{0.4511\\[-1pt]\pm 0.0053}$ & $\substack{0.4762\\[-1pt]\pm 0.0030}$ & $\substack{0.4272\\[-1pt]\pm 0.0027}$ & $\substack{0.4617\\[-1pt]\pm 0.0021}$ & $\substack{0.4714\\[-1pt]\pm 0.0044}$ & $\substack{0.4873\\[-1pt]\pm 0.0030}$ & $\substack{0.5130\\[-1pt]\pm 0.0540}$ & $\substack{0.5279\\[-1pt]\pm 0.0411}$ & $\substack{0.4644\\[-1pt]\pm 0.0068}$ & $\substack{0.4862\\[-1pt]\pm 0.0044}$ & $\substack{0.4569\\[-1pt]\pm 0.0037}$ & $\substack{0.4780\\[-1pt]\pm 0.0034}$ \\
  & 192 & $\substack{0.5037\\[-1pt]\pm 0.0030}$ & $\substack{0.5121\\[-1pt]\pm 0.0020}$ & $\substack{0.4728\\[-1pt]\pm 0.0011}$ & $\substack{0.4938\\[-1pt]\pm 0.0006}$ & $\substack{0.5447\\[-1pt]\pm 0.0016}$ & $\substack{0.5293\\[-1pt]\pm 0.0013}$ & $\substack{0.6430\\[-1pt]\pm 0.1633}$ & $\substack{0.6002\\[-1pt]\pm 0.0895}$ & $\substack{0.5192\\[-1pt]\pm 0.0038}$ & $\substack{0.5231\\[-1pt]\pm 0.0025}$ & $\substack{0.5037\\[-1pt]\pm 0.0034}$ & $\substack{0.5113\\[-1pt]\pm 0.0030}$ \\
  & 336 & $\substack{0.5447\\[-1pt]\pm 0.0033}$ & $\substack{0.5387\\[-1pt]\pm 0.0019}$ & $\substack{0.5168\\[-1pt]\pm 0.0028}$ & $\substack{0.5232\\[-1pt]\pm 0.0012}$ & $\substack{0.5362\\[-1pt]\pm 0.0008}$ & $\substack{0.5336\\[-1pt]\pm 0.0003}$ & $\substack{0.7116\\[-1pt]\pm 0.1847}$ & $\substack{0.6297\\[-1pt]\pm 0.0945}$ & $\substack{0.5524\\[-1pt]\pm 0.0031}$ & $\substack{0.5456\\[-1pt]\pm 0.0022}$ & $\substack{0.5502\\[-1pt]\pm 0.0064}$ & $\substack{0.5421\\[-1pt]\pm 0.0036}$ \\
  & 720 & $\substack{0.6699\\[-1pt]\pm 0.0071}$ & $\substack{0.6170\\[-1pt]\pm 0.0037}$ & $\substack{0.6447\\[-1pt]\pm 0.0045}$ & $\substack{0.6016\\[-1pt]\pm 0.0026}$ & $\substack{0.6710\\[-1pt]\pm 0.0042}$ & $\substack{0.6137\\[-1pt]\pm 0.0022}$ & $\substack{0.8292\\[-1pt]\pm 0.2671}$ & $\substack{0.6946\\[-1pt]\pm 0.1175}$ & $\substack{0.6541\\[-1pt]\pm 0.0102}$ & $\substack{0.6112\\[-1pt]\pm 0.0056}$ & $\substack{0.6758\\[-1pt]\pm 0.0058}$ & $\substack{0.6160\\[-1pt]\pm 0.0036}$ \\

 \multirow{4}{*}{ETTh2} & 96 & $\substack{0.2413\\[-1pt]\pm 0.0013}$ & $\substack{0.3382\\[-1pt]\pm 0.0008}$ & $\substack{0.2278\\[-1pt]\pm 0.0012}$ & $\substack{0.3266\\[-1pt]\pm 0.0017}$ & $\substack{0.2532\\[-1pt]\pm 0.0039}$ & $\substack{0.3453\\[-1pt]\pm 0.0023}$ & $\substack{0.5083\\[-1pt]\pm 0.1119}$ & $\substack{0.5227\\[-1pt]\pm 0.0650}$ & $\substack{0.2735\\[-1pt]\pm 0.0070}$ & $\substack{0.3636\\[-1pt]\pm 0.0055}$ & $\substack{0.2453\\[-1pt]\pm 0.0026}$ & $\substack{0.3411\\[-1pt]\pm 0.0013}$ \\
  & 192 & $\substack{0.2973\\[-1pt]\pm 0.0020}$ & $\substack{0.3800\\[-1pt]\pm 0.0025}$ & $\substack{0.2853\\[-1pt]\pm 0.0015}$ & $\substack{0.3685\\[-1pt]\pm 0.0012}$ & $\substack{0.2939\\[-1pt]\pm 0.0011}$ & $\substack{0.3777\\[-1pt]\pm 0.0010}$ & $\substack{0.6800\\[-1pt]\pm 0.4265}$ & $\substack{0.5978\\[-1pt]\pm 0.1892}$ & $\substack{0.3214\\[-1pt]\pm 0.0036}$ & $\substack{0.3961\\[-1pt]\pm 0.0030}$ & $\substack{0.3067\\[-1pt]\pm 0.0086}$ & $\substack{0.3871\\[-1pt]\pm 0.0068}$ \\
  & 336 & $\substack{0.3424\\[-1pt]\pm 0.0118}$ & $\substack{0.4063\\[-1pt]\pm 0.0062}$ & $\substack{0.3245\\[-1pt]\pm 0.0033}$ & $\substack{0.3929\\[-1pt]\pm 0.0026}$ & $\substack{0.3292\\[-1pt]\pm 0.0010}$ & $\substack{0.4013\\[-1pt]\pm 0.0004}$ & $\substack{0.7325\\[-1pt]\pm 0.6396}$ & $\substack{0.5864\\[-1pt]\pm 0.2438}$ & $\substack{0.3522\\[-1pt]\pm 0.0026}$ & $\substack{0.4135\\[-1pt]\pm 0.0025}$ & $\substack{0.3409\\[-1pt]\pm 0.0134}$ & $\substack{0.4046\\[-1pt]\pm 0.0055}$ \\
  & 720 & $\substack{0.4275\\[-1pt]\pm 0.0155}$ & $\substack{0.4629\\[-1pt]\pm 0.0146}$ & $\substack{0.4120\\[-1pt]\pm 0.0115}$ & $\substack{0.4519\\[-1pt]\pm 0.0114}$ & $\substack{0.4151\\[-1pt]\pm 0.0015}$ & $\substack{0.4531\\[-1pt]\pm 0.0017}$ & $\substack{0.4750\\[-1pt]\pm 0.0717}$ & $\substack{0.4841\\[-1pt]\pm 0.0383}$ & $\substack{0.3989\\[-1pt]\pm 0.0086}$ & $\substack{0.4441\\[-1pt]\pm 0.0074}$ & $\substack{0.4328\\[-1pt]\pm 0.0160}$ & $\substack{0.4669\\[-1pt]\pm 0.0155}$ \\

\bottomrule
\end{tabular}}
\end{table}

\begin{table}[!htbp]
\centering
\caption{MICN (2023) results across five random seeds. Each cell reports the five-seed mean on the first line and sample standard deviation on the second line; MSE and MAE are separated.}
\label{tab:multiseed-micn}
\footnotesize
\setlength{\tabcolsep}{1.8pt}
\renewcommand{\arraystretch}{1.05}
\resizebox{\textwidth}{!}{%
\begin{tabular}{@{}l c *{12}{c}@{}}
\toprule
Dataset & Horizon & \multicolumn{2}{c}{Raw} & \multicolumn{2}{c}{CoReG} & \multicolumn{2}{c}{SARAF (2026)} & \multicolumn{2}{c}{GTR (2026)} & \multicolumn{2}{c}{$\delta$-Adapter (2026)} & \multicolumn{2}{c}{GLAFF (2024)}\\
 & & MSE & MAE & MSE & MAE & MSE & MAE & MSE & MAE & MSE & MAE & MSE & MAE\\
\midrule
 \multirow{4}{*}{ETTh1} & 96 & $\substack{0.4782\\[-1pt]\pm 0.0077}$ & $\substack{0.5089\\[-1pt]\pm 0.0051}$ & $\substack{0.4513\\[-1pt]\pm 0.0055}$ & $\substack{0.4864\\[-1pt]\pm 0.0037}$ & $\substack{0.4960\\[-1pt]\pm 0.0052}$ & $\substack{0.5080\\[-1pt]\pm 0.0031}$ & $\substack{0.4749\\[-1pt]\pm 0.0224}$ & $\substack{0.5091\\[-1pt]\pm 0.0172}$ & $\substack{0.4910\\[-1pt]\pm 0.0077}$ & $\substack{0.5095\\[-1pt]\pm 0.0050}$ & $\substack{0.6325\\[-1pt]\pm 0.1246}$ & $\substack{0.5894\\[-1pt]\pm 0.0644}$ \\
  & 192 & $\substack{0.5026\\[-1pt]\pm 0.0035}$ & $\substack{0.5225\\[-1pt]\pm 0.0023}$ & $\substack{0.4868\\[-1pt]\pm 0.0024}$ & $\substack{0.5098\\[-1pt]\pm 0.0015}$ & $\substack{0.5172\\[-1pt]\pm 0.0015}$ & $\substack{0.5224\\[-1pt]\pm 0.0006}$ & $\substack{0.5039\\[-1pt]\pm 0.0116}$ & $\substack{0.5233\\[-1pt]\pm 0.0090}$ & $\substack{0.5160\\[-1pt]\pm 0.0035}$ & $\substack{0.5251\\[-1pt]\pm 0.0024}$ & $\substack{0.4923\\[-1pt]\pm 0.0031}$ & $\substack{0.5120\\[-1pt]\pm 0.0010}$ \\
  & 336 & $\substack{0.5284\\[-1pt]\pm 0.0046}$ & $\substack{0.5391\\[-1pt]\pm 0.0023}$ & $\substack{0.5195\\[-1pt]\pm 0.0017}$ & $\substack{0.5325\\[-1pt]\pm 0.0011}$ & $\substack{0.5378\\[-1pt]\pm 0.0014}$ & $\substack{0.5392\\[-1pt]\pm 0.0010}$ & $\substack{0.5278\\[-1pt]\pm 0.0042}$ & $\substack{0.5388\\[-1pt]\pm 0.0037}$ & $\substack{0.5366\\[-1pt]\pm 0.0039}$ & $\substack{0.5388\\[-1pt]\pm 0.0026}$ & $\substack{0.5254\\[-1pt]\pm 0.0091}$ & $\substack{0.5360\\[-1pt]\pm 0.0054}$ \\
  & 720 & $\substack{0.6160\\[-1pt]\pm 0.0039}$ & $\substack{0.5986\\[-1pt]\pm 0.0009}$ & $\substack{0.6094\\[-1pt]\pm 0.0033}$ & $\substack{0.5928\\[-1pt]\pm 0.0011}$ & $\substack{0.6218\\[-1pt]\pm 0.0039}$ & $\substack{0.5937\\[-1pt]\pm 0.0019}$ & $\substack{0.6210\\[-1pt]\pm 0.0099}$ & $\substack{0.6015\\[-1pt]\pm 0.0050}$ & $\substack{0.6174\\[-1pt]\pm 0.0032}$ & $\substack{0.5938\\[-1pt]\pm 0.0007}$ & $\substack{0.6301\\[-1pt]\pm 0.0087}$ & $\substack{0.6055\\[-1pt]\pm 0.0035}$ \\

 \multirow{4}{*}{ETTh2} & 96 & $\substack{0.2595\\[-1pt]\pm 0.0028}$ & $\substack{0.3550\\[-1pt]\pm 0.0027}$ & $\substack{0.2249\\[-1pt]\pm 0.0018}$ & $\substack{0.3236\\[-1pt]\pm 0.0006}$ & $\substack{0.2372\\[-1pt]\pm 0.0006}$ & $\substack{0.3346\\[-1pt]\pm 0.0004}$ & $\substack{0.2786\\[-1pt]\pm 0.0143}$ & $\substack{0.3803\\[-1pt]\pm 0.0127}$ & $\substack{0.2596\\[-1pt]\pm 0.0030}$ & $\substack{0.3530\\[-1pt]\pm 0.0024}$ & $\substack{0.5682\\[-1pt]\pm 0.1172}$ & $\substack{0.5374\\[-1pt]\pm 0.0472}$ \\
  & 192 & $\substack{0.2974\\[-1pt]\pm 0.0072}$ & $\substack{0.3838\\[-1pt]\pm 0.0054}$ & $\substack{0.2688\\[-1pt]\pm 0.0018}$ & $\substack{0.3600\\[-1pt]\pm 0.0009}$ & $\substack{0.2902\\[-1pt]\pm 0.0003}$ & $\substack{0.3712\\[-1pt]\pm 0.0001}$ & $\substack{0.3031\\[-1pt]\pm 0.0100}$ & $\substack{0.3915\\[-1pt]\pm 0.0109}$ & $\substack{0.3074\\[-1pt]\pm 0.0072}$ & $\substack{0.3860\\[-1pt]\pm 0.0056}$ & $\substack{0.3486\\[-1pt]\pm 0.0274}$ & $\substack{0.4167\\[-1pt]\pm 0.0166}$ \\
  & 336 & $\substack{0.3340\\[-1pt]\pm 0.0024}$ & $\substack{0.4133\\[-1pt]\pm 0.0020}$ & $\substack{0.3037\\[-1pt]\pm 0.0025}$ & $\substack{0.3894\\[-1pt]\pm 0.0008}$ & $\substack{0.3283\\[-1pt]\pm 0.0003}$ & $\substack{0.3958\\[-1pt]\pm 0.0002}$ & $\substack{0.3366\\[-1pt]\pm 0.0075}$ & $\substack{0.4157\\[-1pt]\pm 0.0056}$ & $\substack{0.3530\\[-1pt]\pm 0.0021}$ & $\substack{0.4193\\[-1pt]\pm 0.0019}$ & $\substack{0.3353\\[-1pt]\pm 0.0107}$ & $\substack{0.4148\\[-1pt]\pm 0.0083}$ \\
  & 720 & $\substack{0.4455\\[-1pt]\pm 0.0056}$ & $\substack{0.4846\\[-1pt]\pm 0.0032}$ & $\substack{0.3778\\[-1pt]\pm 0.0028}$ & $\substack{0.4432\\[-1pt]\pm 0.0025}$ & $\substack{0.4277\\[-1pt]\pm 0.0004}$ & $\substack{0.4605\\[-1pt]\pm 0.0001}$ & $\substack{0.4375\\[-1pt]\pm 0.0132}$ & $\substack{0.4801\\[-1pt]\pm 0.0065}$ & $\substack{0.4522\\[-1pt]\pm 0.0145}$ & $\substack{0.4867\\[-1pt]\pm 0.0068}$ & $\substack{0.4499\\[-1pt]\pm 0.0525}$ & $\substack{0.4883\\[-1pt]\pm 0.0294}$ \\

\bottomrule
\end{tabular}}
\end{table}

\FloatBarrier

\subsection{Complete Data-Sparsity Tables}

\begin{table}[!htbp]\centering
\caption{DLinear results at different training ratios in the data-sparsity experiment. Raw denotes the original Backbone result; 100\%, 50\%, 25\%, and 10\% report CoReG at the corresponding training ratios. Non-Raw cells report the value; green indicates a decrease and red indicates an unchanged or increased error relative to the corresponding 100\% setting. Relative changes from the 100\% setting are reported only in the Avg. row. Each Dataset block ends with an Avg. row averaged over the four horizons.}
\label{tab:data-sparse-dlinear}
\scriptsize
\setlength{\tabcolsep}{1.5pt}
\resizebox{\textwidth}{!}{%
\begin{tabular}{@{}ll*{10}{r}@{}}\toprule\
Dataset & Horizon & \multicolumn{2}{c}{Raw} & \multicolumn{2}{c}{100\%} & \multicolumn{2}{c}{50\%} & \multicolumn{2}{c}{25\%} & \multicolumn{2}{c}{10\%} \\
 & & MSE & MAE & MSE & MAE & MSE & MAE & MSE & MAE & MSE & MAE \\ \midrule\
ETTm1 & 96 & 0.3274 & 0.3732 & \textcolor{coreggreen}{0.3132} & \textcolor{coreggreen}{0.3693} & \textcolor{coregred}{0.3141} & \textcolor{coregred}{0.3717} & \textcolor{coregred}{0.3188} & \textcolor{coregred}{0.3763} & \textcolor{coregred}{0.3318} & \textcolor{coregred}{0.3874} \\
 & 192 & 0.3760 & 0.4034 & \textcolor{coreggreen}{0.3563} & \textcolor{coreggreen}{0.3981} & \textcolor{coregred}{0.3612} & \textcolor{coregred}{0.4028} & \textcolor{coregred}{0.3639} & \textcolor{coregred}{0.4046} & \textcolor{coregred}{0.3778} & \textcolor{coregred}{0.4146} \\
 & 336 & 0.4181 & 0.4317 & \textcolor{coreggreen}{0.4027} & \textcolor{coreggreen}{0.4292} & \textcolor{coregred}{0.4069} & \textcolor{coregred}{0.4299} & \textcolor{coregred}{0.4070} & \textcolor{coregred}{0.4329} & \textcolor{coregred}{0.4182} & \textcolor{coregred}{0.4412} \\
 & 720 & 0.4639 & 0.4689 & \textcolor{coreggreen}{0.4518} & \textcolor{coreggreen}{0.4655} & \textcolor{coregred}{0.4559} & \textcolor{coregred}{0.4671} & \textcolor{coregred}{0.4603} & \textcolor{coregred}{0.4709} & \textcolor{coregred}{0.4675} & \textcolor{coregred}{0.4787} \\
\cmidrule(lr){2-12}
 & Avg. & 0.3964 & 0.4193 & \textcolor{coreggreen}{$\substack{\displaystyle 0.3810\\[-1pt]\scriptstyle \downarrow\,0.00\%}$} & \textcolor{coreggreen}{$\substack{\displaystyle 0.4155\\[-1pt]\scriptstyle \downarrow\,0.00\%}$} & \textcolor{coregred}{$\substack{\displaystyle 0.3846\\[-1pt]\scriptstyle \uparrow\,0.94\%}$} & \textcolor{coregred}{$\substack{\displaystyle 0.4179\\[-1pt]\scriptstyle \uparrow\,0.58\%}$} & \textcolor{coregred}{$\substack{\displaystyle 0.3875\\[-1pt]\scriptstyle \uparrow\,1.71\%}$} & \textcolor{coregred}{$\substack{\displaystyle 0.4212\\[-1pt]\scriptstyle \uparrow\,1.37\%}$} & \textcolor{coregred}{$\substack{\displaystyle 0.3988\\[-1pt]\scriptstyle \uparrow\,4.67\%}$} & \textcolor{coregred}{$\substack{\displaystyle 0.4305\\[-1pt]\scriptstyle \uparrow\,3.61\%}$} \\
\midrule
ETTm2 & 96 & 0.1453 & 0.2508 & \textcolor{coregred}{0.1462} & \textcolor{coreggreen}{0.2503} & \textcolor{coregred}{0.1470} & \textcolor{coregred}{0.2534} & \textcolor{coregred}{0.1485} & \textcolor{coregred}{0.2551} & \textcolor{coregred}{0.1506} & \textcolor{coregred}{0.2585} \\
 & 192 & 0.1785 & 0.2805 & \textcolor{coreggreen}{0.1781} & \textcolor{coreggreen}{0.2785} & \textcolor{coregred}{0.1759} & \textcolor{coregred}{0.2775} & \textcolor{coregred}{0.1816} & \textcolor{coregred}{0.2828} & \textcolor{coregred}{0.1811} & \textcolor{coregred}{0.2839} \\
 & 336 & 0.2133 & 0.3100 & \textcolor{coreggreen}{0.2101} & \textcolor{coreggreen}{0.3050} & \textcolor{coregred}{0.2114} & \textcolor{coregred}{0.3064} & \textcolor{coregred}{0.2094} & \textcolor{coregred}{0.3058} & \textcolor{coregred}{0.2120} & \textcolor{coregred}{0.3074} \\
 & 720 & 0.2669 & 0.3521 & \textcolor{coregred}{0.2698} & \textcolor{coreggreen}{0.3491} & \textcolor{coregred}{0.2600} & \textcolor{coregred}{0.3455} & \textcolor{coregred}{0.2571} & \textcolor{coregred}{0.3429} & \textcolor{coregred}{0.2616} & \textcolor{coregred}{0.3467} \\
\cmidrule(lr){2-12}
 & Avg. & 0.2010 & 0.2983 & \textcolor{coreggreen}{$\substack{\displaystyle 0.2010\\[-1pt]\scriptstyle \downarrow\,0.00\%}$} & \textcolor{coreggreen}{$\substack{\displaystyle 0.2957\\[-1pt]\scriptstyle \downarrow\,0.00\%}$} & \textcolor{coreggreen}{$\substack{\displaystyle 0.1986\\[-1pt]\scriptstyle \downarrow\,1.19\%}$} & \textcolor{coreggreen}{$\substack{\displaystyle 0.2957\\[-1pt]\scriptstyle \downarrow\,0.00\%}$} & \textcolor{coreggreen}{$\substack{\displaystyle 0.1992\\[-1pt]\scriptstyle \downarrow\,0.90\%}$} & \textcolor{coregred}{$\substack{\displaystyle 0.2966\\[-1pt]\scriptstyle \uparrow\,0.30\%}$} & \textcolor{coregred}{$\substack{\displaystyle 0.2013\\[-1pt]\scriptstyle \uparrow\,0.15\%}$} & \textcolor{coregred}{$\substack{\displaystyle 0.2991\\[-1pt]\scriptstyle \uparrow\,1.15\%}$} \\
\midrule
Exchange & 96 & 0.1559 & 0.3066 & \textcolor{coreggreen}{0.1051} & \textcolor{coreggreen}{0.2421} & \textcolor{coregred}{0.1175} & \textcolor{coregred}{0.2604} & \textcolor{coregred}{0.1592} & \textcolor{coregred}{0.3122} & \textcolor{coregred}{0.1942} & \textcolor{coregred}{0.3475} \\
 & 192 & 0.2700 & 0.4025 & \textcolor{coreggreen}{0.1937} & \textcolor{coreggreen}{0.3318} & \textcolor{coregred}{0.2053} & \textcolor{coregred}{0.3455} & \textcolor{coregred}{0.2364} & \textcolor{coregred}{0.3815} & \textcolor{coregred}{0.2759} & \textcolor{coregred}{0.4178} \\
 & 336 & 0.5119 & 0.5580 & \textcolor{coreggreen}{0.2931} & \textcolor{coreggreen}{0.4187} & \textcolor{coregred}{0.3167} & \textcolor{coregred}{0.4408} & \textcolor{coregred}{0.3376} & \textcolor{coregred}{0.4590} & \textcolor{coregred}{0.3700} & \textcolor{coregred}{0.4705} \\
 & 720 & 1.3767 & 0.9020 & \textcolor{coreggreen}{0.5797} & \textcolor{coreggreen}{0.6122} & \textcolor{coregred}{0.5474} & \textcolor{coregred}{0.5985} & \textcolor{coregred}{0.5511} & \textcolor{coregred}{0.6009} & \textcolor{coregred}{0.7102} & \textcolor{coregred}{0.6498} \\
\cmidrule(lr){2-12}
 & Avg. & 0.5786 & 0.5423 & \textcolor{coreggreen}{$\substack{\displaystyle 0.2929\\[-1pt]\scriptstyle \downarrow\,0.00\%}$} & \textcolor{coreggreen}{$\substack{\displaystyle 0.4012\\[-1pt]\scriptstyle \downarrow\,0.00\%}$} & \textcolor{coregred}{$\substack{\displaystyle 0.2967\\[-1pt]\scriptstyle \uparrow\,1.30\%}$} & \textcolor{coregred}{$\substack{\displaystyle 0.4113\\[-1pt]\scriptstyle \uparrow\,2.52\%}$} & \textcolor{coregred}{$\substack{\displaystyle 0.3211\\[-1pt]\scriptstyle \uparrow\,9.63\%}$} & \textcolor{coregred}{$\substack{\displaystyle 0.4384\\[-1pt]\scriptstyle \uparrow\,9.27\%}$} & \textcolor{coregred}{$\substack{\displaystyle 0.3876\\[-1pt]\scriptstyle \uparrow\,32.33\%}$} & \textcolor{coregred}{$\substack{\displaystyle 0.4714\\[-1pt]\scriptstyle \uparrow\,17.50\%}$} \\
\midrule
PEMS08 & 96 & 0.3656 & 0.3579 & \textcolor{coreggreen}{0.2399} & \textcolor{coreggreen}{0.2700} & \textcolor{coregred}{0.2649} & \textcolor{coregred}{0.2882} & \textcolor{coregred}{0.3025} & \textcolor{coregred}{0.3137} & \textcolor{coregred}{0.3455} & \textcolor{coregred}{0.3460} \\
 & 192 & 0.3967 & 0.3724 & \textcolor{coreggreen}{0.2861} & \textcolor{coreggreen}{0.2759} & \textcolor{coregred}{0.3004} & \textcolor{coregred}{0.2880} & \textcolor{coregred}{0.3346} & \textcolor{coregred}{0.3280} & \textcolor{coregred}{0.3413} & \textcolor{coregred}{0.3247} \\
 & 336 & 0.4219 & 0.3915 & \textcolor{coreggreen}{0.3018} & \textcolor{coreggreen}{0.2811} & \textcolor{coregred}{0.3105} & \textcolor{coregred}{0.2914} & \textcolor{coregred}{0.3308} & \textcolor{coregred}{0.2992} & \textcolor{coregred}{0.3582} & \textcolor{coregred}{0.3390} \\
 & 720 & 0.4844 & 0.4401 & \textcolor{coreggreen}{0.3331} & \textcolor{coreggreen}{0.3078} & \textcolor{coregred}{0.3379} & \textcolor{coregred}{0.3163} & \textcolor{coregred}{0.3512} & \textcolor{coregred}{0.3234} & \textcolor{coregred}{0.3619} & \textcolor{coregred}{0.3379} \\
\cmidrule(lr){2-12}
 & Avg. & 0.4172 & 0.3905 & \textcolor{coreggreen}{$\substack{\displaystyle 0.2902\\[-1pt]\scriptstyle \downarrow\,0.00\%}$} & \textcolor{coreggreen}{$\substack{\displaystyle 0.2837\\[-1pt]\scriptstyle \downarrow\,0.00\%}$} & \textcolor{coregred}{$\substack{\displaystyle 0.3034\\[-1pt]\scriptstyle \uparrow\,4.55\%}$} & \textcolor{coregred}{$\substack{\displaystyle 0.2960\\[-1pt]\scriptstyle \uparrow\,4.34\%}$} & \textcolor{coregred}{$\substack{\displaystyle 0.3298\\[-1pt]\scriptstyle \uparrow\,13.65\%}$} & \textcolor{coregred}{$\substack{\displaystyle 0.3161\\[-1pt]\scriptstyle \uparrow\,11.42\%}$} & \textcolor{coregred}{$\substack{\displaystyle 0.3517\\[-1pt]\scriptstyle \uparrow\,21.19\%}$} & \textcolor{coregred}{$\substack{\displaystyle 0.3369\\[-1pt]\scriptstyle \uparrow\,18.75\%}$} \\
\bottomrule
\end{tabular}}
\end{table}

\begin{table}[!htbp]\centering\
\caption{iTransformer results at different training ratios in the data-sparsity experiment. Raw denotes the original Backbone result; 100\%, 50\%, 25\%, and 10\% report CoReG at the corresponding training ratios. Non-Raw cells report the value; green indicates a decrease and red indicates an unchanged or increased error relative to the corresponding 100\% setting. Relative changes from the 100\% setting are reported only in the Avg. row. Each Dataset block ends with an Avg. row averaged over the four horizons.}
\label{tab:data-sparse-itransformer}\
\scriptsize\
\setlength{\tabcolsep}{1.5pt}\
\resizebox{\textwidth}{!}{
\begin{tabular}{@{}ll*{10}{r}@{}}\toprule\
Dataset & Horizon & \multicolumn{2}{c}{Raw} & \multicolumn{2}{c}{100\%} & \multicolumn{2}{c}{50\%} & \multicolumn{2}{c}{25\%} & \multicolumn{2}{c}{10\%} \\
 & & MSE & MAE & MSE & MAE & MSE & MAE & MSE & MAE & MSE & MAE \\ \midrule\
ETTm1 & 96 & 0.3343 & 0.3875 & \textcolor{coreggreen}{0.3193} & \textcolor{coreggreen}{0.3783} & \textcolor{coreggreen}{0.3189} & \textcolor{coregred}{0.3796} & \textcolor{coregred}{0.3219} & \textcolor{coregred}{0.3814} & \textcolor{coregred}{0.3318} & \textcolor{coregred}{0.3893} \\
 & 192 & 0.3894 & 0.4229 & \textcolor{coreggreen}{0.3677} & \textcolor{coreggreen}{0.4115} & \textcolor{coregred}{0.3709} & \textcolor{coregred}{0.4136} & \textcolor{coregred}{0.3673} & \textcolor{coregred}{0.4104} & \textcolor{coregred}{0.3785} & \textcolor{coregred}{0.4180} \\
 & 336 & 0.4318 & 0.4494 & \textcolor{coreggreen}{0.4120} & \textcolor{coreggreen}{0.4388} & \textcolor{coregred}{0.4093} & \textcolor{coregred}{0.4383} & \textcolor{coregred}{0.4122} & \textcolor{coregred}{0.4399} & \textcolor{coregred}{0.4229} & \textcolor{coregred}{0.4480} \\
 & 720 & 0.4779 & 0.4855 & \textcolor{coreggreen}{0.4667} & \textcolor{coreggreen}{0.4780} & \textcolor{coregred}{0.4663} & \textcolor{coregred}{0.4786} & \textcolor{coregred}{0.4673} & \textcolor{coregred}{0.4788} & \textcolor{coregred}{0.4784} & \textcolor{coregred}{0.4875} \\
\cmidrule(lr){2-12}
 & Avg. & 0.4083 & 0.4363 & \textcolor{coreggreen}{$\substack{\displaystyle 0.3914\\[-1pt]\scriptstyle \downarrow\,0.00\%}$} & \textcolor{coreggreen}{$\substack{\displaystyle 0.4267\\[-1pt]\scriptstyle \downarrow\,0.00\%}$} & \textcolor{coreggreen}{$\substack{\displaystyle 0.3913\\[-1pt]\scriptstyle \downarrow\,0.03\%}$} & \textcolor{coregred}{$\substack{\displaystyle 0.4275\\[-1pt]\scriptstyle \uparrow\,0.19\%}$} & \textcolor{coregred}{$\substack{\displaystyle 0.3922\\[-1pt]\scriptstyle \uparrow\,0.20\%}$} & \textcolor{coregred}{$\substack{\displaystyle 0.4276\\[-1pt]\scriptstyle \uparrow\,0.21\%}$} & \textcolor{coregred}{$\substack{\displaystyle 0.4029\\[-1pt]\scriptstyle \uparrow\,2.94\%}$} & \textcolor{coregred}{$\substack{\displaystyle 0.4357\\[-1pt]\scriptstyle \uparrow\,2.11\%}$} \\
\midrule
ETTm2 & 96 & 0.1619 & 0.2686 & \textcolor{coreggreen}{0.1522} & \textcolor{coreggreen}{0.2581} & \textcolor{coregred}{0.1544} & \textcolor{coregred}{0.2590} & \textcolor{coregred}{0.1530} & \textcolor{coregred}{0.2605} & \textcolor{coregred}{0.1533} & \textcolor{coregred}{0.2622} \\
 & 192 & 0.1970 & 0.2972 & \textcolor{coreggreen}{0.1877} & \textcolor{coreggreen}{0.2896} & \textcolor{coregred}{0.1847} & \textcolor{coregred}{0.2872} & \textcolor{coregred}{0.1851} & \textcolor{coregred}{0.2878} & \textcolor{coregred}{0.1850} & \textcolor{coregred}{0.2893} \\
 & 336 & 0.2237 & 0.3178 & \textcolor{coreggreen}{0.2163} & \textcolor{coregred}{0.3109} & \textcolor{coregred}{0.2172} & \textcolor{coregred}{0.3120} & \textcolor{coregred}{0.2155} & \textcolor{coregred}{0.3109} & \textcolor{coregred}{0.2172} & \textcolor{coregred}{0.3121} \\
 & 720 & 0.2965 & 0.3684 & \textcolor{coreggreen}{0.2830} & \textcolor{coreggreen}{0.3600} & \textcolor{coregred}{0.2728} & \textcolor{coregred}{0.3529} & \textcolor{coregred}{0.2697} & \textcolor{coregred}{0.3500} & \textcolor{coregred}{0.2696} & \textcolor{coregred}{0.3492} \\
\cmidrule(lr){2-12}
 & Avg. & 0.2198 & 0.3130 & \textcolor{coreggreen}{$\substack{\displaystyle 0.2098\\[-1pt]\scriptstyle \downarrow\,0.00\%}$} & \textcolor{coreggreen}{$\substack{\displaystyle 0.3047\\[-1pt]\scriptstyle \downarrow\,0.00\%}$} & \textcolor{coreggreen}{$\substack{\displaystyle 0.2073\\[-1pt]\scriptstyle \downarrow\,1.19\%}$} & \textcolor{coreggreen}{$\substack{\displaystyle 0.3028\\[-1pt]\scriptstyle \downarrow\,0.62\%}$} & \textcolor{coreggreen}{$\substack{\displaystyle 0.2058\\[-1pt]\scriptstyle \downarrow\,1.91\%}$} & \textcolor{coreggreen}{$\substack{\displaystyle 0.3023\\[-1pt]\scriptstyle \downarrow\,0.79\%}$} & \textcolor{coreggreen}{$\substack{\displaystyle 0.2063\\[-1pt]\scriptstyle \downarrow\,1.67\%}$} & \textcolor{coreggreen}{$\substack{\displaystyle 0.3032\\[-1pt]\scriptstyle \downarrow\,0.49\%}$} \\
\midrule
Exchange & 96 & 0.1284 & 0.2627 & \textcolor{coreggreen}{0.1212} & \textcolor{coreggreen}{0.2509} & \textcolor{coregred}{0.1222} & \textcolor{coregred}{0.2543} & \textcolor{coregred}{0.1575} & \textcolor{coregred}{0.2948} & \textcolor{coregred}{0.2333} & \textcolor{coregred}{0.3615} \\
 & 192 & 0.2488 & 0.3740 & \textcolor{coreggreen}{0.2325} & \textcolor{coreggreen}{0.3546} & \textcolor{coregred}{0.2731} & \textcolor{coregred}{0.3875} & \textcolor{coregred}{0.2977} & \textcolor{coregred}{0.4087} & \textcolor{coregred}{0.3781} & \textcolor{coregred}{0.4618} \\
 & 336 & 0.4118 & 0.4824 & \textcolor{coreggreen}{0.3795} & \textcolor{coreggreen}{0.4570} & \textcolor{coregred}{0.4419} & \textcolor{coregred}{0.4971} & \textcolor{coregred}{0.4503} & \textcolor{coregred}{0.5014} & \textcolor{coregred}{0.5255} & \textcolor{coregred}{0.5463} \\
 & 720 & 1.2182 & 0.8364 & \textcolor{coreggreen}{1.0685} & \textcolor{coreggreen}{0.7842} & \textcolor{coregred}{1.0968} & \textcolor{coregred}{0.7995} & \textcolor{coregred}{1.1136} & \textcolor{coregred}{0.8088} & \textcolor{coregred}{1.1789} & \textcolor{coregred}{0.8228} \\
\cmidrule(lr){2-12}
 & Avg. & 0.5018 & 0.4888 & \textcolor{coreggreen}{$\substack{\displaystyle 0.4504\\[-1pt]\scriptstyle \downarrow\,0.00\%}$} & \textcolor{coreggreen}{$\substack{\displaystyle 0.4617\\[-1pt]\scriptstyle \downarrow\,0.00\%}$} & \textcolor{coregred}{$\substack{\displaystyle 0.4835\\[-1pt]\scriptstyle \uparrow\,7.35\%}$} & \textcolor{coregred}{$\substack{\displaystyle 0.4846\\[-1pt]\scriptstyle \uparrow\,4.96\%}$} & \textcolor{coregred}{$\substack{\displaystyle 0.5048\\[-1pt]\scriptstyle \uparrow\,12.08\%}$} & \textcolor{coregred}{$\substack{\displaystyle 0.5034\\[-1pt]\scriptstyle \uparrow\,9.03\%}$} & \textcolor{coregred}{$\substack{\displaystyle 0.5790\\[-1pt]\scriptstyle \uparrow\,28.55\%}$} & \textcolor{coregred}{$\substack{\displaystyle 0.5481\\[-1pt]\scriptstyle \uparrow\,18.71\%}$} \\
\midrule
PEMS08 & 96 & 0.2230 & 0.2607 & \textcolor{coreggreen}{0.2194} & \textcolor{coreggreen}{0.2513} & \textcolor{coregred}{0.2464} & \textcolor{coregred}{0.2683} & \textcolor{coregred}{0.2976} & \textcolor{coregred}{0.2979} & \textcolor{coregred}{0.3705} & \textcolor{coregred}{0.3436} \\
 & 192 & 0.2921 & 0.2869 & \textcolor{coreggreen}{0.2908} & \textcolor{coreggreen}{0.2653} & \textcolor{coregred}{0.3064} & \textcolor{coregred}{0.2789} & \textcolor{coregred}{0.3452} & \textcolor{coregred}{0.3008} & \textcolor{coregred}{0.3748} & \textcolor{coregred}{0.3294} \\
 & 336 & 0.3217 & 0.3115 & \textcolor{coreggreen}{0.3069} & \textcolor{coreggreen}{0.2840} & \textcolor{coregred}{0.3244} & \textcolor{coregred}{0.2868} & \textcolor{coregred}{0.3499} & \textcolor{coregred}{0.3017} & \textcolor{coregred}{0.3797} & \textcolor{coregred}{0.3285} \\
 & 720 & 0.4029 & 0.3655 & \textcolor{coreggreen}{0.3575} & \textcolor{coreggreen}{0.3009} & \textcolor{coregred}{0.3699} & \textcolor{coregred}{0.3156} & \textcolor{coregred}{0.3779} & \textcolor{coregred}{0.3276} & \textcolor{coregred}{0.3817} & \textcolor{coregred}{0.3412} \\
\cmidrule(lr){2-12}
 & Avg. & 0.3099 & 0.3062 & \textcolor{coreggreen}{$\substack{\displaystyle 0.2937\\[-1pt]\scriptstyle \downarrow\,0.00\%}$} & \textcolor{coreggreen}{$\substack{\displaystyle 0.2754\\[-1pt]\scriptstyle \downarrow\,0.00\%}$} & \textcolor{coregred}{$\substack{\displaystyle 0.3118\\[-1pt]\scriptstyle \uparrow\,6.16\%}$} & \textcolor{coregred}{$\substack{\displaystyle 0.2874\\[-1pt]\scriptstyle \uparrow\,4.36\%}$} & \textcolor{coregred}{$\substack{\displaystyle 0.3426\\[-1pt]\scriptstyle \uparrow\,16.65\%}$} & \textcolor{coregred}{$\substack{\displaystyle 0.3070\\[-1pt]\scriptstyle \uparrow\,11.47\%}$} & \textcolor{coregred}{$\substack{\displaystyle 0.3767\\[-1pt]\scriptstyle \uparrow\,28.26\%}$} & \textcolor{coregred}{$\substack{\displaystyle 0.3357\\[-1pt]\scriptstyle \uparrow\,21.90\%}$} \\
\bottomrule
\end{tabular}}
\end{table}

\begin{table}[!htbp]\centering\
\caption{PatchMLP results at different training ratios in the data-sparsity experiment. Raw denotes the original Backbone result; 100\%, 50\%, 25\%, and 10\% report CoReG at the corresponding training ratios. Non-Raw cells report the value; green indicates a decrease and red indicates an unchanged or increased error relative to the corresponding 100\% setting. Relative changes from the 100\% setting are reported only in the Avg. row. Each Dataset block ends with an Avg. row averaged over the four horizons.}
\label{tab:data-sparse-patchmlp}\
\scriptsize\
\setlength{\tabcolsep}{1.5pt}\
\resizebox{\textwidth}{!}{
\begin{tabular}{@{}ll*{10}{r}@{}}\toprule\
Dataset & Horizon & \multicolumn{2}{c}{Raw} & \multicolumn{2}{c}{100\%} & \multicolumn{2}{c}{50\%} & \multicolumn{2}{c}{25\%} & \multicolumn{2}{c}{10\%} \\
 & & MSE & MAE & MSE & MAE & MSE & MAE & MSE & MAE & MSE & MAE \\ \midrule\
ETTm1 & 96 & 0.3414 & 0.3929 & \textcolor{coreggreen}{0.3234} & \textcolor{coreggreen}{0.3807} & \textcolor{coreggreen}{0.3221} & \textcolor{coreggreen}{0.3805} & \textcolor{coregred}{0.3275} & \textcolor{coregred}{0.3840} & \textcolor{coregred}{0.3456} & \textcolor{coregred}{0.3980} \\
 & 192 & 0.3968 & 0.4315 & \textcolor{coreggreen}{0.3784} & \textcolor{coreggreen}{0.4163} & \textcolor{coregred}{0.3870} & \textcolor{coregred}{0.4247} & \textcolor{coregred}{0.3799} & \textcolor{coregred}{0.4200} & \textcolor{coregred}{0.3898} & \textcolor{coregred}{0.4271} \\
 & 336 & 0.4432 & 0.4586 & \textcolor{coreggreen}{0.4195} & \textcolor{coreggreen}{0.4425} & \textcolor{coregred}{0.4108} & \textcolor{coregred}{0.4406} & \textcolor{coregred}{0.4196} & \textcolor{coregred}{0.4461} & \textcolor{coregred}{0.4287} & \textcolor{coregred}{0.4523} \\
 & 720 & 0.4838 & 0.4855 & \textcolor{coreggreen}{0.4647} & \textcolor{coreggreen}{0.4770} & \textcolor{coregred}{0.4635} & \textcolor{coregred}{0.4766} & \textcolor{coregred}{0.4670} & \textcolor{coregred}{0.4792} & \textcolor{coregred}{0.4809} & \textcolor{coregred}{0.4886} \\
\cmidrule(lr){2-12}
 & Avg. & 0.4163 & 0.4421 & \textcolor{coreggreen}{$\substack{\displaystyle 0.3965\\[-1pt]\scriptstyle \downarrow\,0.00\%}$} & \textcolor{coreggreen}{$\substack{\displaystyle 0.4291\\[-1pt]\scriptstyle \downarrow\,0.00\%}$} & \textcolor{coreggreen}{$\substack{\displaystyle 0.3958\\[-1pt]\scriptstyle \downarrow\,0.18\%}$} & \textcolor{coregred}{$\substack{\displaystyle 0.4306\\[-1pt]\scriptstyle \uparrow\,0.35\%}$} & \textcolor{coregred}{$\substack{\displaystyle 0.3985\\[-1pt]\scriptstyle \uparrow\,0.50\%}$} & \textcolor{coregred}{$\substack{\displaystyle 0.4323\\[-1pt]\scriptstyle \uparrow\,0.75\%}$} & \textcolor{coregred}{$\substack{\displaystyle 0.4112\\[-1pt]\scriptstyle \uparrow\,3.71\%}$} & \textcolor{coregred}{$\substack{\displaystyle 0.4415\\[-1pt]\scriptstyle \uparrow\,2.89\%}$} \\
\midrule
ETTm2 & 96 & 0.1627 & 0.2665 & \textcolor{coreggreen}{0.1571} & \textcolor{coreggreen}{0.2606} & \textcolor{coreggreen}{0.1548} & \textcolor{coreggreen}{0.2597} & \textcolor{coreggreen}{0.1568} & \textcolor{coregred}{0.2628} & \textcolor{coregred}{0.1593} & \textcolor{coregred}{0.2674} \\
 & 192 & 0.2054 & 0.3015 & \textcolor{coreggreen}{0.1901} & \textcolor{coreggreen}{0.2874} & \textcolor{coregred}{0.1913} & \textcolor{coregred}{0.2892} & \textcolor{coregred}{0.1917} & \textcolor{coregred}{0.2912} & \textcolor{coregred}{0.1952} & \textcolor{coregred}{0.2961} \\
 & 336 & 0.2379 & 0.3246 & \textcolor{coreggreen}{0.2326} & \textcolor{coreggreen}{0.3204} & \textcolor{coregred}{0.2293} & \textcolor{coregred}{0.3181} & \textcolor{coregred}{0.2265} & \textcolor{coregred}{0.3176} & \textcolor{coregred}{0.2305} & \textcolor{coregred}{0.3216} \\
 & 720 & 0.3039 & 0.3703 & \textcolor{coreggreen}{0.2846} & \textcolor{coreggreen}{0.3596} & \textcolor{coregred}{0.2840} & \textcolor{coregred}{0.3586} & \textcolor{coregred}{0.2796} & \textcolor{coregred}{0.3556} & \textcolor{coregred}{0.2762} & \textcolor{coregred}{0.3533} \\
\cmidrule(lr){2-12}
 & Avg. & 0.2275 & 0.3157 & \textcolor{coreggreen}{$\substack{\displaystyle 0.2161\\[-1pt]\scriptstyle \downarrow\,0.00\%}$} & \textcolor{coreggreen}{$\substack{\displaystyle 0.3070\\[-1pt]\scriptstyle \downarrow\,0.00\%}$} & \textcolor{coreggreen}{$\substack{\displaystyle 0.2148\\[-1pt]\scriptstyle \downarrow\,0.60\%}$} & \textcolor{coreggreen}{$\substack{\displaystyle 0.3064\\[-1pt]\scriptstyle \downarrow\,0.20\%}$} & \textcolor{coreggreen}{$\substack{\displaystyle 0.2136\\[-1pt]\scriptstyle \downarrow\,1.16\%}$} & \textcolor{coreggreen}{$\substack{\displaystyle 0.3068\\[-1pt]\scriptstyle \downarrow\,0.07\%}$} & \textcolor{coreggreen}{$\substack{\displaystyle 0.2153\\[-1pt]\scriptstyle \downarrow\,0.37\%}$} & \textcolor{coregred}{$\substack{\displaystyle 0.3096\\[-1pt]\scriptstyle \uparrow\,0.85\%}$} \\
\midrule
Exchange & 96 & 0.1470 & 0.2831 & \textcolor{coreggreen}{0.1367} & \textcolor{coreggreen}{0.2715} & \textcolor{coregred}{0.1565} & \textcolor{coregred}{0.2923} & \textcolor{coregred}{0.1749} & \textcolor{coregred}{0.3090} & \textcolor{coregred}{0.2103} & \textcolor{coregred}{0.3399} \\
 & 192 & 0.3369 & 0.4314 & \textcolor{coreggreen}{0.2707} & \textcolor{coreggreen}{0.3837} & \textcolor{coregred}{0.3021} & \textcolor{coregred}{0.4071} & \textcolor{coregred}{0.3129} & \textcolor{coregred}{0.4150} & \textcolor{coregred}{0.3585} & \textcolor{coregred}{0.4479} \\
 & 336 & 0.6113 & 0.5618 & \textcolor{coreggreen}{0.5226} & \textcolor{coreggreen}{0.5240} & \textcolor{coregred}{0.5043} & \textcolor{coregred}{0.5232} & \textcolor{coregred}{0.4856} & \textcolor{coregred}{0.5152} & \textcolor{coregred}{0.5093} & \textcolor{coregred}{0.5314} \\
 & 720 & 1.6860 & 0.9271 & \textcolor{coreggreen}{1.3026} & \textcolor{coreggreen}{0.8398} & \textcolor{coregred}{1.1269} & \textcolor{coregred}{0.8097} & \textcolor{coregred}{1.1391} & \textcolor{coregred}{0.8150} & \textcolor{coregred}{1.1508} & \textcolor{coregred}{0.8155} \\
\cmidrule(lr){2-12}
 & Avg. & 0.6953 & 0.5509 & \textcolor{coreggreen}{$\substack{\displaystyle 0.5581\\[-1pt]\scriptstyle \downarrow\,0.00\%}$} & \textcolor{coreggreen}{$\substack{\displaystyle 0.5048\\[-1pt]\scriptstyle \downarrow\,0.00\%}$} & \textcolor{coreggreen}{$\substack{\displaystyle 0.5225\\[-1pt]\scriptstyle \downarrow\,6.38\%}$} & \textcolor{coregred}{$\substack{\displaystyle 0.5081\\[-1pt]\scriptstyle \uparrow\,0.65\%}$} & \textcolor{coreggreen}{$\substack{\displaystyle 0.5281\\[-1pt]\scriptstyle \downarrow\,5.38\%}$} & \textcolor{coregred}{$\substack{\displaystyle 0.5135\\[-1pt]\scriptstyle \uparrow\,1.72\%}$} & \textcolor{coreggreen}{$\substack{\displaystyle 0.5572\\[-1pt]\scriptstyle \downarrow\,0.16\%}$} & \textcolor{coregred}{$\substack{\displaystyle 0.5337\\[-1pt]\scriptstyle \uparrow\,5.73\%}$} \\
\midrule
PEMS08 & 96 & 0.2292 & 0.2650 & \textcolor{coreggreen}{0.2183} & \textcolor{coreggreen}{0.2512} & \textcolor{coregred}{0.2584} & \textcolor{coregred}{0.2761} & \textcolor{coregred}{0.3096} & \textcolor{coregred}{0.3072} & \textcolor{coregred}{0.3691} & \textcolor{coregred}{0.3460} \\
 & 192 & 0.3038 & 0.2772 & \textcolor{coreggreen}{0.2903} & \textcolor{coreggreen}{0.2613} & \textcolor{coregred}{0.3047} & \textcolor{coregred}{0.2811} & \textcolor{coregred}{0.3367} & \textcolor{coregred}{0.3015} & \textcolor{coregred}{0.3763} & \textcolor{coregred}{0.3339} \\
 & 336 & 0.3573 & 0.3109 & \textcolor{coreggreen}{0.3218} & \textcolor{coreggreen}{0.2792} & \textcolor{coregred}{0.3365} & \textcolor{coregred}{0.2909} & \textcolor{coregred}{0.3536} & \textcolor{coregred}{0.3030} & \textcolor{coregred}{0.3760} & \textcolor{coregred}{0.3233} \\
 & 720 & 0.4082 & 0.3605 & \textcolor{coreggreen}{0.3644} & \textcolor{coreggreen}{0.3042} & \textcolor{coregred}{0.3747} & \textcolor{coregred}{0.3167} & \textcolor{coregred}{0.3823} & \textcolor{coregred}{0.3300} & \textcolor{coregred}{0.3952} & \textcolor{coregred}{0.3580} \\
\cmidrule(lr){2-12}
 & Avg. & 0.3247 & 0.3034 & \textcolor{coreggreen}{$\substack{\displaystyle 0.2987\\[-1pt]\scriptstyle \downarrow\,0.00\%}$} & \textcolor{coreggreen}{$\substack{\displaystyle 0.2740\\[-1pt]\scriptstyle \downarrow\,0.00\%}$} & \textcolor{coregred}{$\substack{\displaystyle 0.3186\\[-1pt]\scriptstyle \uparrow\,6.66\%}$} & \textcolor{coregred}{$\substack{\displaystyle 0.2912\\[-1pt]\scriptstyle \uparrow\,6.28\%}$} & \textcolor{coregred}{$\substack{\displaystyle 0.3455\\[-1pt]\scriptstyle \uparrow\,15.67\%}$} & \textcolor{coregred}{$\substack{\displaystyle 0.3104\\[-1pt]\scriptstyle \uparrow\,13.28\%}$} & \textcolor{coregred}{$\substack{\displaystyle 0.3791\\[-1pt]\scriptstyle \uparrow\,26.92\%}$} & \textcolor{coregred}{$\substack{\displaystyle 0.3403\\[-1pt]\scriptstyle \uparrow\,24.20\%}$} \\
\bottomrule
\end{tabular}}
\end{table}

\begin{table}[!htbp]\centering\
\caption{Amplifier results at different training ratios in the data-sparsity experiment. Raw denotes the original Backbone result; 100\%, 50\%, 25\%, and 10\% report CoReG at the corresponding training ratios. Non-Raw cells report the value; green indicates a decrease and red indicates an unchanged or increased error relative to the corresponding 100\% setting. Relative changes from the 100\% setting are reported only in the Avg. row. Each Dataset block ends with an Avg. row averaged over the four horizons.}
\label{tab:data-sparse-amplifier}\
\scriptsize\
\setlength{\tabcolsep}{1.5pt}\
\resizebox{\textwidth}{!}{
\begin{tabular}{@{}ll*{10}{r}@{}}\toprule\
Dataset & Horizon & \multicolumn{2}{c}{Raw} & \multicolumn{2}{c}{100\%} & \multicolumn{2}{c}{50\%} & \multicolumn{2}{c}{25\%} & \multicolumn{2}{c}{10\%} \\
 & & MSE & MAE & MSE & MAE & MSE & MAE & MSE & MAE & MSE & MAE \\ \midrule\
ETTm1 & 96 & 0.3308 & 0.3811 & \textcolor{coreggreen}{0.3188} & \textcolor{coreggreen}{0.3731} & \textcolor{coregred}{0.3211} & \textcolor{coregred}{0.3770} & \textcolor{coregred}{0.3212} & \textcolor{coregred}{0.3797} & \textcolor{coregred}{0.3363} & \textcolor{coregred}{0.3931} \\
 & 192 & 0.3775 & 0.4102 & \textcolor{coreggreen}{0.3665} & \textcolor{coreggreen}{0.4053} & \textcolor{coregred}{0.3649} & \textcolor{coregred}{0.4062} & \textcolor{coregred}{0.3706} & \textcolor{coregred}{0.4119} & \textcolor{coregred}{0.3843} & \textcolor{coregred}{0.4227} \\
 & 336 & 0.4218 & 0.4395 & \textcolor{coreggreen}{0.4095} & \textcolor{coreggreen}{0.4344} & \textcolor{coregred}{0.4047} & \textcolor{coregred}{0.4346} & \textcolor{coregred}{0.4127} & \textcolor{coregred}{0.4394} & \textcolor{coregred}{0.4246} & \textcolor{coregred}{0.4494} \\
 & 720 & 0.4777 & 0.4799 & \textcolor{coreggreen}{0.4652} & \textcolor{coreggreen}{0.4744} & \textcolor{coregred}{0.4630} & \textcolor{coregred}{0.4751} & \textcolor{coregred}{0.4671} & \textcolor{coregred}{0.4786} & \textcolor{coregred}{0.4808} & \textcolor{coregred}{0.4884} \\
\cmidrule(lr){2-12}
 & Avg. & 0.4020 & 0.4277 & \textcolor{coreggreen}{$\substack{\displaystyle 0.3900\\[-1pt]\scriptstyle \downarrow\,0.00\%}$} & \textcolor{coreggreen}{$\substack{\displaystyle 0.4218\\[-1pt]\scriptstyle \downarrow\,0.00\%}$} & \textcolor{coreggreen}{$\substack{\displaystyle 0.3884\\[-1pt]\scriptstyle \downarrow\,0.41\%}$} & \textcolor{coregred}{$\substack{\displaystyle 0.4232\\[-1pt]\scriptstyle \uparrow\,0.33\%}$} & \textcolor{coregred}{$\substack{\displaystyle 0.3929\\[-1pt]\scriptstyle \uparrow\,0.74\%}$} & \textcolor{coregred}{$\substack{\displaystyle 0.4274\\[-1pt]\scriptstyle \uparrow\,1.33\%}$} & \textcolor{coregred}{$\substack{\displaystyle 0.4065\\[-1pt]\scriptstyle \uparrow\,4.23\%}$} & \textcolor{coregred}{$\substack{\displaystyle 0.4384\\[-1pt]\scriptstyle \uparrow\,3.94\%}$} \\
\midrule
ETTm2 & 96 & 0.1511 & 0.2582 & \textcolor{coreggreen}{0.1462} & \textcolor{coreggreen}{0.2523} & \textcolor{coregred}{0.1529} & \textcolor{coregred}{0.2577} & \textcolor{coregred}{0.1525} & \textcolor{coregred}{0.2597} & \textcolor{coregred}{0.1518} & \textcolor{coregred}{0.2606} \\
 & 192 & 0.1902 & 0.2893 & \textcolor{coreggreen}{0.1814} & \textcolor{coreggreen}{0.2818} & \textcolor{coregred}{0.1786} & \textcolor{coregred}{0.2810} & \textcolor{coregred}{0.1822} & \textcolor{coregred}{0.2849} & \textcolor{coregred}{0.1888} & \textcolor{coregred}{0.2920} \\
 & 336 & 0.2150 & 0.3110 & \textcolor{coreggreen}{0.2093} & \textcolor{coreggreen}{0.3058} & \textcolor{coregred}{0.2126} & \textcolor{coregred}{0.3080} & \textcolor{coregred}{0.2140} & \textcolor{coregred}{0.3107} & \textcolor{coregred}{0.2169} & \textcolor{coregred}{0.3117} \\
 & 720 & 0.2653 & 0.3487 & \textcolor{coreggreen}{0.2629} & \textcolor{coreggreen}{0.3475} & \textcolor{coregred}{0.2640} & \textcolor{coregred}{0.3462} & \textcolor{coregred}{0.2690} & \textcolor{coregred}{0.3488} & \textcolor{coregred}{0.2670} & \textcolor{coregred}{0.3478} \\
\cmidrule(lr){2-12}
 & Avg. & 0.2054 & 0.3018 & \textcolor{coreggreen}{$\substack{\displaystyle 0.1999\\[-1pt]\scriptstyle \downarrow\,0.00\%}$} & \textcolor{coreggreen}{$\substack{\displaystyle 0.2968\\[-1pt]\scriptstyle \downarrow\,0.00\%}$} & \textcolor{coregred}{$\substack{\displaystyle 0.2020\\[-1pt]\scriptstyle \uparrow\,1.05\%}$} & \textcolor{coregred}{$\substack{\displaystyle 0.2982\\[-1pt]\scriptstyle \uparrow\,0.47\%}$} & \textcolor{coregred}{$\substack{\displaystyle 0.2044\\[-1pt]\scriptstyle \uparrow\,2.25\%}$} & \textcolor{coregred}{$\substack{\displaystyle 0.3010\\[-1pt]\scriptstyle \uparrow\,1.42\%}$} & \textcolor{coregred}{$\substack{\displaystyle 0.2061\\[-1pt]\scriptstyle \uparrow\,3.10\%}$} & \textcolor{coregred}{$\substack{\displaystyle 0.3030\\[-1pt]\scriptstyle \uparrow\,2.09\%}$} \\
\midrule
Exchange & 96 & 0.1809 & 0.3194 & \textcolor{coreggreen}{0.1370} & \textcolor{coreggreen}{0.2731} & \textcolor{coreggreen}{0.1167} & \textcolor{coreggreen}{0.2458} & \textcolor{coregred}{0.1563} & \textcolor{coregred}{0.2930} & \textcolor{coregred}{0.2648} & \textcolor{coregred}{0.3854} \\
 & 192 & 0.2157 & 0.3390 & \textcolor{coregred}{0.2201} & \textcolor{coregred}{0.3421} & \textcolor{coregred}{0.2524} & \textcolor{coregred}{0.3703} & \textcolor{coregred}{0.2810} & \textcolor{coregred}{0.3947} & \textcolor{coregred}{0.3734} & \textcolor{coregred}{0.4577} \\
 & 336 & 0.3663 & 0.4440 & \textcolor{coregred}{0.3775} & \textcolor{coregred}{0.4519} & \textcolor{coregred}{0.4234} & \textcolor{coregred}{0.4838} & \textcolor{coregred}{0.4598} & \textcolor{coregred}{0.5028} & \textcolor{coregred}{0.5074} & \textcolor{coregred}{0.5330} \\
 & 720 & 1.0668 & 0.7860 & \textcolor{coregred}{1.0753} & \textcolor{coreggreen}{0.7831} & \textcolor{coregred}{1.1137} & \textcolor{coregred}{0.8045} & \textcolor{coregred}{1.1117} & \textcolor{coregred}{0.8062} & \textcolor{coregred}{1.1580} & \textcolor{coregred}{0.8156} \\
\cmidrule(lr){2-12}
 & Avg. & 0.4574 & 0.4721 & \textcolor{coreggreen}{$\substack{\displaystyle 0.4525\\[-1pt]\scriptstyle \downarrow\,0.00\%}$} & \textcolor{coreggreen}{$\substack{\displaystyle 0.4626\\[-1pt]\scriptstyle \downarrow\,0.00\%}$} & \textcolor{coregred}{$\substack{\displaystyle 0.4766\\[-1pt]\scriptstyle \uparrow\,5.33\%}$} & \textcolor{coregred}{$\substack{\displaystyle 0.4761\\[-1pt]\scriptstyle \uparrow\,2.92\%}$} & \textcolor{coregred}{$\substack{\displaystyle 0.5022\\[-1pt]\scriptstyle \uparrow\,10.98\%}$} & \textcolor{coregred}{$\substack{\displaystyle 0.4992\\[-1pt]\scriptstyle \uparrow\,7.91\%}$} & \textcolor{coregred}{$\substack{\displaystyle 0.5759\\[-1pt]\scriptstyle \uparrow\,27.27\%}$} & \textcolor{coregred}{$\substack{\displaystyle 0.5479\\[-1pt]\scriptstyle \uparrow\,18.44\%}$} \\
\midrule
PEMS08 & 96 & 0.4914 & 0.4312 & \textcolor{coreggreen}{0.2502} & \textcolor{coreggreen}{0.2615} & \textcolor{coregred}{0.2724} & \textcolor{coregred}{0.2803} & \textcolor{coregred}{0.3211} & \textcolor{coregred}{0.3153} & \textcolor{coregred}{0.4884} & \textcolor{coregred}{0.4254} \\
 & 192 & 0.4704 & 0.4004 & \textcolor{coreggreen}{0.3161} & \textcolor{coreggreen}{0.2752} & \textcolor{coregred}{0.3242} & \textcolor{coregred}{0.2870} & \textcolor{coregred}{0.3492} & \textcolor{coregred}{0.3025} & \textcolor{coregred}{0.4114} & \textcolor{coregred}{0.3674} \\
 & 336 & 0.4671 & 0.4062 & \textcolor{coreggreen}{0.3265} & \textcolor{coreggreen}{0.2823} & \textcolor{coregred}{0.3371} & \textcolor{coregred}{0.2930} & \textcolor{coregred}{0.3690} & \textcolor{coregred}{0.3279} & \textcolor{coregred}{0.3818} & \textcolor{coregred}{0.3386} \\
 & 720 & 0.5026 & 0.4561 & \textcolor{coreggreen}{0.3671} & \textcolor{coreggreen}{0.3080} & \textcolor{coregred}{0.3797} & \textcolor{coregred}{0.3200} & \textcolor{coregred}{0.3844} & \textcolor{coregred}{0.3254} & \textcolor{coregred}{0.3839} & \textcolor{coregred}{0.3434} \\
\cmidrule(lr){2-12}
 & Avg. & 0.4829 & 0.4235 & \textcolor{coreggreen}{$\substack{\displaystyle 0.3150\\[-1pt]\scriptstyle \downarrow\,0.00\%}$} & \textcolor{coreggreen}{$\substack{\displaystyle 0.2818\\[-1pt]\scriptstyle \downarrow\,0.00\%}$} & \textcolor{coregred}{$\substack{\displaystyle 0.3284\\[-1pt]\scriptstyle \uparrow\,4.25\%}$} & \textcolor{coregred}{$\substack{\displaystyle 0.2951\\[-1pt]\scriptstyle \uparrow\,4.72\%}$} & \textcolor{coregred}{$\substack{\displaystyle 0.3559\\[-1pt]\scriptstyle \uparrow\,12.98\%}$} & \textcolor{coregred}{$\substack{\displaystyle 0.3178\\[-1pt]\scriptstyle \uparrow\,12.78\%}$} & \textcolor{coregred}{$\substack{\displaystyle 0.4164\\[-1pt]\scriptstyle \uparrow\,32.19\%}$} & \textcolor{coregred}{$\substack{\displaystyle 0.3687\\[-1pt]\scriptstyle \uparrow\,30.84\%}$} \\
\bottomrule
\end{tabular}}
\end{table}

\FloatBarrier
\subsection{Complete RoleGeo Supervision Ablation Results}\label{app:role-supervision-results}

Table~\ref{tab:role-supervision-detailed} reports complete paired results for the eight datasets and four horizons in the supervision analysis of Appendix~\ref{rq:role-supervision}. FULL uses historical paired results. The three supervision variants retain the same paired assets and unbiased retrieval-key definition, rebuilding RoleGeo memories and training forecasting fusion modules separately. All results use seed 2027.

\begin{table}[!htbp]
\centering
\caption{Complete paired MSE and MAE results for RoleGeo supervision variants with DLinear. Each variant reports the four forecast horizons and their mean error, Avg. Errors are shown to four decimals. Green and red indicate errors below and not below FULL, respectively; colors use unrounded values.}
\label{tab:role-supervision-detailed}
\scriptsize
\setlength{\tabcolsep}{2pt}
\renewcommand{\arraystretch}{1.03}
\resizebox{\textwidth}{!}{%
\begin{tabular}{@{}ll*{16}{c}@{}}
\toprule
Variant & Horizon & \multicolumn{2}{c}{ETTh1} & \multicolumn{2}{c}{ETTh2} & \multicolumn{2}{c}{ETTm1} & \multicolumn{2}{c}{ETTm2} & \multicolumn{2}{c}{Weather} & \multicolumn{2}{c}{Exchange} & \multicolumn{2}{c}{PEMS08} & \multicolumn{2}{c}{PEMS04} \\
\cmidrule(lr){3-4}\cmidrule(lr){5-6}\cmidrule(lr){7-8}\cmidrule(lr){9-10}\cmidrule(lr){11-12}\cmidrule(lr){13-14}\cmidrule(lr){15-16}\cmidrule(lr){17-18}
 & & MSE & MAE & MSE & MAE & MSE & MAE & MSE & MAE & MSE & MAE & MSE & MAE & MSE & MAE & MSE & MAE \\
\midrule
\multirow{5}{*}{FULL} & 96 & 0.4223 & 0.4518 & 0.2232 & 0.3205 & 0.3132 & 0.3693 & 0.1462 & 0.2503 & 0.1565 & 0.2112 & 0.1051 & 0.2421 & 0.2399 & 0.2700 & 0.1438 & 0.2546 \\
 & 192 & 0.4628 & 0.4809 & 0.2723 & 0.3602 & 0.3563 & 0.3981 & 0.1781 & 0.2785 & 0.2007 & 0.2545 & 0.1937 & 0.3318 & 0.2861 & 0.2759 & 0.1382 & 0.2469 \\
 & 336 & 0.5067 & 0.5149 & 0.2969 & 0.3839 & 0.4027 & 0.4292 & 0.2101 & 0.3050 & 0.2468 & 0.2916 & 0.2931 & 0.4187 & 0.3018 & 0.2811 & 0.1418 & 0.2495 \\
 & 720 & 0.6163 & 0.5864 & 0.3804 & 0.4442 & 0.4518 & 0.4655 & 0.2698 & 0.3491 & 0.3089 & 0.3416 & 0.5797 & 0.6122 & 0.3331 & 0.3078 & 0.1603 & 0.2685 \\
 & Avg. & 0.5020 & 0.5085 & 0.2932 & 0.3772 & 0.3810 & 0.4155 & 0.2010 & 0.2957 & 0.2282 & 0.2747 & 0.2929 & 0.4012 & 0.2902 & 0.2837 & 0.1460 & 0.2549 \\
\midrule
\multirow{5}{*}{\shortstack[l]{Target-Future\\Only}} & 96 & \textcolor{coreggreen}{0.4222} & \textcolor{coreggreen}{0.4517} & \textcolor{coreggreen}{0.2231} & \textcolor{coreggreen}{0.3202} & \textcolor{coregred}{0.3133} & \textcolor{coregred}{0.3694} & \textcolor{coregred}{0.1465} & \textcolor{coregred}{0.2506} & \textcolor{coregred}{0.1583} & \textcolor{coregred}{0.2131} & \textcolor{coregred}{0.1277} & \textcolor{coregred}{0.2716} & \textcolor{coregred}{0.2414} & \textcolor{coreggreen}{0.2699} & \textcolor{coregred}{0.1442} & \textcolor{coregred}{0.2550} \\
 & 192 & \textcolor{coregred}{0.4629} & \textcolor{coregred}{0.4809} & \textcolor{coregred}{0.2733} & \textcolor{coregred}{0.3605} & \textcolor{coregred}{0.3564} & \textcolor{coregred}{0.3984} & \textcolor{coregred}{0.1794} & \textcolor{coregred}{0.2793} & \textcolor{coregred}{0.2014} & \textcolor{coregred}{0.2552} & \textcolor{coregred}{0.1939} & \textcolor{coreggreen}{0.3314} & \textcolor{coregred}{0.2891} & \textcolor{coregred}{0.2761} & \textcolor{coregred}{0.1390} & \textcolor{coregred}{0.2475} \\
 & 336 & \textcolor{coregred}{0.5072} & \textcolor{coregred}{0.5151} & \textcolor{coregred}{0.2975} & \textcolor{coregred}{0.3846} & \textcolor{coreggreen}{0.4027} & \textcolor{coregred}{0.4294} & \textcolor{coregred}{0.2106} & \textcolor{coreggreen}{0.3049} & \textcolor{coreggreen}{0.2462} & \textcolor{coreggreen}{0.2913} & \textcolor{coregred}{0.2938} & \textcolor{coregred}{0.4206} & \textcolor{coreggreen}{0.3016} & \textcolor{coregred}{0.2813} & \textcolor{coregred}{0.1420} & \textcolor{coregred}{0.2497} \\
 & 720 & \textcolor{coregred}{0.6164} & \textcolor{coregred}{0.5865} & \textcolor{coregred}{0.3854} & \textcolor{coregred}{0.4472} & \textcolor{coregred}{0.4526} & \textcolor{coregred}{0.4659} & \textcolor{coregred}{0.2718} & \textcolor{coregred}{0.3494} & \textcolor{coreggreen}{0.3081} & \textcolor{coreggreen}{0.3407} & \textcolor{coregred}{0.5905} & \textcolor{coregred}{0.6162} & \textcolor{coreggreen}{0.3323} & \textcolor{coreggreen}{0.3078} & \textcolor{coregred}{0.1603} & \textcolor{coregred}{0.2685} \\
 & Avg. & \textcolor{coregred}{0.5022} & \textcolor{coregred}{0.5085} & \textcolor{coregred}{0.2949} & \textcolor{coregred}{0.3781} & \textcolor{coregred}{0.3813} & \textcolor{coregred}{0.4158} & \textcolor{coregred}{0.2021} & \textcolor{coregred}{0.2960} & \textcolor{coregred}{0.2285} & \textcolor{coregred}{0.2751} & \textcolor{coregred}{0.3015} & \textcolor{coregred}{0.4099} & \textcolor{coregred}{0.2911} & \textcolor{coregred}{0.2837} & \textcolor{coregred}{0.1464} & \textcolor{coregred}{0.2552} \\
\midrule
\multirow{5}{*}{\shortstack[l]{Role-Response\\Only}} & 96 & \textcolor{coregred}{0.4235} & \textcolor{coregred}{0.4524} & \textcolor{coregred}{0.2233} & \textcolor{coregred}{0.3205} & \textcolor{coreggreen}{0.3121} & \textcolor{coreggreen}{0.3680} & \textcolor{coreggreen}{0.1459} & \textcolor{coreggreen}{0.2501} & \textcolor{coregred}{0.1580} & \textcolor{coregred}{0.2133} & \textcolor{coreggreen}{0.1016} & \textcolor{coreggreen}{0.2388} & \textcolor{coregred}{0.2419} & \textcolor{coregred}{0.2713} & \textcolor{coregred}{0.1454} & \textcolor{coregred}{0.2553} \\
 & 192 & \textcolor{coregred}{0.4636} & \textcolor{coregred}{0.4815} & \textcolor{coregred}{0.2726} & \textcolor{coreggreen}{0.3601} & \textcolor{coreggreen}{0.3551} & \textcolor{coreggreen}{0.3970} & \textcolor{coreggreen}{0.1777} & \textcolor{coreggreen}{0.2781} & \textcolor{coreggreen}{0.2007} & \textcolor{coregred}{0.2547} & \textcolor{coreggreen}{0.1918} & \textcolor{coreggreen}{0.3294} & \textcolor{coreggreen}{0.2852} & \textcolor{coregred}{0.2775} & \textcolor{coregred}{0.1408} & \textcolor{coregred}{0.2490} \\
 & 336 & \textcolor{coregred}{0.5076} & \textcolor{coregred}{0.5154} & \textcolor{coregred}{0.2972} & \textcolor{coregred}{0.3843} & \textcolor{coreggreen}{0.4026} & \textcolor{coreggreen}{0.4282} & \textcolor{coreggreen}{0.2091} & \textcolor{coreggreen}{0.3042} & \textcolor{coreggreen}{0.2467} & \textcolor{coreggreen}{0.2914} & \textcolor{coregred}{0.2943} & \textcolor{coregred}{0.4201} & \textcolor{coregred}{0.3032} & \textcolor{coregred}{0.2841} & \textcolor{coregred}{0.1426} & \textcolor{coregred}{0.2513} \\
 & 720 & \textcolor{coreggreen}{0.6162} & \textcolor{coregred}{0.5866} & \textcolor{coregred}{0.3807} & \textcolor{coregred}{0.4445} & \textcolor{coregred}{0.4527} & \textcolor{coregred}{0.4659} & \textcolor{coregred}{0.2702} & \textcolor{coreggreen}{0.3484} & \textcolor{coreggreen}{0.3087} & \textcolor{coreggreen}{0.3410} & \textcolor{coregred}{0.5938} & \textcolor{coregred}{0.6189} & \textcolor{coregred}{0.3356} & \textcolor{coregred}{0.3137} & \textcolor{coreggreen}{0.1600} & \textcolor{coregred}{0.2697} \\
 & Avg. & \textcolor{coregred}{0.5027} & \textcolor{coregred}{0.5090} & \textcolor{coregred}{0.2934} & \textcolor{coregred}{0.3774} & \textcolor{coreggreen}{0.3806} & \textcolor{coreggreen}{0.4148} & \textcolor{coreggreen}{0.2007} & \textcolor{coreggreen}{0.2952} & \textcolor{coregred}{0.2285} & \textcolor{coregred}{0.2751} & \textcolor{coregred}{0.2954} & \textcolor{coregred}{0.4018} & \textcolor{coregred}{0.2915} & \textcolor{coregred}{0.2866} & \textcolor{coregred}{0.1472} & \textcolor{coregred}{0.2563} \\
\midrule
\multirow{5}{*}{\shortstack[l]{Equal\\Weighting}} & 96 & \textcolor{coreggreen}{0.4222} & \textcolor{coreggreen}{0.4517} & \textcolor{coreggreen}{0.2228} & \textcolor{coreggreen}{0.3199} & \textcolor{coreggreen}{0.3127} & \textcolor{coreggreen}{0.3691} & \textcolor{coregred}{0.1465} & \textcolor{coregred}{0.2505} & \textcolor{coregred}{0.1584} & \textcolor{coregred}{0.2134} & \textcolor{coregred}{0.1277} & \textcolor{coregred}{0.2704} & \textcolor{coregred}{0.2408} & \textcolor{coreggreen}{0.2695} & \textcolor{coreggreen}{0.1430} & \textcolor{coreggreen}{0.2540} \\
 & 192 & \textcolor{coregred}{0.4630} & \textcolor{coregred}{0.4810} & \textcolor{coregred}{0.2723} & \textcolor{coreggreen}{0.3596} & \textcolor{coreggreen}{0.3561} & \textcolor{coregred}{0.3984} & \textcolor{coregred}{0.1792} & \textcolor{coregred}{0.2791} & \textcolor{coregred}{0.2014} & \textcolor{coregred}{0.2552} & \textcolor{coreggreen}{0.1935} & \textcolor{coregred}{0.3323} & \textcolor{coreggreen}{0.2824} & \textcolor{coreggreen}{0.2741} & \textcolor{coregred}{0.1389} & \textcolor{coregred}{0.2473} \\
 & 336 & \textcolor{coregred}{0.5068} & \textcolor{coregred}{0.5149} & \textcolor{coregred}{0.2975} & \textcolor{coregred}{0.3845} & \textcolor{coregred}{0.4028} & \textcolor{coregred}{0.4294} & \textcolor{coregred}{0.2104} & \textcolor{coreggreen}{0.3047} & \textcolor{coreggreen}{0.2462} & \textcolor{coreggreen}{0.2911} & \textcolor{coregred}{0.2980} & \textcolor{coregred}{0.4203} & \textcolor{coreggreen}{0.2999} & \textcolor{coreggreen}{0.2801} & \textcolor{coregred}{0.1420} & \textcolor{coregred}{0.2496} \\
 & 720 & \textcolor{coregred}{0.6165} & \textcolor{coregred}{0.5865} & \textcolor{coregred}{0.3817} & \textcolor{coregred}{0.4448} & \textcolor{coregred}{0.4521} & \textcolor{coregred}{0.4656} & \textcolor{coregred}{0.2721} & \textcolor{coregred}{0.3498} & \textcolor{coreggreen}{0.3075} & \textcolor{coreggreen}{0.3400} & \textcolor{coregred}{0.5850} & \textcolor{coregred}{0.6144} & \textcolor{coreggreen}{0.3290} & \textcolor{coreggreen}{0.3059} & \textcolor{coregred}{0.1605} & \textcolor{coregred}{0.2686} \\
 & Avg. & \textcolor{coregred}{0.5021} & \textcolor{coregred}{0.5085} & \textcolor{coregred}{0.2936} & \textcolor{coregred}{0.3772} & \textcolor{coreggreen}{0.3809} & \textcolor{coregred}{0.4156} & \textcolor{coregred}{0.2020} & \textcolor{coregred}{0.2960} & \textcolor{coregred}{0.2284} & \textcolor{coregred}{0.2749} & \textcolor{coregred}{0.3010} & \textcolor{coregred}{0.4093} & \textcolor{coreggreen}{0.2880} & \textcolor{coreggreen}{0.2824} & \textcolor{coregred}{0.1461} & \textcolor{coreggreen}{0.2549} \\
\bottomrule
\end{tabular}}
\end{table}

\FloatBarrier
\clearpage
\section{LLM Usage}\label{app:llm}
\label{app:llm-usage}

We used GPT-5.6 as an auxiliary language tool during the manuscript preparation process. Its use was limited to polishing the language, organizing sentences, and improving readability.

GPT-5.6 had no role in defining the research questions, designing the study, conceiving the methodology, implementing or conducting the experiments, analyzing the results, or formulating the conclusions. The authors conceived, executed, and independently verified all methodological contributions, experimental implementation and execution, analyses, and conclusions. The authors take full responsibility for the technical content, reported results, and final wording of this paper.

\FloatBarrier

\end{document}